\documentclass[11pt]{article}
\usepackage[letterpaper, margin=1in]{geometry}

\usepackage{amsmath,amssymb,mathtools}
\usepackage{amsthm}
\usepackage{enumitem}
\usepackage{needspace}
\usepackage{array}
\usepackage{multirow}

\usepackage{hyperref}
\usepackage[capitalize]{cleveref}
\usepackage[square,numbers]{natbib}

\usepackage{xcolor}
\usepackage{tikz}
\usetikzlibrary{shapes.geometric,calc,patterns, decorations.pathreplacing,
calligraphy}

\newtheorem{theorem}{Theorem}
\newtheorem{lemma}{Lemma}
\newtheorem{proposition}{Proposition}

\theoremstyle{definition}
\newtheorem{definition}{Definition}
\newtheorem{example}{Example}

\theoremstyle{remark}
\newtheorem{remark}{Remark}

\crefname{equation}{Eq.}{Eqs.}
\Crefname{equation}{Eq.}{Eqs.}
\crefname{appendix}{Appendix}{Appendices}
\Crefname{appendix}{Appendix}{Appendices}

\newcommand{\E}{\mathsf{E}}
\newcommand{\R}{\mathbb{R}}

\newcommand{\Cov}{\mathsf{Cov}}
\newcommand{\var}{\mathsf{Var}}
\newcommand{\Var}{\var}

\newcommand{\T}{^{\mathsf{T}}}
\newcommand{\frob}{\mathsf{F}}
\newcommand{\HS}{\mathsf{HS}}
\newcommand{\tr}{{\mathsf{tr}}}
\newcommand{\norm}[1]{\lVert#1\rVert}
\newcommand{\abs}[1]{\lvert#1\rvert}
\newcommand{\TV}{\operatorname{TV}}
\newcommand{\KL}{\operatorname{KL}}
\newcommand{\cP}{\mathcal{P}}

\newcommand{\cG}{\mathcal{G}}

\newcommand{\cU}{\mathcal{U}}
\newcommand{\activeblock}{A}
\newcommand{\balanced}{B}
\newcommand{\leftover}{C}
\newcommand{\multiclassrademachernormalized}{\widehat{\mathfrak
R}^{\mathrm{vec}}}
\newcommand{\multiclassrademacherstandard}{\widehat{\mathfrak
R}^{\mathrm{multi}}}
\newcommand{\rademachernormalized}{\widehat{\mathfrak R}}

\newcommand{\neff}{n_{\mathrm{eff}}}
\makeatletter
\newcommand{\compactparagraph}{\@startsection{paragraph}{4}{\z@}{1.25ex \@plus
.5ex \@minus .2ex}{-1em}{\normalfont\normalsize\bfseries}}
\makeatother
\newcommand{\ind}{\mathbb{I}}

\newcommand{\eps}{\varepsilon}

\newcommand{\wh}{\widehat}
\newcommand{\hyps}{\mathcal{H}}

\newcommand{\one}{\mathbf{1}}

\DeclareMathOperator*{\argmin}{argmin}

\newcommand*{\adddisplayspace}{\vskip\belowdisplayskip}

\usepackage[utf8]{inputenc}
\usepackage{amsthm, amsmath, amsfonts, amssymb}
\usepackage[normalem]{ulem}
\usepackage{xspace}
\usepackage{hyperref}
\usepackage{xcolor}
\usepackage{enumitem}
\usepackage[at]{easylist}

\usepackage[T1]{fontenc}    

\usepackage{url}            
\usepackage{booktabs}       

\usepackage{nicefrac}       
\usepackage{microtype}      

\usepackage{graphicx}
\usepackage{algorithm, algorithmic}

\usepackage{mathtools}

\usepackage{thmtools, thm-restate}
\usepackage{enumitem}

\usepackage{graphicx,wrapfig}
\usepackage[font=small]{caption}

\newcommand{\mathify}[1]{\ensuremath{#1}\xspace}
\newcommand{\fs}{\mathify{\mathcal{X}}} 
\newcommand{\ls}{\mathify{\mathcal{Y}}} 

\usepackage[textsize=tiny]{todonotes}

\usepackage{amsfonts}
\usepackage{dsfont}
\usepackage{amsthm}
\usepackage{color}
\usepackage{thmtools}

\newcommand{\hs}{h^\star}

\newcommand{\regret}{{{Reg}}}

\newcommand{\cX}{\mathcal{X}}
\newcommand{\cY}{\mathcal{Y}}
\newcommand{\cZ}{\mathcal{Z}}
\newcommand{\popl}{\mathcal{L}}

\newcommand{\cD}{\mathcal{D}}
\newcommand{\cF}{\mathcal{F}}
\newcommand{\cM}{\mathcal{M}}
\newcommand{\Rset}{\mathbb{R}}

\newcommand{\full}[1]{\ifnum \FULL=1{#1}\fi}
\newcommand{\short}[1]{\ifnum \FULL=0{#1}\fi}

\usepackage{etoolbox}
\makeatletter
\patchcmd{\l@section}{1.0em \@plus\p@}{0.4em \@plus\p@}{}{}
\makeatother

\title{\bf Supervised Learning with Hidden Correspondences}

\author{%
    August Chen\thanks{Cornell University.} \and
    Claudio Gentile\thanks{Google Research NYC.} \and
    Haim Kaplan\thanks{School of Computer Science and AI, Tel Aviv University;
    and Google Research, Tel Aviv.} \and
    Tomer Koren\footnotemark[3]
    }
\date{}

\begin{document}
\pagenumbering{roman}

\maketitle
\thispagestyle{empty}

\begin{abstract}
In standard supervised models of machine learning, every input comes with its
own label. In many applications, however, the link between inputs and labels is
lost or withheld, while side information still restricts the possible links
between inputs and labels, for example when databases without a common
identifier are merged or when labels are released only in aggregate over
groups. We introduce a new general model of learning with hidden correspondences:
the learner observes $n$ inputs and $n$ labels from $n$ independent input-label
pairs, together with a bipartite graph $G$, such that the true pairing is an
unknown perfect matching of $G$. The model interpolates between standard supervised learning, when $G$ is a
perfect matching, and a complete loss of correspondence, when $G$ is the
complete bipartite graph, and it includes learning from label proportions, when
$G$ consists of disjoint complete blocks; since the candidate graph can be
arbitrary, however, it is substantially more general than these previously
studied special cases.

We show that learning with hidden correspondences is governed by a single,
natural spectral quantity: the Laplacian energy $\neff(G)$ of the graph $G$.
This is the minimum energy of an electrical flow that sends one unit of current
out of every input and into every label. For every fixed candidate graph $G$, we
provide a learning algorithm based on Empirical Risk Minimization (ERM)
achieving agnostic excess risk $O(\sqrt{d/\neff(G)})$ for hypothesis classes of VC dimension $d$, with analogous bounds for multiclass classes of finite
Natarajan dimension. In particular, non-trivial learning is possible for VC
classes whenever $G$ has sub-quadratically-many edges, regardless of how else
$G$ is structured. More generally, our learning algorithm obtains rates of
$O(\mathfrak R/\sqrt{\neff(G)})$ for bounded losses that are affine in the
label, such as the square and logistic losses, where $\mathfrak R$ is a
Rademacher-type complexity of the hypothesis class. We show that the dependence
on $\neff(G)$ is optimal up to logarithmic factors in general, already for a
class of VC dimension one, and that learning becomes impossible when the graph
may depend on the sample, even if $\neff(G)=\Omega(n)$.
Our approach connects covariance estimation via bilinear forms (here, the
covariance between functions of the inputs and the labels) to the Laplacian
energy of the graph. We then control these estimates uniformly over the hypothesis class with a new
uniform Hanson-Wright inequality for bilinear forms in independent pairs of
dependent variables, which may be of independent interest. 
\end{abstract}

\newpage
{\small\tableofcontents}
\newpage
\pagenumbering{arabic}

\section{Introduction}\label{sec:intro}
\vspace{-0.05in}

In standard supervised models of machine learning, a learning algorithm (or \emph{learner}) observes labeled examples, each consisting of an input paired with its corresponding label, and seeks to learn a \emph{hypothesis} (a function) that accurately predicts the labels of unseen inputs. In many practical settings, however, the exact correspondence between inputs and labels is lost or deliberately obscured, leaving only partial information about which inputs and labels might match.
Such settings arise naturally across several domains. When merging a database of individual attributes with a separate database of outcomes that lacks a shared identifier, blocking criteria, such as matching zip codes and birth years, restrict the set of candidate links without uniquely identifying the true pairs \citep{scheuren1993regression,sadinle2017bipartite}. Similarly, in learning from label proportions (LLP), labels are reported only in aggregate across groups of inputs (often to preserve privacy), making any permutation of those labels among a group's inputs plausible \citep{quadrianto2009estimating,busa2023easy}. Likewise, when input signals and outcomes are logged asynchronously by systems with imprecise clocks, an observed outcome could plausibly be attributed to any input recorded within a given time window.

\vspace{-0.1in}
\paragraph{Learning with hidden correspondences.}
We introduce a general model of these situations, which we call {\em learning
with hidden correspondences}. The learner observes inputs $X_1,\ldots,X_n$ in an
input space $\cX$ and labels $Y_1,\ldots,Y_n$ in a label space $\cY$, together
with a bipartite graph $G=(U\cup V,E)$, the \emph{candidate graph}. The role of
$G$ is to provide side information on the true correspondence relating the $X_i$
and the $Y_i$. In particular, $U$ and $V$ are two copies of $[n]=\{1,\ldots,n\}$
that index the inputs and the labels, an edge $(i,j)\in E$ indicates that $X_i$
and $Y_j$ may belong to the same example, and the true correspondence is encoded
by a \emph{perfect matching} of $G$.

We identify this perfect matching with a bijection $M:U\to V$, which we call the
\emph{hidden matching}. Let $\cM(G)$ denote the set of perfect matchings of $G$.
We assume that the matched pairs $(X_1,Y_{M(1)}),\ldots,(X_n,Y_{M(n)})$ are
i.i.d. draws from an unknown probability distribution $\cD$ over $\cX\times\cY$.
The graph $G$ and the hidden matching $M$ are otherwise arbitrary, but both are
chosen independently of the sample. The learner is given $G$ in addition to
$\{X_i\}_{i=1}^n$ and $\{Y_i\}_{i=1}^n$, but does not know the hidden matching $M$,
and seeks guarantees that hold for every $M\in\cM(G)$. Note that edges that lie
in no perfect matching cannot belong to the hidden matching and can be removed
efficiently (\cref{app:matching_covered}). We therefore assume throughout that
$G$ is \emph{matching-covered}: each of its edges lies in some perfect matching.

\begin{figure}[t]
\centering
\begin{tikzpicture}[
    vtx/.style={circle, fill=black, inner sep=0pt, minimum size=4pt},
    cand/.style={black!30, line width=0.6pt},
    hid/.style={black, line width=1.4pt}]
  \foreach \p in {0,1,2,3} {
    \foreach \k/\y in {1/-0.45,2/-0.9,3/-1.35,4/-2.25,5/-2.7,6/-3.15} {
      \coordinate (u\p-\k) at ({4.2*\p}, \y);
      \coordinate (v\p-\k) at ({4.2*\p+1.5}, \y);
    }
    \coordinate (u\p-m) at ({4.2*\p}, -1.8);
    \coordinate (v\p-m) at ({4.2*\p+1.5}, -1.8);
  }
  \foreach \k in {1,...,6} \draw[hid] (u0-\k) -- (v0-\k);
  \foreach \k in {1,2,3} \foreach \l in {1,2,3} \draw[cand] (u1-\k) -- (v1-\l);
  \foreach \k in {4,5,6} \foreach \l in {4,5,6} \draw[cand] (u1-\k) -- (v1-\l);
  \foreach \k/\l in {1/2,2/3,3/1,4/6,5/4,6/5} \draw[hid] (u1-\k) -- (v1-\l);
  \foreach \k/\l in {1/1,1/2,2/1,2/2,2/3,3/2,3/3,4/4,4/5,5/4,5/5,5/6,6/5,6/6}
  \draw[cand] (u2-\k) -- (v2-\l);
  \draw[cand, shorten >=0.55cm] (u2-3) -- (v2-m);
  \draw[cand, shorten <=0.55cm] (u2-m) -- (v2-3);
  \draw[cand, shorten >=0.55cm] (u2-4) -- (v2-m);
  \draw[cand, shorten <=0.55cm] (u2-m) -- (v2-4);
  \foreach \k/\l in {1/1,2/3,3/2,4/4,5/6,6/5} \draw[hid] (u2-\k) -- (v2-\l);
  \foreach \k in {1,...,6} \foreach \l in {1,...,6} \draw[cand] (u3-\k) --
  (v3-\l);
  \foreach \k/\l in {1/5,2/1,3/6,4/3,5/2,6/4} \draw[hid] (u3-\k) -- (v3-\l);
  \foreach \p in {0,1,2,3} {
    \foreach \k in {1,...,6} {
      \node[vtx] at (u\p-\k) {};
      \node[vtx] at (v\p-\k) {};
    }
    \node at (u\p-m) {$\vdots$};
    \node at (v\p-m) {$\vdots$};
    \node[font=\small] at ({4.2*\p}, 0) {$U$};
    \node[font=\small] at ({4.2*\p+1.5}, 0) {$V$};
  }
  \foreach \k/\lbl in {1/1,2/2,3/3,4/n-2,5/n-1,6/n} \node[font=\scriptsize,
  left] at (u0-\k) {$\lbl$};
  \node[font=\small, align=center] at (0.75, -3.9) {(a) known
  pairing\\$\neff(G)=n$};
  \node[font=\small, align=center] at (4.95, -3.9) {(b) bags of size
  $b$\\$\neff(G)=n/b$};
  \node[font=\small, align=center] at (9.15, -3.9) {(c) time window of width
  $w$\\$\neff(G)\approx n/(2w+1)$};
  \node[font=\small, align=center] at (13.35, -3.9) {(d) complete
  graph\\$\neff(G)=1$};
\end{tikzpicture}
\vspace{-0.05in}
\caption{Candidate graphs with $n$ inputs (the vertices $U$, on the left of each
panel) and $n$ labels (the vertices $V$, on the right). Vertices are indexed
from top to bottom, and the vertical dots stand for vertices that are not drawn.
Gray edges are candidate pairings (edges in $G$), and black edges form a hidden
matching. (a) A perfect matching, so the correspondence is known. (b) Bags of
size $b$, drawn for $b=3$, as in learning from label proportions. (c) A time
window of width $w$, drawn for $w=1$: $(i,j)\in E$ if and only if $\abs{i-j}\le
w$ (see \cref{ex:time_window} for $\neff(G)$). (d) The complete graph $K_{n,n}$,
which carries no information about the pairing. The effective sample size
$\neff(G)$ is defined in \cref{eq:intro_neff}.}
\label{fig:intro_examples}
\vspace{-0.1in}
\end{figure}
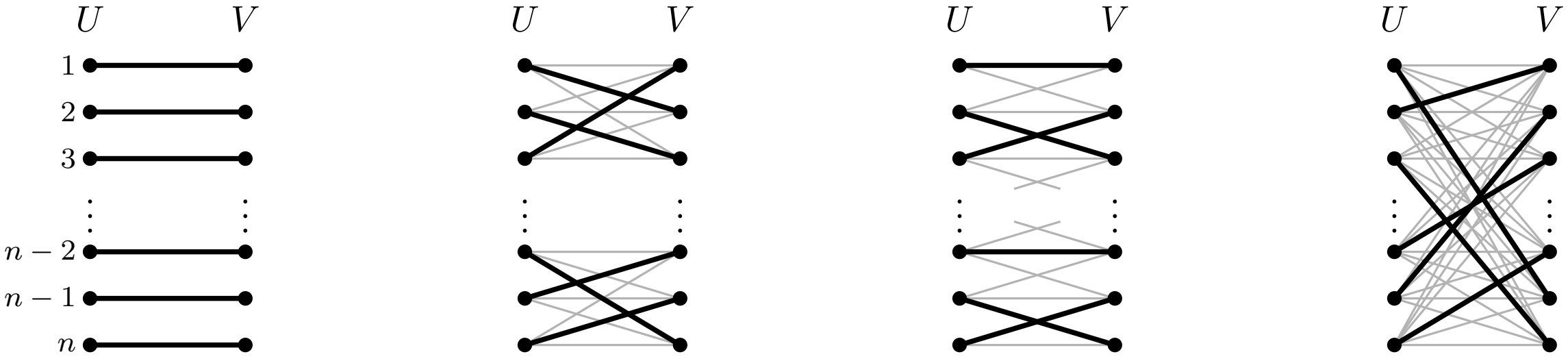

As the structure of the graph $G$ varies, our model contains several familiar
settings as special cases and interpolates between them
(\cref{fig:intro_examples}); it also covers settings, such as time windows, that
none of these special cases capture.
\begin{itemize}[leftmargin=*,topsep=0.5ex,itemsep=0.25ex,parsep=0pt]
\item When $G$ is a perfect matching, the correspondence relating the $X_i$ and
the $Y_i$ is known exactly, and we recover standard supervised learning from
i.i.d. examples.
\item When $G$ is a disjoint union of complete bipartite graphs $K_{b,b}$, we
recover the problem of learning from label proportions (LLP) with bags of size
$b$ (e.g., \citep{quadrianto2009estimating,busa2023easy}).
\item When $G$ has edge set $E=\{(i,j) \in U\times V\,:\, |i-j| \le w\}$ for some $w \ge
1$, we obtain the setting of time windows, where outcomes are attributed to any
input signal recorded within a time window.
\item When $G$ is the complete bipartite graph $K_{n,n}$, the $\{X_i\}_{i=1}^n$
and $\{Y_i\}_{i=1}^n$ are two unlinked samples, as in shuffled regression
\citep{unnikrishnan2018unlabeled,pananjady2018shuffled,hsu2017correspondence}
and broken random samples \citep{degroot1971matchmaking, degroot1980estimation}
which, in the absence of further assumptions, reveal only the two marginal distributions.
\end{itemize}
Perfect matchings, label proportions, and unlinked samples have each been studied separately. Our model raises a question that arises only for general candidate graphs: for a general bipartite graph $G$, how much does a hidden correspondence inflate the sample complexity of learning, and when is learning possible beyond specially structured graphs?
Specifically, we seek \emph{agnostic sample-complexity guarantees}: characterizing the sample size $n$ required to find a hypothesis whose population loss (expected loss under $\cD$) is within a target tolerance of the best in a given class, uniformly over all distributions $\cD$ and hidden matchings $M \in \cM(G)$, as a function of the $n \times n$ bipartite graph $G$, the hypothesis class, and the loss function.

\vspace{-0.05in}
\subsection{Challenges compared to traditional supervised
learning}\label{sec:intro_challenges}
\vspace{-0.05in}
Classical sample complexity analyses in machine learning rely on the empirical risk,
the average loss on observed input-label pairs $(X_i, Y_i)$. Under this
framework, independence of the input-label pairs leads to independent losses,
and the empirical risk converges uniformly to the true risk at a rate governed
by the complexity of the hypothesis class. Learning with hidden correspondences
significantly complicates this framework: the correspondence between the inputs
$X_i$ and labels $Y_i$ is unknown, so the usual empirical risk cannot be
evaluated directly. Nor can a learning algorithm first recover the hidden matching and
then learn as usual: already in linear regression with Gaussian inputs and a
fully shuffled sample, exact recovery of the matching requires a
signal-to-noise ratio that grows polynomially with $n$, and the
maximum-likelihood estimate of the matching is NP-hard to compute in the worst
case \citep{pananjady2018shuffled}. Our algorithm never estimates the matching. Instead, we must account for all possible correspondences
between inputs and labels compatible with the graph $G$, a collection that is
potentially exponentially large.

Furthermore, it is not clear how to measure the informativeness of a general
candidate graph $G$. A natural guess is the number of candidate labels per
input, with fewer candidates meaning more information, but this guess can be
badly wrong. Since each label belongs to exactly one input  under the hidden
matching $M$, the candidates of different inputs constrain one another, in
potentially contradictory ways. A meaningful measure must therefore capture
these \emph{global} combinatorial constraints for any graph. Finally, to show
that no learning algorithm can do better than our guarantees in our lower bounds, one must
understand what the data reveals when the hidden matching $M$ is chosen
arbitrarily among exponentially many possibilities.

One natural approach is to draw on existing tools for learning from dependent
data. The literature has developed several tools towards this end, for example
based on mixing conditions requiring dependence to decay with time or distance
\citep{yu1994rates,mohri2010stability}, or in the spirit of Dobrushin's
condition requiring each observation to be only weakly influenced by the others
\citep{daskalakis2019regression,dagan2019weakly}. (LLP escapes this difficulty
because distinct bags are often assumed to be independent
\cite{busa2023easy,li2024optimistic,busa2025nearly}, so that each bag can act as
a single example.) However, these conditions do not apply in full generality
over the arbitrary candidate graphs $G$ that we consider.

Rather than assuming particular structure on $G$, our approach proceeds
by a general reduction from estimating population loss to covariance estimation
for losses that are affine in the label. The key insight is that for \emph{any}
bipartite graph $G$, the variance of the covariance estimator can be controlled
through its Laplacian energy $\neff(G)$, with larger energy yielding a smaller
variance and therefore better statistical rates. A priori, this does not yet
yield learning guarantees: we need this estimator to be uniformly accurate over
the hypothesis class. We establish this uniform concentration via a uniform 
version of the Hanson-Wright inequality over a function space.
We revisit the aforementioned challenges below, through our results in 
\cref{sec:intro_results} and the techniques behind them in \cref{sec:overview}.

\vspace{-0.05in}
\subsection{Main results}\label{sec:intro_results}
\vspace{-0.05in}

In this section, we present our learning guarantees. Surprisingly, no further
assumptions on the graph are needed. For \emph{any} graph $G$, we provide a
learning algorithm achieving standard agnostic learning rates up to logarithmic
factors, but with the number of examples $n$ replaced by $\neff(G)$, where
$\neff(G)$ is a single spectral quantity: the Laplacian energy of $G$.
Thus \emph{for every graph, the Laplacian energy acts as the effective sample
size in our guarantees}, and our lower bounds show that this dependence cannot
be improved in general by more than a logarithmic factor. When $G$ is a
perfect matching and hence the correspondence is known, $\neff(G)=n$, while
when $G = K_{n,n}$, $\neff(G)=1$. Since $\neff(G) \ge n^2/|E|$, an immediate
sufficient condition for learning is that $G$ has sub-quadratically many edges
(and otherwise arbitrary). 

We now formally define $\neff(G)$. Let $L$ be the Laplacian of $G$, that is, the
$2n\times 2n$ diagonal matrix of vertex degrees minus the adjacency matrix, let
$L^\dagger$ be its Moore-Penrose pseudoinverse, and let $u\in\R^{2n}$ be the
vector with entries $+1$ on $U$ and $-1$ on $V$.
The Laplacian energy is defined by
\begin{align}\label{eq:intro_neff}
    \neff(G)=u\T L^\dagger u~.
\end{align}
This quantity has a direct interpretation in terms of electrical flows. View $G$
as a network of unit resistors, inject one unit of current at every input
vertex, and extract one unit at every label vertex. The resulting electrical
flow  minimizes the energy $\sum_{e\in E}w_e^2$ among all flows $w\in\R^{|E|}$
with these injections and extractions (Thomson's principle; see
\cite{doyle1984random}), and $\neff(G)$ is its energy.

The hidden matching is one such flow with energy $n$, so $\neff(G)\le n$ with
equality when $G$ is a perfect matching, and adding candidate pairings can only
decrease $\neff(G)$. This is why we remove the edges that lie in no perfect
matching: on some graphs, removing them raises $u\T L^\dagger u$ from order
$\log n$ to $n$ (\cref{lem:triangular_gap}).
We also note that $\neff(G)$ can be bounded below through the degrees:
\begin{align}\label{eq:intro_degree_bound}
    \neff(G)\ge\max\Bigg\{\sum_{i\in U}\frac{1}{\deg(i)},\,\sum_{j\in
    V}\frac{1}{\deg(j)}\Bigg\}\ge\frac{n^2}{|E|}~,
\end{align}
where $\deg(v)$ is the degree of a vertex $v$ (\cref{lem:degree_bound}).
\Cref{fig:intro_examples} shows $\neff(G)$ for several graphs; for instance,
$\neff(G)=n/\Delta$ for every $\Delta$-regular graph.

\vspace{-0.05in}
\paragraph{Learning guarantees.}
Our learning algorithm computes, from $G$ alone, a vector of edge weights
proportional to the electrical flow above. It uses these weights to replace the
unknown label of each input by a real-valued \emph{pseudo-label}, computed once
for all hypotheses, and then minimizes the empirical risk of an affine extension
of the loss over the pseudo-labeled sample (\cref{sec:overview_learning}). We
call this procedure \emph{pseudo-label Empirical Risk Minimization}, or
pseudo-label ERM, for short; it also generalizes naturally to the multiclass
case. The weights make the estimated risk unbiased under every hidden matching, up
to an empirical-centering term of at most the order of the statistical error.
This removes the bias of naive surrogates, such as averaging the loss of each
input over its candidate labels. Our analysis handles the dependence
among the pseudo-labeled examples by working with the underlying independent
matched pairs (\cref{sec:intro_challenges,sec:overview_learning}).

We now formally state our learning guarantee. We measure the complexity of
binary classes by their VC dimension and that of multiclass classes by their
Natarajan dimension, which extends the VC dimension to more than two labels
(\cref{sec:multiclass_shuffled_learning}). We let $\hyps$ denote the hypothesis
class, and we write $\popl(h)=\Pr_{(X,Y)\sim\cD}(h(X)\ne Y)$ for the 0-1 risk,
or misclassification probability, of hypothesis $h$.

\begin{theorem}[Agnostic learning with 0-1 loss]\label{thm:intro_learning}
There is an absolute constant $C>0$ such that the following holds for every
matching-covered candidate graph $G$ with $n$ vertices on each side, every
hidden matching $M\in\cM(G)$, every distribution $\cD$, and every
$\delta\in(0,1/e)$.
\begin{enumerate}[label=(\roman*)]
\item Let $\cY=\{0,1\}$, and let $\hyps$ have VC dimension $d\ge1$. With
probability at least $1-\delta$, pseudo-label ERM outputs $\widehat h\in\hyps$
with
\vspace{-0.1in}
\begin{align*}
    \popl(\widehat h)-\inf_{h\in\hyps}\popl(h)
    \le\frac{C}{\sqrt{\neff(G)}}\left(\sqrt{d\log\frac{1}{\delta}}+\log\frac{1}%
    {\delta}\right) \le \frac{C\sqrt{|E|}}{n}
    \left(\sqrt{d\log\frac{1}{\delta}}+\log\frac{1}{\delta}\right)~.
\end{align*}
\item Let $\cY=[k]$ with $k\ge2$, and let $\hyps$ have Natarajan dimension
$d\ge1$. Then the same guarantee as above holds with $d$ replaced by
$d\log(nk)$.
\end{enumerate}
\end{theorem}

\Cref{thm:intro_learning} demonstrates that pseudo-label ERM learns at the rate
of
standard ERM with $\neff(G)$ labeled examples in place of $n$, up to logarithmic
factors. That is, for any $G$, our bound on the statistical cost of the hidden
correspondence depends on $G$ only through the Laplacian energy $\neff(G)$. As a consequence,
\emph{pseudo-label ERM yields non-trivial learning for VC classes whenever $G$
has sub-quadratically many edges}, despite the otherwise arbitrary structure of
$G$.
\Cref{thm:intro_learning} follows from
\cref{thm:vc_shuffled_uniform_convergence,thm:multiclass_shuffled_learning} in
\cref{sec:learning}, which also show that the estimated risks are uniformly
accurate over $\hyps$.

When $G$ is a perfect matching, $\neff(G)=n$, pseudo-label ERM reduces to
ordinary ERM, and \cref{thm:intro_learning} recovers the standard agnostic
learning rates up to logarithmic factors.
For bags of size $b$, $\neff(G)=n/b$, and the guarantee corresponds to learning
from $n/b$ fully labeled examples.
Apart from the final minimization over $\hyps$, pseudo-label ERM runs in
almost-linear time in $\abs E$, and for binary classification this minimization
is a single call to a weighted ERM oracle (\cref{sec:affine_learning}).

One might ask whether the Laplacian energy $\neff(G)$ in \Cref{thm:intro_learning} can be replaced by the simpler inverse-degree sums of~\cref{eq:intro_degree_bound}. This is generally not the case. Unlike degree profiles, the Laplacian energy accounts for the {\em global} structure of $G$, a dependence intuitively necessary as per \cref{sec:intro_challenges}. Moreover, the gap between these quantities can be of order $n$: as shown in \cref{lem:ratio_bound}, there exist matching-covered graphs whose inverse-degree sums are bounded by a constant even though $\neff(G)$ is of order $n$.
Together with our subsequent lower bounds, such graphs show that no guarantee
that depends on $G$ only through its input degrees (or its global sparsity
$n^2/|E|$) can replace $\neff(G)$; such guarantees improve on ours by at most
logarithmic factors on every graph, and on the graphs in
\cref{lem:ratio_bound}, they are weaker by a factor of order at least $\sqrt
n/\log n$. %

\vspace{-0.05in}
\paragraph{Lower bounds.}
Our next theorem shows that the dependence on $\neff(G)$ in
\cref{thm:intro_learning} is optimal up to logarithmic factors in general,
already for a hypothesis class of VC dimension one. Our lower bound is
worst-case over candidate graphs: for every prescribed sequence of input
degrees, we construct a graph for which the lower bound holds.

\begin{restatable}[Lower bound for
learning]{theorem}{learninglowerbound}\label{thm:intro_lower}
Let $\cX=\cY=\{0,1\}$, let $\popl$ be the 0-1 risk, and let $\hyps=\{h_+,h_-\}$,
where $h_+(x)=x$ and $h_-(x)=1-x$; this class has VC dimension one. For all
$d_1,\ldots,d_n\in\{2,\ldots,n\}$, there is a matching-covered graph $G$ in
which the $i$-th input vertex has degree $d_i$ for every $i$, with
$\sum_{i}1/d_i\le\neff(G)\le 6(\log_2n)\sum_{i}1/d_i$, such that the following
holds. For every learning algorithm, there exist a distribution $\cD$ over
$\cX\times\cY$ and a hidden matching $M\in\cM(G)$ such that with probability at
least $1/3$, the output $\widehat h:\cX\to\cY$ of the algorithm satisfies
\begin{align*}
    \popl(\widehat
    h)-\min_{h\in\hyps}\popl(h)\ge\frac{1}{40\sqrt{\neff(G)\log_2n}}~.
\end{align*}
\end{restatable}
When the VC dimension $d=1$ and $\delta$ is constant, the upper bound of
\cref{thm:intro_learning} is of order $\neff(G)^{-1/2}$. Thus on these graphs,
the dependence on $\neff(G)$ in \cref{thm:intro_learning} is optimal up to a
$\sqrt{\log n}$ factor, even for improper learning algorithms.
In fact, a corollary of \cref{thm:intro_lower} and its proof is that in the
following situations, \cref{thm:intro_learning} is optimal up to \emph{universal
constants}:
(i) Whenever $\neff(G)$ is of order $n$, as discussed at the end of \cref{app:learning_lower_bound};
(ii) For bags of size $b$, by \cref{prop:bags_learning_lower} in
\cref{sec:lower_bounds}, which shows the lower bound
$\frac1{16}\sqrt{b/n}=1/(16\sqrt{\neff(G)})$. This additionally shows that when
$G=K_{n,n}$, no learning algorithm succeeds within constant accuracy with high probability.

To construct the graphs in \cref{thm:intro_lower}, we choose the hidden matching
uniformly at random within blocks of vertices. Thus the learner observes
mixtures over many hidden matchings.
We show that these mixtures are statistically close under positive and under negative correlation, using the cycle index of the symmetric group of
permutations (\cref{sec:overview_lower}).
The same constructions give matching lower bounds for covariance estimation
(\cref{thm:degree_sequence_exchange_cycle_lower,thm:block_regular_lower}).

\vspace{-0.1in}
\paragraph{Data-dependent graphs.}
Our guarantees require the candidate graph $G$ to be chosen independently of the
sample. Here we show that this requirement cannot be dropped. Consider a model
in which an adversary observes the paired sample and then selects a candidate
graph that contains the true pairs, after which the labels, together with the
graph, are relabeled by a uniformly random permutation that the learner does not
observe (\cref{sec:problem_setting}).
\begin{theorem}[Data-dependent graphs]\label{thm:intro_adaptive}
Let $\cX=\{-1,0,1\}$ and $\cY=\{-1,1\}$ and let $\popl$ be the 0-1 risk. Let
$\hyps=\{h_+,h_-\}$, where $h_+(x)=1$ for $x\ge0$, $h_+(-1)=-1$, and $h_-=-h_+$.
Then for all $n$ larger than a universal constant, there are two distributions
$\cD_1, \cD_2$ over $\cX\times\cY$ and a rule that selects, as a function of the
paired sample, a matching-covered candidate graph $G$ with $\neff(G)\ge n/9$,
such that the following holds. For every learning algorithm, there is $\cD \in
\{\cD_1, \cD_2\}$ such that, under $\cD$, with probability at least $1/5$, the
output $\widehat g$ of the learning algorithm satisfies
\begin{align*}
\popl(\widehat g)-\min_{h\in\hyps}\popl(h)\ge c
\end{align*}
\vspace{-0.05in}
where $c>0$ is an absolute constant.
\end{theorem}

The construction of $\hyps$ above has VC dimension 1. Thus if $G$ was chosen
independently of the sample, \cref{thm:intro_learning} gives excess risk of
order $\sqrt{1/n}$ since $\neff(G)\ge n/9$.
In contrast, \cref{thm:intro_adaptive} prevents learning within constant
accuracy even though $\neff(G)$ is linear in $n$. Moreover, the construction of
$G$ has only $|E|= O(n^{3/2})$ edges, so it is not a dense graph.
\Cref{thm:intro_adaptive} is a direct consequence of \cref{thm:adaptive_graphs};
the degree conditions therein imply $\neff(G)\ge n/9$ by
\cref{eq:intro_degree_bound}.

\vspace{-0.05in}
\paragraph{Affine losses and general classes.}
Beyond classification, our guarantee for pseudo-label ERM applies for every loss
$\ell$ that is affine in the label: those of the form
\begin{align}\label{eq:intro_affine_loss}
\ell(z,y)=f_1(z)+yf_2(z)\,.
\end{align}
Losses of this form include square loss, logistic loss, and more generally the
negative log-likelihoods of one-parameter exponential families
(\cref{sec:problem_setting}). For all such losses, we obtain a conclusion
similar to \cref{thm:intro_learning}: \emph{our bounds depend on the candidate
graph only through its Laplacian energy $\neff(G)$.}
For these losses and general classes $\hyps$ of real-valued predictors, our
bounds will depend on the \emph{coefficient-normalized Rademacher complexity} of
$\hyps$ on the inputs $X=(X_1,\ldots,X_n)$. A closely related weighted Rademacher
complexity appears in \cite{mohri2019agnostic}. Our quantity is defined by
\begin{align}\label{eq:intro_rademacher_def}
\widehat{\mathfrak R}_X(\hyps) =\sup_{\norm{\alpha}_2\le1}\E_\eps\,
\sup_{h\in\hyps}\left| \sum_{i=1}^n \eps_i\alpha_ih(X_i) \right|\,,
\end{align}
where the $\eps_i \in \{-1, +1\}$ are unbiased, i.i.d. Rademacher signs. The
supremum over $\alpha$ arises to account for the random, unequal weights created
by dependencies in the data; see \cref{sec:overview_learning} for further
discussion. This also helps us disconnect the complexity of $\hyps$ from the
underlying graph $G$.

\Cref{app:rademacher_comparison} contains a discussion of the properties
of $\widehat{\mathfrak R}_X$ and its comparison to the standard Rademacher
complexity. In particular, on every sample, the complexity $\widehat{\mathfrak
R}_X$ is $O(\sqrt{d+1})$ for binary classes of VC dimension $d\ge0$, and
at most $DR$ for linear predictors $x\mapsto\langle w,x\rangle$ with
$\norm{w}_2\le D$ on inputs of Euclidean norm at most $R$. Hence, for these
classes the resulting bounds do not depend on the data.
More generally, if $|h(x)|\le B$ uniformly and the {\em pseudo-dimension} of
$\hyps$ (that is, the VC-dimension of all possible output-thresholded versions
of $\hyps$) is bounded by $d$, then $\widehat{\mathfrak R}_X(\hyps) =
O(B\sqrt{d+1})$ (\cref{prop:pdim}).

\begin{theorem}[Agnostic learning with affine losses]\label{thm:intro_affine}
Let $\hyps$ be a class of functions with values in a set $\cZ\subseteq\R$, and
suppose $\ell$ takes the form~\cref{eq:intro_affine_loss}. Let $\popl(h) =
\E_{(X,Y)\sim\cD}[\ell(h(X),Y)]$.
Let $f_1$ and $f_2$ be functions on $\cZ$ such that $f_i$ is $L_i$-Lipschitz and
satisfies $|f_i| \le B_i$ for $i \in \{1,2\}$.
Then there is an absolute constant $C>0$ such that, for every matching-covered
graph $G$, every hidden matching $M\in\cM(G)$, every distribution $\cD$ with
labels in $[-B_Y,B_Y]$, and every $\delta\in(0,1/e)$, with probability at least
$1-\delta$, pseudo-label ERM outputs $\widehat h\in\hyps$ with
\vspace{-0.05in}
\begin{align*}
    \popl(\widehat h)-\inf_{h\in\hyps}\popl(h)
    \le\frac{C}{\sqrt{\neff(G)}}\left((L_1+B_YL_2)\,\widehat{\mathfrak
    R}_X(\hyps)\sqrt{\log\frac 1\delta}+(B_1+B_YB_2)\log\frac 1\delta\right).
\end{align*}
\end{theorem}

\Cref{thm:intro_affine} is a direct consequence of \cref{thm:affine_learning}.
The aforementioned bound on $\widehat{\mathfrak R}_X(\hyps)$ for VC classes
recovers part~(i) of \cref{thm:intro_learning}, and for the square loss with
linear predictors, the above bounds give a rate that does not depend on the
input dimension (\cref{sec:affine_learning}).

We also touch on some proof ideas. 
The pseudo-labeled examples used by pseudo-label ERM are in fact dependent, due to the coupling introduced by centering with the 
empirical mean (see \cref{sec:overview_learning}). 
We analyze them through the original independent input-label pairs. 
To this end, we need a variant of the classical Hanson-Wright
inequality~\cite{hw71,w73,rudelson2013hanson} that allows for dependence within
each pair and holds uniformly over $\hyps$. For a single form, such a variant is
due to Park, Wang, and Lim~\cite{park2021estimating,park2023sparse}. We prove a uniform version, \cref{thm:overview_uniform_hw}, which
bounds these bilinear forms simultaneously over a class of functions, with
the class measured by its coefficient-normalized Rademacher complexity and the
coefficients by their Frobenius norm. It may be of independent interest.

\vspace{-0.05in}
\paragraph{Stochastic gradient descent.}
When the predictors are parametrized and the loss is convex in the parameters
for every real value of the label, we additionally establish that projected
Stochastic Gradient Descent (SGD) on the pseudo-labeled sample enjoys expected
excess risk $\neff(G)^{-1/2}$ after $n$ steps, matching the guarantees of
pseudo-label ERM. See \cref{thm:shuffled_sgd} in \cref{sec:shuffled_sgd}. This
holds despite the dependent examples ruling out standard online-to-batch
analyses of SGD, and the pseudo-labels (which can be large) potentially slowing
down the optimization. For generalized linear losses, such as the logistic loss,
with parameters of norm at most $D$ and inputs of norm at most $R$, the bound is
$O(DR/\sqrt{\neff(G)})$, independent of the input dimension
(\cref{cor:shuffled_sgd_glm}).

\vspace{-0.05in}
\subsection{Related work}\label{sec:intro_related}
\vspace{-0.05in}

We give an abridged account of related work here, deferring further discussion
to \cref{app:related_work}. In \cref{sec:intro_challenges}, we discussed the
related problem of learning from dependent data; here we discuss other settings
and approaches that are similar to our work.

\vspace{-0.05in}
\compactparagraph{Broken samples and record linkage.}
Our model of learning with hidden correspondences is closely related to two
fundamental statistical problems: record linkage \citep{scheuren1993regression, lahiri2005regression, sadinle2017bipartite},
where a loss of correspondence occurs when datasets are merged, and the problem
of broken random samples \citep{degroot1971matchmaking, degroot1980estimation, bai2005broken, jiao2025broken}, where one receives
pairs whose pairing has been lost. Our approach of pseudo-label ERM can be
viewed as removing bias using a known matrix (\cref{sec:overview_learning}), an
idea considered in several works on record linkage \cite{scheuren1993regression,
lahiri2005regression}. However, unlike the record linkage literature which
generally studies a probabilistic model of the linkage \cite{scheuren1993regression, lahiri2005regression, sadinle2017bipartite}, we instead obtain
guarantees that hold for every admissible matching.

Our lower bounds are related to several works \cite{degroot1980estimation, bai2005broken, jiao2025broken} on broken random samples. \cite{degroot1980estimation} showed that for normally distributed pairs at zero
correlation, a fully broken sample carries only as much information about the
correlation as a single observed pair, and subsequent work \cite{bai2005broken, jiao2025broken} established impossibility results for testing. Our lower bounds compute the second moment of the likelihood ratio within the blocks of general candidate graphs; a similar computation for a single broken sample, $G=K_{n,n}$, appears in \cite{bai2005broken, jiao2025broken}. We combine it with a construction, for every prescribed sequence of input degrees, of a graph on which the number of blocks, at most of order $\neff(G)\log n$, acts as the sample size; this shows that the dependence of our learning guarantees on $\neff(G)$ cannot be improved in general by more than a logarithmic factor.

\vspace{-0.05in}
\compactparagraph{Regression without correspondence.}
Also related to our setting are the problems of unlabeled sensing and shuffled
regression, where one observes inputs and responses in a regression model whose
pairing is hidden
\citep{unnikrishnan2018unlabeled,pananjady2018shuffled,hsu2017correspondence}.
This has been extended to a range of other setups, including generalized linear
models \citep{fang2023permutation}, sparsely permuted data
\citep{slawski2019linear}, and monotone regression from shuffled or unlinked
samples \citep{rigollet2019uncoupled,balabdaoui2021unlinked,durot2024minimax}.
These works often place specific assumptions on the distribution $\cD$ in the
regression model, treat structure in the permutation such as sparsity as an
assumption, and aim to recover the permutation, which requires a high
signal-to-noise ratio and can be computationally difficult
\citep{pananjady2018shuffled}. We instead receive structure in the form of the
candidate graph, make no assumption on $\cD$, obtain agnostic guarantees over
arbitrary hypothesis classes, and never estimate the hidden matching.

\vspace{-0.05in}
\compactparagraph{Learning from label proportions.}
The special case when $G$ is a union of disjoint complete blocks is exactly the
problem of learning from label proportions (LLP), where several disjoint bags of
size $b$ partition the $n$ labels, and labels are revealed only through their
proportions in a given bag. LLP has seen intensive study in the machine learning
literature, a subset of which includes
\cite{quadrianto2009estimating, patrini2014almost, patrini2016loss,
busa2023easy, li2024optimistic}. In this case, our pseudo-label ERM algorithm
and the guarantees of \cref{thm:intro_affine} match those of \cite{atgkt26},
with faster rates for specific losses available in \citep{li2024optimistic, busa2025nearly}. 
Our general approach also bears
several similarities with the LLP literature. The approach of pursuing an
unbiased estimator (\cref{sec:overview_unbiased}) was also pursued in
\citep{busa2023easy,li2024optimistic,busa2025nearly,atgkt26}, and our affine loss
decomposition~\cref{eq:intro_affine_loss} is similar to the earlier work
\cite{patrini2016loss,atgkt26}, see also \cite{quadrianto2009estimating,
patrini2014almost}. For general candidate graphs, however, the candidate sets of
different inputs overlap and the sample does not split into independent bags:
the weights must make the estimates unbiased under all perfect matchings at once, which leads to
the electrical flow and to $\neff(G)$, and the resulting estimates require
uniform concentration for dependent pairs.

\vspace{-0.05in}
\compactparagraph{Concentration of quadratic forms and U-processes.} 
The classical Hanson-Wright inequality \citep{hw71,w73,rudelson2013hanson}
bounds quadratic forms in a random vector with independent coordinates. For a
single bilinear form in independent pairs of dependent variables, a bound of the
same form was established by Park, Wang, and
Lim~\cite{park2021estimating,park2023sparse}; other extensions allow dependent
coordinates under global conditions on their distribution
\citep{hsu2012tail,adamczak2015note}, and uniform versions take the supremum
over a class of \emph{matrices}
\citep{talagrand1996new,krahmer2014suprema,adamczak2015note,klochkov2020uniform}.
Suprema over a class of kernels are the subject of the theory of U-processes
\citep{nolan1987u,arcones1993limit,arcones1994u,delapena1999decoupling}, with
applications in ranking \citep{clemencon2008ranking} and learning from networked
data \citep{papa2016graph,wang2018erm}, and inequalities for generalized
U-statistics, whose kernels may depend on the pair of indices, bound their tails
or moments through norms of the kernel matrix or through suprema of auxiliary
empirical processes
\citep{gine2000exponential,houdre2003exponential,adamczak2006moment}. Our
uniform Hanson-Wright inequality (\cref{thm:uniform_bilinear_hw}) gives a new
and explicit bound of this kind for weighted bilinear forms in independent
pairs, uniformly over a class of functions of the inputs: the class enters only
through its coefficient-normalized Rademacher complexity, which does not grow
with $n$ for VC classes, and the coefficients only through their Frobenius norm.
This explicit form is what makes our learning guarantees depend on the graph
only through $\neff(G)$.

\vspace{-0.05in}
\section{Technical Overview}\label{sec:overview}
\vspace{-0.05in}

We now explain how our approach meets the challenges of
\cref{sec:intro_challenges}. The problem of estimating a single covariance under a hidden matching already contains the main ideas in
their simplest form.

\vspace{-0.05in}
\subsection{A general reduction to covariance
estimation}\label{sec:overview_reduction} 

Consider affine losses $\ell$
of the form
\cref{eq:intro_affine_loss}. Such losses cover all losses on binary labels,
square loss, logistic loss, and more generally the negative log-likelihoods of
one-parameter exponential families; see \cref{sec:problem_setting} for further
discussion.
For every hypothesis $h:\cX\to\cZ$, taking expectations gives
\begin{align}\label{eq:overview_risk}
\popl(h)=\E[f_1(h(X))]+\E[f_2(h(X))]\,\E[Y]+\Cov\bigl(f_2(h(X)),Y\bigr)~.
\end{align}
The first two terms depend only on the marginal distributions of $X$ and $Y$.
The two unlinked samples estimate these at the usual rates, which are at least
as fast as $\neff(G)^{-1/2}$ since $\neff(G)\le n$. The covariance is the only
term that couples inputs with labels.
This reduction, which holds for every loss with an affine representation, is
the first idea of our approach: the hidden correspondence affects the risk of
each hypothesis only through a single covariance, so learning reduces to
estimating covariances uniformly over a hypothesis class. 
Our approach then proceeds with three steps: estimate the covariance $\Cov(X,Y)$
of two real random variables (\cref{sec:overview_unbiased}); generalize this
approach to estimate $\Cov(f(X),Y)$ uniformly over the hypothesis class $\hyps$;
and turn these uniform estimates into a learning algorithm
(\cref{sec:overview_learning}).

\subsection{Covariance estimation with hidden
correspondences}\label{sec:overview_unbiased}

The above discussion motivates the following simpler problem. Suppose we are
given $\{X_i\}_{i=1}^n, \{Y_i\}_{i=1}^n$, and $G$, as in learning with hidden correspondences, and that the respective marginal random variables
$X, Y$ from distribution $\cD$ are real valued. How can we estimate
the covariance $\theta=\Cov(X,Y)$?

A natural candidate is a bilinear estimator with weights supported on the edges
of $G$:
\begin{align}\label{eq:overview_estimator}
    Z(w)=\sum_{(i,j)\in E}w_{ij}\,(X_i-\widehat\mu_X)(Y_j-\widehat\mu_Y)~,
\end{align}
where $w\in\R^{|E|}$ is a vector of edge weights and
$\widehat\mu_X,\widehat\mu_Y$ are the sample means. Indeed, we will show that,
for a particular choice of weights $w^\star \in \R^{|E|}$ given
by~\cref{eq:optimalwgt_def}, the effective sample size for covariance estimation
with hidden correspondences is also given by the Laplacian energy $\neff(G)$:
\begin{proposition}[Covariance estimation]\label{prop:overview_covariance}
Consider the above setting, suppose  $\norm{X}_{\psi_2},\norm{Y}_{\psi_2}\le K$
where $\norm{\cdot}_{\psi_2}$ is the sub-Gaussian norm, and let $w^\star$ be
given by~\cref{eq:optimalwgt_def}. Then there is a universal constant $C>0$ such
that for every $\delta\in(0,1/e)$, with probability at least $1-\delta$,
\begin{align}\label{eq:overview_covariance}
    \abs{Z(w^\star)-\Cov(X,Y)}\le\frac{CK^2}{\sqrt{\neff(G)}}\log\frac1\delta~.
\end{align}
\end{proposition}
For further detail on \cref{prop:overview_covariance} and its full proof, see
\cref{thm:meannonzero_result}, \cref{sec:cov}. When $G$ is a perfect matching,
$Z(w^\star)$ is the usual empirical covariance and \cref{eq:overview_covariance}
recovers the standard rate $n^{-1/2}$ for covariance estimation. Our lower
bounds in \cref{sec:lower_bounds} show that for covariance estimation, the rate
$\neff(G)^{-1/2}$ cannot be improved in general by more than a $\sqrt{\log n}$
factor. One can also upper bound the rate~\cref{eq:overview_covariance} in
terms of inverse degrees or global sparsity, via the
bound~\cref{eq:intro_degree_bound}.

To prove \cref{prop:overview_covariance}, we need a concentration bound on $Z(w^\star)$.
However, the products defining $Z(w^\star)$ have complicated dependencies: each
label $Y_j$ enters the products with all of its candidate inputs $X_i$ given by
edges $(i, j) \in E$, and the sample means $\widehat\mu_X, \widehat\mu_Y$ couple
all of them. Concentration of $Z(w^\star)$ is therefore not a matter of
averaging independent terms, as it is for the empirical covariance of a paired
sample; this is the challenge in \cref{sec:intro_challenges} in its simplest
form.

\vspace{-0.1in}
\paragraph{Unbiased estimators, the choice of weights, and the Laplacian energy.}
To remove the coupling introduced by the sample means, consider the idealized
bilinear estimator that replaces the sample means by the true means
$\mu_X,\mu_Y$ in~\cref{eq:overview_estimator}:
\vspace{-0.05in}
\begin{align}\label{eq:overview_estimator_trueman}
\bar Z(w) = \sum_{(i,j)\in E}w_{ij}\,(X_i-\mu_X)(Y_j-\mu_Y)~.
\vspace{-0.05in}
\end{align}
$\bar Z(w)$ is simpler to analyze. For any fixed hidden matching $M$, if $(i,j)
\not\in M$ then $X_i, Y_j$ are independent and $\E (X_i-\mu_X)(Y_j-\mu_Y) = 0$,
while if $(i,j) \in M$ then $\E (X_i-\mu_X)(Y_j-\mu_Y) = \Cov(X, Y)=\theta$.
Hence, letting $x_M\in\{0,1\}^{|E|}$ denote the indicator vector of the hidden
matching and $\langle a,b\rangle=a\T b$ denote the inner product, we have
\begin{align}\label{eq:overview_expectation}
\E\bar Z(w)=\theta\sum_{e\in M}w_e=\theta\langle w,x_M\rangle\,.
\end{align}
Therefore, for $\bar Z(w)$ to be unbiased for every possible hidden matching, we
require that
\begin{align}\label{eq:overview_feasible}
    \langle w,x_{M'}\rangle=1\qquad\text{for every }M'\in\cM(G)~.
\end{align}
In general, \cref{eq:overview_feasible} imposes exponentially many linear
constraints, leading to a potentially intractable optimization problem to find
the optimal weights $w$. The choice of the optimal weight is motivated by the
fact that, from \cref{lem:estimator_properties}, $\Var\big( \bar Z(w) \big) =
O(\norm{w}_2^2)$.
This leads us to choose the weights $w$ with minimum $\ell_2$ norm
satisfying~\cref{eq:overview_feasible}, and this is where the spectral
properties of $G$ naturally emerge.
Let $B\in\R^{2n\times |E|}$ be the incidence matrix of $G$ with edges oriented
from $U$ to $V$, so that the column of an edge $e=(i,j)$ equals $1$ at $i$, $-1$
at $j$, and 0 elsewhere; then the Laplacian $L=BB\T$. Recall that $L^\dagger$
denotes its Moore-Penrose pseudoinverse, and that $u\in\R^{2n}$ is the vector
with entries $+1$ on $U$ and $-1$ on $V$. We have the following:

\begin{restatable}[Unbiased
weights]{proposition}{optimalweights}\label{lem:geom_opt}
Let $G$ be a matching-covered bipartite graph with $n$ vertices on each side. A
vector $w\in\R^{|E|}$ satisfies $\langle w,x_{M'}\rangle=1$ for every
$M'\in\cM(G)$ if and only if $w=B\T z$ for some $z\in\R^{2n}$ with $\langle
z,u\rangle=1$. Among these vectors, the unique minimizer of $\norm{w}_2$ is
\begin{align}\label{eq:optimalwgt_def}
    w^\star=\frac{B\T L^\dagger u}{u\T L^\dagger u}~,
    \qquad\text{and}\qquad
    \norm{w^\star}_2^2=\frac{1}{\neff(G)}~.
\end{align}
\end{restatable}
Consequently, $\bar Z(w^\star)$ is an unbiased estimator of $\Cov(X,Y)=\theta$.
The norm of $w^\star$ here is precisely the origin of the effective sample size
$\neff(G)$. This optimal weight vector $w^\star$, which can be computed
efficiently from $G$ alone, reflects the global structure of $G$, which is
intuitively necessary as per \cref{sec:intro_challenges}. Some of these weights
can even be negative (\cref{ex:negative_weights}).
Letting $z$ be any solution to $Lz=u$, we have $w^\star = B\T z/(u\T z)$. Note
that approximate (properly normalized) solutions of the Laplacian system $Lz=u$
give unbiased weights, because \cref{eq:overview_feasible} is implied as long as
$w=B\T z$ for \emph{any} $z \in \R^{2n}$, $\langle z, u \rangle=1$. See
\cref{rem:approximate_laplacian_solutions} for further discussion.

To go from an unbiased estimator to \cref{prop:overview_covariance}, we
rely on
concentration of the unbiased estimator $\bar Z(w^\star)$ around its
mean, and simply account for the difference between $Z(w^\star)$ and $\bar
Z(w^\star)$ arising from centering with the empirical rather than population
means.

\vspace{-0.1in}
\paragraph{A twist on the Hanson-Wright inequality.}
Let $\xi_i=X_i-\mu_X$ and $\zeta_i=Y_{M(i)}-\mu_Y$. Thus the pairs
$(\xi_i,\zeta_i)$ are independent across $i$, but $\xi_i$ and $\zeta_i$ are
\emph{dependent}. Defining the matrix $A \in \R^{n \times n}$ where
$A_{ik}=w_{i,M(k)}$ if $(i,M(k))\in E$ and $A_{ik}=0$ otherwise, $\bar Z(w)$
equals the bilinear form
\begin{align}\label{eq:overview_bilinear_eq}
\bar Z(w) = \xi\T A\zeta~.
\end{align}
Concentration of a bilinear form is handled by the classical Hanson-Wright
inequality \citep{hw71,w73,rudelson2013hanson}, provided that $\xi_i$,
$\zeta_i$ are independent, which is not the case here. Direct workarounds such
as conditioning on $\zeta$ do not help, as the conditional means of the
coordinates of $\xi$ need not vanish.
Instead, we need another version of the Hanson-Wright inequality where
dependence within each pair is allowed. This is provided by a result of Park,
Wang, and Lim~\cite[Theorem~1]{park2023sparse}. In our setting, their result
yields that with probability at least $1-\delta$, for some universal constant
$C>0$,
\begin{align}\label{eq:overview_bilinearhwstandard}
\big| \xi\T A\zeta - \E[\xi\T A\zeta] \big| \le CK^2 \norm{A}_\frob
\log(1/\delta)~,
\end{align}
where $K$ is a bound on the sub-Gaussian norm of  $X$ and $Y$, and
$\norm{A}_\frob$ is the Frobenius norm of $A$.
Their approach proceeds by decoupling pair indices rather than coordinates
\citep[see also][]{delapena1999decoupling,vershynin2026high}; see
\cref{thm:bilinearHW} for a formal statement and further discussion.

Since $\norm{A}_\frob=\norm{w}_2$, 
combining~\cref{eq:overview_bilinear_eq,eq:overview_expectation} with
\cref{lem:geom_opt}, and specializing to $w=w^\star$, we obtain with probability
at least $1-\delta$,
\begin{align*}
\big| \bar Z(w^\star) - \theta \big| = \big| \xi\T A\zeta - \E[\xi\T A\zeta]
\big| \le
CK^2 \norm{w^\star}_2 \log(1/\delta) = \frac{CK^2}{\sqrt{\neff(G)}}
\log(1/\delta)~.
\end{align*}

\paragraph{Empirical centering and putting it all together.}
Finally, we account for the difference between $Z(w^\star)$ and $\bar
Z(w^\star)$ caused by centering with the empirical vs true mean. This is a
simple correction: empirical centering replaces $A$ by $\Pi A\Pi$, where
$\Pi=I_n-\one_n\one_n\T/n$ is the centering projection and $\one_n$ is the
all-ones vector. This does not increase the Frobenius norm, and it introduces a
bias of magnitude $\abs{\theta}\,\abs{\sum_{e\in
E}w_e}/n\le\abs{\theta}\,\norm{w}_2$, of the same order as the fluctuations
(\cref{lem:covariance_weight_concentration}). Since
$\norm{w^\star}_2=\neff(G)^{-1/2}$ by \cref{lem:geom_opt}, this proves
\cref{prop:overview_covariance}.

\subsection{From covariance estimation to learning}\label{sec:overview_learning}

We now build on the above discussion to provide a learning algorithm. Recall
that to estimate the population loss from the affine
decomposition~\cref{eq:overview_risk}, we need to estimate $\Cov(f_2(h(X)),
Y)$. Hence our covariance estimates must hold \emph{simultaneously} over $h
\in\hyps$. We estimate the population loss similarly to
\cref{sec:overview_unbiased}: via pseudo-label ERM. This algorithm was briefly
introduced in \cref{sec:intro_results}, and we formally define it below. 

\vspace{-0.05in}
\paragraph{Pseudo-label ERM.}
Although \cref{eq:overview_estimator} uses empirical centering, it is linear in
the vector of input values once $w$ and the labels are fixed.
For a function $f:\cX\to\R$, let $Z_f(w)$ denote the estimator in
\cref{eq:overview_estimator}, now applied to the observations $f(X_i)$ and
$Y_j$, and let $\widehat\mu_f=n^{-1}\sum_if(X_i)$. Collecting the coefficient of
each $f(X_i)$ gives, for every such $f$,
\begin{align}\label{eq:overview_moment}
    \frac1n\sum_{i=1}^nf(X_i)\,\widetilde
    Y_i=\widehat\mu_f\,\widehat\mu_Y+Z_f(w^\star)~,
    \qquad\text{where}\qquad
    \widetilde Y=\widehat\mu_Y\one_n+n\,\Pi A(w^\star)\Pi\,Y~,
\end{align}
and where $Y=(Y_1,\ldots,Y_n)$ is the vector of observed labels,
$A(w^\star)\in\R^{n\times n}$ is the matrix with entry $w^\star_{ij}$ for
$(i,j)\in E$ and 0 otherwise, and $\Pi=I_n-\one_n\one_n\T/n$ is the centering
projection. This identity is derived in \cref{sec:affine_learning}. We call
$\widetilde Y_i$ the \emph{pseudo-label} of $X_i$; it can fall outside the label
range.

By \cref{eq:overview_risk,eq:overview_moment}, for a loss that is affine in the
label, the estimate of $\popl(h)$ obtained by combining $Z_{f_2\circ
h}(w^\star)$ with the sample means is equal to the empirical risk of $h$ on the
pseudo-labeled sample $(X_i,\widetilde Y_i)_{i=1}^n$:
\vspace{-0.1in}
\begin{align*}
\widehat\popl_G(h)=\frac1n\sum_{i=1}^n\bigl[f_1(h(X_i))+\widetilde
Y_i\,f_2(h(X_i))\bigr]~.
\end{align*}
Pseudo-label ERM then minimizes $\widehat\popl_G(h)$ over $h \in\hyps$. The
pseudo-labels do not depend on $h$, hence a single linear transformation of the labels
suffices for the whole class.

\vspace{-0.05in}
\paragraph{Uniform covariance estimation and learning.}
We now extend the analysis of \cref{sec:overview_unbiased} to obtain our
learning guarantees.
As in \cref{sec:overview_unbiased}, the pseudo-labeled examples are dependent:
through the empirical mean $\widehat\mu_Y$, every pseudo-label depends on every
label. We therefore never analyze $(X_i,\widetilde Y_i)_{i=1}^n$ directly.
Instead, by \cref{eq:overview_risk,eq:overview_moment}, it suffices to estimate
$\Cov(f(X),Y)$ uniformly over the function class $\mathcal F=\{f_2\circ
h:h\in\hyps\}$. Thus we need the concentration result in
\cref{eq:overview_bilinearhwstandard}, which handles the dependence within pairs
that is central to our application, to also hold uniformly over $\mathcal F$. 
We prove such a uniform inequality, stated here for
real-valued functions.
\begin{theorem}[Uniform Hanson-Wright inequality for dependent
pairs]\label{thm:overview_uniform_hw}
Let $(X_1,V_1),\ldots,(X_n,V_n)$ be i.i.d. pairs with $\E V_i=0$ and
$\abs{V_i}\le1$, within which $X_i$ and $V_i$ may be arbitrarily dependent, and
let $\mathcal F$ be a class of functions with $\E f(X_i)=0$ and $\abs{f}\le1$.
There is an absolute constant $C>0$ such that for every deterministic matrix
$A\in\R^{n\times n}$ and all $\delta\in(0,1/e)$, with probability at least
$1-\delta$,
\begin{align}\label{eq:overview_uniform_hw_eq}
    \sup_{f\in\mathcal
    F}\Bigg|\sum_{i,j=1}^nA_{ij}f(X_i)V_j-\sum_{i=1}^nA_{ii}\E\bigl[f(X_i)V_i%
    \bigr]\Bigg|
    \le C\norm{A}_\frob\left(\widehat{\mathfrak R}_X(\mathcal F)\sqrt{\log\frac
    1\delta}+\log\frac 1\delta\right).
\end{align}
\end{theorem}
\Cref{thm:overview_uniform_hw} is the scalar case of the more general
\cref{thm:uniform_bilinear_hw}, which generalizes to the vector case to cover
multiclass classification. Compared with~\cref{eq:overview_bilinearhwstandard},
the supremum over the class costs only the factor $\widehat{\mathfrak
R}_X(\mathcal F)$ in the first term; recall the definition of
$\widehat{\mathfrak R}_X(\mathcal F)$ from~\cref{eq:intro_rademacher_def}.

The proof of \Cref{thm:overview_uniform_hw} starts from the classical Bernoulli
selector argument \citep{delapena1999decoupling, rudelson2013hanson,
park2021estimating, vershynin2026high}, which handles the dependence within
pairs. For simplicity,
consider the off-diagonal $i\neq j$ terms in \cref{eq:overview_uniform_hw_eq};
the diagonal part can be handled analogously. The Bernoulli selector argument 
randomly partitions $[n]$ into two groups $I, I^c$.
This turns the off-diagonal part, for each subset $I$, into the process
$f\mapsto\sum_{i\in I}c_i\,(f(X_i)-\E f(X_i))$, $f \in \cF$, with random weights
$c_i=\sum_{j\notin I}A_{ij} V_j$. These weights depend only on $(V_j)_{j \not\in
I}$, so they are \emph{independent} of $(X_i)_{i\in I}$, and $\E\sum_{i\in
I}c_i^2\le\norm{A}_\frob^2\max_j\E V_j^2$. In the i.i.d.\ setting,
symmetrization controls an average with equal weights through the Rademacher
complexity of $\cF$. Here the weights $c_i$ are random and unequal, so we
measure $\cF$ against all possible unit vector weights at once, through its
coefficient-normalized Rademacher complexity $\widehat{\mathfrak R}_X(\mathcal
F)$ from~\cref{eq:intro_rademacher_def}: conditionally on $(V_j)_{j \not\in
I}$, symmetrization bounds the expected supremum of the process by
$2\norm{c}_2\,\E\widehat{\mathfrak R}_X(\mathcal F)$. 
To turn this into a high-probability bound, we bound the $L_p$ norms of the
suprema after suitable normalization, and return to a tail bound through
Markov's inequality with $p$ of order $\log(1/\delta)$. Bounding moments
directly keeps the fluctuations at the scale $\norm{A}_\frob$, which can be much
smaller than the scale obtained by applying bounded differences directly to the
original bilinear process.

Applying~\cref{thm:overview_uniform_hw} with a correction for empirical
centering now gives \cref{thm:uniform_covariance}: if $\abs{f}\le1$ for every
$f\in\mathcal F$ and $\abs{Y}\le1$, then for every $\delta\in(0,1/e)$, with
probability at least $1-\delta$,
\vspace{-0.05in}
\begin{align}\label{eq:overview_uniform}
    \sup_{f\in\mathcal F}\big| Z_f(w^\star)-\Cov(f(X),Y) \big|
    \le\frac{C}{\sqrt{\neff(G)}}\left(\widehat{\mathfrak R}_X(\mathcal
    F)\sqrt{\log\frac{1}{\delta}}+\log\frac{1}{\delta}\right)~.
\end{align}
The graph enters this bound only through the effective sample size $\neff(G)$.
Combining it with estimates of the marginal terms makes $\widehat\popl_G$
uniformly accurate over $\hyps$, so minimizing it yields a predictor with
near-optimal population loss. Bounds on $\widehat{\mathfrak R}_X(\mathcal F)$
for VC and Natarajan classes now give \cref{thm:intro_learning}, and a
contraction lemma for $\widehat{\mathfrak R}_X(\mathcal F)$ yields
\cref{thm:intro_affine}.

\vspace{-0.05in}
\subsection{Lower bounds}\label{sec:overview_lower}
\vspace{-0.05in}
We now describe the ideas behind \cref{thm:intro_lower}, which shows that the
rate $\neff(G)^{-1/2}$ cannot be improved by more than $(\log n)^{1/2}$ for
worst-case $G$. For simplicity, we specialize to the case when $G$ is a disjoint
union of complete blocks $K_{b,b}$, which already contains many of the main
ideas. We choose $M$ to be the product of $n/b$ matchings for each block, each
matching chosen uniformly at random. We then show every block reveals about as
much information about the dependence between inputs and labels as a single
pair. Hence the number of blocks $n/b$, which equals $\neff(G)$ for this graph,
acts as the sample size.

Within a single complete block, the observations are a mixture over all $b!$
matchings. We compare these mixtures when the inputs and labels have correlation
$\theta$ vs correlation 0 by computing the second moment of their likelihood
ratio. By Le Cam's two-point method, this controls the error of every test. 
Specifically, we show that this second moment is upper bounded by $e^{4\theta^2}$, using the cycle-index generating function of the symmetric group of permutations; a similar computation appears in \cite{bai2005broken, jiao2025broken}. The bound thus does not depend on the size of
the block $b$, whereas $b$ independent pairs would give $(1-\theta^2)^{-b}$, a
quantity exponentially large in $b$. Hence a uniformly random matching makes a
block of $b$ pairs reveal about as much as a single pair.

\vspace{-0.05in}
\section{Discussion and Open Problems}\label{sec:discussion}
\vspace{-0.05in}

Our paper shows general learnability results in the presence of hidden
correspondences when the loss of interest is affine in the label (like in
classification tasks).
The hidden correspondences enter only through covariances, and the information
in a candidate graph is essentially captured by a global, electrical quantity.
Several questions remain open.
\begin{itemize}[leftmargin=*,topsep=0.5ex,itemsep=0.25ex,parsep=0pt]
\item \emph{Instance-wise optimality.} Our upper bounds hold for every candidate
graph, whereas our lower bounds match them only on specific families of graphs
and on graphs with $\neff(G)$ of order $n$ (\cref{app:learning_lower_bound}). Is
$\neff(G)^{-1/2}$ the minimax rate, up to logarithmic factors, for every
matching-covered graph $G$? Among bilinear estimators that are unbiased under
every perfect matching, the electrical flow minimizes the weight norm
(\cref{lem:geom_opt}), but estimators outside this class could exploit the
structure of particular graphs.
\item \emph{Dimension and fast rates.} Our lower bound for learning concerns a
class of VC dimension one; does a class of VC dimension $d$ require excess risk
of order $\sqrt{d/\neff(G)}$? In the realizable case, perfect correspondences
give the rate $d/n$, and it is unclear which rates are achievable with hidden
correspondences (between the $x$'s and their corresponding labels), since
pseudo-labels can be noisy even when the labels are a deterministic function of the
inputs.
\item \emph{Losses that are not affine in the label.} Our reduction applies to
losses that are affine in the label, which include all classification losses and
exponential-family likelihoods, but not, for example, the absolute loss in
regression.
\item \emph{Uncertain and data-dependent graphs.} We assume that the candidate
graph is known exactly and chosen independently of the sample, and
\cref{thm:intro_adaptive} shows that arbitrary dependence on the sample is too
permissive for an adversary. Which more limited forms of dependence still allow
learning? In record linkage, for instance, blocking rules build the candidate
graph from attributes recorded in the data.
\item \emph{Collection of bipartite graphs.} While a bipartite graph $G$ can
encode prior information regarding the latent matching $M$ via its set of
perfect matchings $\cM(G)$, arbitrary families of perfect matchings from $[n]$
to $[n]$ cannot in general be expressed as a single graph. A natural question is
whether our framework can be generalized to prior knowledge structured as a
union, $M \in \bigcup_{i=1}^s \cM(G_i)$, for a prescribed collection of
matching-covered bipartite graphs $G_1,\ldots, G_s$.
\end{itemize}

\section{Preliminaries}\label{s:prel}

We collect the learning model, graph notation, and probabilistic definitions
used in the remaining sections.\footnote{We assume that all functions, learning
rules, and suprema over function classes appearing throughout are measurable.}
Throughout, $[n]=\{1,\ldots,n\}$, and $\log$ denotes the natural logarithm (base
$e$) unless a base is specified. Symbols such as $C$ and $c$ denote positive
absolute constants whose values may change between occurrences, except when
explicitly assigned another meaning.

\subsection{Problem setting}\label{sec:problem_setting}

\paragraph{Supervised learning setup.}
Let $\cD$ be an unknown distribution over an input space $\fs$ paired with a label space
$\ls$, with associated random variables $(X,Y)$. We consider binary labels
$\cY=\{0,1\}$, one-hot multiclass labels $\cY=\{e_1,\ldots,e_k\} \subset \R^k$,
where $e_1, \ldots, e_k$ are the standard basis vectors (equivalently, $\cY =
[k]$),
and regression labels $\cY\subseteq\R$. A hypothesis class $\hyps$ consists of
functions $h:\cX\to\cZ$ mapping $\cX$ into a prediction space $\cZ$. Typical
choices are $\cZ=[0,1]$ for binary class probabilities, $\cZ=\Delta_k$ for
multiclass probabilities, where $\Delta_k=\{p\in\R^k:p_r\ge0,\,\sum_{r=1}^k
p_r=1\}$, and $\cZ=\cY$ for regression predictions of the conditional mean. A
loss function $\ell:\cZ\times\cY\to\Rset$ measures prediction error; examples
include square loss (Brier score for class probabilities), log loss, and 0-1
loss. The \emph{population loss}, or (statistical) risk, of $h$ is
$\popl(h)=\E_{(X,Y)\sim\cD}[\ell(h(X),Y)]$, and its \emph{excess risk}, or
regret, is $\regret(h)=\popl(h)-\popl(\hs_{\hyps})$, where
$\hs_{\hyps}=\argmin_{h\in\hyps}\popl(h)$ is a best-in-class hypothesis. We work
in the agnostic setting: the Bayes-optimal predictor
$\hs=\argmin_{h:\fs\to\cZ}\popl(h)$, with the minimum over all predictors, need
not belong to $\hyps$. Given a sample $S=\{(X_i,Y_i)\}_{i=1}^n$ drawn
i.i.d.\ from $\cD$, the learning objective is to produce $\wh h\in\hyps$ with
small excess risk with high probability. We omit distributional subscripts from
expectations when the underlying distribution is clear.

\paragraph{Affine losses.}
A special role will be played by loss functions that admit an \emph{affine}
representation of the form
\begin{align}\label{eq:general_multiclass_affine}
\ell(z,y) = f_1(z) + \langle y, f_2(z) \rangle~,
\end{align}
for functions $f_1:\cZ\to\R$ and $f_2:\cZ\to\R^k$, with scalar-valued $f_2$ when
the label is scalar. The following classes and examples admit this
representation (in the regression examples, after removing terms that depend
only on the label):
\begin{itemize}
    \item \textbf{Classification losses.} Every loss on binary or one-hot
    multiclass labels admits an affine representation. For binary labels
    $y\in\{0,1\}$,
    \begin{align}\label{e:affine}
    \ell(z,y)
    &= y\,\ell(z,1)+(1-y)\,\ell(z,0) 
    = f_1(z)+yf_2(z)~,
    \end{align}
    where $f_1(z)=\ell(z,0)$ and $f_2(z)=\ell(z,1)-\ell(z,0)$.
    For one-hot multiclass labels $y\in\{e_1,\ldots,e_k\}$, every loss can be
    written as
    \begin{align*}
    \ell(z,y)=\sum_{r=1}^k\ind\{y=e_r\}\,\ell(z,e_r)~.
    \end{align*}
    Thus $f_1(z)=0$ and $f_2(z)$ is the $k$-dimensional vector
    $f_2(z)=[\ell(z,e_1),\ldots,\ell(z,e_k)]\T$.
    \item \textbf{Exponential-family regression losses.} For real-valued labels,
    an affine representation need not exist. A sufficient condition, up to terms
    depending only on $y$, is that the loss is the negative log-likelihood of a
    distribution in a single-parameter canonical exponential family with
    sufficient statistic $y$; a self-contained proof is given in
    \cref{app:exponential_family_affine_losses}. Square loss and Poisson log
    loss provide examples.
    For square loss, expanding $\ell(z,y)=(y-z)^2=y^2-2yz+z^2$ gives
    $f_1(z)=z^2$ and $f_2(z)=-2z$ after removing the label-only term $y^2$,
    which does not affect excess risk. Square loss corresponds to a Gaussian
    negative log-likelihood with fixed variance, up to scaling and an additive
    constant.
    The Poisson log loss $\ell(z,y)=z-y\log z$ is the negative
    log-likelihood of a Poisson distribution after removing a term depending
    only on $y$. Its affine representation has $f_1(z)=z$ and $f_2(z)=-\log z$.
\end{itemize}

\paragraph{Learning with hidden correspondences.}\label{ss:shuffle}
We now formalize the model of \cref{sec:intro}. The learner does not observe the
pairing in the sample $S$: it receives the unlinked sequences $(X_1,\ldots,X_n)$
and $(Y_1,\ldots,Y_n)$ together with the candidate graph $G=(U\cup V,E)$, whose
sides $U$ and $V$ are disjoint copies of $[n]$ indexing the inputs and the
labels. We write $m=|E|$ for the number of candidate pairings and $\deg_G(v)$,
or simply $\deg(v)$, for the degree of a vertex $v$. The true correspondence is
a perfect matching of $G$, identified with the bijection $M:U\to V$ induced by
its edges, so the true pairs are $(X_i,Y_{M(i)})$. We assume that the set
$\cM(G)$ of perfect matchings is nonempty and, without loss of generality, that
$G$ is \emph{matching-covered}.\footnote{A bipartite graph is matching-covered
if every edge belongs to at least one perfect matching; connectedness is not
required. The matching-covered assumption is without loss of generality, as
shown in \cref{app:matching_covered}: deleting edges that belong to no perfect
matching preserves $\cM(G)$. This reduction can be computed in polynomial time
from $G$ alone, without knowing the true hidden matching. All graph quantities,
including degrees and the Laplacian, are evaluated on the reduced graph, again
denoted by $G$.} For example, with $K_{a,b}$ the complete bipartite graph
between sides of sizes $a$ and $b$, a disjoint union of blocks $K_{b,b}$ models
groups of $b$ inputs and $b$ labels whose pairing within each group is unknown
(\cref{fig:intro_examples}(b)).

We distinguish two cases according to how the graph is chosen:
\begin{itemize}
    \item \textbf{Data-independent graphs.} Unless explicitly stated otherwise,
    $G$ is fixed independently of the sampled data. For a given $G$, an
    adversary may choose any hidden matching $M\in\cM(G)$, also independently of
    the sampled data, and our guarantees hold for every such matching. The true
    pairs $(X_i,Y_{M(i)})$ are i.i.d.\ with law $\cD$: variables within a pair
    may be dependent, while $X_i$ and $Y_j$ are independent whenever
    $(i,j)\notin M$.
    \item \textbf{Data-dependent graphs.}\label{par:adaptive_model} First draw
    the paired sample $S$. An adversary then chooses a bipartite graph
    containing the identity matching $\{(i,i):i\in[n]\}$ as a function of $S$,
    so the choice of edges may depend on the observed values. Finally, apply a
    uniformly random permutation, independent of the sample and graph-selection
    rule, to the $Y$-side vertex labels and carry the incident edges along with
    those labels. The algorithm observes the $X$-values, the permuted
    $Y$-values, and the relabeled graph, but not the permutation.
    \Cref{thm:adaptive_graphs} investigates covariance estimation (and
    statistical learning) in this model; the same observation model also applies
    to population-loss estimation.
\end{itemize}
Our goal is to obtain learning guarantees in terms of $\cD$, $\hyps$, $\ell$,
and the properties of $G$.

\subsection{Graph Laplacians}\label{sec:prel}

\paragraph{Laplacian and pseudoinverse.}
Let $A_G\in\R^{2n\times 2n}$ be the unweighted adjacency matrix of $G$, and let
$D$ be the diagonal matrix of vertex degrees. The \emph{unnormalized graph
Laplacian} is $L=D-A_G$. To relate vertex and edge quantities, let
$B\in\R^{2n\times m}$ be the \emph{oriented incidence matrix} of $G$, with every
edge directed from $U$ to $V$. For an edge $e=(i,j)$, set $B_{i,e}=1$ and
$B_{j,e}=-1$, with all other entries zero. Then $BB\T=L$.

Since $L$ is singular, we use its Moore-Penrose pseudoinverse $L^\dagger$, which
inverts the positive eigenvalues of $L$ and is zero on its kernel. For $x$
orthogonal to that kernel, $L^\dagger x$ is the unique solution of $Ly=x$ with
minimal Euclidean norm.

\paragraph{Laplacian energy.}
The bipartite {\em demand vector} $u\in\R^{2n}$ has entries $+1$ on $U$ and $-1$
on $V$. The kernel of $L$ is spanned by the indicator vectors of the connected
components. Each component has equally many vertices on the two sides because
$G$ contains a perfect matching, so $u$ is orthogonal to the kernel. The graph
quantity governing our estimation bounds is the \emph{Laplacian energy} of this
demand vector,
\begin{align}\label{eq:laplacian_energy}
    u\T L^\dagger u~.
\end{align}
This quantity is positive, and its reciprocal square root appears in the
estimation error. We denote it by $\neff(G)=u\T L^\dagger u$, and call it the
\emph{effective sample size} of $G$, as in \cref{sec:intro_results}. The next
lemma lower bounds this energy using vertex degrees and the total number of
edges.

\begin{lemma}[Degree lower bounds for the Laplacian
energy]\label{lem:degree_bound}
Let $G=(U\cup V,E)$ be a bipartite graph with $|U|=|V|=n$, $m=|E|$, that admits at least
one perfect matching. For its Laplacian $L$ and bipartite demand vector $u$, the
energy in \cref{eq:laplacian_energy} satisfies
\begin{align}\label{eq:laplacian_energy_degree_bound}
    u\T L^\dagger u
    \ge \max\Bigg\{
        \sum_{i\in U}\frac{1}{\deg(i)} \,,\,
        \sum_{j\in V}\frac{1}{\deg(j)}
    \Bigg\}
    \ge \frac{n^2}{m}~.
\end{align}
\end{lemma}
The proof is given in \cref{app:degree_bound_proof}. The inverse-degree sums
give finer lower bounds than the edge count alone. Taking reciprocal square
roots gives upper bounds on the graph factor $(u\T L^\dagger u)^{-1/2}$ in our
estimation guarantees.

\subsection{Sub-Gaussian and sub-exponential random
variables}\label{sec:probability_notation}

Our concentration bounds use sub-Gaussian and sub-exponential norms to quantify
the tails of the observed random variables. We use the following definitions;
see, e.g., Vershynin~\cite{vershynin2026high} for background.

\begin{definition}[Sub-Gaussian and sub-exponential norms]
\label{def:orlicz_norms}
For a real-valued random variable $X$, the sub-Gaussian norm $\norm{X}_{\psi_2}$
and the sub-exponential norm $\norm{X}_{\psi_1}$ are defined as follows:
\begin{align*}
\norm{X}_{\psi_2} &= \inf \left\{ t > 0 : \E [\exp(X^2/t^2)] \le 2 \right\}, \\
\norm{X}_{\psi_1} &= \inf \left\{ t > 0 : \E [\exp(|X|/t)] \le 2 \right\}.
\end{align*}
A random variable $X$ is called \emph{sub-Gaussian} if $\norm{X}_{\psi_2} <
\infty$, and \emph{sub-exponential} if $\norm{X}_{\psi_1} < \infty$.
\end{definition}

Both norms are homogeneous and satisfy the triangle inequality, properties used
throughout the concentration arguments. We also use some elementary facts about
these norms. For every real random variable $X$,
\begin{align}\label{eq:orlicz_moments_centering}
    \E X^2\le(\log2)\norm{X}_{\psi_2}^2~,\qquad
    \E\abs{X}\le(\log2)\norm{X}_{\psi_1}~,\qquad
    \norm{X-\E X}_{\psi_j}\le2\norm{X}_{\psi_j}\quad\text{for }j=1,2~.
\end{align}
The first bound follows from Jensen's inequality: every $t>\norm{X}_{\psi_2}$
satisfies $\exp(\E X^2/t^2)\le\E\exp(X^2/t^2)\le2$, and letting $t$ decrease to
$\norm{X}_{\psi_2}$ proves it. The second bound follows in the same way. For the
centering bounds, a constant $c$ has $\norm{c}_{\psi_2}=\abs{c}/\sqrt{\log2}$
and $\norm{c}_{\psi_1}=\abs{c}/\log2$, so the first two bounds give $\norm{\E
X}_{\psi_j}\le\norm{X}_{\psi_j}$, and the triangle inequality concludes.
Finally, a product of two sub-Gaussian variables is sub-exponential, with
$\norm{XY}_{\psi_1}\le\norm{X}_{\psi_2}\norm{Y}_{\psi_2}$
\citep[Lemma~2.8.6]{vershynin2026high}.

For $p\ge1$, we also use the $L_p$ norm $\norm{W}_{L_p}=(\E\abs{W}^p)^{1/p}$ of
a real random variable $W$. It satisfies the triangle inequality
$\norm{W+W'}_{L_p}\le\norm{W}_{L_p}+\norm{W'}_{L_p}$, and Markov's inequality
applied to $\abs{W}^p$ gives $\Pr(\abs{W}\ge e\norm{W}_{L_p})\le e^{-p}$, which
converts moment bounds into tail bounds.

\section{Estimating Covariances with Hidden
Correspondences}\label{sec:cov}\label{subsec:covariance_upper_bound}

In this section, we study covariance estimation. This is essential for learning
with hidden correspondences, since for scalar affine losses the population loss
of a hypothesis is the sum of marginal expectations and a single covariance, as
explained in \cref{sec:overview_reduction}. We use this simpler problem to
develop the estimator and concentration tools needed for the learning results.

Formally, fix a matching-covered bipartite graph $G=(U\cup V,E)$ with $n$
vertices on each side and $m=|E|$, and a hidden matching $M\in\cM(G)$, both
chosen independently of the data. The true pairs $(X_i,Y_{M(i)})_{i=1}^n$ are
i.i.d.\ from an unknown distribution $\cD$ on $\R\times\R$ with finite second
moments. Given $G$ and the two unlinked sequences $(X_1,\ldots,X_n)$ and
$(Y_1,\ldots,Y_n)$, an estimator $\widehat\theta$ must estimate
$\theta=\Cov(X,Y)=\E[XY]-\mu_X\mu_Y$, where $\mu_X=\E[X]$ and $\mu_Y=\E[Y]$ are
unknown. We seek bounds on $|\widehat\theta-\theta|$ holding with high
probability for every fixed $M\in\cM(G)$ and depending on the structure of $G$.
When $\mu_X=\mu_Y=0$, the target is the cross-moment $\E[XY]$.

We construct a weight-dependent estimator and prove its guarantee by combining a
concentration bound for normalized weights with an explicit solution of the
weight optimization problem. \Cref{app:lower_bounds} shows that this guarantee
is nearly tight for a broad family of graphs, and \cref{app:adaptive_graphs}
shows that data-dependent graph selection can prevent consistent estimation
despite favorable degree bounds.

For a fixed vector of edge weights $w=(w_e)_{e\in E}\in\R^m$, we estimate the
covariance by the weighted sum of empirically centered products, using the
sample means:
\begin{align}\label{eq:covariance_estimator}
    \begin{aligned}
    Z(w)
    &=\sum_{e=(i,j)\in E}w_e(X_i-\widehat{\mu}_X)(Y_j-\widehat{\mu}_Y)
    =\widehat{X}\T A(w)\widehat{Y}~,\\
    \widehat{\mu}_X
    &=\frac1n\sum_{i=1}^n X_i~,
    \qquad \widehat{\mu}_Y=\frac1n\sum_{j=1}^n Y_j~,
    \end{aligned}
\end{align}
where $\widehat{X}=(X_i-\widehat{\mu}_X)_{i=1}^n$,
$\widehat{Y}=(Y_j-\widehat{\mu}_Y)_{j=1}^n$, and $A(w)\in\R^{n\times n}$ has
entry $w_e$ for $e=(i,j)\in E$ and zero otherwise.

For each $M'\in\cM(G)$, let $x_{M'}\in\{0,1\}^m$ be its edge-indicator vector.
To motivate the choice of weights, consider the version $\bar Z(w)$ of
\cref{eq:covariance_estimator} that uses the true means $\mu_X,\mu_Y$. Only the
true pairs contribute to its expectation, so $\E\bar Z(w)=\theta\langle
w,x_M\rangle$. We call $w$ \emph{feasible} if $\langle w,x_{M'}\rangle=1$ for
every $M'\in\cM(G)$; these constraints ensure that $\bar Z(w)$ is unbiased for
every hidden matching. The variance of $\bar Z(w)$ is at most a
distribution-dependent constant times $\norm{w}_2^2$
(\cref{lem:estimator_properties} in \cref{app:proof_covariance}), which
motivates minimizing $\norm{w}_2$ over feasible weights.

The theorem below bounds the error of the empirically centered estimator. Its
proof combines two ingredients: a concentration bound for normalized fixed
weights, including the centering bias, and a formula for the smallest norm among
feasible weights.

\begin{theorem}\label{thm:meannonzero_result}
Fix a matching-covered bipartite graph $G=(U\cup V,E)$ with $n$ vertices on each
side and a hidden matching $M\in\cM(G)$ independent of the data. Suppose the
pairs $\{(X_i,Y_{M(i)})\}_{i=1}^n$ are i.i.d.\ from $\cD$, with
$\norm{X_i}_{\psi_2},\norm{Y_j}_{\psi_2}\le K$ for all $i,j\in[n]$. Choose
\begin{align*}
    w^\star=\frac{B\T L^\dagger u}{u\T L^\dagger u}
\end{align*}
as $w$ in the estimator in \cref{eq:covariance_estimator}, where $B$, $L$, and
$u$ are the oriented incidence matrix, Laplacian, and bipartite demand vector
from \cref{sec:prel}. Then there is an absolute constant $C>0$ such that, for
every $\delta\in(0,1/e)$, with probability at least $1-\delta$,
\begin{align}\label{eq:noncentered_guarantee}
    \big|Z(w^\star)-\Cov(X,Y)\big|
    \le \frac{CK^2}{\sqrt{u\T L^\dagger u}}\log\frac1\delta~.
\end{align}
Moreover, on the same event, we have the following bounds based on the degrees and the edge-count:
\begin{align}\label{eq:noncentered_guarantee2}
    \big|Z(w^\star)-\Cov(X,Y)\big|
    &\le CK^2\min\Bigg\{
        \Big(\sum_{i\in U}\frac1{\deg(i)}\Big)^{-1/2} \,,\,
        \Big(\sum_{j\in V}\frac1{\deg(j)}\Big)^{-1/2}
    \Bigg\}\log\frac1\delta\notag\\
    &\le CK^2\frac{\sqrt m}{n}\log\frac1\delta~,
\end{align}
where $m=|E|$.
\end{theorem}

The three bounds in \cref{thm:meannonzero_result} can differ substantially. For
even $n$, the disjoint union of $K_{n/2,n/2}$ and a perfect matching on the
remaining $n/2$ vertices of each side has $m=\Theta(n^2)$ edges, so the
edge-count bound is constant for each $n$ (hence a vacuous error bound), while each inverse-degree sum equals $1+n/2$,
which gives an $O(n^{-1/2})$ error bound. The Laplacian energy bound can be tighter
still: \cref{lem:ratio_bound}, proved in \cref{app:ratio_bound}, shows that the
degree-based bound exceeds the Laplacian energy bound by at most a factor $n$,
and matching-covered examples attain this gap up to constants, so retaining the
full Laplacian energy can improve the error bound by a factor of order $\sqrt
n$.

The remainder of this section is devoted to proving
\cref{thm:meannonzero_result}. We first discuss the concentration of bilinear
forms in dependent pairs and establish a concentration bound for normalized
weights in \cref{lem:covariance_weight_concentration}, then identify the optimal
weight norm in \cref{lem:geom_opt}. Combining these two results yields the
theorem.

\paragraph{Concentration of bilinear forms in dependent pairs.}
With the true means in place of the sample means, the estimator is a bilinear
form in the centered observations. Order the labels along the hidden matching by
setting $\xi_i=X_i-\mu_X$ and $\zeta_i=Y_{M(i)}-\mu_Y$. The pairs
$(\xi_i,\zeta_i)$ are independent across $i$, but $\xi_i$ and $\zeta_i$ are
dependent, and their dependence is exactly the covariance we estimate. The
classical Hanson-Wright inequality \citep{hw71,w73,rudelson2013hanson} requires
independent coordinates, and conditioning on $\zeta$ does not help, since the
conditional means of the coordinates of $\xi$ need not vanish; extensions to
dependent coordinates impose global conditions on the distribution, such as a
positive semidefinite matrix \citep{hsu2012tail} or the convex concentration
property \citep{adamczak2015note}. The following inequality uses only the
independence across pairs and marginal sub-Gaussian bounds. Its off-diagonal
part is Lemma~5 of Park, Wang, and Lim~\cite{park2021estimating}, and Theorem~1
of~\cite{park2023sparse}, which allows missing observations, contains it as a
special case.

\begin{restatable}[Bilinear Hanson-Wright
inequality]{proposition}{bilinearhw}\label{thm:bilinearHW}
Let $X=(X_1,\ldots,X_n)$ and $Y=(Y_1,\ldots,Y_n)$ be random vectors in $\R^n$
such that the pairs $(X_1,Y_1),\ldots,(X_n,Y_n)$ are mutually independent, $\E
X_i=\E Y_i=0$, and $\norm{X_i}_{\psi_2},\norm{Y_i}_{\psi_2}\le K$ for all $i$.
There is an absolute constant $C$ such that, for every $n\times n$ matrix $A$
and every $\delta\in(0,1/e)$, with probability at least $1-\delta$,
\begin{align*}
    \big| X\T AY-\E[X\T AY] \big|
    \le
    CK^2\left(\norm{A}_\frob\sqrt{\log\frac{1}{\delta}}+\norm{A}_2\log\frac{1}{%
    \delta}\right),
\end{align*}
where $\norm{A}_\frob$ and $\norm{A}_2$ are the Frobenius and spectral norms of
$A$.
\end{restatable}

For completeness, and as a step toward its uniform version, we give a short
self-contained proof in \cref{sec:bilinear_hw_proof}. As
in~\cite{park2021estimating}, the proof decouples pairs of indices rather than
coordinates: a uniformly random subset $I\subseteq[n]$ places each ordered pair
of distinct indices in $I\times I^c$ with probability $1/4$, and the vector
$(X_I,Y_{I^c})$ never contains both coordinates of a pair, so the classical
inequality applies to the corresponding part of the form. This is the classical Bernoulli selector argument \citep{delapena1999decoupling, rudelson2013hanson,
park2021estimating, vershynin2026high}. 
In \cref{sec:uniform_hw}, we prove a uniform version of this inequality,
\cref{thm:uniform_bilinear_hw}, which holds
simultaneously over a class of functions of the inputs and measures the class by
its coefficient-normalized Rademacher complexity.

\paragraph{Concentration for normalized weights.}
We first bound the sampling error for fixed weights satisfying $\langle
w,x_M\rangle=1$. This normalization makes the estimator $\bar Z(w)$ with true
means unbiased; the lemma also accounts for the bias introduced by empirical
centering.

\begin{lemma}[Covariance concentration for normalized
weights]\label{lem:covariance_weight_concentration}
Under the graph, sampling, and sub-Gaussian norm assumptions of
\cref{thm:meannonzero_result}, let $\theta=\Cov(X,Y)$. For every deterministic
$w\in\R^m$ satisfying $\langle w,x_M\rangle=1$ and every $\delta\in(0,1/e)$,
with probability at least $1-\delta$,
\begin{align}\label{eq:covariance_general_weights}
    |Z(w)-\theta|
    \le CK^2\norm{w}_2\log\frac1\delta~,
\end{align}
where $C>0$ is an absolute constant.
\end{lemma}
For feasible weights, the normalization condition holds for every possible
hidden matching. To apply \cref{thm:bilinearHW} to $Z(w)$, we handle the
additional dependence introduced by empirical centering by moving the centering
operation into the deterministic coefficient matrix, then bounding the resulting
bias.

\begin{proof}[Proof of \cref{lem:covariance_weight_concentration}]
By \cref{thm:bilinearHW}, if $\xi,\zeta\in\R^n$ have centered coordinates with
sub-Gaussian norms at most $K$, and the pairs $(\xi_i,\zeta_i)$ are mutually
independent, then for every deterministic matrix $A\in\R^{n\times n}$ and
$\delta\in(0,1/e)$, with probability at least $1-\delta$,
\begin{align}\label{eq:bilinear_hw_covariance_sketch}
    \big|\xi\T A\zeta-\E[\xi\T A\zeta]\big|
    \le CK^2\left(\norm{A}_\frob\sqrt{\log\frac1\delta}
    +\norm{A}_2\log\frac1\delta\right)~,
\end{align}
where $\norm{A}_\frob$ and $\norm{A}_2$ are the Frobenius and spectral norms of
$A$.

Fix a deterministic weight vector $w$ with $\langle w,x_M\rangle=1$. Align the
pairs by setting $\xi_i=X_i-\mu_X$ and $\zeta_i=Y_{M(i)}-\mu_Y$. Let $P_M$ be
the permutation matrix satisfying $(P_My)_i=y_{M(i)}$, and write
$A_M=A(w)P_M\T$. Permuting the labels preserves their sample mean. Hence, with
the centering projection $\Pi=I_n-\one_n\one_n\T/n$, where $I_n$ is the $n\times
n$ identity matrix and $\one_n$ is the all-ones vector,
\begin{align*}
    Z(w)=\xi\T\Pi A_M\Pi\zeta,
    \qquad
    \norm{\Pi A_M\Pi}_2\le\norm{\Pi
    A_M\Pi}_\frob\le\norm{A(w)}_\frob=\norm{w}_2~.
\end{align*}
The norm inequalities use the fact that $\Pi$ is an orthogonal projection and
that multiplication by a permutation matrix preserves the Frobenius norm. The
final equality holds because $A(w)$ contains each edge weight in exactly one
entry and is zero elsewhere: $\norm{A(w)}_\frob^2=\sum_{e\in
E}w_e^2=\norm{w}_2^2$. For fixed $G,M,w$, the matrix $\Pi A_M\Pi$ is
deterministic, and the centered coordinates have sub-Gaussian norms at most $2K$
by \cref{eq:orlicz_moments_centering}. Applying
\cref{eq:bilinear_hw_covariance_sketch} and using
$\sqrt{\log(1/\delta)}\le\log(1/\delta)$ therefore gives, with probability at
least $1-\delta$,
\begin{align*}
    |Z(w)-\E Z(w)|\le CK^2\norm{w}_2\log(1/\delta)~.
\end{align*}

To compute the bias, independence and centering give $\E[\xi_i\zeta_j]=0$ when
$i\ne j$, while $\E[\xi_i\zeta_i]=\Cov(X,Y)=\theta$. Thus $\E[\xi\zeta\T]=\theta
I_n$. The diagonal entries of $A_M$ are $A(w)_{i,M(i)}$, so the normalization
gives $\tr(A_M)=\sum_{e\in M}w_e=\langle w,x_M\rangle=1$. Using $\Pi^2=\Pi$ and
cyclicity of the trace, we obtain
\begin{align*}
    \E Z(w)
    &=\theta\,\tr(\Pi A_M\Pi)
    =\theta\,\tr(A_M\Pi)
    =\theta\left(\tr(A_M)-\frac1n\one_n\T A_M\one_n\right)
    =\theta\left(1-\frac1n\sum_{e\in E}w_e\right)~.
\end{align*}
The last equality also uses $P_M\T\one_n=\one_n$, so $\one_n\T A_M\one_n$ is the
sum of all entries of $A(w)$, namely $\sum_{e\in E}w_e$.

To bound $|\theta|$, the sub-Gaussian norm bound and Jensen's inequality imply
$\E[X^2],\E[Y^2]\le K^2\log 2$. The Cauchy-Schwarz inequality then gives
\begin{align*}
    |\theta|
    =\big|\E[(X-\mu_X)(Y-\mu_Y)]\big|
    \le\sqrt{\Var(X)\Var(Y)}
    \le\sqrt{\E[X^2]\E[Y^2]}
    \le K^2\log 2~.
\end{align*}
Also, Cauchy-Schwarz and $m\le n^2$ give $|\sum_e w_e|/n\le (\sqrt
m/n)\norm{w}_2\le\norm{w}_2$. Consequently, the bias satisfies $|\E
Z(w)-\theta|\le CK^2\norm{w}_2$. On the concentration event, the triangle
inequality and $\log(1/\delta)\ge1$ therefore yield
\begin{align*}
    |Z(w)-\theta|
    \le |Z(w)-\E Z(w)|+|\E Z(w)-\theta|
    \le CK^2\norm{w}_2\log(1/\delta)~.
\end{align*}
This is the claimed bound.
\end{proof}

\paragraph{Optimal weights and Laplacian energy.}\label{sec:geom_opt}
We now minimize the weight norm controlling the concentration bound, while
ensuring the normalization holds for every possible hidden matching:
\begin{align}\label{eq:opt}
    \min_{w\in\R^m}\Big\{\norm{w}_2^2:
    \langle w,x_{M'}\rangle=1\text{ for every }M'\in\cM(G)\Big\}~.
\end{align}
We restate \cref{lem:geom_opt} from \cref{sec:overview_unbiased}, which
characterizes the feasible weights and solves \cref{eq:opt}.

\optimalweights*

Geometrically, the matching-covered assumption makes the affine hull of the
perfect matching polytope equal to $\{x:Bx=u\}$, so normalization on every
perfect matching extends to every real flow with demand $u$, and the optimal
weights are a rescaling of the minimum-norm such flow, the electrical flow.

\begin{proof}[Proof of \cref{lem:geom_opt}]
We first show that every feasible $w$ is a normalized potential difference, then
prove the converse, and finally identify the minimum-norm feasible vector.

By the Birkhoff-von Neumann theorem, the perfect matching polytope of a
bipartite graph is $\{x\ge0:Bx=u\}$ \citep{schrijver2003}, so every nonnegative
$y$ with $By=u$ is a convex combination of perfect matching indicators, and a
feasible $w$ satisfies $\langle w,y\rangle=1$. Let $x^\circ$ be the average of
all perfect matching indicators. Then $Bx^\circ=u$, and every coordinate of
$x^\circ$ is positive because $G$ is matching-covered. For any $v\in\ker(B)$,
both $x^\circ+\eps v$ and $x^\circ-\eps v$ are nonnegative for
sufficiently small $\eps>0$, and both satisfy $B(x^\circ\pm\eps
v)=u$. A feasible $w$ therefore has inner product one with both vectors, and
subtracting gives $\langle w,v\rangle=0$. Hence every feasible $w$ is orthogonal
to $\ker(B)$, that is, $w=B\T z$ for some $z\in\R^{2n}$, and then $\langle
z,u\rangle=\langle z,Bx^\circ\rangle=\langle w,x^\circ\rangle=1$. Conversely, if
$w=B\T z$ with $\langle z,u\rangle=1$, then $\langle w,x_{M'}\rangle=\langle
z,Bx_{M'}\rangle=\langle z,u\rangle=1$ for every $M'\in\cM(G)$, because every
perfect matching covers each vertex exactly once. This proves the
characterization.

Set $x^\star=B\T L^\dagger u$. By \cref{sec:prel}, $u$ is orthogonal to
$\ker(L)$, so $Bx^\star=LL^\dagger u=u$, and
\begin{align*}
    \norm{x^\star}_2^2
    =u\T L^\dagger BB\T L^\dagger u
    =u\T L^\dagger L L^\dagger u
    =u\T L^\dagger u~.
\end{align*}
The vector $w^\star=x^\star/\norm{x^\star}_2^2$ equals $B\T z$ for $z=L^\dagger
u/(u\T L^\dagger u)$, which satisfies $\langle z,u\rangle=1$, so it is feasible.
Every feasible $w=B\T z$ satisfies $\langle w,x^\star\rangle=\langle
z,Bx^\star\rangle=\langle z,u\rangle=1$, and the Cauchy-Schwarz inequality gives
$\norm{w}_2\ge1/\norm{x^\star}_2$, with equality only for
$w=x^\star/\norm{x^\star}_2^2$. This proves the claimed minimizer and norm.
\end{proof}

\begin{remark}[Approximate Laplacian
solutions]\label{rem:approximate_laplacian_solutions}
By \cref{lem:geom_opt}, any potentials $z\in\R^{2n}$ with $\langle
z,u\rangle\ne0$ give feasible weights: since $Bx_{M'}=u$ for every perfect
matching $M'$, the weights $w=B\T z/\langle z,u\rangle$ satisfy $\langle
w,x_{M'}\rangle=\langle z,Bx_{M'}\rangle/\langle z,u\rangle=1$, so they are
exactly feasible. In particular, approximate solutions of the Laplacian system
$Lz=u$ yield unbiased estimators. Since $\norm{B\T z}_2^2=z\T Lz$ and $\langle
z,u\rangle=z\T L\,L^\dagger u$, the squared norm of these weights is
$1/(\neff(G)\cos^2\phi)$, where $\phi$ is the angle between $z$ and $L^\dagger
u$ in the inner product $\langle a,b\rangle_L=a\T Lb$. A solution with relative
error at most $\eps<1$ in the corresponding norm has
$\cos^2\phi\ge1-\eps^2$, so it increases the squared weight norm by a factor
of at most $(1-\eps^2)^{-1}$.
\end{remark}

\begin{proof}[Proof of \cref{thm:meannonzero_result}]
By \cref{lem:geom_opt}, the weights $w^\star$ depend only on $G$, satisfy
$\langle w^\star,x_M\rangle=1$ for every possible hidden matching, and have norm
$(u\T L^\dagger u)^{-1/2}$. Applying \cref{lem:covariance_weight_concentration}
to these weights gives \cref{eq:noncentered_guarantee}. Taking inverse square
roots in the Laplacian energy bounds of \cref{lem:degree_bound} gives
\cref{eq:noncentered_guarantee2} on the same event.
\end{proof}

\section{Agnostic Learning with Hidden Correspondences}\label{sec:learning}

This section proves \cref{thm:intro_learning} and its extension to general
affine losses (\cref{thm:intro_affine}).
We first extend the concentration result of \cref{thm:bilinearHW} to a uniform variant over a hypothesis class (\cref{sec:uniform_hw}), 
and apply it to covariance
estimation uniformly over function classes
(\cref{sec:uniform_function_classes}). We then present pseudo-label ERM for
losses that are affine in a scalar label and prove its guarantee
(\cref{sec:affine_learning}), specialize it to binary classification
(\cref{sec:vc_shuffled_learning}), and extend the construction and the guarantee
to multiclass classification (\cref{sec:multiclass_shuffled_learning}). The
proofs of the concentration and contraction results are deferred to
\cref{app:uniform_covariance}. Throughout, the concentration arguments concern
the original independent pairs rather than the dependent pseudo-labeled
examples.

\subsection{Function space complexities and contraction properties}

Before proceeding, we formally state our complexity definitions and establish their contraction properties. Specifically, we revisit the coefficient-normalized empirical Rademacher complexity $\widehat{\mathfrak R}_X$ from \cref{eq:intro_rademacher_def}; a closely related weighted Rademacher complexity appears in \cite{mohri2019agnostic}.

\begin{definition}[Coefficient-normalized empirical Rademacher
complexity]\label{def:coefficient_empirical_rademacher}
For a nonempty class $\mathcal F$ of real-valued functions on $\fs$ and a
realized sample $X=(X_1,\ldots,X_n)$, define
\begin{align*}
\widehat{\mathfrak R}_X(\mathcal F)
=
\sup_{\alpha\in\R^n:\,\norm{\alpha}_2\le1}
\E_\eps
\sup_{f\in\mathcal F}
\left|
\sum_{i=1}^n \eps_i\alpha_i f(X_i)
\right|,
\end{align*}
where $\eps_1,\ldots,\eps_n$ are independent Rademacher signs, each equal to
$+1$ or $-1$ with probability $1/2$, independent of all other random variables.
The expectation is only over these auxiliary signs, conditionally on the
realized $X$-sample.
\end{definition}
\Cref{app:rademacher_comparison} contains a more thorough presentation of $\widehat{\mathfrak R}_X(\mathcal F)$, including a discussion of conditions under which $\widehat{\mathfrak R}_X(\mathcal F)$ is bounded independently of $n$, and a thorough comparison to the standard Rademacher complexity.

Fixing $\alpha=\mathbf1_n/\sqrt n$ instead of taking the supremum gives $\sqrt
n$ times the empirical Rademacher complexity under the absolute-value convention
used in \cref{app:rademacher_comparison}, so $\widehat{\mathfrak R}_X(\mathcal
F)$ is at least that quantity. Like the usual Rademacher complexity,
$\widehat{\mathfrak R}_X$ satisfies a contraction inequality under Lipschitz
maps \citep{ledoux2011probability}, explicitly written in \cref{lem:contractionlemma} below. We use it in \cref{sec:affine_learning} to
control losses that are Lipschitz in the prediction. For a function
$\phi:\R\to\R$ and a class $\mathcal F$ of real-valued functions, write
$\phi\circ\mathcal F=\{\phi\circ f:f\in\mathcal F\}$.

\begin{lemma}[Contraction]\label{lem:contractionlemma}
Let $\phi:\R\to\R$ be $L$-Lipschitz, and let $\mathcal F$ be a nonempty class of
real-valued functions on $\cX$. For every sample $X=(X_1,\ldots,X_n)$,
\begin{align*}
    \widehat{\mathfrak R}_X(\phi\circ\mathcal F)\le2L\,\widehat{\mathfrak
    R}_X(\mathcal F)+\abs{\phi(0)}~.
\end{align*}
\end{lemma}
\cref{lem:contractionlemma} follows directly from the standard contraction lemma for the usual empirical Rademacher complexity (with absolute value convention). Indeed, fix $\alpha \in \R^n$ with $\|\alpha\|_2 \le 1$ and define
\[
T_\alpha=\{(\alpha_i f(X_i))_{i=1}^n:f\in\mathcal F\}~,
\qquad
\psi_i(t)=
\begin{cases}
\alpha_i \big(\phi(t/\alpha_i) - \phi(0)\big) &: \alpha_i\neq 0~,\\
0 &: \alpha_i=0~.
\end{cases}
\]
Each $\psi_i$ is $L$-Lipschitz and satisfies $\psi_i(0)=0$, so we may apply the standard contraction lemma from \citep{ledoux2011probability} for the empirical Rademacher complexity with the set $T_\alpha$ and coordinate-wise functions $\psi_i$. The constant term is upper bounded by $|\phi(0)|$. Taking supremums over $\alpha$ then yields \cref{lem:contractionlemma}.

For vector-valued functions, we use a single Euclidean normalization across the
sample; for $k=1$, the following definition coincides with
\cref{def:coefficient_empirical_rademacher}.

\begin{definition}[Vector coefficient-normalized Rademacher
complexity]\label{def:multiclass_vector_complexity}
For a nonempty class $\mathcal F$ of functions $f:\cX\to\R^k$ and a sample
$x=(x_1,\ldots,x_n)$, define
\begin{align*}
    \widehat{\mathfrak R}^{\mathrm{vec}}_x(\mathcal F)
    =\sup_{\substack{a_1,\ldots,a_n\in\R^k\\\sum_i\norm{a_i}_2^2\le1}}
    \E_\eps\sup_{f\in\mathcal F}
    \left|\sum_{i=1}^n\eps_i\langle a_i,f(x_i)\rangle\right|~,
\end{align*}
where the $\eps_i$ are independent Rademacher signs. For a random sample
$X=(X_1,\ldots,X_n)$, this expectation is conditional on $X$ and averages only
over the signs.
\end{definition}
The complexity measure $\multiclassrademachernormalized$ does not itself satisfy
a contraction property. Instead, we rely on a multivariate version of the
coefficient-normalized Rademacher complexity combined with
the vector contraction inequality of Maurer~\cite{maurer2016vector}; see also Lemma 1 of 
\cite{lei2019data} or Lemma 5 of \cite{cortes2016structured} for similar results. The proof of the next lemma is given in
\cref{app:multiclass_contraction_pf}.
\begin{lemma}[Vector-valued contraction]\label{lem:multiclass_contraction}
Let $\mathcal F$ be a nonempty class of functions $\cX\to\R^k$,
$\phi:\cZ\to\R^{k'}$ be $L$-Lipschitz for some $k' \ge 1$, and let $X=(X_1,\ldots,X_n)$ be a sample
with $\sup_{f\in\mathcal F}\max_i\norm{\phi(f(X_i))}_2\le B_\phi$. Define
\begin{align*}
    \multiclassrademacherstandard_X(\mathcal
    F)=\sup_{\norm{\alpha}_2\le1}\E_\eps \sup_{f\in\mathcal
    F}\sum_{i=1}^n\sum_{r=1}^k\eps_{ir}\alpha_i f_r(X_i)~,
\end{align*}
where $f_r$ denotes the $r$-th component function of $f$, and where $\eps_{ir}$
are i.i.d. unbiased Rademacher signs in $\{-1, +1\}$ for $1 \le i \le n, 1 \le r \le k$. Then we have the inequality
\begin{align*}
\multiclassrademachernormalized_X(\phi\circ\mathcal F)\le \sqrt{2}
L\,\multiclassrademacherstandard_X(\mathcal F) + B_\phi~.
\end{align*}
\end{lemma}
A further discussion of the complexity measure $\multiclassrademacherstandard_X$ is provided in \cref{app:rademacher_multiclass}.

\subsection{A uniform Hanson-Wright inequality for dependent
pairs}\label{sec:uniform_hw}
We now state the concentration result behind our learning guarantees.
Recall that pseudo-label ERM compares hypotheses through covariance estimates, one for each
function $f=f_2\circ h$ of the inputs, so it requires concentration of bilinear
forms with independent pairs of random variables with possible dependencies within each pair, simultaneously over a class of functions. 
The following theorem provides this. It bounds the
deviation of such bilinear forms simultaneously over a class of functions of the
inputs, both in expectation and with high probability, in terms of the Frobenius
norm of the coefficient matrix and the coefficient-normalized Rademacher
complexity of the class. We compare it with related results on U-processes in
\cref{app:related_work}.

\begin{theorem}[Uniform bilinear Hanson-Wright
inequality]\label{thm:uniform_bilinear_hw}
Let $k\ge1$, and let $(X_1,V_1),\ldots,(X_n,V_n)$ be independent pairs, where
$X_i$ takes values in $\cX$, $V_i\in\R^k$, $\E V_i=0$, and $\norm{V_i}_2\le B_V$
almost surely; within each pair, $X_i$ and $V_i$ may be arbitrarily dependent.
Let $\mathcal F$ be a nonempty class of functions $f:\cX\to\R^k$ such that $\E
f(X_i)=0$ for every $f\in\mathcal F$ and $i\in[n]$, and $\sup_{f\in\mathcal
F}\norm{f(X_i)}_2\le B_F$ almost surely for every $i\in[n]$, where $B_F,B_V>0$.
There is an absolute constant $C>0$ such that, for every deterministic matrix
$A\in\R^{n\times n}$, the following hold.
\begin{enumerate}[label=(\roman*)]
\item In expectation,
\begin{align}\label{eq:uniform_bilinear_expectation}
    &\E\sup_{f\in\mathcal F}
    \left|\sum_{i,j=1}^n A_{ij}\langle f(X_i),V_j\rangle
        -\sum_{i=1}^n A_{ii}\E\langle f(X_i),V_i\rangle\right|
    \le CB_V\norm{A}_\frob\,
        \E\widehat{\mathfrak R}^{\mathrm{vec}}_X(\mathcal F)~.
\end{align}
\item For every $\delta\in(0,1/e)$, with probability at least $1-\delta$,
\begin{align}\label{eq:multiclass_vector_bilinear}
    &\sup_{f\in\mathcal F}
    \left|\sum_{i,j=1}^n A_{ij}\langle f(X_i),V_j\rangle
    -\sum_{i=1}^n A_{ii}\E\langle f(X_i),V_i\rangle\right|
    \le CB_V\norm{A}_\frob
    \left(\widehat{\mathfrak R}^{\mathrm{vec}}_X(\mathcal
    F)\sqrt{\log\frac{1}{\delta}}+B_F\log\frac{1}{\delta}\right).
\end{align}
\end{enumerate}
\end{theorem}
Notice that in the statement above only the diagonal terms require centering: when $i\neq j$, the variables $X_i$
and $V_j$ belong to different independent pairs, so
$\E\langle f(X_i),V_j\rangle=0$. The bound is expressed entirely in Euclidean
norms and therefore introduces no explicit dependence on the output dimension
$k$, which is important for the multiclass setting. The complexity of the
function class enters instead through the vector-valued coefficient-normalized
Rademacher complexity $\widehat{\mathfrak R}^{\mathrm{vec}}_X(\mathcal F)$. 
In applications, it may be
replaced by any deterministic upper bound, such as one derived from VC or
Natarajan dimension. Indeed, for binary classes of VC dimension $d\ge0$, this
term is at most $C\sqrt{d+1}$, for every sample size (\cref{lem:vc_complexity}).
For linear functions $x\mapsto\langle w,x\rangle$ with $\norm{w}_2\le D$ and
inputs of Euclidean norm at most $R$, it is at most $DR$, independently of the ambient 
dimension (\cref{app:shuffled_sgd_glm}). For a single function and $k=1$,
Cauchy-Schwarz gives $\widehat{\mathfrak R}_X(\{f\})\le B_F$, and part~(ii)
recovers the bilinear inequality of \cref{thm:bilinearHW} for bounded variables,
with the Frobenius norm in place of the spectral norm in the second term.

The proof of \cref{thm:uniform_bilinear_hw}, given in
\cref{app:uniform_covariance}, uses the same classical Bernoulli selector argument as in the
proof of \cref{thm:bilinearHW} to separate the dependent pairs. For a fixed
partition, the off-diagonal terms become weighted sums of $f(X_i)$ over
independent inputs, where the weights are determined by the labels outside the
selected set. 
These weights are independent of the selected inputs, but they are neither uniform nor fixed in advance. 
We therefore measure the complexity of a class
against arbitrary coefficient vectors, normalized in Euclidean norm, leading to our definition of coefficient-normalized Rademacher complexity.

After conditioning on the labels in the selected set, we can then use symmetrization to control
the supremum of these weighted sums (precisely the off-diagonal terms) over $f\in\mathcal F$, controlling the function class by its
coefficient-normalized Rademacher complexity and the weights by their Euclidean
norm. This gives the expectation bound. The high-probability bound requires one
additional step because the empirical complexity is itself random.

\subsection{Uniform covariance estimation}\label{sec:uniform_function_classes}

We now apply \cref{thm:uniform_bilinear_hw} to extend the covariance-estimation
guarantee of \cref{thm:meannonzero_result} uniformly over a class of bounded
observables $f(X)$. We use the same graph weights and empirical centering as in
\cref{sec:cov}; the additional cost is measured by the complexity of the
function class on the observed sample. Boundedness replaces the sub-Gaussian
assumption in this uniform result. We apply it to affine losses and binary
classification in \cref{sec:affine_learning,sec:vc_shuffled_learning}.

For each $f\in\mathcal F$, we apply the estimator in
\cref{eq:covariance_estimator} to the observations $f(X_i)$ and $Y_j$, using
their sample means:
\begin{align}\label{eq:uniform_covariance_estimator}
    \begin{aligned}
        Z_f(w)&=\sum_{(i,j)\in E}w_{(i,j)}
            \bigl(f(X_i)-\widehat\mu_f\bigr)
            \bigl(Y_j-\widehat\mu_Y\bigr)~,\\
        \widehat\mu_f&=\frac1n\sum_{i=1}^n f(X_i)~,
        \qquad \widehat\mu_Y=\frac1n\sum_{j=1}^n Y_j~.
    \end{aligned}
\end{align}
For $f=f_2\circ h$ and $w=w^\star$, these are the covariance estimates used by
pseudo-label ERM (\cref{eq:pseudo_label_moment} in \cref{sec:affine_learning}).

The next proposition controls these covariance estimates uniformly, both in
expectation and with high probability, with the same Laplacian factor as in
\cref{thm:meannonzero_result}. Its independence assumptions concern the original
matched pairs, rather than the transformed examples.

\begin{proposition}[Uniform covariance estimation]\label{thm:uniform_covariance}
Fix a matching-covered bipartite graph $G=(U\cup V,E)$ with $n$ vertices on each
side and a hidden matching $M\in\cM(G)$, independent of the data. Suppose the
pairs $(X_i,Y_{M(i)})_{i=1}^n$ are i.i.d.\ from a distribution $\cD$ on
$\fs\times\R$. Let $\mathcal F$ be a nonempty class of functions satisfying
$\sup_{f\in\mathcal F}|f(X)|\le B_F$ and $|Y|\le B_Y$ almost surely, for some
$B_F,B_Y>0$. Use the weights $w^\star=B\T L^\dagger u/(u\T L^\dagger u)$ from
\cref{thm:meannonzero_result}. Then there is an absolute constant $C>0$ such that
\begin{align}\label{eq:uniform_covariance_graph_expectation}
    \E\sup_{f\in\mathcal F}
    \left|Z_f(w^\star)-\Cov(f(X),Y)\right|
    \le\frac{CB_Y}{\sqrt{u\T L^\dagger u}}
    \left(\E\widehat{\mathfrak R}_X(\mathcal F)+B_F\right)~,
\end{align}
where the expectations average over the sample. Moreover, for every
$\delta\in(0,1/e)$, with probability at least $1-\delta$,
\begin{align}\label{eq:uniform_covariance_graph_bound}
    \sup_{f\in\mathcal F}
    \left|Z_f(w^\star)-\Cov(f(X),Y)\right|
    \le\frac{CB_Y}{\sqrt{u\T L^\dagger u}}
    \left(
        \widehat{\mathfrak R}_X(\mathcal F)\sqrt{\log\frac 1\delta}
        +B_F\log\frac 1\delta
    \right)~.
\end{align}
\end{proposition}
The graph dependence is unchanged by requiring uniform control over $\mathcal
F$. The expectation bound depends on the average empirical complexity and will
be used for stochastic optimization in \cref{sec:shuffled_sgd}. In particular,
\cref{lem:degree_bound} gives the same degree and edge-count consequences as in
\cref{eq:noncentered_guarantee2}. For a singleton class $\mathcal F=\{f\}$,
Cauchy-Schwarz gives $\E_\eps|\sum_i\eps_i\alpha_i
f(X_i)|\le(\sum_i\alpha_i^2f(X_i)^2)^{1/2}\le B_F$ whenever
$\norm{\alpha}_2\le1$, recovering the bounded-observable rate in
\cref{thm:meannonzero_result}. Neither the estimator nor the complexity requires
the population means.

The proof applies \cref{thm:uniform_bilinear_hw} with $k=1$ and uses
\cref{lem:geom_opt} to express the weight norm through the Laplacian energy.
Empirical centering is handled by a trace-one correction that preserves the norm
bound and changes the statistic by a product of sample-mean errors; a second
application of \cref{thm:uniform_bilinear_hw}, to the averaging matrix, controls
this correction. The full proof is given in \cref{app:uniform_covariance}.

\subsection{Supervised learning with affine losses}\label{sec:affine_learning}

We return to the learning problem of \cref{sec:problem_setting} for losses that
are affine in a scalar label. The key link from covariance estimation to
learning is a reusable transformation of the sample: the graph weights determine
a pseudo-label for each input, and the algorithm minimizes the average loss on
these transformed examples. Uniform covariance estimation
(\cref{thm:uniform_covariance}) supplies the population-risk guarantee despite
their dependence. We present this algorithm and its guarantee for general affine
losses, in terms of the coefficient-normalized complexity of
\cref{def:coefficient_empirical_rademacher}, together with a consequence for
Lipschitz losses. \Cref{sec:vc_shuffled_learning} specializes the guarantee to
binary classification. The proofs are given at the end of the subsection.

Fix a matching-covered graph $G=(U\cup V,E)$ with $n$ vertices on each side and
a hidden matching $M\in\cM(G)$, both generated independent of the data, and draw the true
pairs $\{(X_i,Y_{M(i)})\}_{i=1}^n$ i.i.d.\ from a distribution $\cD$ on
$\cX\times\cY$, where $\cY\subseteq[-B_Y,B_Y]$ for some $B_Y>0$. Let $\hyps$ be
a nonempty class of functions $h:\cX\to\cZ$ with values in a set
$\cZ\subseteq\R$, and consider a loss of the form
\begin{align}\label{eq:scalar_affine_loss}
    \ell(z,y)=f_1(z)+y\,f_2(z)~,
    \qquad\text{where}\quad
    \abs{f_1(z)}\le B_1
    \quad\text{and}\quad
    \abs{f_2(z)}\le B_2
    \quad\text{for all }z\in\cZ~,
\end{align}
for functions $f_1,f_2:\cZ\to\R$ and constants $B_1,B_2>0$. As explained in
\cref{sec:problem_setting}, every loss on binary labels has this form, and so do
the negative log-likelihoods of one-parameter exponential families after
removing terms that depend only on the label; removing such terms does not
change excess risks. The learner receives $G$ and the two unlinked samples. Its
goal is to select a hypothesis with small population loss
$\popl(h)=\E\,\ell(h(X),Y)$.

\paragraph{Pseudo-label ERM.}
For an optimization tolerance $\eta\ge0$, use the following empirical risk
minimization rule:
\begin{enumerate}[label=(\roman*),leftmargin=*,itemsep=0.5ex]
    \item \textbf{Compute the pseudo-labels.} Compute the optimal weights
    $w^\star=B\T L^\dagger u/(u\T L^\dagger u)$ from \cref{lem:geom_opt} and set
    $A=A(w^\star)$, $J=\mathbf1_n\mathbf1_n\T/n$, and $\Pi=I_n-J$. For
    $Y=(Y_1,\ldots,Y_n)\T$ and $\widehat\mu_Y=n^{-1}\sum_jY_j$, form
    \begin{align}\label{eq:graph_pseudo_labels}
        T_G&=J+n\Pi A\Pi~,\notag\\
        \widetilde Y&=T_GY
            =\widehat\mu_Y\mathbf1_n+n\Pi A\Pi Y~.
    \end{align}
    Assign the pseudo-label $\widetilde Y_i$ to $X_i$ and reuse it for every
    hypothesis.
    \item \textbf{Evaluate the empirical risk.} For a candidate $h\in\hyps$,
    evaluate the affine loss at the pseudo-labels:
    \begin{align}\label{eq:affine_empirical_risk}
        \widehat{\popl}_G(h)
        =\frac1n\sum_{i=1}^n
        \bigl[f_1(h(X_i))+\widetilde Y_i\,f_2(h(X_i))\bigr]~.
    \end{align}
    \item \textbf{Select a hypothesis.} Return a hypothesis $\widehat h\in\hyps$
    satisfying
    \begin{align}\label{eq:vc_erm_rule}
        \widehat{\popl}_G(\widehat h)
        \le\inf_{h\in\hyps}\widehat{\popl}_G(h)+\eta~.
    \end{align}
\end{enumerate}
The connection to covariance estimation is exact. For a real-valued observable
$f$, write $\widehat\mu_f=n^{-1}\sum_i f(X_i)$ and let $Z_f(w^\star)$ denote the
estimator in \cref{eq:uniform_covariance_estimator} applied to $f(X_i)$ and
$Y_j$. Then
\begin{align}\label{eq:pseudo_label_moment}
    \frac1n\sum_{i=1}^n f(X_i)\widetilde Y_i
    =\widehat\mu_f\widehat\mu_Y+Z_f(w^\star)~.
\end{align}
Indeed, for $f(X)=(f(X_1),\ldots,f(X_n))\T$, \cref{eq:graph_pseudo_labels} gives
$n^{-1}f(X)\T\widetilde Y=\widehat\mu_f\widehat\mu_Y+f(X)\T\Pi A\Pi Y$, and the
last term is $Z_f(w^\star)$. Also, $\Pi\mathbf1_n=0$ implies
$T_G\mathbf1_n=\mathbf1_n$ and $\mathbf1_n\T T_G=\mathbf1_n\T$, so the
pseudo-label mean is $\widehat\mu_Y$. Thus $Z_f(w^\star)$ is the empirical
covariance of $f(X_i)$ and $\widetilde Y_i$, and applying
\cref{eq:pseudo_label_moment} with $f=f_2\circ h$ shows that
\begin{align}\label{eq:affine_covariance_risk}
    \widehat{\popl}_G(h)
    =\widehat\mu_{f_1\circ h}+\widehat\mu_{f_2\circ
    h}\,\widehat\mu_Y+Z_{f_2\circ h}(w^\star)~.
\end{align}
This is precisely the loss estimate obtained by combining covariance estimation
with the marginal sample means.

Two features of this construction matter for the analysis. First, pseudo-labels
can lie outside the label range; clipping them would change the estimator in
\cref{eq:affine_empirical_risk}. Second, and more importantly, the transformed
examples $(X_i,\widetilde Y_i)$ are \emph{generally dependent}: their labels
combine observations from the same original sample. Ordinary i.i.d.\ uniform
convergence bounds therefore do not apply to this transformed sample. The
guarantees below instead follow from \cref{eq:affine_covariance_risk} and
uniform covariance estimation over the original independent matched pairs.

To appreciate the effect of pseudo-label transformation, consider for instance a $\Delta$-regular graph. In this case, $w_e^\star=1/n$ on every edge, and
\cref{eq:graph_pseudo_labels} simplifies to
\begin{align*}
    \widetilde Y_i=\sum_{j:(i,j)\in E}Y_j-(\Delta-1)\widehat\mu_Y~.
\end{align*}
Thus the construction sums the candidate labels and subtracts a baseline for the
extra candidates. For a single perfect matching it returns $\widetilde
Y_i=Y_{M(i)}$; for the complete bipartite graph every pseudo-label equals
$\widehat\mu_Y$.

\paragraph{Computation.}
Apart from the final minimization over $\hyps$, pseudo-label ERM runs in
almost-linear time in $\abs E$. The edges that lie in no perfect matching can be
removed in almost-linear time, by computing one perfect matching
\citep{chen2022maximum_sicomp} and the strongly connected components of an
auxiliary directed graph (\cref{lem:matching_covered_reduction} in
\cref{app:matching_covered}). The weights require one solution of the Laplacian
system $Lz=u$, which can be computed to high accuracy in nearly-linear time
\citep{spielman2014nearly}; errors in this solution affect the variance of the
estimated risks but not their unbiasedness (\cref{sec:cov}). Forming the
pseudo-labels then takes $O(\abs E+n)$ operations: apply $\Pi$ by subtracting a
mean and multiply by the sparse matrix $A$. For binary classification, the final
minimization is a single call to a weighted empirical risk minimization oracle
(\cref{sec:vc_shuffled_learning}).

\paragraph{Guarantees for affine losses.}
The next theorem shows that the empirical risk is uniformly accurate, and that
minimizing it yields a population loss close to the best in $\hyps$. The graph
dependence is the same Laplacian factor as in covariance estimation, and the
class enters through the coefficient-normalized complexities of the two classes
$f_1\circ\hyps=\{f_1\circ h:h\in\hyps\}$ and $f_2\circ\hyps=\{f_2\circ
h:h\in\hyps\}$.

\begin{theorem}[Learning with affine losses]\label{thm:affine_learning}
Under the preceding assumptions, there is an absolute constant $C>0$ such that:

\begin{enumerate}
    \item For every $\delta\in(0,1/e)$, with probability at least $1-\delta$,
\begin{align}\label{eq:affine_uniform_bound}
    \sup_{h\in\hyps}\abs{\widehat{\popl}_G(h)-\popl(h)}
    \le\frac{C}{\sqrt{u\T L^\dagger u}}
    \left[\Bigl(\widehat{\mathfrak R}_X(f_1\circ\hyps)+B_Y\widehat{\mathfrak
    R}_X(f_2\circ\hyps)\Bigr)\sqrt{\log\frac{1}{\delta}}
    +(B_1+B_YB_2)\log\frac{1}{\delta}\right].
\end{align}
On the same event, any output $\widehat h$ satisfying \cref{eq:vc_erm_rule}
obeys $\popl(\widehat h)-\inf_{h\in\hyps}\popl(h)\le2\eps+\eta$, where
$\eps$ is the right-hand side of \cref{eq:affine_uniform_bound}. Both
guarantees hold for every fixed hidden matching $M\in\cM(G)$ and every
distribution $\cD$ on $\cX\times\cY$.

\item Suppose in addition that $f_1$ and $f_2$ are $L_1$- and $L_2$-Lipschitz on
$\cZ$. Then, for every $\delta\in(0,1/e)$, with probability at least $1-\delta$,
every output $\widehat h$ satisfying \cref{eq:vc_erm_rule} obeys
\begin{align*}
    \popl(\widehat h)-\inf_{h\in\hyps}\popl(h)
    &\le\frac{C}{\sqrt{u\T L^\dagger u}}
    \biggl[(L_1+B_YL_2)\,\widehat{\mathfrak
    R}_X(\hyps)\sqrt{\log\frac{1}{\delta}}
    +(B_1+B_YB_2)\log\frac{1}{\delta}\biggr]+\eta~.
\end{align*}
\end{enumerate}
\end{theorem}

For a single perfect matching, $u\T L^\dagger u=n$ and pseudo-label ERM is
ordinary empirical risk minimization, so \cref{thm:affine_learning} takes the
form of a standard uniform convergence bound, with the coefficient-normalized
complexity in place of the usual Rademacher complexity. When the two components
of the loss are Lipschitz in the prediction, the contraction inequality of
\cref{lem:contractionlemma} bounds both complexities by the complexity of
$\hyps$ itself, yielding 2).

For example, consider the square loss $\ell(z,y) = (y-z)^2$ with labels in
$[-B_Y,B_Y]$ and linear predictors $h_w(x)=\langle w,x\rangle$ with
$\norm{w}_2\le D$, on inputs with $\norm{x}_2\le R$. The predictions lie in
$\cZ=[-DR,DR]$, and removing the label-only term $y^2$ gives $f_1(z)=z^2$ and
$f_2(z)=-2z$, so that $B_1=(DR)^2$, $B_2=2DR$, $L_1=2DR$, and $L_2=2$. The
complexity of the class is at most $DR$, as for the Rademacher complexity of
norm-bounded linear classes: for every $\alpha$ with $\norm{\alpha}_2\le1$,
Jensen's inequality gives $\E_\eps\sup_{\norm{w}_2\le
D}\abs{\sum_i\eps_i\alpha_i\langle
w,X_i\rangle}=D\,\E_\eps\norm{\sum_i\eps_i\alpha_iX_i}_2\le
D(\sum_i\alpha_i^2\norm{X_i}_2^2)^{1/2}\le DR$.
Since $(L_1+B_YL_2)DR+B_1+B_YB_2=3(DR)^2+4B_YDR$, for fixed $\delta$, item 2) of
\cref{thm:affine_learning} then shows that the excess risk of pseudo-label ERM
is at most a constant multiple of $DR(DR+B_Y)/\sqrt{\neff(G)}$, independent of
the input dimension.\\

\begin{proof}[Proof of \cref{thm:affine_learning}]
We first prove 1). We express the 
pseudo-label empirical 
risk $\widehat{\popl}_G(h)$ through a covariance
estimate and the marginal sample means, bound each part uniformly over $\hyps$,
and conclude with the empirical minimization property. All concentration
arguments concern the original matched pairs.

For $h\in\hyps$ and $j\in\{1,2\}$, write $\mu_{j,h}=\E f_j(h(X))$,
$\widehat\mu_{j,h}=n^{-1}\sum_if_j(h(X_i))$, $\mu_Y=\E Y$, and
$\theta_h=\Cov(f_2(h(X)),Y)$. Taking expectations in
\cref{eq:scalar_affine_loss} gives
\begin{align}\label{eq:affine_population_risk}
    \popl(h)=\mu_{1,h}+\mu_{2,h}\mu_Y+\theta_h~.
\end{align}
We compare this with \cref{eq:affine_covariance_risk} term by term, using
$\widehat\mu_{2,h}\widehat\mu_Y-\mu_{2,h}\mu_Y=(\widehat\mu_{2,h}-\mu_{2,h})%
\widehat\mu_Y+\mu_{2,h}(\widehat\mu_Y-\mu_Y)$, $\abs{\widehat\mu_Y}\le B_Y$, and
$\abs{\mu_{2,h}}\le B_2$. This gives, for every $h\in\hyps$,
\begin{align}\label{eq:affine_risk_decomposition}
    \abs{\widehat{\popl}_G(h)-\popl(h)}
    \le\abs{Z_{f_2\circ h}(w^\star)-\theta_h}
    +\abs{\widehat\mu_{1,h}-\mu_{1,h}}
    +B_Y\abs{\widehat\mu_{2,h}-\mu_{2,h}}
    +B_2\abs{\widehat\mu_Y-\mu_Y}~.
\end{align}

Write $r=(u\T L^\dagger u)^{-1/2}$ and $t=4\log(1/\delta)$.
Applying \cref{thm:uniform_covariance} to the class $f_2\circ\hyps$, with
$B_F=B_2$ and failure probability $\delta/2$, and using $\log(2/\delta)\le t$,
gives
\begin{align*}
    \sup_{h\in\hyps}\abs{Z_{f_2\circ h}(w^\star)-\theta_h}
    \le CB_Yr\Bigl(\widehat{\mathfrak R}_X(f_2\circ\hyps)\sqrt t+B_2t\Bigr)~.
\end{align*}
For the marginal means, we apply \cref{lem:bounded_empirical_comparison} from
\cref{sec:supporting} with coefficients $a_i=1/n$ to the classes $f_1\circ\hyps$
and $f_2\circ\hyps$ of functions of the inputs, and to the single function
$y\mapsto y$ of the labels. Taking $\alpha=\mathbf1_n/\sqrt n$ in
\cref{def:coefficient_empirical_rademacher} bounds the Rademacher averages of
the first two classes by $\widehat{\mathfrak R}_X(f_j\circ\hyps)/\sqrt n$, and
Cauchy-Schwarz bounds that of the labels by $(\sum_jY_j^2)^{1/2}/n\le B_Y/\sqrt
n$. Hence, each with probability at least $1-2e^{-t}=1-2\delta^4\ge1-\delta/6$,
\begin{align*}
    \sup_{h\in\hyps}\abs{\widehat\mu_{j,h}-\mu_{j,h}}
    \le\frac{2\widehat{\mathfrak R}_X(f_j\circ\hyps)}{\sqrt n}+CB_j\sqrt{\frac
    tn}
    \quad\text{for }j\in\{1,2\}~,
    \qquad
    \abs{\widehat\mu_Y-\mu_Y}\le CB_Y\sqrt{\frac tn}~,
\end{align*}
where the last bound also uses $t\ge1$. By a union bound, all four bounds hold
simultaneously with probability at least $1-\delta$.

The hidden matching is a feasible flow with squared norm $n$, so the
minimum-norm characterization in the proof of \cref{lem:geom_opt} gives $u\T
L^\dagger u\le n$, that is, $n^{-1/2}\le r$.
Substituting the four bounds into \cref{eq:affine_risk_decomposition} and using
$n^{-1/2}\le r$ and $1\le\sqrt t\le t$ gives
\begin{align*}
    \sup_{h\in\hyps}\abs{\widehat{\popl}_G(h)-\popl(h)}
    \le Cr\left[\Bigl(\widehat{\mathfrak
    R}_X(f_1\circ\hyps)+B_Y\widehat{\mathfrak R}_X(f_2\circ\hyps)\Bigr)\sqrt
    t+(B_1+B_YB_2)t\right]~.
\end{align*}
Since $t=4\log(1/\delta)$, this proves \cref{eq:affine_uniform_bound} after
enlarging $C$.

The excess-risk bound follows on the same event. By \cref{eq:vc_erm_rule}, for
every $h\in\hyps$,
\begin{align*}
    \popl(\widehat h)
    \le\widehat{\popl}_G(\widehat h)+\eps
    \le\widehat{\popl}_G(h)+\eta+\eps
    \le\popl(h)+\eta+2\eps~,
\end{align*}
and taking the infimum over $h$ completes the proof of the first part of the
theorem.

We now prove 2), the case of Lipschitz $f_1, f_2$. We deal with the two complexities in 1)
using \cref{lem:contractionlemma}. We extend $f_1,f_2$ to Lipschitz functions on all of $\R$ to apply \cref{lem:contractionlemma} as it is stated. Namely, for $j\in\{1,2\}$, let $\bar
f_j(s)=\inf_{z\in\cZ}\{f_j(z)+L_j\abs{s-z}\}$ for $s\in\R$. This infimum is
finite, since $f_j\ge-B_j$ on $\cZ$. The function $\bar f_j$ is $L_j$-Lipschitz
on $\R$, as an infimum of $L_j$-Lipschitz functions, and it agrees with $f_j$ on
$\cZ$, because $f_j$ is $L_j$-Lipschitz there. Moreover, for every $h\in\hyps$,
the Lipschitz property gives $\abs{\bar
f_j(0)}\le\abs{f_j(h(X_1))}+L_j\abs{h(X_1)}\le B_j+L_j\abs{h(X_1)}$. Taking
$\alpha=e_1$ in \cref{def:coefficient_empirical_rademacher} shows that
$\abs{h(X_1)}\le\widehat{\mathfrak R}_X(\hyps)$, and hence $\abs{\bar f_j(0)}\le
B_j+L_j\widehat{\mathfrak R}_X(\hyps)$. Since $f_j\circ h=\bar f_j\circ h$ for
every $h\in\hyps$, \cref{lem:contractionlemma} gives
\begin{align*}
    \widehat{\mathfrak R}_X(f_j\circ\hyps)
    \le3L_j\widehat{\mathfrak R}_X(\hyps)+B_j~.
\end{align*}
Substituting these bounds into the excess-risk bound of 1) and using
$\sqrt{\log(1/\delta)}\le\log(1/\delta)$ concludes the proof.
\end{proof}

\subsection{Binary classification}\label{sec:vc_shuffled_learning}

We now specialize \cref{sec:affine_learning} to agnostic binary classification
with the 0-1 loss and prove part~(i) of \cref{thm:intro_learning}. The VC
dimension enters only through a bound on the coefficient-normalized complexity
of the class (\cref{lem:vc_complexity} below). The proofs are given at the end
of this subsection. Here $\cY=\cZ=\{0,1\}$ and
$\popl(h)=\Pr_{(X,Y)\sim\cD}(h(X)\ne Y)$. For $z,y\in\{0,1\}$, the identity
$\ind\{z\ne y\}=z+y(1-2z)$ directly shows that the 0-1 loss has the form of
\cref{eq:scalar_affine_loss} with $f_1(z)=z$, $f_2(z)=1-2z$, and
$B_1=B_2=B_Y=1$. The empirical risk in \cref{eq:affine_empirical_risk} therefore
becomes
\begin{align}\label{eq:vc_empirical_risk}
    \widehat{\popl}_G(h)
    =\frac1n\sum_{i=1}^n
    \bigl[h(X_i)+(1-2h(X_i))\widetilde Y_i\bigr]~.
\end{align}
Up to terms that do not depend on $h$, this is a weighted classification error,
in which $X_i$ receives the label $\ind\{\widetilde Y_i>1/2\}$ and the weight
$\abs{1-2\widetilde Y_i}$. Pseudo-label ERM therefore needs a single call to a
weighted empirical risk minimization oracle for $\hyps$.
We measure the complexity of a class $\hyps$ of functions $h:\cX\to\{0,1\}$ by
its Vapnik-Chervonenkis (VC) dimension. Recall that a class of binary-valued
functions \emph{shatters} a finite set if its restrictions to that set realize
every binary labeling. Its VC dimension is the largest cardinality of a
shattered set, or infinite if arbitrarily large finite sets can be shattered.
The next lemma bounds the coefficient-normalized complexity of a VC class
independently of the sample size. It is the weighted counterpart of the bound
$C\sqrt{d/n}$ on the Rademacher complexity of a class of VC dimension $d$
\citep[Theorem~8.3.15 and Remark~8.3.16]{vershynin2026high}, and its proof is
the same chaining argument, with the empirical measure replaced by the measure
that weights each sample point by its squared coefficient.

\begin{lemma}[Complexity of VC classes]\label{lem:vc_complexity}
Let $\hyps$ be a nonempty class of $\{0,1\}$-valued functions with VC dimension
$d\ge0$. Then $\widehat{\mathfrak R}_x(\hyps)\le C\sqrt{d+1}$ for every sample
$x=(x_1,\ldots,x_n) \in \cX^n$, and every $n$, where $C>0$ is an absolute constant.
\end{lemma}

Combining \cref{lem:vc_complexity} with \cref{thm:affine_learning} gives the
guarantee for binary classification.

\begin{theorem}[Learning guarantee for binary
classification]\label{thm:vc_shuffled_uniform_convergence}
Let $\cY=\{0,1\}$, let $\popl$ be the 0-1 risk, and let $\hyps$ be a nonempty
class of functions $h:\cX\to\{0,1\}$ with VC dimension $d\ge1$. There is an
absolute constant $C>0$ such that, for every $\delta\in(0,1/e)$, with
probability at least $1-\delta$,
\begin{align}\label{eq:vc_shuffled_uniform_bound}
    \sup_{h\in\hyps}\left|\widehat{\popl}_G(h)-\popl(h)\right|
    \le
    \frac{C}{\sqrt{u\T L^\dagger u}}
    \left(
        \sqrt{d\log\frac{1}{\delta}}
        +\log\frac{1}{\delta}
    \right)~.
\end{align}

On the same event, any output $\widehat h$ satisfying \cref{eq:vc_erm_rule}
obeys
\begin{align}\label{eq:vc_shuffled_excess_risk}
    \popl(\widehat h)-\inf_{h\in\hyps}\popl(h)
    \le
    \frac{C}{\sqrt{u\T L^\dagger u}}
    \left(
        \sqrt{d\log\frac{1}{\delta}}
        +\log\frac{1}{\delta}
    \right)+\eta~.
\end{align}
Both guarantees hold for every fixed hidden matching $M\in\cM(G)$ and every
distribution $\cD$ on $\cX\times\{0,1\}$.
\end{theorem}

For a single perfect matching, the energy is $n$ and \cref{eq:vc_empirical_risk}
is exactly the usual empirical 0-1 loss, so the theorem recovers the supervised
agnostic rate $\sqrt{d/n}$ at fixed confidence. For a $\Delta$-regular graph,
the energy is $n/\Delta$, and the bound grows by a factor of $\sqrt{\Delta}$
compared with known pairings. More generally, \cref{lem:degree_bound} gives
degree-based bounds and allows the factor $(u\T L^\dagger u)^{-1/2}$ to be
replaced by $\sqrt{m}/n$. Thus, at fixed confidence, the condition $md=o(n^2)$
suffices for the uniform error bound to vanish.

We now prove \cref{lem:vc_complexity,thm:vc_shuffled_uniform_convergence}.

\begin{proof}[Proof of \cref{lem:vc_complexity}]
We follow the chaining proof of \citep[Theorem~8.3.15]{vershynin2026high}, with
a weighted measure in place of the empirical one. Fix the sample $x$ and a
vector $\alpha\ne0$ with $\norm{\alpha}_2\le1$, and let
$Z_h=\sum_{i=1}^n\eps_i\alpha_ih(x_i)$ for $h\in\hyps$. Let $\nu$ be the
probability measure on $\{x_1,\ldots,x_n\}$ that assigns mass
$\alpha_i^2/\norm{\alpha}_2^2$ to $x_i$, adding the masses of repeated points.
By Hoeffding's inequality, the increments of the mean-zero process
$(Z_h)_{h\in\hyps}$ satisfy
\begin{align*}
    \norm{Z_h-Z_g}_{\psi_2}
    \le C\Bigl(\sum_{i=1}^n\alpha_i^2\bigl(h(x_i)-g(x_i)\bigr)^2\Bigr)^{1/2}
    =C\norm{\alpha}_2\,\norm{h-g}_{L_2(\nu)}
    \qquad\text{for all }h,g\in\hyps~.
\end{align*}
The $L_2(\nu)$ diameter of $\hyps$ is at most one, and its covering numbers
satisfy $N(\hyps,L_2(\nu),\eps)\le(2/\eps)^{Cd}$ for every
$\eps\in(0,1)$, since this bound holds for every probability measure
\citep[Theorem~8.3.13]{vershynin2026high}. Dudley's integral inequality
\citep[Theorem~8.1.3]{vershynin2026high} therefore gives
\begin{align*}
    \E_\eps\sup_{h\in\hyps}Z_h
    \le C\norm{\alpha}_2\int_0^1\sqrt{d\log(2/\eps)}\,d\eps
    \le C\sqrt d~.
\end{align*}
Fix $h_0\in\hyps$. Since $(Z_h)_{h\in\hyps}$ and $(-Z_h)_{h\in\hyps}$ have the
same distribution,
$\E_\eps\sup_h\abs{Z_h-Z_{h_0}}\le\E_\eps\sup_{h,g}(Z_h-Z_g)=2\E_\eps\sup_hZ_h$,
and $\E_\eps\abs{Z_{h_0}}\le(\E_\eps Z_{h_0}^2)^{1/2}\le\norm{\alpha}_2\le1$.
Hence $\E_\eps\sup_h\abs{Z_h}\le C\sqrt d+1$, and taking the supremum over
$\alpha$ in \cref{def:coefficient_empirical_rademacher} proves the lemma after
increasing the universal constant.
\end{proof}

\begin{proof}[Proof of \cref{thm:vc_shuffled_uniform_convergence}]
We apply \cref{thm:affine_learning} with $f_1(z)=z$, $f_2(z)=1-2z$, and
$B_1=B_2=B_Y=1$. Since $f_1\circ h=h$, the first complexity is
$\widehat{\mathfrak R}_X(\hyps)$. Since $f_2\circ h=1-2h$, the triangle
inequality and $\E_\eps\abs{\sum_i\eps_i\alpha_i}\le\norm{\alpha}_2\le1$ give
$\widehat{\mathfrak R}_X(f_2\circ\hyps)\le1+2\widehat{\mathfrak R}_X(\hyps)$.
\Cref{lem:vc_complexity} bounds $\widehat{\mathfrak R}_X(\hyps)$ by $C\sqrt d$.
Substituting these bounds into \cref{thm:affine_learning}, and absorbing the
constant term using $\sqrt{\log(1/\delta)}\le\log(1/\delta)$,
proves both \cref{eq:vc_shuffled_uniform_bound,eq:vc_shuffled_excess_risk}.
\end{proof}

\subsection{Vector-valued labels and multiclass
classification}\label{sec:multiclass_shuffled_learning}

We extend the learning rule and uniform convergence guarantee of
\cref{sec:affine_learning,sec:vc_shuffled_learning} to general affine losses of
the form~\cref{eq:general_multiclass_affine}, where labels are vector valued.
This is relevant, in particular, for multiclass classification.
We consider the same learning setting as in \cref{sec:affine_learning}.
Let $k\ge2$ be the number of labels. We again fix a matching-covered graph
$G=(U\cup V,E)$ with $n$ vertices on each side and a hidden matching
$M\in\cM(G)$, independently of the data. The true pairs
$\{(X_i,Y_{M(i)})\}_{i=1}^n$ are drawn i.i.d.\ from a distribution $\cD$ on
$\cX\times \{e_1, \ldots, e_k\}$. Our hypothesis space $\hyps$ now consists of a
nonempty class of functions $h:\cX \rightarrow \cZ$ where $\cZ \subset \R^k$. We
now suppose that our losses take the affine form
\begin{align*}
\ell(z,y)=f_1(z)+\langle f_2(z),y\rangle~,\qquad
\text{where}\quad\abs{f_1(z)}\le B_1\quad\text{and}\quad\norm{f_2(z)}_2\le
B_2\quad\text{for all } z\in\cZ~,
\end{align*}
where now $f_1:\cZ \rightarrow \R$ and $f_2:\cZ \rightarrow \R^k$. As before,
the learner receives the graph and the two unlinked samples, and its goal is to
minimize $\popl(h)=\E_{(X,Y)\sim\cD}\left[\ell(h(X), Y) \right]$ over
$h\in\hyps$.

Encoding labels as standard basis vectors lets us apply the graph transformation
of \cref{sec:affine_learning} coordinatewise, giving a vector pseudo-label for
each input. The analysis is the same as in the scalar case, with the trace of a vector
cross-covariance in place of a covariance; what changes is the complexity
measure, which now needs a vector contraction inequality
(\cref{lem:multiclass_contraction}) and, for classification, the Natarajan
dimension. The proofs are given in \cref{app:multiclass_proofs}.

\paragraph{Learning algorithm.}
Every hypothesis uses the same vector pseudo-labels: its estimated loss replaces
the one-hot label in the affine representation by the vector pseudo-label of
each input.

For an optimization tolerance $\eta\ge0$, use the following learning rule:
\begin{enumerate}[label=(\roman*),leftmargin=*,itemsep=0.5ex]
    \item \textbf{Compute the vector pseudo-labels.} Compute $w^\star=B\T
    L^\dagger u/(u\T L^\dagger u)$ and set $A=A(w^\star)$, $\Pi$, and $T_G$ as
    in \cref{eq:graph_pseudo_labels}. Form the label matrix $Q\in\R^{n\times k}$
    with rows $Y_j\T$ and the frequency vector $\widehat q=n^{-1}\sum_j Y_j$,
    then compute
    \begin{align}\label{eq:multiclass_pseudo_labels}
        \widetilde Q=T_GQ
        =\mathbf1_n\widehat q\T+n\Pi A\Pi Q~.
    \end{align}
    Assign to $X_i$ the vector pseudo-label $\widetilde q_i$, whose transpose is
    the $i$-th row of $\widetilde Q$, and reuse these vectors for every
    hypothesis.
    \item \textbf{Evaluate the empirical risk.} For a candidate $h\in\hyps$,
    evaluate the affine loss at the pseudo-labels:
    \begin{align}\label{eq:multiclass_pseudo_risk}
        \widehat{\popl}_G(h)
        =\frac1n\sum_{i=1}^n \big[
            f_1(h(X_i))
            +\langle f_2(h(X_i)),\widetilde q_i\rangle
        \big]~.
    \end{align}
    \item \textbf{Select a hypothesis.} Return a hypothesis $\widehat h\in\hyps$
    satisfying
    \begin{align}\label{eq:multiclass_erm_rule}
        \widehat{\popl}_G(\widehat h)
        \le\inf_{h\in\hyps}\widehat{\popl}_G(h)+\eta~.
    \end{align}
\end{enumerate}
The identities $T_G\mathbf1_n=\mathbf1_n$ and $\mathbf1_n\T T_G=\mathbf1_n\T$
imply $\sum_{r=1}^k\widetilde q_{i,r}=1$ and $n^{-1}\sum_i\widetilde
q_i=\widehat q$. Although each pseudo-label sums to one, its coordinates can be
negative, so it need not be a probability vector; the algorithm retains these
coordinates as computed.

\paragraph{Guarantees for affine losses.}
Similar to \cref{sec:affine_learning}, we have the following guarantees for
the above ERM algorithm.
\begin{theorem}[Multiclass learning with affine
losses]\label{thm:affine_learning_multiclass}
Under the preceding assumptions, there is an absolute constant $C>0$ such that:
\begin{enumerate}
    \item For every $\delta\in(0,1/e)$, with probability at least $1-\delta$,
\begin{align}\label{eq:affine_uniform_bound_multiclass}
    \sup_{h\in\hyps}\abs{\widehat{\popl}_G(h)-\popl(h)}
    \le\frac{C}{\sqrt{u\T L^\dagger u}}
    \left[\Bigl(
    \multiclassrademachernormalized_X(f_1\circ\hyps)+%
    \multiclassrademachernormalized_X(f_2\circ\hyps)\Bigr)\sqrt{\log\frac{1}{%
    \delta}}
    +(B_1+B_2)\log\frac{1}{\delta}\right].
\end{align}
On the same event, any output $\widehat h$ satisfying
\cref{eq:multiclass_erm_rule} obeys $\popl(\widehat
h)-\inf_{h\in\hyps}\popl(h)\le2\eps+\eta$, where $\eps$ is the
right-hand side of \cref{eq:affine_uniform_bound_multiclass}. Both guarantees
hold for every fixed hidden matching $M\in\cM(G)$ and every distribution $\cD$
on $\cX\times\cY$.

\item Suppose in addition that $f_1$ and $f_2$ are $L_1$- and $L_2$-Lipschitz on
$\cZ$. Then, for every $\delta\in(0,1/e)$, with probability at least $1-\delta$,
every output $\widehat h$ satisfying \cref{eq:multiclass_erm_rule} obeys
\begin{align*}
    \popl(\widehat h)-\inf_{h\in\hyps}\popl(h)
    &\le\frac{C}{\sqrt{u\T L^\dagger u}}
    \biggl[(L_1+L_2)\,\multiclassrademacherstandard_X(\hyps)\sqrt{\log\frac{1}{%
    \delta}}
    +(B_1+B_2)\log\frac{1}{\delta}\biggr]+\eta~.
\end{align*}
Furthermore, $\sup_{h\in\hyps}\abs{\widehat{\popl}_G(h)-\popl(h)}$ is upper
bounded by the right-hand side of the above display, without the additive
$+\eta$.
\end{enumerate}
\end{theorem}

The conclusion of 2) of \cref{thm:affine_learning_multiclass} applies to several
examples, including the multiclass 0-1 loss, multi-class square loss or Brier
loss, and the Poisson log-loss with capped predictions. For the 0-1 loss, we can
take $f_1(z)=1$, $f_2(z)=-z$, and therefore we can take $L_1=0$,
$B_1=B_2=L_2=1$. For the Brier loss, we have $\ell(z, y) = \norm{z - y}_2^2 =
\norm{z}_2^2+1-2 \langle y, z \rangle$, and therefore $f_1(z)=1+\norm{z}_2^2$,
$f_2(z)=-2z$. If $z$ is a vector in the $k$-dimensional probability simplex $\Delta_k$, it
directly follows that we can take $B_1=B_2=L_1=L_2=2$. For the coordinatewise
Poisson log-loss with capped predictions $\ell(z,y) = \sum_{r=1}^k (z_r-y_r\log
z_r)$ with $z_r\in[p,P]$, then $f_1(z)=\sum_{r=1}^k z_r$ and $f_2(z)=(-\log
z_1,\ldots,-\log z_k)\T$, so $B_1=kP$, $L_1=\sqrt k$, and $B_2=\sqrt
k\max\{\log(1/p),\log P\}$ grow with $k$, while $L_2=1/p$ does not.

In order to ensure that the predictions form a valid probability distributions over the $k$ classes as discussed in \cref{sec:problem_setting}, several hypothesis classes $\hyps$ take the form $\hyps = \phi \circ \cG$, where $\cG:\cX \rightarrow \R^k$ is another function class and $\phi$ is the Euclidean projection of vectors in $\R^k$ onto the probability simplex $\Delta_k$. A few examples of such $\hyps$ are provided in our discussion of $\multiclassrademacherstandard_X$ in  \cref{app:rademacher_multiclass}. For $\hyps$ in this form, we obtain a similar conclusion as 2) of \cref{thm:affine_learning_multiclass}: under the assumptions and notation therein, we have with probability at least $1-\delta$,
\begin{align}\label{eq:multiclass_G_result}
\popl(\widehat h)-\inf_{h\in\hyps}\popl(h)
    &\le\frac{C}{\sqrt{u\T L^\dagger u}}
    \biggl[(L_1+L_2)\,\multiclassrademacherstandard_X(\cG)\sqrt{\log\frac{1}{%
    \delta}}
    +(B_1+B_2)\log\frac{1}{\delta}\biggr]+\eta~.
\end{align}
This follows in the same way as 2) of \cref{thm:affine_learning_multiclass}, by 1) of the same theorem and the contraction result in \cref{lem:multiclass_contraction}, this time combined with the fact that, for $i \in \{1,2\}$, the composition $f_i \circ \phi$ is $L_i$-Lipschitz. \\

We now specialize the above learning guarantees to learning with the multiclass
0-1 loss. We measure the complexity of a multiclass hypothesis class by its
Natarajan dimension. A finite set $\{x_1,\ldots,x_r\}$ is
\emph{Natarajan-shattered} if there are labels $a_i\ne b_i$ at each $x_i$ such
that every one of the $2^r$ choices between these labels is realized by a
hypothesis in $\hyps$ \citep{natarajan1989learning}. The \emph{Natarajan dimension} is the largest size of
such a set, or infinity if arbitrarily large finite sets are shattered in this
sense. It equals the VC dimension for two labels.

The dimension controls the number of prediction patterns on a sample. For $h \in
\hyps$, define the function $\bar h:\cX \rightarrow [k]$ by letting, for all $x
\in \cX$, $\bar h(x)=i$ where $h(x) = e_i$ for some $i \in [k]$. Now define the
growth function by
\begin{align}\label{eq:multiclass_growth}
    S_{\hyps}(n)
    =\sup_{x_1,\ldots,x_n\in\cX}
    \left|\{(\bar h(x_1),\ldots, \bar h(x_n)):h\in\hyps\}\right|~.
\end{align}
In particular, $S_{\hyps}(n)\le k^n$, and $S_{\hyps}(n)\le|\hyps|$ for a finite
class. For a class of finite Natarajan dimension $d\ge1$, the multiclass
counting bound \citep[Lemma~11]{daniely2011multiclass} gives
\begin{align}\label{eq:multiclass_natarajan_growth}
    S_{\hyps}(n)\le n^d k^{2d}~,
    \qquad \log\bigl(2S_{\hyps}(n)\bigr)\le C d\log(nk)~.
\end{align}

The next theorem gives uniform accuracy of the estimated multiclass risk and the
resulting learning guarantee in terms of the Natarajan dimension. The number of
labels enters only through the logarithmic factor $\log(nk)$.

\begin{theorem}[Learning guarantee for multiclass
classification]\label{thm:multiclass_shuffled_learning}
Under the preceding assumptions, suppose $\hyps$ has finite Natarajan dimension
$d\ge1$. There is an absolute constant $C>0$ such that, for every
$\delta\in(0,1/e)$, with probability at least $1-\delta$,
\begin{align}\label{eq:multiclass_uniform_risk}
    \sup_{h\in\hyps}|\widehat{\popl}_G(h)-\popl(h)|
    \le\frac{C}{\sqrt{u\T L^\dagger u}}
    \left(\sqrt{d\log(nk)\log\frac 1\delta}+\log\frac 1\delta\right)~.
\end{align}

On the same event, any output satisfying \cref{eq:multiclass_erm_rule} obeys
\begin{align*}
    \popl(\widehat h)-\inf_{h\in\hyps}\popl(h)
    \le\frac{C}{\sqrt{u\T L^\dagger u}}
    \left(\sqrt{d\log(nk)\log\frac 1\delta}+\log\frac 1\delta\right)+\eta~.
\end{align*}
\end{theorem}
The graph dependence is unchanged from binary classification. In particular,
\cref{lem:degree_bound} allows $(u\T L^\dagger u)^{-1/2}$ to be replaced by
$\sqrt{m}/n$, where $m=|E|$. At fixed confidence $\delta$, the condition $m
d\log(nk)=o(n^2)$ therefore suffices for the uniform error bound to vanish. For
$k=2$, the Natarajan dimension equals the VC dimension and the vector
pseudo-labels reduce to the binary ones, so
\cref{thm:multiclass_shuffled_learning} recovers
\cref{thm:vc_shuffled_uniform_convergence} up to the factor $\sqrt{\log(2n)}$,
which the chaining bound of \cref{lem:vc_complexity} removes in the binary case.

\Cref{thm:multiclass_shuffled_learning} follows directly from 2) of
\cref{thm:affine_learning_multiclass} combined with the following lemma, proved
in \cref{app:multiclass_proofs}.
\begin{lemma}\label{lem:mauermulticlassrademacher_natarajanbd}
With the above notation, we have
\begin{align*}
\multiclassrademacherstandard_X(\hyps) \le \sqrt{2 \log S_\hyps(n)} \le C\sqrt{d
\log(nk)}~.
\end{align*}
\end{lemma}

\section{Lower Bounds}\label{sec:lower_bounds}

This section presents the lower bounds stated in \cref{sec:intro_results}; the
proofs not given here are in \cref{app:proofs_lower}. \Cref{app:lower_bounds}
shows that the covariance estimation guarantee of \cref{thm:meannonzero_result}
is nearly tight for graphs chosen independently of the data, and
\cref{app:learning_lower_bound} transfers the construction to learning, proves
\cref{thm:intro_lower}, and derives two consequences that apply to more general graphs.
\Cref{app:adaptive_graphs} states \cref{thm:adaptive_graphs}, which shows that
the independence of the graph from the data cannot be dropped.

\subsection{Covariance estimation with data-independent
graphs}\label{app:lower_bounds}\label{subsec:lower_bounds}

We now examine the limits of covariance estimation for graphs chosen
independently of the data. We exhibit a broad family of matching-covered graphs
on which the upper bounds in \cref{thm:meannonzero_result} are tight up to an
$O(\sqrt{\log n})$ factor. For every sequence $d_1,\ldots,d_n\in\{2,\ldots,n\}$,
this family contains a graph having these degrees on one side.

\begin{theorem}[Nearly tight lower bound]
\label{thm:degree_sequence_exchange_cycle_lower}
Let $d_1,\ldots,d_n\in\{2,\ldots,n\}$. Then there exists a matching-covered
bipartite graph
$
    G=(U\cup V,E)
$
with
$
    U=\{u_1,\ldots,u_n\}
$
and
$
    V=\{v_1,\ldots,v_n\}
$
with $\deg_G(u_i)=d_i$ for every $i$, such that, if $L_G$ is the
unnormalized graph Laplacian of $G$ and $u$ is the standard bipartite demand
vector,
then
\begin{align*}
    \sum_{i=1}^n \frac1{d_i}
    \le
    u\T L_G^\dagger u
    \le
    6\log_2 n\sum_{i=1}^n \frac1{d_i}~.
\end{align*}
For this graph, the following holds. Consider the
centered Gaussian model $P_{\theta,M}$ in which, for a fixed hidden perfect
matching $M\in\cM(G)$ and $|\theta|<1$, the pairs
$\{(X_i,Y_{M(i)})\}_{i=1}^n$ are independent bivariate Gaussian random vectors
with
covariance matrix
$
    \begin{psmallmatrix}
    1 & \theta \\
    \theta & 1
\end{psmallmatrix}.
$
Then for every estimator $\widehat\theta$, there exists $\theta_\star\in(-1,1)$ and
$M_\star\in\cM(G)$ such that
\begin{align*}
    P_{\theta_\star,M_\star}\!\left(
    \abs{\widehat\theta-\theta_\star}
    \ge \frac{1}{20\sqrt{(\log_2 n)\sum_{i=1}^n 1/d_i}}
    \ge \frac{1}{20\sqrt{(\log_2 n)\,u\T L_G^\dagger u}}
    \right)\ge\frac14.
\end{align*}
\end{theorem}

The two lower bounds in \cref{thm:degree_sequence_exchange_cycle_lower} are
within an $O(\sqrt{\log n})$ factor of the corresponding degree-based and
Laplacian-energy upper bounds in \cref{thm:meannonzero_result}, for fixed
sub-Gaussian norm and failure probability. Thus both graph quantities capture
the estimation difficulty throughout this family up to this log factor.
We also obtain a slightly stronger lower bound for the case of disjoint complete blocks: for the
disjoint union of $n/b$ copies of $K_{b,b}$, with $b$ dividing $n$, the lower
bound is $\Omega(\sqrt{b/n})$, removing the extra $\sqrt{\log n}$ factor, hence
matching the upper bound up to constants. See \cref{thm:block_regular_lower}
below.

We first establish the lower bound of $\sqrt{b/n}$ for disjoint complete blocks of size $b$, which removes
the logarithmic loss in the regular case. The
proof is provided in \cref{sec:proofs_lower_data_independent}. We then use this construction to prove
\cref{thm:degree_sequence_exchange_cycle_lower} for prescribed degree sequences.

\begin{proposition}[Lower bound for disjoint complete blocks]
\label{thm:block_regular_lower}
Assume that $b$ divides $n$, and let $G$ be the disjoint union of $n/b$ copies
of the complete bipartite graph $K_{b,b}$, as defined in
\cref{sec:problem_setting}. Consider the centered Gaussian model $P_{\theta,M}$
in which, for a fixed hidden perfect matching $M$ and $|\theta|<1$, the pairs
$\{(X_i,Y_{M(i)})\}_{i=1}^n$ are independent bivariate Gaussian random vectors
with covariance matrix
$
    \begin{psmallmatrix}
    1 & \theta \\
    \theta & 1
    \end{psmallmatrix}.
$
Then, for every estimator $\widehat\theta$, there exist
$\theta_\star$ and $M_\star\in\cM(G)$
such that
\[
    P_{\theta_\star,M_\star}
    \left(
    \abs{\widehat\theta-\theta_\star}
    \ge
    \frac18\sqrt{\frac{b}{n}}
    \right)
    \ge
    \frac14.
\]
\end{proposition}

Since these graphs are $b$-regular, \cref{thm:meannonzero_result} gives an upper
bound of the same order for fixed sub-Gaussian norm and failure probability.
Thus the rate $\sqrt{b/n}$ is optimal up to absolute constants for general $b$-regular graphs.

The proof of \cref{thm:block_regular_lower}, and later the proof of \cref{thm:intro_lower} and \cref{prop:bags_learning_lower} 
in \cref{app:learning_lower_bound}, will rest on the following cycle-index identity and bound for the symmetric group of permutations. 
Similar results can be extracted from Lemma 5 of \cite{bai2005broken} and, in a more general setting, from Theorem 1 and Corollary 1 of \cite{jiao2025broken}. For completeness, we provide a self-contained proof in \cref{sec:proofs_lower_data_independent}. 
\begin{lemma}[Cycle-index identity and bound for the symmetric group]
\label{lem:block_cycle_index}
Let $S_b$ be the symmetric group of all permutations of $[b]$, let $P_\sigma$
denote the permutation matrix of $\sigma\in S_b$, and let $\sigma$ and $\tau$ be arbitrary permutations in $S_b$. Then for every $0\le t<1$,
\begin{align}\label{eq:block_cycle_index_identity}
\det(I-tP_\sigma P_{\tau}\T)
= \prod_{c'} (1-t^{|c'|})~,
\end{align}
where $c'$ ranges over the cycles of $\sigma \tau^{-1}$ and $|c'|$ denotes the length of $c'$.

Furthermore, if $\sigma, \tau$ are independent and uniformly random elements of $S_b$, then for every $0\le t<1$,
\begin{align}
    \E_{\sigma,\tau\sim S_b}
    \det(I-tP_\sigma P_\tau\T)^{-1}
    =
    \prod_{k=1}^b (1-t^k)^{-1}.
    \label{eq:block_cycle_index_exact}
\end{align}
Consequently, for every $0\le t\le 1/2$,
\begin{align}
    \E_{\sigma,\tau\sim S_b}
    \det(I-tP_\sigma P_\tau\T)^{-1}
    \le
    \exp(4t)~,
    \label{eq:block_cycle_index_bound}
\end{align}
independent of $b$.
\end{lemma}

The proof of \cref{thm:degree_sequence_exchange_cycle_lower}, given in
\cref{sec:proofs_lower_data_independent}, then builds the graph from complete
bipartite base blocks, whose sizes follow the dyadic scales of the prescribed
degrees, and adds filler edges between the blocks to reach these degrees. The
hidden matching $M$ is drawn uniformly at random within each base block, so the bounds from the proof of \cref{thm:block_regular_lower} apply block by block.

\subsection{A lower bound for learning}\label{app:learning_lower_bound}

We now prove \cref{thm:intro_lower} and its counterpart for bags,
\cref{prop:bags_learning_lower}. The graphs are precisely those of
\cref{thm:degree_sequence_exchange_cycle_lower,thm:block_regular_lower}, respectively, with
binary observations in place of Gaussian ones. 

\learninglowerbound*

The same argument gives a sharper bound for bags, without the logarithmic
factor.

\begin{proposition}[Lower bound for bags]\label{prop:bags_learning_lower}
In the setting of \cref{thm:intro_lower}, let $b$ divide $n$, and let $G$ be the
disjoint union of $n/b$ copies of $K_{b,b}$. For every learning algorithm, there
exists a distribution $\cD$ over $\cX\times\cY$ and a hidden matching
$M\in\cM(G)$ such that, with probability at least $1/3$, the output $\widehat h:\cX\to\cY$ of the algorithm satisfies
\begin{align*}
    \popl(\widehat h)-\min_{h\in\hyps}\popl(h)\ge\frac{1}{16}\sqrt{\frac{b}{n}}=\frac{1}{16%
    \sqrt{\neff(G)}}~.
\end{align*}
\end{proposition}

We now present the proofs of \cref{thm:intro_lower} and \cref{prop:bags_learning_lower} together in a unified manner. The proof has three steps. We
first compute the second moment of the likelihood ratio for a single block under
binary observations and compare it with the Gaussian case, which lets us reuse
\cref{lem:block_cycle_index}. We then bound the total variation distance between the law of the observations under each of the two signs of the correlation. Finally, we
reduce learning the class $\hyps$ to deciding this sign.
\paragraph{The binary model.}
For $\theta\in(-1,1)$, let $\cD_\theta$ be the distribution on $\{0,1\}^2$ given
by $\cD_\theta(x,y)=\frac14\bigl(1+\theta\,s(x)s(y)\bigr)$, where
$s(z)=2z-1\in\{-1,1\}$. Both marginals of $\cD_\theta$ are uniform, and we have 
$\Pr(X=Y)=(1+\theta)/2$. For a hidden matching $M\in\cM(G)$, let $P_{\theta,M}$
be the law of the observations $(X_1,\ldots,X_n,Y_1,\ldots,Y_n)$ when the pairs
$\{(X_i,Y_{M(i)})\}_{i=1}^n$ are independent with law $\cD_\theta$; the graph is
fixed and carries no randomness. Under $P_0=P_{0,M}$, all $2n$ observations are
independent and uniform, so $P_0$ does not depend on $M$. Writing
$\eps_i=s(X_i)$ and $\eta_j=s(Y_j)$, and using that $P_0$ assigns probability
$1/4$ to each value of a pair, the likelihood ratio is
\begin{align}\label{eq:binary_likelihood_ratio}
    \frac{dP_{\theta,M}}{dP_0}=\prod_{i=1}^n\bigl(1+\theta\,\eps_i\eta_{M(i)}%
    \bigr)~.
\end{align}

\paragraph{Risks.}
Under $\cD_\theta$, the two hypotheses in $\hyps$ have risks
$\popl(h_+)=\Pr(X\ne Y)=(1-\theta)/2$ and $\popl(h_-)=\Pr(X=Y)=(1+\theta)/2$,
and the two constant predictors have risk $1/2$. These four functions are all
the predictors from $\{0,1\}$ to $\{0,1\}$. Hence, for $\theta_0>0$, every
predictor $g$ whose excess risk $\popl(g)-\min_{h\in\hyps}\popl(h)$ is smaller
than $\theta_0/2$ under $\cD_{\theta_0}$ must equal $h_+$, and every such predictor
under $\cD_{-\theta_0}$ must equal $h_-$.

\paragraph{One block.}
The next lemma is the binary counterpart of the Gaussian identity
\cref{eq:block_fixed_pair_second_moment}. It shows that binary observations are
dominated, block by block, by the Gaussian ones.

\begin{lemma}[Second moment for binary
observations]\label{lem:binary_block_second_moment}
Let $\sigma,\tau$ be permutations of $[b]$, and let $\eps,\eta$ be independent
uniformly random vectors in $\{-1,1\}^b$. Then for every $\theta\in(-1,1)$,
\begin{align}\label{eq:binary_block_second_moment}
\E_{\eps,\eta}\left[\prod_{i=1}^b\bigl(1+\theta\eps_i\eta_{\sigma(i)}\bigr)\bigl(1+%
    \theta\eps_i\eta_{\tau(i)}\bigr)\right]
    =\prod_{c}\bigl(1+\theta^{2|c|}\bigr)
    \le\det\bigl(I-\theta^2P_\sigma P_\tau\T\bigr)^{-1}~,
\end{align}
where $c$ ranges over the cycles of the permutation $\tau\sigma^{-1}$ including fixed
points, $|c|$ denotes the length of $c$, $\det$ denotes the
determinant, and $P_\sigma$ is the permutation matrix of $\sigma$.
\end{lemma}

\begin{proof}
We average first over $\eps$ and then over $\eta$, and finally compare the
result with the determinant. The coordinates of $\eps$ are independent and
centered and $\eps_i^2=1$. Averaging the $i$th factor over $\eps_i$ therefore
gives $1+\theta^2\eta_{\sigma(i)}\eta_{\tau(i)}$. Substituting $j=\sigma(i)$ and
writing $\omega=\tau\sigma^{-1}$, the expectation becomes
\begin{align*}
    \E_\eta \prod_{j=1}^b\bigl(1+\theta^2\eta_j\eta_{\omega(j)}\bigr)~.
\end{align*}
The factors in the above product can be grouped according to the cycles of $\omega$, and different cycles
involve disjoint sets of coordinates of $\eta$, so the expectation factorizes
over the cycles. A fixed point $j$ of $\omega$ contributes
$\E(1+\theta^2\eta_j^2)=1+\theta^2$. For a cycle $(j_1,\ldots,j_k)$ of length
$k\ge2$, with $j_{k+1}=j_1$, expanding
$\prod_{l=1}^k(1+\theta^2\eta_{j_l}\eta_{j_{l+1}})$ gives a sum over subsets
$S\subseteq[k]$ of the terms $\theta^{2|S|}\prod_{l\in
S}\eta_{j_l}\eta_{j_{l+1}}$. Such a term has nonzero expectation only if every
coordinate $\eta_{j_l}$ appears in it an even number of times. On a cycle, this
happens only for $S=\emptyset$ and $S=[k]$, and these two terms contribute
$1+\theta^{2k}$. This proves the equality in~\cref{eq:binary_block_second_moment}.

For the inequality, $1+t\le(1-t)^{-1}$ for $t\in[0,1)$, so the product is at
most $\prod_c(1-\theta^{2|c|})^{-1}$. \cref{lem:block_cycle_index}
shows that $\det(I-tP_\sigma P_\tau\T)=\prod_{c'}(1-t^{|c'|})$, where $c'$
ranges over the cycles of $\sigma\tau^{-1}$. This permutation is the inverse of
$\tau\sigma^{-1}$ and hence has the same cycle lengths. Taking $t=\theta^2$
proves the inequality.
\end{proof}

\paragraph{Mixtures over perfect matchings.}
We compare the laws of the observation with $P_0$ through the chi-square divergence and the
total variation distance. For two probability measures $Q\ll P$, these are defined by
\begin{align}
    \chi^2(Q,P)
    =
    \E_P\left[
    \Big(\frac{dQ}{dP}-1\Big)^2
    \right]
    =
    \E_P\left[
    \Big(\frac{dQ}{dP}\Big)^2
    \right]-1~,
    \label{eq:block_chi_square_definition}
\end{align}
and
\begin{align}
    \TV(Q,P)
    =
    \frac12\E_P\left[
    \Big|\frac{dQ}{dP}-1\Big|
    \right]
    \le
    \frac12\sqrt{\chi^2(Q,P)}~,
    \label{eq:block_tv_chi_square}
\end{align}
where the inequality follows by Cauchy-Schwarz. Let $\pi$ be the prior
over hidden matchings used in the proofs of
\cref{thm:block_regular_lower,thm:degree_sequence_exchange_cycle_lower}:
independently in each block (for the graph of
\cref{thm:degree_sequence_exchange_cycle_lower}, in each base block), it draws a
uniformly random perfect matching of that block. This prior is supported on
$\cM(G)$. Let $R$ be the number of blocks, and let $\overline
P_\theta=\E_{M\sim\pi}P_{\theta,M}$. 

The observations in different blocks are
independent under $P_0$ and under every $P_{\theta,M}$ with $M$ in the support
of $\pi$, and $\pi$ is a product measure over the blocks. Hence the likelihood
ratio $d\overline P_\theta/dP_0$ factors over the blocks, with each factor given by the uniform average of the likelihood ratios in \cref{eq:binary_likelihood_ratio} over the perfect matchings of that block.
Consequently, by \cref{lem:binary_block_second_moment} and
\cref{lem:block_cycle_index}, for $\theta^2\le1/2$,
\begin{align*}
    1+\chi^2(\overline P_\theta,P_0)
    &=\prod_{r=1}^R\E_{\sigma_r,\tau_r}\E_0\left[\prod_{i}\bigl(1+\theta\eps_i%
    \eta_{\sigma_r(i)}\bigr)\bigl(1+\theta\eps_i\eta_{\tau_r(i)}\bigr)\right]\\
    &\le\prod_{r=1}^R\E_{\sigma_r,\tau_r}\det\bigl(I-\theta^2P_{\sigma_r}P_{%
    \tau_r}\T\bigr)^{-1}
    \le e^{4R\theta^2}~.
\end{align*}
Here, for each block $r$, the permutations $\sigma_r,\tau_r$ are independent
uniformly random perfect matchings of the block and the inner product ranges
over its input vertices. The bound depends on $\theta$ only through $\theta^2$,
so it also holds for $\overline P_{-\theta}$.

\paragraph{Choice of the correlation.}
We now choose 
\begin{align*}
R^\star = \begin{cases} n/b &: \quad \text{for \cref{prop:bags_learning_lower}}~, \\ (\lceil\log_2n\rceil+4)\sum_{i=1}^n1/d_i &: \quad \text{for \cref{thm:degree_sequence_exchange_cycle_lower}}~.
\end{cases}
\end{align*}
Thus the number of blocks $R \le R^\star$, where this follows by
\cref{eq:degree_sequence_block_count} for the graph of \cref{thm:degree_sequence_exchange_cycle_lower}. In both cases $R^\star\ge1$. Let
\begin{align*}
\theta_0=1/(8\sqrt{R^\star})~.
\end{align*}
Then $\theta_0\le1/8$ and $4R\theta_0^2\le1/16$,
so from the previous paragraph, we obtain 
\begin{align*}
\chi^2(\overline P_{\pm\theta_0},P_0)\le e^{1/16}-1\le0.07
\quad \implies \quad \TV(\overline
P_{\pm\theta_0},P_0)\le\frac12\sqrt{0.07}\le0.14~,
\end{align*}
where we used \cref{eq:block_tv_chi_square}. 
The triangle inequality thus 
gives $\TV(\overline P_{\theta_0},\overline P_{-\theta_0})\le0.28$.

\paragraph{From learning to testing.}
Fix a learning algorithm, possibly randomized, and let $\widehat h$ be its
output. We treat the internal randomness of the algorithm as part of the
observation; this leaves the total variation distances above unchanged, since
the internal randomness is independent of the data and has the same law under
all hypotheses. Consider the test that declares the sign $+$ if $\widehat
h=h_+$, and the sign $-$ otherwise. 

By the discussion of the risks earlier, under
$P_{\theta_0,M}$ the event that the excess risk of $\widehat h$ is smaller than
$\theta_0/2$ implies that this test declares $+$, and under $P_{-\theta_0,M}$ the
same event implies that the test declares $-$. For every test, the sum of its error
probabilities under $\overline P_{\theta_0}$ and under $\overline P_{-\theta_0}$
is at least $1-\TV(\overline P_{\theta_0},\overline P_{-\theta_0})\ge0.72$, by
Le Cam's two point method (see e.g., \cite{tsybakov2009introduction}). 

Hence one of the two error probabilities, say the one under
$\overline P_{s\theta_0}$ with $s\in\{-1,1\}$, is at least $0.36$. Since
$\overline P_{s\theta_0}$ is the average of $P_{s\theta_0,M}$ over $M\sim\pi$,
some $M$ in the support of $\pi$ satisfies the same bound under
$P_{s\theta_0,M}$. Under $\cD=\cD_{s\theta_0}$ and this hidden matching $M$, it follows that the
excess risk of $\widehat h$ is therefore at least $\theta_0/2$ with probability
at least $0.36\ge1/3$.

\paragraph{Conclusion.}
It remains to express the lower bound on the excess risk established above, $\theta_0/2$, through $\neff(G)$. A disjoint union of
copies of $K_{b,b}$ is $b$-regular, so $Lu=2bu$ and $\neff(G)=n/b$; hence
$\theta_0/2=\frac1{16}\sqrt{b/n}=1/(16\sqrt{\neff(G)})$, which proves
\cref{prop:bags_learning_lower}. For \cref{thm:intro_lower},
\cref{thm:degree_sequence_exchange_cycle_lower} provides the degrees and the
bounds on $\neff(G)$, and in particular $\sum_i1/d_i\le\neff(G)$. Since
$\lceil\log_2n\rceil+4\le6\log_2n$ for $n\ge2$, we obtain
$\theta_0/2\ge1/(16\sqrt{6\log_2n\,\neff(G)})\ge1/(40\sqrt{\neff(G)\log_2n})$.
This completes the proof of \cref{thm:intro_lower}.

\paragraph{Consequences for every graph.}
Although the hard instances are specific graphs, \cref{thm:intro_lower} also
yields two comparisons that apply to every candidate graph. First, a learning algorithm that observes labeled pairs can simulate the observations for any
matching-covered graph $G$ by placing the labels along a fixed perfect matching
of $G$. \Cref{prop:bags_learning_lower} with $b=1$ concerns labeled pairs, so
its lower bound $1/(16\sqrt n)$ holds for every $G$, and
\cref{thm:intro_learning} is therefore optimal up to constant factors, at fixed
confidence, whenever $\neff(G)$ is of order $n$. 

Second, consider a guarantee on
the excess risk, valid with probability greater than $2/3$, that holds for all
matching-covered graphs whose input vertices have prescribed degrees
$d_1,\ldots,d_n\in\{2,\ldots,n\}$. Applied to the graph of
\cref{thm:intro_lower}, such a guarantee must be at least $1/(40\sqrt{\neff(G)\log_2n})$,
which is at least $1/(40\sqrt6\,\log_2n\,(\sum_i1/d_i)^{1/2})$ by the upper
bound on $\neff(G)$ in \cref{thm:intro_lower}. Every graph with these degrees
has $\neff(G)\ge\sum_i1/d_i$ by \cref{lem:degree_bound}, so such a guarantee
improves on \cref{thm:intro_learning} by at most logarithmic factors, on every
graph with these degrees. For the graphs $G_k$ in the proof of
\cref{lem:ratio_bound}, the inverse-degree sums are at most $5/2$ while
$\neff(G_k)\ge n/6$. There, every such guarantee is of order at least $1/\log
n$, whereas \cref{thm:intro_learning} gives a bound of order $n^{-1/2}$, which
is optimal up to constant factors by the first comparison.

\subsection{Data-dependent
graphs}\label{app:adaptive_graphs}\label{subsec:covariance_data_dependent}

We finally examine why the graph must be chosen independently of the samples. In
the data-dependent model of the end of \cref{sec:problem_setting}, the adversary observes
the paired sample before choosing $G$, and an independent random permutation
then hides the correspondence on the $Y$ side. The next theorem shows that such
a choice can prevent consistent covariance estimation, and the learning of a
class of VC dimension one, even for graphs that are not dense, with $\sqrt{m}/n=O(n^{-1/4})$ and an inverse degree-sum bound
of order $n^{-1/2}$. The theorem is itself a slightly stronger statement than
\cref{thm:intro_adaptive}. The proof can be found in
\cref{sec:proofs_lower_data_dependent}.

\begin{theorem}[Lower bound for data-dependent graphs]
\label{thm:adaptive_graphs}
There is an absolute constant $\theta_0>0$ such that the following holds for
every $n \ge C_0$, where $C_0>0$ is a sufficiently large universal constant.
For any (possibly randomized) algorithm producing an estimator
$\widehat{\theta}$ given the $\{X_i\}_{i=1}^n$, $\{Y_i\}_{i=1}^n$, and the bipartite graph $G=(U \cup V, E)$, there exist a pair of
distributions $\cD_1, \cD_2$ over $(X,Y)$ with $\E[X]=\E[Y]=0$ and $\theta =\E[XY]$ with
either $\theta = +\theta_0$ or $\theta =-\theta_0$, and an adaptive
graph-selection rule in the data-dependent graph model, such that the following holds. First, 
\begin{align}\label{eq:datadependent_graphconditions}
\frac{\sqrt{|E|}}{n} \le \frac{7}{n^{1/4}}~,\qquad \min \Bigg\{ \bigg( \sum_{i \in
U} \frac{1}{\deg(i)} \bigg)^{-1/2}, \bigg( \sum_{j \in V} \frac{1}{\deg(j)}
\bigg)^{-1/2} \Bigg\} \le \frac{3}{\sqrt{n}}~,
\end{align}
while under some $\cD \in \{\cD_1, \cD_2\}$, with probability at least $1/5$ over the data, the independent random
permutation on the $Y$ side, and any randomness of the estimator, we have 
\begin{align}\label{eq:datadependent_testing}
\big| \widehat{\theta}-\theta \big| \ge \frac{\theta_0}{2}~.    
\end{align}
Moreover, let $h_+(x)=1$ for $x\ge0$, $h_+(-1)=-1$, $h_-=-h_+$, and
$\hyps=\{h_+,h_-\}$, and let $\popl$ be the 0-1 risk for labels in $\{-1,1\}$.
For the same pair of distributions $\cD_1, \cD_2$ and graph rule, and for every (possibly
randomized) learning algorithm given the same observations, under some $\cD \in \{\cD_1, \cD_2\}$, with probability at least $1/5$, the output $\widehat
h$ of the learning algorithm satisfies
\begin{align}\label{eq:datadependent_learning}
\popl(\widehat h)-\min_{h\in\hyps}\popl(h)\ge\theta_0/2~. 
\end{align}
\end{theorem}

The graph conditions in \cref{thm:adaptive_graphs} imply $\neff(G)\ge n/9$ by
\cref{lem:degree_bound}. For a data-independent graph, these conditions would therefore give
an $O(n^{-1/2})$ error bound by \cref{thm:meannonzero_result}, with fixed
sub-Gaussian norm and failure probability, and an excess-risk bound of order
$\sqrt{1/n}$ by \cref{thm:intro_learning}. The constant lower bounds
therefore show that our guarantees do not apply when the graph is selected in a
data-dependent way, even with favorable degrees and edge counts.

\section{Stochastic Gradient Descent with Hidden
Correspondences}\label{sec:shuffled_sgd}

The learning results of \cref{sec:learning} reduce population loss minimization
to minimizing a uniformly accurate estimate of the loss. We now use the same
pseudo-label construction with stochastic gradient descent (SGD) for convex
objectives with the affine label dependence from \cref{sec:problem_setting}.
Although the transformed examples are dependent, independent index sampling
gives stochastic gradients that are unbiased for the estimated objective
conditional on the sample. Uniform loss estimation then transfers its
optimization guarantee to population loss. We first specify the optimization
problem, then present the pseudo-label algorithm and its guarantee, and
illustrate its application to generalized linear models. Proofs are deferred to
\cref{app:proofs_sgd}.

\subsection{Stochastic convex optimization with hidden
correspondences}\label{subsec:shuffled_sgd_setting}

Fix a matching-covered graph $G=(U\cup V,E)$ with $n$ vertices on each side and
a hidden matching $M\in\cM(G)$, independently of the data. The pairs
$\{(X_i,Y_{M(i)})\}_{i=1}^n$ are i.i.d.\ from $\cD$, with scalar labels
satisfying $|Y|\le1$ almost surely. Let $ \Theta\subset\R^d$ be a nonempty
compact convex parameter set of diameter at most $D>0$. We consider losses
\begin{align}\label{eq:sgd_affine_loss}
    \ell_\theta(x,y)=a_\theta(x)+y\,b_\theta(x)~,
    \qquad F(\theta)=\E[\ell_\theta(X,Y)]~, \qquad \theta \in \Theta~.
\end{align}

The normalization $|Y|\le1$ is without loss of generality for bounded labels: if
$|Y|\le B_Y$ for some $B_Y>0$, replacing $Y$ by $Y/B_Y$ and $b_\theta(\cdot)$ by
$B_Yb_\theta(\cdot)$ preserves the loss, with all subsequent bounds applied to
the rescaled functions. Terms independent of $\theta$ may be omitted from the
loss. Assume that $a_\theta(x)$ and $b_\theta(x)$ are differentiable in $\theta$
on a neighborhood of $\Theta$, with
\begin{align}\label{eq:sgd_gradient_envelopes}
    \sup_{\theta\in\Theta}\max\Big\{
        \norm{\nabla_\theta a_\theta(X)}_2,
        \norm{\nabla_\theta b_\theta(X)}_2
    \Big\}\le L_0
    \quad\text{almost surely},
\end{align}
for a known bound $L_0>0$. We require $\theta\mapsto a_\theta(x)+z b_\theta(x)$
to be convex on $\Theta$ for every $z\in\R$ and almost every $x$. This
requirement includes the real values taken by the pseudo-labels, which need not
lie in the original label range. Convexity only at the original labels would not
suffice. A sufficient condition is that $a_\theta(x)$ is convex and
$b_\theta(x)$ is affine in $\theta$; no generalized linear form is otherwise
required. For linear predictions $h_\theta(x)=\langle \theta,x\rangle$, this
holds for the squared loss, with $a_\theta(x)=h_\theta(x)^2$ and
$b_\theta(x)=-2h_\theta(x)$ after omitting the label-only term $y^2$, and for
the binary logistic loss, with $a_\theta(x)=\log(1+e^{h_\theta(x)})$ and
$b_\theta(x)=-h_\theta(x)$.

Fix a reference parameter $\theta_0\in\Theta$. Subtracting
$\ell_{\theta_0}(x,y)$ changes neither the gradients nor excess risk, so we
normalize $a_{\theta_0}(x)=b_{\theta_0}(x)=0$. The gradient bound and convexity
of $\Theta$ then give $\max\{|a_\theta(X)|,|b_\theta(X)|\}\le DL_0$
simultaneously for all $\theta\in\Theta$.

\subsection{The pseudo-label SGD algorithm}\label{subsec:shuffled_sgd_algorithm}

The algorithm computes the pseudo-labels of \cref{sec:affine_learning} once and
runs projected SGD, with uniformly sampled indices, on the average loss over the
pseudo-labeled examples.

For an iteration budget $T\ge1$, run the following algorithm:
\begin{enumerate}[label=(\roman*),leftmargin=*,itemsep=0.5ex]
    \item \textbf{Compute the pseudo-labels.} Compute the optimal edge weights
    $w^\star=B\T L^\dagger u/(u\T L^\dagger u)$,
    set $A=A(w^\star)$ and $T_G$ as in \cref{eq:graph_pseudo_labels}, and
    compute
    \begin{align}\label{eq:sgd_pseudo_labels}
        \widetilde Y=T_GY~,
        \qquad Q_G=\left(\frac1n\sum_{i=1}^n\widetilde Y_i^2\right)^{1/2}~.
    \end{align}
    \item \textbf{Initialize.} Set $V_G=L_0(1+Q_G)$, $\eta=D/(V_G\sqrt T)$, and
    $\theta_1=\theta_0$.
    \item \textbf{Sample and update.} For $t=1,\ldots,T$, sample $I_t$ uniformly
    from $[n]$, independently of the data and all previous index draws, and set
    \begin{align}\label{eq:sgd_update}
        g_t&=\nabla_\theta a_{\theta_t}(X_{I_t})
              +\widetilde Y_{I_t}\nabla_\theta b_{\theta_t}(X_{I_t})~,\notag\\
        \theta_{t+1}&=\Pi_{\Theta}(\theta_t-\eta g_t)~.
    \end{align}
    Here $\Pi_{\Theta}$ is Euclidean projection onto $\Theta$.
    \item \textbf{Return the average.} Output $\bar \theta_T=T^{-1}\sum_{t=1}^T
    \theta_t$.
\end{enumerate}
The algorithm applies SGD to the estimated loss
\begin{align}\label{eq:sgd_finite_sum}
    \widehat F_G(\theta)
    =\frac1n\sum_{i=1}^n\ell_\theta(X_i,\widetilde Y_i)~.
\end{align}
For $\bar a_\theta=n^{-1}\sum_i a_\theta(X_i)$, $\bar b_\theta=n^{-1}\sum_i
b_\theta(X_i)$, and $\bar Y=n^{-1}\sum_jY_j$, the moment identity in
\cref{eq:pseudo_label_moment} gives
\begin{align}\label{eq:sgd_estimated_loss}
    \widehat F_G(\theta)
    =\bar a_\theta+\bar b_\theta\bar Y+Z_{b_\theta}(w^\star)~,
\end{align}
where $Z_{b_\theta}$ is the empirically centered covariance estimator in
\cref{eq:uniform_covariance_estimator}. This is the same connection between
pseudo-label learning and uniform covariance estimation used in
\cref{sec:affine_learning}.

Each iteration evaluates one component gradient and one projection.

\subsection{Population optimization
guarantee}\label{subsec:shuffled_sgd_guarantee}

The statistical error depends on the expected complexity of the two loss
components. For $\mathcal A=\{a_\theta:\theta\in\Theta\}$ and $\mathcal
B=\{b_\theta:\theta\in\Theta\}$, define their common complexity bound using
\cref{def:coefficient_empirical_rademacher} by
\begin{align*}
    \rho=\max\left\{
        \E\widehat{\mathfrak R}_X(\mathcal A),
        \E\widehat{\mathfrak R}_X(\mathcal B)
    \right\},
\end{align*}
where the expectations average over the input sample.

The next theorem separates the optimization error, which decreases with $T$,
from the statistical error due to the hidden correspondence. Its expectations
average over both the i.i.d.\ sample and the index draws in
\cref{eq:sgd_update}.

\begin{theorem}[SGD with pseudo-labels]\label{thm:shuffled_sgd}
Under the assumptions of \cref{subsec:shuffled_sgd_setting}, for every iteration
budget $T\ge1$,
\begin{align}\label{eq:sgd_population_guarantee}
    \E\left[F(\bar \theta_T)-\min_{\theta\in\Theta}F(\theta)\right]
    \le\frac{C}{\sqrt{u\T L^\dagger u}}\left[
        DL_0\sqrt{\frac{n}{T}}+\rho+DL_0
    \right],
\end{align}
where $C>0$ is an absolute constant. In particular, for every $T\ge n$,
\begin{align}\label{eq:sgd_population_statistical_rate}
    \E\left[F(\bar \theta_T)-\min_{\theta\in\Theta}F(\theta)\right]
    \le\frac{C(\rho+DL_0)}{\sqrt{u\T L^\dagger u}}.
\end{align}
\end{theorem}
The term involving $T$ in \cref{eq:sgd_population_guarantee} is the optimization
error; the remaining terms measure the statistical error. Graph ambiguity
affects both errors through the Laplacian energy $u\T L^\dagger u$, which may be
replaced by its lower bound $n^2/|E|$ from \cref{lem:degree_bound}. The
algorithm uses the observed value $V_G$ to set its step size without knowing the
population distribution.

Three steps of the proof, given in \cref{app:proofs_sgd}, are specific to learning with hidden
correspondences. First, conditionally on the observations, $\widehat F_G$ is a
fixed finite sum of convex functions, so stochastic gradients at uniformly
sampled indices are unbiased for it, even though the pseudo-labeled examples are
dependent (\cref{lem:sgd_finite_sum}). Second, the online-to-batch conversion of
single-pass SGD relies on a fresh independent example in every step, so it does
not apply to dependent examples. We instead bound the excess risk by the
optimization error on $\widehat F_G$ plus twice the expected uniform deviation
$\E\sup_{\theta\in\Theta}\abs{\widehat F_G(\theta)-F(\theta)}$, which the
expectation bound of \cref{thm:uniform_covariance} controls
(\cref{lem:sgd_uniform_loss}). Third, the hidden correspondence also slows down
the optimization. The stochastic gradients scale with the pseudo-labels, whose
mean square satisfies $\E Q_G^2\le2n/(u\T L^\dagger u)$ (see the proof of
\cref{lem:sgd_pseudo_label_norm}), again through the Frobenius norm of the
pseudo-label map, so the optimization error is of order $DL_0\sqrt{n/(T\,u\T
L^\dagger u)}$. As a result, $n$ stochastic gradient steps suffice to match the
statistical error, whatever the graph.

For generalized linear losses $\ell_\theta(x,y)=\psi(\langle
\theta,x\rangle)-y\langle \theta,x\rangle$, suppose $0\in\Theta$, $\norm{X}_2\le
R_X$ almost surely, and $\psi$ is convex and differentiable with $|\psi'|\le
L_\psi$ on the prediction range. Taking $L_0=R_X\max\{1,L_\psi\}$ gives
$\rho\le2DL_0$, so \cref{thm:shuffled_sgd} yields a dimension-independent bound
and an expected excess risk of order $DL_0/\sqrt{u\T L^\dagger u}$ for $T\ge n$.
This includes logistic and squared losses. The formal statement and its proof
are given in \cref{app:shuffled_sgd_glm}.

\paragraph{AI Methodology:}
The authors used Chat GPT 6 Astra, Claude Opus 5.5, and Gemini 3.x to assist
with the development and verification of proofs, writing, literature search, and
copy-editing. These tools materially affected all sections of this paper. We
verified the correctness and originality of all content, including references,
and take full responsibility for its correctness.

\bibliographystyle{alpha}
\newcommand{\etalchar}[1]{$^{#1}$}

\appendix
\crefalias{section}{appendix}
\crefalias{subsection}{appendix}
\crefalias{subsubsection}{appendix}

\newpage

The appendix is organized as follows. We first present a further discussion of
related work in \cref{app:related_work}.  Two preliminary results,
\cref{lem:estimator_properties} and \cref{thm:bilinearHW}, are proved in
\cref{app:preliminaries}. We then provide the remaining proofs for
\cref{sec:learning} in \cref{app:multiclass_concentration}, for
\cref{sec:lower_bounds} in \cref{app:proofs_lower}, and for
\cref{sec:shuffled_sgd} in \cref{app:proofs_sgd}.
\cref{app:rademacher_comparison} contains further discussion of the properties
of $\widehat{\mathfrak R}_X$ and its connections to standard Rademacher
complexity. Finally, \cref{app:helping_claims} proves various supporting claims
used throughout this paper, including our assumption that $G$ is
matching-covered without loss of generality.

\section{Additional Related Work}\label{app:related_work}

This appendix expands on \cref{sec:intro_related} and further details the
related literature. Several related lines of work study special cases of our
model of learning with a hidden correspondence: broken random samples and
shuffled regression correspond to $G=K_{n,n}$, and learning from label
proportions corresponds to when $G$ is composed of disjoint complete blocks.

\paragraph{Broken random samples.}
DeGroot, Feder, and Goel~\cite{degroot1971matchmaking} introduced the problem of broken random
samples, in which the two components of $n$ i.i.d.\ pairs are observed
separately, and studied how to pair the observed values so as to reproduce as
many of the original pairs as possible. This problem has received significant attention. For a partial list of works, see, for instance, \cite{degroot1971matchmaking, degroot1980estimation, bai2005broken, jiao2025broken, bi2026density}. 
This corresponds to our model with $G=K_{n,n}$, and our lower bounds are related to several works in this literature \cite{degroot1980estimation, bai2005broken, jiao2025broken}. \cite{degroot1980estimation} showed that for normally distributed pairs at zero
correlation, a fully broken sample carries only as much information about the
correlation as a single observed pair, and subsequent work \cite{bai2005broken, jiao2025broken} generalized this result to nonzero correlation and higher dimensions and established impossibility results for testing. Our lower bounds compute the second moment of the likelihood ratio within the blocks of general candidate graphs; a similar computation for a single broken sample, $G=K_{n,n}$, appears in \cite{bai2005broken, jiao2025broken}. We combine it with a construction, for every prescribed sequence of input degrees, of a graph on which the number of blocks, at most of order $\neff(G)\log n$, acts as the sample size; this shows that the dependence of our learning guarantees on $\neff(G)$ cannot be improved in general by more than a logarithmic factor. \cite{bi2026density} studied the problem of batched broken random samples, where we have $N$ i.i.d. batches of broken random samples. This is a special case of our model with $G$ composed of disjoint complete blocks, corresponding exactly to the setting of learning with label proportions that we discuss below.

\paragraph{Regression without correspondence.}
Our setting is related to and shares its central difficulty with unlabeled sensing and shuffled
regression, where one observes inputs and responses in a regression model whose
correspondence is 
hidden. 
For an incomplete survey, see e.g., \cite{hsu2017correspondence, unnikrishnan2018unlabeled, pananjady2018shuffled, slawski2019linear, rigollet2019uncoupled, balabdaoui2021unlinked, wang2023regularization, fang2023permutation, durot2024minimax, abbasi2025alternating}.
For example, Unnikrishnan, Haghighatshoar, and
Vetterli~\cite{unnikrishnan2018unlabeled} study recovery from unordered linear
measurements. For noisy linear regression, Pananjady, Wainwright, and
Courtade~\cite{pananjady2018shuffled} characterize statistical and computational
limits of permutation recovery, while Hsu, Shi, and
Sun~\cite{hsu2017correspondence} study estimation of the regression function
without observing the correspondence. Extensions include generalized linear
models \citep{fang2023permutation}; sparsely permuted data, in which only a
small fraction of the pairs is mismatched and robust regression can estimate the
parameter \citep{slawski2019linear}; and nonparametric estimation under
monotonicity constraints from shuffled or unlinked samples
\citep{rigollet2019uncoupled,balabdaoui2021unlinked}, for which Durot and
Mukherjee~\cite{durot2024minimax} compare the minimax rates of the two problems
as the noise vanishes. These results exploit assumptions on the regression model
to recover a function or the hidden correspondence, and structure in the hidden
permutation enters through assumptions such as sparsity (see e.g., \cite{slawski2019linear, abbasi2025alternating}) or a prior over the permutation (see e.g., \cite{wang2023regularization}). On the contrary,
our candidate graph explicitly specifies the admissible pairings, and our learning
results give agnostic population-risk guarantees over hypothesis classes, using
a known graph of admissible pairings and without first recovering the matching.

\paragraph{Record linkage and learning from partial labels.}
Our setting is also related to the stream of literature on record linkage and learning from partial labels.
In record linkage, one seeks correspondences between records in
different data sets, where uncertainty in the correspondence arises when these records are merged (see e.g., \citep{scheuren1993regression, lahiri2005regression, sadinle2017bipartite, slawski2025general}). 
Our approach of pseudo-label ERM can be
viewed as removing bias using a known matrix, an
idea considered in several works on record linkage \cite{scheuren1993regression,
lahiri2005regression}. However, the record linkage literature generally studies a probabilistic model
of the correspondence, as in \cite{scheuren1993regression, lahiri2005regression, sadinle2017bipartite, slawski2025general}; for example,
Sadinle~\cite{sadinle2017bipartite} uses Bayesian inference to quantify linkage
uncertainty in this model. We instead make no such assumptions and obtain
guarantees that hold for every admissible matching.

In learning from partial labels, each input is supplied with a set of candidate classes containing its true class. This problem and several variants have been studied extensively, see e.g., \citep{nguyen2008classification, luo2010learning, cour2011partial, yu2014large, chen2020general, cabannnes2020structured}. In our model, we generalize this structure by representing ambiguity between inputs and possible labels via the bipartite graph $G$, with each input's possible labels given by its neighbors. Valid correspondences must form a perfect matching in $G$, coupling the assignments across inputs with combinatorial constraints. We study how the structure of an arbitrary such graph governs the difficulty of learning.

\paragraph{Learning from label proportions.}
The case when $G$ is a disjoint union of complete bipartite graphs corresponds to the problem of learning from label proportions (LLP). In LLP, the learner
observes groups of inputs or `bags' (corresponding to each complete bipartite graph in our model) and their aggregate labels, while seeking accurate
predictions on individual inputs. For binary or categorical labels, the class
proportions of each bag specifies the unordered set of labels within the bag.
LLP has seen intensive study in the machine learning
literature, an incomplete survey of which includes
\cite{quadrianto2009estimating, patrini2014almost, patrini2016loss,
busa2023easy, li2024optimistic}.
For a few particular recent developments related to our setting, \cite{busa2023easy} introduce
EasyLLP, which corrects aggregate labels to estimate individual losses and
gradients, yielding guarantees for ERM and SGD. \cite{li2024optimistic} obtain more
refined classification guarantees, and \cite{busa2025nearly} give nearly optimal
sample-complexity bounds under square loss using ERM and SGD with variance
reduction. 
Our pseudo-label ERM algorithm
and the guarantees of \cref{thm:intro_affine} for LLP with affine losses match those of \cite{atgkt26}. 

Our general approach also bears
some similarities with the LLP literature. For bags of a common size $b$, our pseudo-label formula in
\cref{eq:graph_pseudo_labels} sums the labels in each bag and subtracts $(b-1)$
times the empirical label mean, giving the form of the EasyLLP correction with
an empirical class prior \cite{busa2023easy}. The approach of pursuing an
unbiased estimator (\cref{sec:overview_unbiased}) was also pursued in
\citep{busa2023easy,li2024optimistic,busa2025nearly,atgkt26}, and our affine loss
decomposition~\cref{eq:intro_affine_loss} is similar to the earlier work
\cite{patrini2016loss,atgkt26}, see also \cite{quadrianto2009estimating,
patrini2014almost}. Our contribution extends such results to general candidate graphs, where the
candidate sets of different inputs overlap and the sample does not split into
independent bags: the weights must then make the estimates unbiased under all perfect matchings at once, which leads to the electrical flow and to $\neff(G)$, and the resulting
estimates require uniform concentration for dependent pairs. This generality
complements the finer rates available for particular bag models and losses
\citep{li2024optimistic, busa2025nearly}.

\paragraph{Concentration of quadratic forms.} 
The proofs of our learning guarantees rely on uniform concentration of quadratic
forms over the hypothesis class. For a single hypothesis and with additional
independence assumptions, this is the classical Hanson-Wright inequality
\citep{hw71,w73,rudelson2013hanson}, which bounds the deviations of a quadratic
form in a random vector with independent coordinates. Extensions allow dependent
coordinates under global conditions on their distribution, such as positive
semidefinite forms in sub-Gaussian vectors \citep{hsu2012tail} or the convex
concentration property \citep{adamczak2015note}. Closer to our work, Park, Wang,
and Lim~\cite{park2021estimating,park2023sparse} study bilinear forms in
independent pairs of possibly dependent variables, motivated by the problem of
covariance estimation with missing observations. Their concentration result is
non-uniform and applies for a single hypothesis.

Uniform variants of Hanson-Wright and related concentration results have been developed. Distinctly from our application, one line of work bounds the supremum
of quadratic forms in one random vector over a class of \emph{matrices}:
Talagrand~\cite{talagrand1996new} for Rademacher random variables, Krahmer,
Mendelson, and Rauhut~\cite{krahmer2014suprema} through chaining, with
applications to the restricted isometry property,
Adamczak~\cite{adamczak2015note} under concentration for Lipschitz functions,
and Klochkov and Zhivotovskiy~\cite{klochkov2020uniform} for independent
sub-Gaussian coordinates.

Another line of work concerns uniform concentration over a class of kernels, the
subject of the theory of U-processes
\citep{nolan1987u,arcones1993limit,arcones1994u,delapena1999decoupling}, which
has been applied in ranking \citep{clemencon2008ranking} and learning from
networked data \citep{papa2016graph,wang2018erm}, including the analysis of
ERM-based algorithms in these applications. These results concern a single
kernel applied to every pair of observations, whereas our forms weight each pair
$(i,j)$ by its own coefficient $A_{ij}$. Generalized U-statistics, whose kernels
may depend on the pair of indices, are closer to our forms. Gin\'e, Lata{\l}a,
and Zinn~\cite{gine2000exponential} and Houdr\'e and
Reynaud-Bouret~\cite{houdre2003exponential} prove exponential inequalities for a
single real-valued such statistic, in terms of norms of the kernel matrix.
Adamczak~\cite{adamczak2006moment} proves moment inequalities for Banach-valued
ones, which apply to suprema over a class of functions, in terms of expected
suprema of auxiliary empirical processes. Applied to our forms, these
inequalities still require bounding such suprema for the class at hand, starting
with the expected supremum of the form itself. \Cref{thm:uniform_bilinear_hw}
gives these bounds explicitly: the class enters only through its
coefficient-normalized Rademacher complexity, which does not grow with $n$ for
VC classes (\cref{lem:vc_complexity}), and the coefficients only through
$\norm{A}_\frob$. This explicit form is what makes our learning guarantees
depend on the graph only through $\neff(G)$.

\paragraph{Learning from dependent examples.}
Our pseudo-label construction reuses observed labels and empirical means, thus the pseudo-labeled examples $(X_i, \tilde Y_i)$ are statistically dependent. 
This is somewhat connected to the literature developing concentration and learning guarantees for dependent examples. 
Several works have studied such guarantees with variables or examples interacting through dependency graphs and weighting schemes, see e.g. \citep{janson2004large, usunier2005interdependent, ralaivola2010chromatic, wang2017networked}. 
Other work studies learning under mixing, correlation-decay, or related conditions that impose limitations on the interactions between the data \citep{yu1994rates,mohri2010stability,daskalakis2019regression,dagan2019weakly}.
Our model differs from these settings: our bipartite graph specifies the admissible input-label
correspondences, 
but the original data paired under the true correspondence are i.i.d.
Rather, dependencies arise in the pseudo-labeled examples through the particular graph-based transformation used to construct the pseudo-labels. 
Our guarantees exploit this particular structure to obtain learning guarantees without making further structural assumptions on $G$.

\paragraph{Recovering planted structures and graph matching.}
Our work shares some parallels with work on detection and
estimation in random graph models with planted signal. Such models include the
stochastic block model (for an incomplete survey see, e.g.
\cite{decelle2011inference, massoulie2014community, bordenave2015non,
mossel2014belief, mossel2015reconstruction, moore2017computer,
abbe2018community}), the planted matching problem (e.g.,
\cite{chertkov2010inference,semerjian2020recovery,moharrami2021planted,%
ding2021planted}), and the graph and geometric matching problems (e.g.,
\cite{ding2023matching, mao2023random,
kunisky2022strong,wang2022random,gong2024umeyama}). In all these problems,
however, the observations are generated by the hidden structure, which is the
object of inference. In contrast, our candidate graph is fixed and known, it
only constrains the hidden matching, 
and our procedures never estimate the matching.
We instead are interested in learning the unknown relationship between inputs
and labels. The proof of our lower bound \cref{thm:intro_lower} also bears
similarities to the work of Wu, Xu, and Yu~\citep{wu2023testing}, 
who study the problem of testing whether two unlabeled random graphs are
correlated. Similar to our proof, they also proceed by bounding the second
moment of the likelihood ratio via averaging over a random vertex permutation and
decomposing according to its cycles.

\section{Preliminaries}\label{app:preliminaries}
We begin by establishing several initial results that introduce and motivate our
ideas. In \cref{app:proof_covariance}, we prove \cref{lem:estimator_properties}, which bounds
the variance of a bilinear estimator with weights $w$ by a constant multiple of
$\|w\|_2^2$ and motivates the choice of weights in \cref{thm:meannonzero_result}.
In \cref{subsec:bilinear_hw_inequality}, we prove the (non-uniform) Bilinear
Hanson-Wright Inequality, \cref{thm:bilinearHW}. Its off-diagonal part is due to
Park, Wang, and Lim \cite[Lemma~5]{park2021estimating}, and the inequality is a
special case of \cite[Theorem~1]{park2023sparse}; we provide a self-contained proof
that introduces, in a simpler form, several of the ideas we will need to prove
the \emph{uniform} variant of this inequality later in \cref{app:uniform_HW_pf}.

\subsection{Variance of the Covariance Estimator}\label{app:proof_covariance}

We give a variance bound for the covariance estimator with true means under
finite moment assumptions. It shows that the weight norm $\norm{w}_2$ governs
the fluctuations of the estimator, which motivates the optimization problem in
\cref{eq:opt}.

\paragraph{Variance of the true-centered estimator.}
The following proposition quantifies the role of the weight norm without
requiring sub-Gaussian tails. We state it for zero-mean observations;
subtracting the true means gives the corresponding bound for general
observations.

\begin{proposition}[Variance of the true-centered
estimator]\label{lem:estimator_properties}
Fix a bipartite graph $G$ and a hidden matching $M\in\cM(G)$, independently of
the data. Suppose the pairs $(X_i,Y_{M(i)})_{i=1}^n$ are i.i.d.\ copies of
$(X,Y)$, with $\E[X]=\E[Y]=0$ and $\E[X^2],\E[Y^2],\E[X^2Y^2]<\infty$. For every
deterministic edge weight vector $w\in\R^m$, the estimator $\bar
Z(w)=\sum_{(i,j)\in E}w_{(i,j)}X_iY_j$ satisfies
\begin{align*}
    \Var(\bar Z(w))\le\sigma_{\max}^2\norm{w}_2^2~,
    \qquad
    \sigma_{\max}^2=\max\bigl\{\Var(XY),\Var(X)\Var(Y)+\theta^2\bigr\}~,
\end{align*}
where $\theta=\Cov(X,Y)$.
\end{proposition}

\begin{proof}
We align the observations by the hidden matching, identify the nonzero
covariance terms, and bound their sum by the squared weight norm.

Let $Y'_i=Y_{M(i)}$ and let $P_M$ be the permutation matrix satisfying
$P_MY=Y'$. Write $A_M=A(w)P_M\T=(a_{ij})_{i,j=1}^n$, so that
\begin{align*}
    \bar Z(w)=X\T A_M Y'=\sum_{i,j=1}^n a_{ij}X_iY'_j~.
\end{align*}
The pairs $(X_i,Y'_i)$ are independent copies of $(X,Y)$. Distinct diagonal
products $X_iY'_i$ and $X_kY'_k$ are independent. For any other two distinct
products whose index pairs are not reversals of one another, some pair index
occurs only once. Independence across pairs and centering then make their
covariance zero. Thus, apart from individual variances, only the covariances
between $X_iY'_j$ and $X_jY'_i$ for $i\ne j$ can contribute.

The diagonal products have variance $\Var(XY)$. For $i\ne j$, independence of
$X_i$ and $Y'_j$ gives $\Var(X_iY'_j)=\Var(X)\Var(Y)$, while
\begin{align*}
    \Cov(X_iY'_j,X_jY'_i)
    =\E[X_iY'_i]\,\E[X_jY'_j]
    =\theta^2~.
\end{align*}
Consequently,
\begin{align*}
    \Var(\bar Z(w))
    &=\Var(XY)\sum_{i=1}^n a_{ii}^2
    +\Var(X)\Var(Y)\sum_{i\ne j}a_{ij}^2
    +2\theta^2\sum_{1\le i<j\le n}a_{ij}a_{ji}~.
\end{align*}
Using $2a_{ij}a_{ji}\le a_{ij}^2+a_{ji}^2$ therefore yields
\begin{align*}
    \Var(\bar Z(w))
    &\le\Var(XY)\sum_{i=1}^n a_{ii}^2
    +\bigl(\Var(X)\Var(Y)+\theta^2\bigr)\sum_{i\ne j}a_{ij}^2\\
    &\le\sigma_{\max}^2\norm{A_M}_\frob^2
    =\sigma_{\max}^2\norm{w}_2^2~.
\end{align*}
The last equality follows because permuting columns preserves the Frobenius norm
and $A(w)$ contains each edge weight in exactly one entry. This proves the
bound.
\end{proof}

\subsection{Proof of the Bilinear Hanson-Wright Inequality}
\label{sec:bilinear_hw_proof}

This appendix proves \cref{thm:bilinearHW}, the Hanson-Wright inequality for
bilinear forms in independent pairs of dependent variables discussed in
\cref{sec:cov}. Its off-diagonal part is Lemma~5 of Park, Wang, and
Lim~\cite{park2021estimating}, and the inequality is a special case
of~\cite[Theorem~1]{park2023sparse}. We include a short self-contained proof for
completeness and as a step toward the uniform version,
\cref{thm:uniform_bilinear_hw}. As in~\cite{park2021estimating}, it reduces the
off-diagonal part to the classical inequality by decoupling pair indices.

\subsubsection{Preliminaries}
\label{subsec:bilinear_hw_preliminaries}

We rely on standard concentration results and properties of sub-Gaussian
variables in high-dimensional probability. For broader context, refer to
\cite{vershynin2026high}.

The sub-Gaussian and sub-exponential norms are defined in
\cref{def:orlicz_norms}, and their moment, centering and product bounds are
recorded in \cref{sec:probability_notation}. We write 
$\norm{A}_2$
for the spectral norm of a matrix $A$. We now record the concentration tools
used in the proofs.

\begin{lemma}[{Bernstein's inequality; \cite[Theorem~2.9.1]{vershynin2026high}}]
\label{lem:bernstein}
Let $X_1, \dots, X_N$ be independent, mean-zero, sub-exponential random
variables. Then, for every $t \ge 0$,
\begin{align*}
\Pr\left( \left| \sum_{i=1}^N X_i \right| \ge t \right) \le 2 \exp \left( -C
\min \left( \frac{t^2}{\sum_{i=1}^N \norm{X_i}_{\psi_1}^2}, \frac{t}{\max_i
\norm{X_i}_{\psi_1}} \right) \right),
\end{align*}
where $C > 0$ is an absolute constant.
\end{lemma}

\begin{lemma}[{Hanson-Wright inequality;
\cite[Theorem~6.2.2]{vershynin2026high}}]\label{thm:standard_HW}
Let $X = (X_1, \dots, X_n) \in \R^n$ be a random vector with independent,
mean-zero, sub-Gaussian components satisfying $\norm{X_i}_{\psi_2} \le K$. Let
$A$ be an $n \times n$ matrix. Then, for every $t \ge 0$,
\begin{align*}
\Pr\left( \abs{X\T A X - \E[X\T A X]} \ge t \right) \le 2 \exp \left( -C \min
\left( \frac{t^2}{K^4 \norm{A}_\frob^2}, \frac{t}{K^2 \norm{A}_{2}} \right)
\right),
\end{align*}
where $C > 0$ is an absolute constant.
\end{lemma}

\Needspace{16\baselineskip}
\subsubsection{The Bilinear Hanson-Wright
Inequality}\label{subsec:bilinear_hw_inequality}

We restate \cref{thm:bilinearHW}. It allows dependence within each pair while
retaining the Frobenius and spectral norm terms of the classical Hanson-Wright
bound.

\bilinearhw*

The proof follows the ideas of Vershynin~\cite[Chapter~6]{vershynin2026high}. We
first decompose the sum into diagonal terms (where indices match and
dependencies are strong) and off-diagonal terms (where indices differ). For the
off-diagonal part, we employ a \emph{decoupling} argument. Specifically, we use
Bernoulli selectors to split the indices into two disjoint sets $I$ and $I^c$.
For a fixed split, the concatenated vector $(X_I,Y_{I^c})$ has mutually
independent coordinates, because it never contains both coordinates from the
same dependent pair. The selected bilinear form can then be written as a
symmetric quadratic form in this concatenated vector, so the standard
Hanson-Wright inequality applies. We integrate the resulting tail bound to
obtain moment bounds, average these over partitions using the triangle
inequality, and recover a tail bound for the full sum by Markov's inequality.

\begin{proof}
We use Bernstein's inequality for the diagonal part and classical Hanson-Wright
on random partitions for the off-diagonal part. We transfer the latter bounds
through their moments and conclude by a union bound. If $A=0$, the claim holds
directly, so assume $A\ne0$.
We seek to bound the deviation of the centered random variable $Z$:
\[
Z = X\T A Y - \E[X\T A Y] = \sum_{i,j=1}^n a_{i,j} X_i Y_j - \sum_{i=1}^n
a_{i,i} \E[X_i Y_i]~.
\]
We decompose $Z$ into diagonal (dependent indices) and off-diagonal (independent
indices) parts:
\[
Z = \underbrace{\sum_{i=1}^n a_{i,i} (X_i Y_i - \E[X_i Y_i])}_{Z_{\text{diag}}}
+ \underbrace{\sum_{i \neq j} a_{i,j} X_i Y_j}_{Z_{\text{off}}}.
\]
Note that for $i \neq j$, $\E[X_i Y_j] = \E[X_i]\E[Y_j] = 0$ due to the
independence of pairs. Thus, both $Z_{\text{diag}}$ and $Z_{\text{off}}$ are
mean-zero random variables. We bound each term separately with failure
probability $\delta/2$.

\paragraph{Step 1: The diagonal part.}

Let $W_i = a_{i,i}(X_i Y_i - \E[X_i Y_i])$. The pairs $(X_i, Y_i)$ are
independent for distinct $i$, so $\{W_i\}_{i=1}^n$ are independent scalar random
variables.
By the product bound in \cref{sec:probability_notation}, the product of
sub-Gaussian variables is sub-exponential. Specifically:
\[
\norm{X_i Y_i}_{\psi_1} \le \norm{X_i}_{\psi_2} \norm{Y_i}_{\psi_2} \le K^2~.
\]
The centering bound in \cref{eq:orlicz_moments_centering} therefore gives
$\norm{W_i}_{\psi_1}\le2K^2|a_{i,i}|$.
We apply Bernstein's Inequality (\cref{lem:bernstein}):
\[
\Pr\left( |Z_{\text{diag}}| \ge t \right) \le 2 \exp\left( -C \min\left(
\frac{t^2}{\sum_{i=1}^n \norm{W_i}_{\psi_1}^2}, \frac{t}{\max_i
\norm{W_i}_{\psi_1}} \right) \right)~.
\]
Setting the probability to $\delta/2$ and solving for $t$ yields:
\[
|Z_{\text{diag}}| \le C K^2 \left( \sqrt{\sum_{i=1}^n a_{i,i}^2} \sqrt{\log
\frac{4}{\delta}} + \max_i |a_{i,i}| \log \frac{4}{\delta} \right)~.
\]
Using $\sqrt{\sum_{i=1}^n a_{i,i}^2} \le \norm{A}_\frob$ and $\max_i |a_{i,i}|
\le \norm{A}_2$, we obtain:
\begin{equation}
|Z_{\text{diag}}| \le C K^2 \left( \norm{A}_\frob \sqrt{\log \frac{4}{\delta}} +
\norm{A}_2 \log \frac{4}{\delta} \right).
\label{eq:diag_bound}
\end{equation}

\paragraph{Step 2: The off-diagonal part.}

We analyze the sum over $i \neq j$. Although $X_i$ and $Y_j$ are independent,
the vectors $X$ and $Y$ are dependent via their indices. We use a Bernoulli
selector argument to decouple them.

Let $\gamma_1, \dots, \gamma_n$ be independent Bernoulli($1/2$) random
variables. For any $i \neq j$, observe that $\E_\gamma [\gamma_i (1 - \gamma_j)]
= 1/4$. Thus:
\[
Z_{\text{off}}
= \sum_{i \neq j} a_{i,j} X_i Y_j
= 4 \E_\gamma \left[ \sum_{i \neq j} \gamma_i (1 - \gamma_j) a_{i,j} X_i Y_j
\right].
\]
Let $I = \{k : \gamma_k = 1\}$ be the random set of indices selected by
$\gamma$, and let $I^c = [n] \setminus I$ be its complement. Then the term
inside the expectation is:
\[
Z_\gamma
= \sum_{i \in I} \sum_{j \in I^c} a_{i,j} X_i Y_j~.
\]
We first prove a tail bound for this fixed-selector form, then average the
corresponding moment bounds over selectors and apply Markov's inequality to
control $Z_{\text{off}}$.

\paragraph{A fixed selector as a quadratic form.}

Fix the selector $\gamma$, and hence the set $I$. If $I=\emptyset$ or
$I^c=\emptyset$, then $Z_\gamma=0$, and all the bounds below are trivial.
Otherwise define
\[
W_\gamma =
\begin{bmatrix}
X_I\\
Y_{I^c}
\end{bmatrix},
\qquad
B_\gamma =
\begin{bmatrix}
0 & \frac12 A_{I,I^c}\\
\frac12 A_{I,I^c}\T & 0
\end{bmatrix}.
\]
The coordinates of $W_\gamma$ are mutually independent: each coordinate is a
function of one pair $(X_i,Y_i)$, and no pair contributes both $X_i$ and $Y_i$
because $I$ and $I^c$ are disjoint. These coordinates are centered and have
sub-Gaussian norm at most $K$. Moreover,
\[
Z_\gamma = W_\gamma\T B_\gamma W_\gamma
\quad\text{and}\quad
\E Z_\gamma=0.
\]
If $B_\gamma=0$, then $Z_\gamma=0$ and the following tail bound is trivial.
Otherwise, applying the standard Hanson-Wright inequality
(\cref{thm:standard_HW}) gives, for every $t\ge0$,
\[
\Pr\left(|Z_\gamma|\ge t\right)
\le
2\exp\left(
-C\min\left(
\frac{t^2}{K^4\norm{B_\gamma}_\frob^2},
\frac{t}{K^2\norm{B_\gamma}_2}
\right)
\right)~.
\]
The block matrix norms are controlled by the corresponding norms of $A$:
\[
\norm{B_\gamma}_\frob^2
=\frac12\norm{A_{I,I^c}}_\frob^2
\le \frac12\norm{A}_\frob^2,
\qquad
\norm{B_\gamma}_2
=\frac12\norm{A_{I,I^c}}_2
\le \frac12\norm{A}_2~.
\]
Therefore, after adjusting absolute constants, uniformly over all selectors
$\gamma$,
\begin{equation}
\Pr\left(|Z_\gamma|\ge t\right)
\le
2\exp\left(
-C\min\left(
\frac{t^2}{K^4\norm{A}_\frob^2},
\frac{t}{K^2\norm{A}_2}
\right)
\right).
\label{eq:zgamma_tail}
\end{equation}

\paragraph{Transferring the fixed-selector bound.}

Set $\sigma=K^2\norm{A}_\frob$ and $b=K^2\norm{A}_2$, which are positive since
$A\ne0$. We use the $L_p$ norms of \cref{sec:probability_notation}. We convert
\cref{eq:zgamma_tail} to a moment bound by writing
$|Z_\gamma|^p=\int_0^{|Z_\gamma|}p t^{p-1}\,dt$ and exchanging the integrals.
Since $e^{-\min\{u,v\}}\le e^{-u}+e^{-v}$, that bound gives, for an absolute
constant $c>0$,
\begin{align*}
    \E|Z_\gamma|^p
    &=\int_0^\infty p t^{p-1}\Pr(|Z_\gamma|>t)\,dt\\
    &\le2p\int_0^\infty t^{p-1}
        \left(e^{-ct^2/\sigma^2}+e^{-ct/b}\right)\,dt\\
    &\le(C\sigma\sqrt p)^p+(Cbp)^p.
\end{align*}
For the last inequality, substitute $s=ct^2/\sigma^2$ and $s=ct/b$,
respectively, and integrate by parts once. The resulting integrals are bounded
using $\int_0^\infty s^q e^{-s}\,ds\le2(2q/e)^q$ for $q>0$, which follows by
maximizing $s^q e^{-s/2}$. Taking $p$-th roots and using the triangle inequality
for the finite average over selectors yields
\begin{align*}
    \norm{Z_{\text{off}}}_{L_p}
    &=4\norm{\E_\gamma Z_\gamma}_{L_p}
    \le4\E_\gamma\norm{Z_\gamma}_{L_p}
    \le C(\sigma\sqrt p+bp).
\end{align*}
Choose $p=\log(4/\delta)>1$. Markov's inequality gives
$\Pr(|Z_{\text{off}}|>eC(\sigma\sqrt p+bp))\le e^{-p}=\delta/4\le\delta/2$.
Consequently, with probability at least $1-\delta/2$,
\begin{align}\label{eq:off_bound}
    |Z_{\text{off}}|
    \le CK^2\left(\norm{A}_\frob\sqrt{\log\frac4\delta}
        +\norm{A}_2\log\frac4\delta\right).
\end{align}

\paragraph{Concluding the proof.}

A union bound makes \cref{eq:diag_bound,eq:off_bound} hold simultaneously with
probability at least $1-\delta$. Since
$\log(4/\delta)=\log4+\log(1/\delta)\le3\log(1/\delta)$ for $\delta<1/e$, the
triangle inequality gives
\begin{align*}
    |Z|\le |Z_{\text{diag}}|+|Z_{\text{off}}|
    \le CK^2\left(\norm{A}_\frob\sqrt{\log\frac1\delta}
        +\norm{A}_2\log\frac1\delta\right).
\end{align*}
This proves the proposition.
\end{proof}

\section{Proofs for \texorpdfstring{\cref{sec:learning}: Agnostic Learning and
Uniform Concentration}{Section
\ref{sec:learning}}}\label{app:uniform_covariance}%
\label{app:multiclass_concentration}

\subsection{Contraction: proof of \texorpdfstring{\cref{lem:multiclass_contraction}}{}}\label{app:multiclass_contraction_pf}
Fix vectors $a_1, \ldots, a_n \in \R^{k'}$ with $\sum_i\|a_i\|_2^2\le1$, and set
\begin{align*}
\alpha_i=\|a_i\|_2~,\qquad
\psi_i(f)=\left\langle a_i,\phi(f(X_i)) \right\rangle~,\qquad
S(\eps)=\sup_{f\in\mathcal F}
\sum_i\eps_i\psi_i(f)~.
\end{align*}
Lipschitzness of $\phi$ implies
\begin{align*}
|\psi_i(f)-\psi_i(g)| \le L\alpha_i\|f(X_i)-g(X_i)\|_2~.
\end{align*}
Applying Theorem 3 of Maurer \cite{maurer2016vector} (with $\phi_i(f)$ therein equal to $L\alpha_i f(X_i)$)\footnote
{
Technically, Theorem 3 of \cite{maurer2016vector} is stated only for countable domains of the functions $\psi_i$, but this can be dealt with by a standard approximation argument.
}
gives
\begin{equation}
\begin{aligned}\label{eq:multiclass_contraction_mauer}
\E_\eps\sup_f
\sum_i\eps_i\psi_i(f)
= \E S(\eps) &\le
\sqrt2\,L\,
\E_\eps\sup_f
\sum_{i,r}\eps_{ir}\alpha_i f_r(X_i)\\
&\le
\sqrt2\,L\,\multiclassrademacherstandard_X(\mathcal F)~.
\end{aligned}
\end{equation}

We now convert this to a bound where the left hand side above has an absolute
value inside the supremum, thus letting us upper bound
$\multiclassrademachernormalized_X$. Observe that
\[
\sup_{f\in\mathcal F}
\left|\sum_i\eps_i\psi_i(f)\right|
=\max\{S(\eps),S(-\eps)\}.
\]
The two variables $S(\eps),S(-\eps)$ have the same expectation, so
\begin{align}\label{eq:multiclasscontraction_varbd}
\E\max\{S(\eps),S(-\eps)\}
&=\E S(\eps)+\frac12\E|S(\eps)-S(-\eps)| \le\E
S(\eps) +\sqrt{\Var(S)}.
\end{align}
For the last inequality, subtract $\E S(\eps)$ and then apply the triangle inequality and Cauchy-Schwarz.
Let $\eps^{(i)}$ denote $\eps$ with its $i$-th sign flipped.
The definition of $B_\phi$ gives
\[
\left|S(\eps)-S(\eps^{(i)}) \right| \le 2B_\phi\|a_i\|_2~.
\]
The variance inequality for independent Rademacher signs therefore yields
\[
\Var(S)
\le\frac14\sum_i
\E \bigl(S(\eps)-S(\eps^{(i)})\bigr)^2
\le B_\phi^2\sum_i\|a_i\|_2^2
\le B_\phi^2~.
\]
Combining with
\cref{eq:multiclass_contraction_mauer,eq:multiclasscontraction_varbd} and taking
the supremum over the vectors $a_i$ now proves the lemma.

\subsection{Proofs of
\texorpdfstring{\cref{thm:uniform_bilinear_hw,thm:uniform_covariance}}{Theorem
\ref{thm:uniform_bilinear_hw} and Proposition
\ref{thm:uniform_covariance}}}\label{app:uniform_HW_pf}

Here we prove \cref{thm:uniform_bilinear_hw,thm:uniform_covariance}. 
We first prove both parts of \cref{thm:uniform_bilinear_hw} and then use it to derive
\cref{thm:uniform_covariance}. Standard supporting technical results that we use throughout the proof are provided later in \cref{sec:supporting}. 
In this proof, we use the $L_p$ norms as defined in \cref{sec:probability_notation}, and for a real number
$a$, we write $a_+=\max\{a,0\}$.

Our proof uses the classical bounded differences inequality \citep{mcdiarmid1989bounded} in
the following form. If a real-valued function $W$ of independent variables
changes by at most $c_i$ when its $i$-th input is replaced, then, for $z\ge0$,
\begin{align}\label{eq:multiclass_bounded_differences}
    \Pr(W-\E W>z)\le\exp\left(-\frac{2z^2}{\sum_i c_i^2}\right)~.
\end{align}
Integrating this tail then gives $\norm{(W-\E W)_+}_{L_p}\le C\sqrt p\,(\sum_i
c_i^2)^{1/2}$ for $p\ge1$. Consequently, for nonnegative $W$, we have 
\begin{align}\label{eq:multiclass_bounded_diff_moments}
\norm{W}_{L_p}\le\E W+C\sqrt p\,(\sum_i c_i^2)^{1/2}~.  
\end{align}
Note also that if every $c_i$ is zero,
$W$ is constant and these moment bounds hold directly. 

\paragraph{Proof of \cref{thm:uniform_bilinear_hw}. }
The case $A=0$ is immediate, so assume $A\ne0$. Write
$\rho_X=\widehat{\mathfrak R}^{\mathrm{vec}}_X(\mathcal F)$, which is finite
since boundedness and Cauchy-Schwarz give $\rho_X\le B_F\sqrt n$. Decompose the quantity inside the supremum in \cref{eq:multiclass_vector_bilinear} as $D_f+O_f$, where
\begin{align*}
    D_f&=\sum_i A_{ii}\bigl(\langle f(X_i),V_i\rangle-\E\langle
    f(X_i),V_i\rangle\bigr)~, \qquad 
    O_f=\sum_{i\ne j}A_{ij}\langle f(X_i),V_j\rangle~.
\end{align*}
For the diagonal terms, let $D=\sup_f|D_f|$ and let
\begin{align}\label{eq:uniform_RD_def}
    R_D=\E_\eps\sup_f
        \left|\sum_i\eps_i A_{ii}\langle f(X_i),V_i\rangle\right|
\end{align}
be their Rademacher average. Normalizing the vector coefficients $A_{ii}V_i$ in
\cref{def:multiclass_vector_complexity} gives the pointwise bound $R_D\le\rho_X B_V\norm{A}_\frob$. Therefore \cref{lem:bounded_empirical_comparison} gives
\begin{align}\label{eq:uniform_expectation_diagonal}
    \E D\le2\E R_D\le2B_V\norm{A}_\frob\,\E\rho_X~.
\end{align}

For the off-diagonal terms, let $\gamma_i$ be independent Bernoulli$(1/2)$
variables, independent of the data, and set $I_\gamma=\{i:\gamma_i=1\}$. Every
ordered pair of distinct indices lies in $I_\gamma\times I_\gamma^c$ with
probability $1/4$, so
\begin{align}\label{eq:uniform_offdiag_expectation}
    O_f=4\E_\gamma\sum_{i\in I_\gamma,\,j\notin I_\gamma}
        A_{ij}\langle f(X_i),V_j\rangle~,
    \qquad \sup_f|O_f|\le4\E_\gamma W_\gamma~,
\end{align}
where 
\begin{align}\label{eq:unform_offdiag_Wgamma_def}
W_\gamma = \sup_{f} \left| \sum_{i\in I_\gamma,\,j\notin I_\gamma} A_{ij}\langle f(X_i),V_j\rangle \right|~.
\end{align}
Now fix a partition $I=I_\gamma$ and condition on $V_{I^c}=(V_j)_{j\notin I}$.
\cref{lem:bounded_empirical_comparison} (applied conditionally on $V_{I^c}$) gives
\begin{align}
\E W_\gamma\le2\E R_\gamma~. \notag 
\end{align}
Now define for $i \in I$,
\begin{align}\label{eq:uniform_offdiag_concentration_def}
    c_i&=\sum_{j\notin I}A_{ij}V_j~, \qquad 
    b_\gamma=\left(\sum_{i\in I}\norm{c_i}_2^2\right)^{1/2}~, \qquad 
    R_\gamma=\E_\eps\sup_f\left|\sum_{i\in I}\eps_i\langle
    c_i,f(X_i)\rangle\right|~.
\end{align}
The inputs $X_i$, $i\in I$, remain independent and satisfy $\E[f(X_i)\mid
V_{I^c}]=0$, since their indices are disjoint from $I^c$. Let
$\rho_I=\widehat{\mathfrak R}^{\mathrm{vec}}_{X_I}(\mathcal F)$, with value zero
for an empty $I$. Normalizing the coefficients gives $R_\gamma\le\rho_I
b_\gamma$, and extending them by zero outside $I$ gives $\rho_I\le\rho_X$.
Moreover, $\rho_I$ is independent of $b_\gamma$, and independence and centering
of the vectors $V_j$ give
\begin{align*}
    \E b_\gamma^2
    =\sum_{i\in I,j\notin I}A_{ij}^2\E\norm{V_j}_2^2
    \le B_V^2\norm{A}_\frob^2~.
\end{align*}
(Empty sums contribute zero throughout.) 
Thus independence of $\rho_I$ and $b_\gamma$, followed by
Cauchy-Schwarz, the bound on $\E b_\gamma^2$, and the aforementioned bounds $R_\gamma \le \rho_I b_\gamma$, $\rho_I \le \rho_X$, yield
\begin{align*}
    \E W_\gamma \le 2 \E R_\gamma
    &\le2\E[\rho_I b_\gamma]
      =2(\E\rho_I)(\E b_\gamma)
      \le2B_V\norm{A}_\frob\,\E\rho_X~.
\end{align*}

Combining with~\cref{eq:uniform_expectation_diagonal,eq:uniform_offdiag_expectation}, we obtain
\begin{align*}
    \E\sup_f|D_f+O_f|
    \le\E D+4\E_\gamma\E W_\gamma
    \le10B_V\norm{A}_\frob\,\E\rho_X~,
\end{align*}
which proves the first part \cref{eq:uniform_bilinear_expectation} of the theorem. \newline 

For the high-probability bound~\cref{eq:multiclass_vector_bilinear} of the theorem, fix $p\ge1$ and set $d_p=\rho_X+B_F\sqrt p$.
This denominator is positive and does not depend on the partition $I$. Apply
\cref{lem:bounded_empirical_comparison} with independent random variables $(X_i, V_i)$, functions
$(x,v)\mapsto\langle f(x),v\rangle$, and weights $A_{ii}$. These functions are
bounded by $B_FB_V$, thus we obtain, recalling the definitions of $D, R_D$ in~\cref{eq:uniform_RD_def}, 
\begin{align*}
    \norm{(D-2R_D)_+}_{L_p}\le C B_FB_V\norm{A}_\frob\sqrt p~.
\end{align*}
Since $D\le2R_D+(D-2R_D)_+$ and $R_D\le\rho_X B_V\norm{A}_\frob$, we obtain after combining and taking moments
\begin{align}\label{eq:multiclass_diagonal_moment}
    \left\|\frac{D}{d_p}\right\|_{L_p}
    \le2B_V\norm{A}_\frob
        +\frac{\norm{(D-2R_D)_+}_{L_p}}{B_F\sqrt p}
    \le C B_V\norm{A}_\frob~.
\end{align}
(All inequalities involving $d_p$ hold pointwise before moments are taken; thus no
independence of $\rho_X$ from the data is assumed.)

For a fixed partition $I$, recalling the definitions of $c_i, b_\gamma, R_\gamma$ in~\cref{eq:uniform_offdiag_concentration_def} and $W_\gamma$ in~\cref{eq:unform_offdiag_Wgamma_def}, apply \cref{lem:bounded_empirical_comparison}
conditionally on $V_{I^c}$ with weights $\norm{c_i}_2$ and functions
\begin{align*}
    g_f(i,x)=\begin{cases}
        \langle c_i/\norm{c_i}_2,f(x)\rangle &: \quad c_i\ne0~,\\
        0 &: \quad c_i=0~.
    \end{cases}
\end{align*}
These are functions of the independent inputs $(i,X_i)$, bounded by $B_F$ and
centered under the conditioning. Writing $H_\gamma=(W_\gamma-2R_\gamma)_+$, the last part of \cref{lem:bounded_empirical_comparison} gives
\begin{align*}
    \E\left[H_\gamma^p\mid V_{I^c}\right]^{1/p}
    \le C B_F b_\gamma\sqrt p~,
    \qquad
    \norm{H_\gamma}_{L_p}\le C B_F\sqrt p\,\norm{b_\gamma}_{L_p}~.
\end{align*}
Here the second inequality follows by raising the first to the $p$-th power and
averaging over $V_{I^c}$. Using the inequality $R_\gamma\le\rho_X b_\gamma$ established earlier and
$W_\gamma\le2R_\gamma+H_\gamma$, we obtain
\begin{align*}
    \left\|\frac{W_\gamma}{d_p}\right\|_{L_p}
    \le2\norm{b_\gamma}_{L_p}
        +\frac{\norm{H_\gamma}_{L_p}}{B_F\sqrt p}\le C\norm{b_\gamma}_{L_p}
    \le C B_V\norm{A}_\frob\sqrt p~,
\end{align*}
where the last step uses \cref{lem:multiclass_vector_coefficients} with the submatrix
$A_{I,I^c}$, whose Frobenius norm is at most $\norm{A}_\frob$.

Because $d_p$ is independent of $\gamma$, convexity and~\cref{eq:uniform_offdiag_expectation} give
\begin{align*}
    \left\|\frac{\sup_f|O_f|}{d_p}\right\|_{L_p}
    \le4\E_\gamma\left\|\frac{W_\gamma}{d_p}\right\|_{L_p}
    \le C B_V\norm{A}_\frob\sqrt p~.
\end{align*}
Combining this with \cref{eq:multiclass_diagonal_moment} and since $p\ge1$, we obtain
\begin{align*}
    \left\|\frac{\sup_f|D_f+O_f|}{\rho_X+B_F\sqrt p}\right\|_{L_p} = \left\|\frac{\sup_f|D_f+O_f|}{d_p}\right\|_{L_p} 
    \le C B_V\norm{A}_\frob\sqrt p~.
\end{align*}

Set $p=\log(1/\delta)$, which is at least one because $\delta<1/e$, and apply
Markov's inequality to the above nonnegative ratio on the left hand side. Except on an event of probability
at most $e^{-p}=\delta$, the ratio is at most $eC B_V\norm{A}_\frob\sqrt p$, and
multiplying by its denominator establishes the bound~\cref{eq:multiclass_vector_bilinear}, completing the proof of \cref{thm:uniform_bilinear_hw}.

\paragraph{Proof of \cref{thm:uniform_covariance}.} We now derive \cref{thm:uniform_covariance} using \cref{thm:uniform_bilinear_hw}. The argument is an extension of the proof of \cref{lem:covariance_weight_concentration} in \cref{subsec:covariance_upper_bound}. Set $k=1$ in \cref{thm:uniform_bilinear_hw}; then $\multiclassrademachernormalized_X(\cF) = \widehat{\mathfrak R}_X(\cF)$. By homogeneity, it suffices to prove \cref{thm:uniform_covariance} with $B_F=B_Y=1$: the
estimator and covariance scale by $B_FB_Y$, and the complexity scales by $B_F$.

Write $\rho=\widehat{\mathfrak R}_X(\mathcal F)$. For
$f\in\mathcal F$, let $\mu_f=\E f(X)$ and $\theta_f=\Cov(f(X),Y)$, and let
$\mu_Y=\E Y$. Each function in the centered class $\overline{\mathcal F}=\{f-\mu_f:f\in\mathcal
F\}$ is bounded by $2$. Applying the triangle inequality in
\cref{def:coefficient_empirical_rademacher} together with $|\mu_f|\le1$ and the bound
$\E_\eps|\sum_i\eps_i\alpha_i|\le\norm{\alpha}_2$ gives
\begin{align*}
    \widehat{\mathfrak R}_X(\overline{\mathcal F})\le\rho+1.
\end{align*}
The centered labels are also bounded in magnitude by $2$, and Cauchy-Schwarz gives
$|\theta_f|\le1$. \\ 

To align the observations with the independent pairs, let $P_M$ satisfy
$(P_My)_i=y_{M(i)}$ and define the matrix $A_M=A(w^\star)P_M\T$. Let
$J=\mathbf1_n\mathbf1_n\T/n$ and $\Pi=I_n-J$. Letting $\xi_f=(f(X_i)-\mu_f)_{i=1}^n$
and $\zeta=(Y_{M(i)}-\mu_Y)_{i=1}^n$, it follows that 
$Z_f(w^\star)=\xi_f\T\Pi A_M\Pi\zeta$.

Since $M$ is a feasible matching, $\tr(A_M)=1$. Write $s=\sum_e w_e^\star$ and define the matrix 
\begin{align*}
    \bar A=\Pi A_M\Pi+JA_MJ
            =\Pi A_M\Pi+\frac{s}{n}J~.
\end{align*}
The matrix $\bar A$ is deterministic because the graph and matching are independent of
the sample. Furthermore, since $J, \Pi$ are complementary orthogonal projections,
\begin{align}
    \tr(\bar A)&=\tr\left(A_M(\Pi+J) \right)=1~, \notag  \\ 
    \norm{\bar A}_\frob^2 
    &=\norm{\Pi A_M\Pi}_\frob^2+\norm{JA_MJ}_\frob^2
      \le\norm{A_M}_\frob^2= \norm{w^\star}_2^2~. \label{eq:Acircwstar}
\end{align}
Here the inequality follows because the four blocks obtained by inserting $J$ or $\Pi$ on
each side of $A_M$ are orthogonal in the Frobenius inner product, and $\bar A$ retains exactly two of them. Also note that $\norm{J}_\frob=\tr(J)=1$ and $|s|\le\sqrt{|E|}\, \norm{w^\star}_2 \le
n \norm{w^\star}_2$. \\

Both claims in \cref{thm:uniform_covariance} now follow from the same argument using \cref{thm:uniform_bilinear_hw}. 
Indeed, since $Z_f(w^\star)=\xi_f\T \bar A\zeta-(s/n)\xi_f\T J\zeta$ and
$|\theta_f|\le1$, we have 
\begin{align}\label{eq:uniform_covariance_centering_reduction}
    \sup_{f\in\mathcal F} \left|Z_f(w^\star)-\theta_f \right|
    \le \sup_{f\in\mathcal F} \left|\xi_f\T \bar A \zeta-\theta_f \right| +\frac{|s|}{n}\left( \sup_{f\in\mathcal F} \left|\xi_f\T J \zeta-\theta_f \right| +1\right)~.
\end{align}
(Here the matrix $J$ controls the correction due to centering with empirical vs true means: writing
$\Delta_f=n^{-1}\sum_i f(X_i)-\mu_f$ and $\Delta_Y=n^{-1}\sum_jY_j-\mu_Y$, we
have $\xi_f\T J\zeta=n\Delta_f\Delta_Y$.)

We now apply \cref{eq:uniform_bilinear_expectation} of \cref{thm:uniform_bilinear_hw} with $k=1$ to the centered
class $\overline{\cF}$ and centered labels, with matrices $\bar A$ and $J$. The true pairs are
i.i.d.\ and both matrices have trace one, so the expectation terms in \cref{eq:uniform_bilinear_expectation} both equal $\theta_f$ here. Thus by \cref{eq:Acircwstar}, 
\begin{align*}
    \E \sup_{f\in\mathcal F} \left|\xi_f\T \bar A \zeta-\theta_f \right| \le C\norm{w^\star}_2 \left(\E\rho+1 \right)~,
    \qquad \E \sup_{f\in\mathcal F} \left|\xi_f\T J \zeta-\theta_f \right| \le C \left(\E\rho+1 \right)~.
\end{align*}
Taking expectations in \cref{eq:uniform_covariance_centering_reduction} and
using $|s|/n\le \norm{w^\star}_2$ now yields
\begin{align}\label{eq:uniformcov_expectation_pf}
\E \sup_{f\in\mathcal F} \left|Z_f(w^\star)-\theta_f \right| \le C\norm{w^\star}_2 \left(\E\rho+1 \right)~.
\end{align}

For the high-probability claim~\cref{eq:uniform_covariance_graph_bound}, apply~\cref{eq:multiclass_vector_bilinear} in \cref{thm:uniform_bilinear_hw} to the same
centered observations and the same two matrices, each with failure probability
$\delta/2$. We obtain with
probability at least $1-\delta$,
\begin{align*}
\sup_{f\in\mathcal F} \left|\xi_f\T \bar A \zeta-\theta_f \right| &\le C \norm{w^\star}_2 \left(\rho\sqrt{\log(1/\delta) } + \log(1/\delta) \right)~, \\
 \sup_{f\in\mathcal F} \left|\xi_f\T J \zeta-\theta_f \right| &\le C \left(\rho\sqrt{\log(1/\delta)}+ \log(1/\delta) \right)~.
\end{align*}
Substituting into \cref{eq:uniform_covariance_centering_reduction} and using
$|s|/n\le \norm{w^\star}_2$ gives
\begin{align}\label{eq:uniformcov_prob_pf}
    \sup_{f\in\mathcal F} \left|Z_f(w^\star)-\theta_f \right|
    \le C \norm{w^\star}_2 \left(\rho\sqrt{ 
\log(1/\delta)}+ 
\log(1/\delta) \right).
\end{align}
Finally, \cref{lem:geom_opt} gives $\norm{w^\star}_2=(u\T L^\dagger u)^{-1/2}$. Combining with~\cref{eq:uniformcov_expectation_pf,eq:uniformcov_prob_pf} and scaling appropriately by the
factors $B_F,B_Y$ as discussed initially now concludes the proof of
\cref{thm:uniform_covariance}.

\subsection{Supporting complexity and moment bounds}\label{sec:supporting}

Here we prove the supporting results used in the proof above. 
To keep the empirical class complexity in the final bound of \cref{thm:uniform_bilinear_hw}, we compare an
empirical process with its Rademacher average on the same sample. This was done via the following lemma. This lemma is a direct consequence of the standard symmetrization argument \cite{ledoux2011probability, van1996weak}, combined with McDiarmid's inequality in the form \cref{eq:multiclass_bounded_differences,eq:multiclass_bounded_diff_moments}. 
\begin{lemma}[Empirical-process
comparison]\label{lem:bounded_empirical_comparison}
Let $U_1,\ldots,U_m$ be independent random variables and let $\mathcal G$ be a
nonempty class of real-valued functions satisfying $\sup_{g\in\mathcal
G}|g(U_i)|\le B$ almost surely for every $i$, where $B>0$. For deterministic
weights $a_1,\ldots,a_m$, define
\begin{align*}
    Z&=\sup_{g\in\mathcal G}\left|\sum_i a_i\bigl(g(U_i)-\E
    g(U_i)\bigr)\right|~, \qquad
    R=\E_\eps\sup_{g\in\mathcal G}\left|\sum_i\eps_i a_i g(U_i)\right|~,
\end{align*}
where the $\eps_i \in \{-1,+1\}$ are independent Rademacher signs, independent of the sample. Then $\E Z \le 2 \E R$, and for every $t\ge0$, with probability at least $1-2e^{-t}$,
\begin{align*}
    Z\le2R+C B\left(\sum_i a_i^2\right)^{1/2}\sqrt t~.
\end{align*}
Furthermore, for every $p\ge1$,
\begin{align}
    \norm{(Z-2R)_+}_{L_p}
    \le C B\left(\sum_i a_i^2\right)^{1/2}\sqrt p~. \notag 
\end{align}
\end{lemma}




The following bound controls the vector coefficients that appear after
partitioning the pair indices. It is a straightforward consequence of McDiarmid's inequality, in the form \cref{eq:multiclass_bounded_diff_moments}, and also follows from Theorem 3.5 of \cite{pinelis1994optimum}. We include a proof via \cref{eq:multiclass_bounded_diff_moments} for completeness.

\begin{lemma}[Norm of random vector
coefficients]\label{lem:multiclass_vector_coefficients}
Let $V_1,\ldots,V_s\in\R^k$ be independent centered vectors with
$\norm{V_j}_2\le B$ almost surely, and let $T\in\R^{r\times s}$ be
deterministic. For every $p\ge1$,
\begin{align}\label{eq:multiclass_vector_coefficients}
    \left\|\Bigg(\sum_{i=1}^r
    \Big\|\sum_{j=1}^s T_{ij}V_j\Big\|_2^2\Bigg)^{1/2}\right\|_{L_p}
    \le C B\norm{T}_\frob\sqrt p~.
\end{align}
\end{lemma}
Note that independence is required
only among the vectors $V_j$. No independence assumption on their coordinates is
needed.

\begin{proof}[Proof of \cref{lem:multiclass_vector_coefficients}]
We bound the second moment of the coefficient norm and then apply bounded
differences to obtain its higher moments. Let $H_T=(\sum_i\norm{\sum_j
T_{ij}V_j}_2^2)^{1/2}$. Independence and centering cancel all cross terms with
distinct $j$, giving
\begin{align*}
    \E H_T^2
    =\sum_{i,j}T_{ij}^2\E\norm{V_j}_2^2
    \le B^2\norm{T}_\frob^2~.
\end{align*}
Hence $\E H_T\le B\norm{T}_\frob$. If $V_j$ is replaced by $V'_j$, the reverse
triangle inequality in the product Euclidean space bounds the change in $H_T$ by
\begin{align*}
    \left(\sum_i T_{ij}^2\norm{V_j-V'_j}_2^2\right)^{1/2}
    \le2B\norm{T_{\cdot,j}}_2~,
\end{align*}
where $T_{\cdot,j}$ is the $j$-th column of $T$. The sum of the squared
bounded-difference constants is therefore at most $4B^2\norm{T}_\frob^2$. \cref{eq:multiclass_bounded_diff_moments} therefore gives
$\norm{H_T}_{L_p}\le B\norm{T}_\frob+C B\norm{T}_\frob\sqrt p$, which proves
\cref{eq:multiclass_vector_coefficients} for $p\ge1$.
\end{proof}

\subsection{Proofs for multiclass classification}\label{app:multiclass_proofs}

This subsection proves the results of \cref{sec:multiclass_shuffled_learning},
in the notation introduced there. To analyze the algorithm, write $m_h=\E f_2(h(X))$,
$\widehat m_h=\frac1n\sum_i f_2(h(X_i))$, $q = \E Y$. Define
\begin{align}\label{eq:multiclass_trace_covariance}
\theta_h = \E\langle f_2(h(X))-m_h,Y-q\rangle~.
\end{align}
The population loss decomposes as
\begin{align}\label{eq:multiclass_population_risk}
    \popl(h)
    =\E f_1(h(X))+\langle m_h,q\rangle+\theta_h~.
\end{align}
Applying \cref{eq:pseudo_label_moment} coordinatewise across $1 \le r \le k$ and summing gives
\begin{align}\label{eq:multiclass_graph_estimators}
    \widehat{\popl}_G(h)
    &=
    \frac1n\sum_{i=1}^n f_1(h(X_i))
    +\langle\widehat m_h,\widehat q\rangle
    +\widehat C_G(h)~,
\end{align}
where we define the graph covariance estimator
\begin{align*}
\widehat C_G(h)
&=
\sum_{(i,j)\in E}w^\star_{ij}
    \big\langle f_2(h(X_i))-\widehat m_h,
            Y_j-\widehat q \big\rangle~.
\end{align*}

We are now ready to prove \cref{thm:affine_learning_multiclass}.

\begin{proof}[Proof of \cref{thm:affine_learning_multiclass}]
We first prove 1). We use the notation of the proof of
\cref{thm:affine_learning}, including $r=(u\T L^\dagger u)^{-1/2}$ and
$t=4\log(1/\delta)$. Recall that by
\cref{eq:multiclass_population_risk,eq:multiclass_graph_estimators}, we have
\begin{align*}
\popl(h) = \mu_{1,h}+\langle m_h,q\rangle+\theta_h ~,\qquad \widehat{\popl}_G(h)
= \widehat\mu_{1,h} + \langle\widehat m_h,\widehat q\rangle + \widehat C_G(h)~.
\end{align*}
Therefore
\begin{align}\label{eq:affinelearn_multiclass_init}
\left| \widehat{\popl}_G(h) - \popl(h) \right| \le \left| \widehat C_G(h) - \theta_h \right| +
\left| \widehat\mu_{1,h} - \mu_{1,h} \right| + \left| \langle\widehat
m_h,\widehat q\rangle - \langle m_h, q\rangle \right|~.
\end{align}

We first control the difference in the graph covariance estimator and the population covariance, $\widehat C_G(h) - \theta_h$. 
Let $K$ be the $n \times n$ matrix given by $K_{ij}=A_{i,M(j)}$ and let $D=\Pi
K\Pi$, where we recall that $\Pi = I_n - \one_n \one_n\T / n$. Since $\Pi$
subtracts the sample mean, letting $Z_j = Y_{M(j)}$, we have
\begin{equation}\label{eq:multiclasscov_transform}
\begin{aligned}
\widehat C_G(h) = \sum_{(i,j)\in E}w^\star_{ij} \left\langle f_2(h(X_i))-\widehat
m_h,Y_j-\widehat q \right\rangle &= \sum_{1 \le i,j \le n} K_{ij} \left\langle
f_2(h(X_i))-\widehat m_h,Z_j-\widehat q \right\rangle \\
&= \sum_{1 \le i,j \le n} D_{ij} \langle f_2(h(X_i)), Z_j \rangle~.
\end{aligned}
\end{equation}
Since $D\one = \one\T D =0$, it follows that
\[ \widehat C_G(h) = \sum_{1 \le i,j \le n} D_{ij} \langle f_2(h(X_i)), Z_j \rangle =
\sum_{1 \le i,j \le n} D_{ij} \langle f_2(h(X_i))-m_h,Z_j-q\rangle~. \]
Moreover, $\|D\|_{\frob}\le\|K\|_{\frob}=\|A\|_{\frob}=r$.

We now apply \cref{thm:uniform_bilinear_hw} to the centered function class $\{f_2 \circ
h - m_h : h \in \hyps\}$ and the centered labels $V_j=Y_{M(j)}-q = Z_j-q$. We first
consider the conditions of the theorem. We have
\[ \|f_2(h(X_i))-m_h\|_2\le2B_2~,\qquad \|V_j\|_2\le\sqrt2~.\]
Also observe that
\begin{align*}
\multiclassrademachernormalized_X\left( \{f_2 \circ h - m_h : h \in \hyps\}
\right) \le \multiclassrademachernormalized_X\left( f_2 \circ \hyps \right) +
B_2~,
\end{align*}
which follows because for every valid $a_1,\ldots,a_n$,
\begin{align*}
\E_\eps\sup_h
\left|\sum_i\eps_i\langle a_i,m_h\rangle\right|
&\le B_2\,\E_\eps
\left\|\sum_i\eps_i a_i\right\|_2 \le
B_2\left(\sum_i\|a_i\|_2^2\right)^{1/2}
\le B_2~.
\end{align*}
Now consider $\E \widehat C_G(h)$. By \cref{eq:multiclasscov_transform}, we have
\begin{align*}
\E \widehat C_G(h) = \tr(D) \theta_h~.
\end{align*}
By definition of $D$ and $\Pi$,
\[ \tr(D) = \tr(K)-\frac1n\mathbf1^{\T} K\mathbf1 = 1-\frac{s}{n} \qquad
\text{where} \qquad s=\sum_{e\in E}w^\star_e~. \]
Since $\|w^\star\|_2=r$ and $|E|\le n^2$, the Cauchy-Schwarz inequality gives
\[ \frac{|s|}{n} \le \frac{\sqrt{|E|}\,\,\|w^\star\|_2}{n} \le r~. \]
Furthermore, by Cauchy-Schwarz and the earlier bounds,
\[ |\theta_h| \le \E\big[ \|f_2(h(X))-m_h\|_2\,\|Y-q\|_2 \big] \le2\sqrt2 B_2~.
\]
Thus for any $h \in \hyps$,
\[ \left| \E \widehat C_G(h) - \theta_h \right|=
\left|\tr(D)\theta_h-\theta_h\right| = \frac{|s|}{n}|\theta_h| \le2\sqrt2 B_2r~.
\]
Therefore combining \cref{thm:uniform_bilinear_hw} with failure probability
$\delta/8$ with the preceding bounds yields that with probability at least
$1-\delta/8$,
\begin{align}\label{eq:affinelearn_multiclass_cov}
\sup_h \left|\widehat C_G(h)-\theta_h \right| \le \sup_h \left|\widehat
C_G(h)-\E \widehat C_G(h) \right| + C B_2 r \le Cr\left(
\multiclassrademachernormalized_X\left( f_2 \circ \hyps \right) \sqrt
t+B_2t\right)~.
\end{align}
Here since $t\ge1$, the bias which is at most $C B_2 r$ and the $B_2\sqrt t$
term from centering the function class are both absorbed into the $B_2t$ term.

Next, we control the difference
\begin{align*}
\left| \langle\widehat m_h,\widehat q\rangle - \langle m_h, q\rangle \right| \le
\left| \langle\widehat m_h - m_h , q\rangle \right| + \left| \langle \widehat
m_h, \widehat q - q \rangle \right| ~.
\end{align*}
For the first term, note since $\|q\|_2\le1$ and $\|f_2(h(x))\|_2\le B_2$, we
have $|\langle f_2(h(x)), q \rangle |\le B_2$. Moreover,
\[
\rademachernormalized_X \Big( \langle f_2(h(x)), q \rangle \Big)\le
\multiclassrademachernormalized_X(f_2 \circ \hyps)~,
\]
which follows by considering any scalar coefficients $\alpha_1,\ldots,\alpha_n$
with $\sum_i\alpha_i^2\le1$ in \cref{def:coefficient_empirical_rademacher} and
taking $a_i=\alpha_iq$ in \cref{def:multiclass_vector_complexity}.
\cref{lem:bounded_empirical_comparison} therefore gives with probability at
least $1-\delta/4$,
\begin{align*}
\sup_{h\in\hyps}
\left| \langle\widehat m_h - m_h , q\rangle \right| &\le
2\E_\eps\sup_{h\in\hyps}
\left|
\frac1n\sum_i\eps_i
\langle f_2(h(X_i)),q\rangle
\right|
+CB_2\sqrt{\frac tn}\\
&\le
\frac{2}{\sqrt n}\,
\multiclassrademachernormalized_X(f_2\circ\hyps)
+CB_2\sqrt{\frac tn}~.
\end{align*}
For the second term, $\|\widehat m_h\|_2\le B_2$ for every $h \in \hyps$, so
with probability at least $1-\delta/8$,
\[
\sup_h \left|\langle\widehat m_h,\widehat q-q\rangle \right| \le B_2\|\widehat
q-q\|_2 \le CB_2\sqrt{\frac tn}~.
\]
Here we used that $\|\widehat q-q\|_2\le C {\sqrt \frac{t}{n}}$ with probability
at least $1-\delta/8$. This follows by noting that from independence, we have
\begin{align*}
\E\norm{\widehat q-q}_2^2 = \frac1n\E\norm{Y-q}_2^2 =
\frac{1-\norm{q}_2^2}{n}\le\frac1n~.
\end{align*}
Thus $\E\norm{\widehat q-q}_2\le n^{-1/2}$. Replacing one label changes this
norm by at most $\sqrt{2}/n$, so an application of McDiarmid's bounded
differences inequality \cite{mcdiarmid1989bounded} (see the display
\cref{eq:multiclass_bounded_differences}), with failure probability $\delta/8$,
proves the high-probability bound. Combining these bounds gives with probability
at least $1-\delta/2$,
\begin{align}\label{eq:affinelearn_multiclass_prod}
\sup_{h \in \hyps} \left| \langle\widehat m_h,\widehat q\rangle - \langle m_h,
q\rangle \right| \le \frac{C}{\sqrt{n}} \left(
\multiclassrademachernormalized_X(f_2\circ\hyps) + B_2 \sqrt{t} \right)~.
\end{align}

Finally, applying \cref{lem:bounded_empirical_comparison} to the scalar-valued class $f_1\circ\hyps$ and
taking coefficients $\alpha_i=1/\sqrt n$ in the coefficient-normalized
complexity, gives, with probability at least $1-\delta/4$,
\begin{align}\label{eq:affinelearn_multiclass_mean}
\sup_{h\in\hyps} \left|\widehat\mu_{1,h}-\mu_{1,h} \right| \le \frac{2}{\sqrt n}
\multiclassrademachernormalized_X(f_1\circ\hyps) + CB_1\sqrt{\frac{t}n}~.
\end{align}

We now combine the bounds
\cref{eq:affinelearn_multiclass_cov,eq:affinelearn_multiclass_prod,%
eq:affinelearn_multiclass_mean} via a union bound with
\cref{eq:affinelearn_multiclass_init}, yielding
\cref{eq:affine_uniform_bound_multiclass}, since $t=4\log(1/\delta)$. The rest
of the theorem follows identically as in the proof of
\cref{thm:affine_learning}, now using \cref{lem:multiclass_contraction}
and part 1) of this theorem.
\end{proof}

Finally, we prove the complexity bound for classes of finite Natarajan
dimension.

\begin{proof}[Proof of \cref{lem:mauermulticlassrademacher_natarajanbd}]
Fix the sample $X$. For $v = (\bar h(X_1), \ldots, \bar h(X_n))$, let $S_v =
\sum_i\alpha_i\eps_{i,\bar h(X_i)}$. Note for every fixed $\alpha$ with
$\|\alpha\|\le 1$, each sum $\sum_i\alpha_i\eps_{i,\bar h(X_i)}$ is
centered sub-Gaussian with variance proxy at most 1, where $\eps_{i, \bar
h(X_i)}$ is the Rademacher sign in row $i$, column $\bar h(X_i) \in [k]$.
Furthermore, there are only $S_\hyps(n)$ possible labelings $(\bar h(X_1),
\ldots, \bar h(X_n))$. Therefore, with expectations in the following over the
signs, we have
\begin{align*}
\E \max_{v = (\bar h(X_1), \ldots, \bar h(X_n))} S_v
&\le\frac1\lambda\log\E e^{\lambda\max_v S_v} \le\frac1\lambda\log\sum_v 
\E e^{\lambda S_v} \le\frac{\log S_\hyps(n)}{\lambda}+\frac{\lambda}{2}~.
\end{align*}
In particular, choosing $\lambda=\sqrt{2\log S_\hyps(n)}$ yields
\[
\E \sup_h \sum_i\alpha_i\eps_{i,\bar h(X_i)} \le\sqrt{2\log S_\hyps(n)}~.
\]
The second inequality in the statement of the lemma
is~\cref{eq:multiclass_natarajan_growth}.
\end{proof}

\section{Proofs for \texorpdfstring{\cref{sec:lower_bounds}: Lower
Bounds}{Section \ref{sec:lower_bounds}}}\label{app:proofs_lower}

The proofs in this appendix compare distributions through the chi-square
divergence and the total variation distance, defined in
\cref{eq:block_chi_square_definition,eq:block_tv_chi_square}.

\subsection{Lower bounds for covariance estimation and learning with
data-independent graphs}\label{sec:proofs_lower_data_independent}

Here we prove \cref{thm:block_regular_lower} and \cref{thm:degree_sequence_exchange_cycle_lower}. To this end we first prove \cref{lem:block_cycle_index}. Analogous results have appeared in \cite{bai2005broken, jiao2025broken}; here we provide a self-contained proof.
\begin{proof}[Proof of \cref{lem:block_cycle_index}]
Let $\omega = \sigma \tau^{-1}$. 
If $c_k(\omega)$ is the number of cycles of length $k$
in $\omega$, then we claim
\[
    \det(I-tP_\omega)
    =
    \det(I-tP_\sigma P_{\tau}\T)
    =
    \prod_{k=1}^b(1-t^k)^{c_k(\omega)}~,
\]
which is exactly~\cref{eq:block_cycle_index_identity}. Indeed, after permuting coordinates, $P_\omega$ is block diagonal with one block
for each cycle of $\omega$. A cycle of length $k$ contributes the $k\times k$
cyclic shift matrix $C_k$, whose eigenvalues are the $k$th roots of unity. Hence
\[
    \det(I-tC_k)
    =
    \prod_{\zeta^k=1}(1-t\zeta)
    =
    t^k \prod_{\zeta^k=1}(t^{-1}-\zeta)
    =
    t^k (t^{-k}-1)
    =
    1-t^k.
\]
Multiplying this contribution over all cycles of $\omega$ gives the displayed
identity. 

Now suppose that $\sigma$ and $\tau$ are independent and uniform. Then the relative permutation $\omega$ is also uniform on $S_b$. Thus the determinant average has become a purely combinatorial average
over the cycle counts of a uniform permutation; by~\cref{eq:block_cycle_index_identity}, the left-hand side of \cref{eq:block_cycle_index_exact} is
\[
    \E_{\omega\sim S_b}
    \prod_{k=1}^b (1-t^k)^{-c_k(\omega)}~.
\]
We now evaluate this average using the cycle-index generating function of the
symmetric groups. We recall its short derivation. Fix nonnegative integers
$(m_1,\ldots,m_b)$ satisfying
\[
    \sum_{k=1}^b k m_k=b~.
\]
The number of permutations in $S_b$ with exactly $m_k$ cycles of length $k$ for
each $k$ is
\[
    \frac{b!}{\prod_{k=1}^b k^{m_k}m_k!}~.
\]
Indeed, one may first arrange the $b$ labels in a line, cut the line into blocks
of sizes prescribed by the cycles, read each block cyclically, and then quotient
by the $k$ cyclic rotations of each $k$-cycle and by the $m_k!$ reorderings of
cycles with the same length. Therefore, for any sequence $(a_k)_{k\ge1}$,
\begin{align*}
    \E_{\omega\sim S_b}
    \prod_{k=1}^b a_k^{c_k(\omega)}
    =
    \sum_{\substack{m_1,\ldots,m_b\ge0\\ \sum_k km_k=b}}
    \prod_{k=1}^b
    \frac{1}{m_k!}
    \left(\frac{a_k}{k}\right)^{m_k}~.
\end{align*}
Multiplying by $z^b$ and summing over all $b\ge0$ absorbs the constraint
$\sum_k k m_k=b$ into the power of $z$: each cycle-count vector
$(m_1,m_2,\ldots)$ contributes with total power $z^{\sum_k k m_k}$. Therefore 
\begin{align*}
    \sum_{b\ge0} z^b
    \E_{\omega\sim S_b}
    \prod_{k\ge1} a_k^{c_k(\omega)}
    &=
    \sum_{m_1,m_2,\ldots\ge0}
    \prod_{k\ge1}
    \frac{1}{m_k!}
    \left(\frac{a_kz^k}{k}\right)^{m_k} \\
    &=
    \prod_{k\ge1}
    \sum_{m\ge0}
    \frac{1}{m!}
    \left(\frac{a_kz^k}{k}\right)^m \\
    &=
    \prod_{k\ge1}
    \exp\left\{\frac{a_kz^k}{k}\right\} \\
    &=
    \exp\left\{
    \sum_{k\ge1}\frac{a_kz^k}{k}
    \right\}~.
\end{align*}
This is the so-called cycle-index generating function. Substituting
$a_k=(1-t^k)^{-1}$ yields
\begin{align*}
    \sum_{b\ge0} z^b
    \E_{\omega\sim S_b}
    \prod_{k=1}^b (1-t^k)^{-c_k(\omega)}
    &=
    \exp\left\{
    \sum_{k\ge1}\frac{z^k}{k(1-t^k)}
    \right\} \\
    &=
    \exp\left\{
    \sum_{r\ge0}\sum_{k\ge1}\frac{(zt^r)^k}{k}
    \right\} \\
    &=
    \prod_{r\ge0}(1-zt^r)^{-1}~.
\end{align*}
By (a specialization of) Cauchy's $q$-binomial theorem
\cite[cf.][Eq.~(1.3.2)]{gasperRahman2004basic},
\[
    \prod_{r\ge0}(1-zt^r)^{-1}
    =
    \sum_{b\ge0} z^b
    \prod_{k=1}^b (1-t^k)^{-1}~.
\]
Comparing coefficients of $z^b$ proves \cref{eq:block_cycle_index_exact}.

For \cref{eq:block_cycle_index_bound}, use $-\log(1-x)\le 2x$ for $0\le
x\le1/2$. Then, for $0\le t\le1/2$,
\begin{align*}
    \log\prod_{k=1}^b(1-t^k)^{-1}
    =
    \sum_{k=1}^b -\log(1-t^k)
    \le
    2\sum_{k=1}^b t^k
    \le
    \frac{2t}{1-t}
    \le
    4t~.
    &\qedhere
\end{align*}
\end{proof}

We are now ready to prove \cref{thm:block_regular_lower}.

\begin{proof}[Proof of \cref{thm:block_regular_lower}]
Write $B=n/b$ for the number of blocks, and decompose $G$ as a disjoint union
of $B$ complete bipartite graphs $K_{b,b}$. Thus the vertices are partitioned
into blocks
\[
    U=U_1\cup\cdots\cup U_B,
    \qquad
    V=V_1\cup\cdots\cup V_B,
\]
with $\abs{U_i}=\abs{V_i}=b$, and the edge set is
\[
    E=\bigcup_{i=1}^B U_i\times V_i~.
\]
Every perfect matching of $G$ is obtained by choosing, independently in each
block, a uniformly random matching between $U_i$ and $V_i$.

Set
\[
    \theta=\frac{1}{4\sqrt B}
    =
    \frac14\sqrt{\frac{b}{n}}~.
\]
Let $\pi$ be the prior that, for each block, samples an independent uniformly random perfect
matching (equivalently a uniformly random permutation of $[b]$). Write $\overline P_{\theta,\pi}$ for the resulting
law when the matched pairs $X_i, Y_{M(i)}$ have correlation $\theta$, and let $P_0$ denote the null law corresponding to correlation 0 (which does not depend on the permutation).

For one block $K_{b,b}$ and a permutation $\sigma\in S_b$, let
$P_{\theta,\sigma}^{(b)}$ be the centered Gaussian law of the one-block
observation vector
\[
    Z^{(b)}=(X_1,\ldots,X_b,Y_1,\ldots,Y_b)
\]
with covariance matrix
\[
    \Sigma_{\theta,\sigma}^{(b)}
    =
    \begin{pmatrix}
    I_b & \theta P_\sigma \\
    \theta P_\sigma\T & I_b
    \end{pmatrix}~,
\]
where $P_\sigma$ is the corresponding permutation matrix. Let $P_0^{(b)}$ be the corresponding one-block null law, and define the likelihood ratio
\[
    L_{\theta,\sigma}^{(b)}
    =
    \frac{dP_{\theta,\sigma}^{(b)}}{dP_0^{(b)}}~.
\]
The one-block mixture law under a uniformly random hidden matching represented by $\sigma$ is
\[
    Q_{\theta,b}
    =
    \E_{\sigma\sim S_b} P_{\theta,\sigma}^{(b)}
    =
    \frac{1}{b!}\sum_{\sigma\in S_b}P_{\theta,\sigma}^{(b)}~.
\]
Its likelihood ratio relative to $P_0^{(b)}$ is
\begin{align}
    \overline L_{\theta,b}
    =
    \frac{dQ_{\theta,b}}{dP_0^{(b)}}
    =
    \E_{\sigma\sim S_b} L_{\theta,\sigma}^{(b)}
    =
    \frac{1}{b!}
    \sum_{\sigma\in S_b}L_{\theta,\sigma}^{(b)}~.
    \label{eq:block_mixture_likelihood}
\end{align}
Since $\pi$ samples an independent uniform permutation for each block,
\[
    \overline P_{\theta,\pi}
    =
    Q_{\theta,b}^{\otimes B}~,
    \qquad
    P_0
    =
    (P_0^{(b)})^{\otimes B}~.
\]
Thus if $Z_i$ denotes the data in block $i$, then
\[
    \overline L_{\theta,\pi}(Z)
    =
    \frac{d\overline P_{\theta,\pi}}{dP_0}(Z)
    =
    \prod_{i=1}^B \overline L_{\theta,b}(Z_i)~.
\]
We now bound $\TV(\overline P_{\theta,\pi},P_0)$. By
\cref{eq:block_tv_chi_square}, it suffices to bound the chi-square divergence
$
    \chi^2(\overline P_{\theta,\pi},P_0).
$
Using \cref{eq:block_chi_square_definition} and the block factorization of
$\overline L_{\theta,\pi}$,
\begin{align}
    1+\chi^2(\overline P_{\theta,\pi},P_0)
    =
    \E_0[\overline L_{\theta,\pi}^2]
    =
    \left(
    \E_{0,b}[\overline L_{\theta,b}^2]
    \right)^B~,
    \label{eq:block_chi_square_tensorization}
\end{align}
where $\E_{0,b}$ denotes expectation under $P_0^{(b)}$. Thus the remaining task
is to bound the one-block second moment.

Expanding the square in the one-block second moment and using
\cref{eq:block_mixture_likelihood} gives
\begin{align}
    \E_{0,b}[\overline L_{\theta,b}^2]
    =
    \E_{\sigma,\tau\sim S_b}
    \E_{0,b}\left[
    L_{\theta,\sigma}^{(b)}L_{\theta,\tau}^{(b)}
    \right]~.
    \label{eq:block_mixture_second_moment_expand}
\end{align}
For fixed $\sigma,\tau$, a Gaussian likelihood calculation gives
\begin{align}
    \E_{0,b}\left[
    L_{\theta,\sigma}^{(b)}L_{\theta,\tau}^{(b)}
    \right]
    =
    \det(I_b -\theta^2P_\sigma P_\tau\T)^{-1}~.
    \label{eq:block_fixed_pair_second_moment}
\end{align}
Indeed, if
\[
    K_\sigma
    =
    \begin{pmatrix}
    0 & P_\sigma \\
    P_\sigma\T & 0
    \end{pmatrix},
\]
then $\Sigma_{\theta,\sigma}^{(b)}=I_{2b}+\theta K_\sigma$ and
$K_\sigma^2=I_{2b}$. Evaluating the Gaussian integral for the product of the two
likelihood ratios yields
\[
    \det(I_{2b}-\theta^2 K_\sigma K_\tau)^{-1/2}.
\]
Since
\[
    K_\sigma K_\tau
    =
    \begin{pmatrix}
    P_\sigma P_\tau\T & 0 \\
    0 & P_\sigma\T P_\tau
    \end{pmatrix}
\]
and the two diagonal blocks have the same determinant, this is exactly
\cref{eq:block_fixed_pair_second_moment}.

Combining
\cref{eq:block_mixture_second_moment_expand,eq:block_fixed_pair_second_moment}
and then applying \cref{lem:block_cycle_index} gives
\[
    \E_{0,b}[\overline L_{\theta,b}^2]
    \le
    \exp(4\theta^2)~.
\]
\Cref{eq:block_chi_square_tensorization} therefore gives
\begin{align*}
    1+\chi^2(\overline P_{\theta,\pi},P_0)
    \le
    \exp(4B\theta^2)
    =
    e^{1/4}
    <
    2~.
\end{align*}
Therefore $\chi^2(\overline P_{\theta,\pi},P_0)<1$, and the initial TV to
chi-square reduction gives
\[
    \TV(\overline P_{\theta,\pi},P_0)
    \le
    \frac12
    \sqrt{\chi^2(\overline P_{\theta,\pi},P_0)}
    <
    \frac12~.
\]
Set $\eps=\theta/2$.
Now suppose, toward a contradiction, that
\[
    P_0(\abs{\widehat\theta}<\eps)>\frac34
\]
and, for every $M\in\cM(G)$,
\[
    P_{\theta,M}(\abs{\widehat\theta-\theta}<\eps)>\frac34~.
\]
Define the test $\phi=\ind\{\abs{\widehat\theta}\ge\eps\}$. Under $P_0$, its
type-I error is at most $1/4$. Under every $P_{\theta,M}$, the event
$\abs{\widehat\theta-\theta}<\eps$ implies $\abs{\widehat\theta}\ge\eps$, so its
type-II error is at most $1/4$. Averaging over $M\sim\pi$, the same type-II
bound holds under $\overline P_{\theta,\pi}$. Thus this test has total error at
most $1/2$ for testing $P_0$ against $\overline P_{\theta,\pi}$.

This contradicts Le Cam's inequality, since every test has total error at least
\[
    1-\TV(\overline P_{\theta,\pi},P_0)
    >
    \frac12~.
\]
Therefore at least one of the two success assertions fails. This is exactly the
claimed conclusion.
\end{proof}

\begin{proof}[Proof of \cref{thm:degree_sequence_exchange_cycle_lower}]
We build $G$ in two stages. The first stage is a block-disjoint graph: we
partition $U$ and $V$ into equally sized pairs of groups and place a complete
bipartite graph inside each pair. These complete bipartite pieces will be called the
\emph{base blocks}. The second stage adds filler edges between different base blocks,
only to raise the left degrees to the prescribed values.

To form the base blocks, group the left vertices by dyadic degree scale:
\[
    I_\ell=\{i:2^\ell\le d_i<2^{\ell+1}\},
    \qquad
    \ell=1,\ldots,\lceil \log_2 n\rceil~.
\]
For each nonempty bucket $I_\ell$, set
$
    h_\ell=2^{\ell-1}
$
and partition $I_\ell$ into groups of size $h_\ell$, except possibly for one
remaining group of smaller size. Let
$
    A_1,\ldots,A_R
$
be all resulting left base blocks, and choose a partition
$
    B_1,\ldots,B_R
$
of $V$ with $\abs{B_r}=\abs{A_r}$.

For every base block $A_r\subseteq I_\ell$, we have
$
    \abs{A_r}\le h_\ell\le d_i/2<d_i
$
for every $u_i\in A_r$. Thus the residual
\[
    b_i=d_i-\abs{A_r}
\]
is positive for every vertex. Also,
\[
    b_i
    =
    d_i-\abs{A_r}
    \le
    n-\abs{A_r}~.
\]
Hence $u_i$ has enough possible right endpoints outside its own base block,
to receive all of its $b_i$ filler edges.

We now add the filler edges. Choose a cyclic ordering
$r_1,\ldots,r_R$ of the base blocks. There are at least two base blocks: each
block $A_r$ satisfies
$
    \abs{A_r}\le d_i/2\le n/2
$
for its vertices. First add a base cycle of filler edges by choosing, for each
$a$, one left vertex in $A_{r_a}$ with remaining residual demand and one right
vertex in $B_{r_{a+1}}$, where $r_{R+1}=r_1$. This consumes one unit of residual
demand from each base block. Then, for every left vertex, add its remaining
filler edges to distinct right vertices outside its own base block, avoiding
duplicate edges with the same left endpoint. The inequality above guarantees
that this is possible.

Let
\[
    E_{\mathrm{base}}
    =
    \bigcup_{r=1}^R A_r\times B_r
\]
and let $E_{\mathrm{fill}}$ be the filler edges just constructed. Define
$
    G=(U\cup V,E_{\mathrm{base}}\cup E_{\mathrm{fill}}).
$
By construction, the left degree of every $u_i$ is exactly $d_i$.
\Cref{fig:degree_sequence_graph} illustrates the construction.

\begin{figure}[ht]
    \centering
    \begin{tikzpicture}[
        vertex/.style={circle, draw=black, fill=black, inner sep=0pt, minimum
        size=4.5pt},
        dense edge/.style={-, thin, black!35},
        cycle edge/.style={-, ultra thick, black},
        filler edge/.style={-, thick, black, dashed},
        set border/.style={draw=black!60, rounded corners=2mm, thin}
    ]

        \foreach \k/\y in {1/0,2/-0.5} {
            \coordinate (a1\k) at (0,\y);
            \coordinate (b1\k) at (6,\y);
        }
        \foreach \k/\y in {1/-1.3,2/-1.8} {
            \coordinate (a2\k) at (0,\y);
            \coordinate (b2\k) at (6,\y);
        }
        \foreach \k/\y in {1/-3.5,2/-4.0,3/-4.5,4/-5.0} {
            \coordinate (a3\k) at (0,\y);
            \coordinate (b3\k) at (6,\y);
        }
        \foreach \k/\y in {1/-5.8,2/-6.3,3/-6.8,4/-7.3} {
            \coordinate (a4\k) at (0,\y);
            \coordinate (b4\k) at (6,\y);
        }

        \foreach \i in {1,2} {
            \foreach \j in {1,2} {
                \draw[dense edge] (a1\i) -- (b1\j);
                \draw[dense edge] (a2\i) -- (b2\j);
            }
        }
        \foreach \i in {1,...,4} {
            \foreach \j in {1,...,4} {
                \draw[dense edge] (a3\i) -- (b3\j);
                \draw[dense edge] (a4\i) -- (b4\j);
            }
        }

        \draw[cycle edge] (a12) -- (b21);
        \draw[cycle edge] (a22) -- (6,-2.45);
        \draw[cycle edge] (0,-2.85) -- (b31);
        \draw[cycle edge] (a34) -- (b41);
        \draw[cycle edge] (a44) -- (b11);

        \draw[filler edge] (a11) -- (b33);
        \draw[filler edge] (a21) -- (b44);
        \draw[filler edge] (a32) -- (b12);
        \draw[filler edge] (a42) -- (b22);
        \draw[filler edge] (a41) -- (b32);

        \foreach \t/\btm in {0.25/-0.75,-1.05/-2.05,-3.25/-5.25,-5.55/-7.55} {
            \draw[set border] (-0.45,\t) rectangle (0.45,\btm);
            \draw[set border] (5.55,\t) rectangle (6.45,\btm);
        }
        \node at (0,-2.65) {$\vdots$};
        \node at (6,-2.65) {$\vdots$};

        \node[anchor=east] at (-0.6,-0.25) {$A_1(h_\ell)$};
        \node[anchor=east] at (-0.6,-1.55) {$A_2(h_\ell)$};
        \node[anchor=east] at (-0.6,-4.25) {$A_{R-1}(h_{\ell'})$};
        \node[anchor=east] at (-0.6,-6.55) {$A_R(h_{\ell'})$};
        \node[anchor=west] at (6.6,-0.25) {$B_1(h_\ell)$};
        \node[anchor=west] at (6.6,-1.55) {$B_2(h_\ell)$};
        \node[anchor=west] at (6.6,-4.25) {$B_{R-1}(h_{\ell'})$};
        \node[anchor=west] at (6.6,-6.55) {$B_R(h_{\ell'})$};
        \node[anchor=south] at (0,0.35) {$U$};
        \node[anchor=south] at (6,0.35) {$V$};

        \foreach \k in {1,2} {
            \node[vertex] at (a1\k) {};
            \node[vertex] at (b1\k) {};
            \node[vertex] at (a2\k) {};
            \node[vertex] at (b2\k) {};
        }
        \foreach \k in {1,...,4} {
            \node[vertex] at (a3\k) {};
            \node[vertex] at (b3\k) {};
            \node[vertex] at (a4\k) {};
            \node[vertex] at (b4\k) {};
        }
    \end{tikzpicture}
    \caption{A schematic illustration of the graph $G$ in the proof of
    \cref{thm:degree_sequence_exchange_cycle_lower}. The left vertices of each
    dyadic bucket $I_\ell$ are split into base blocks of size
    $h_\ell=2^{\ell-1}$, except possibly one smaller block; the figure shows
    blocks from two buckets $\ell<\ell'$. Each base block $A_r$ is paired with a
    set $B_r\subseteq V$ of the same size. The gray edges form the complete
    blocks $A_r\times B_r$. The thick edges form the base cycle of filler edges,
    from $A_r$ to $B_{r+1}$ and from $A_R$ to $B_1$. The dashed edges show some
    of the remaining filler edges. Together with the base cycle, they give each
    $u_i\in A_r$ exactly $d_i-\abs{A_r}$ neighbors outside $B_r$, so that $u_i$
    has degree $d_i$.}
    \label{fig:degree_sequence_graph}
\end{figure}
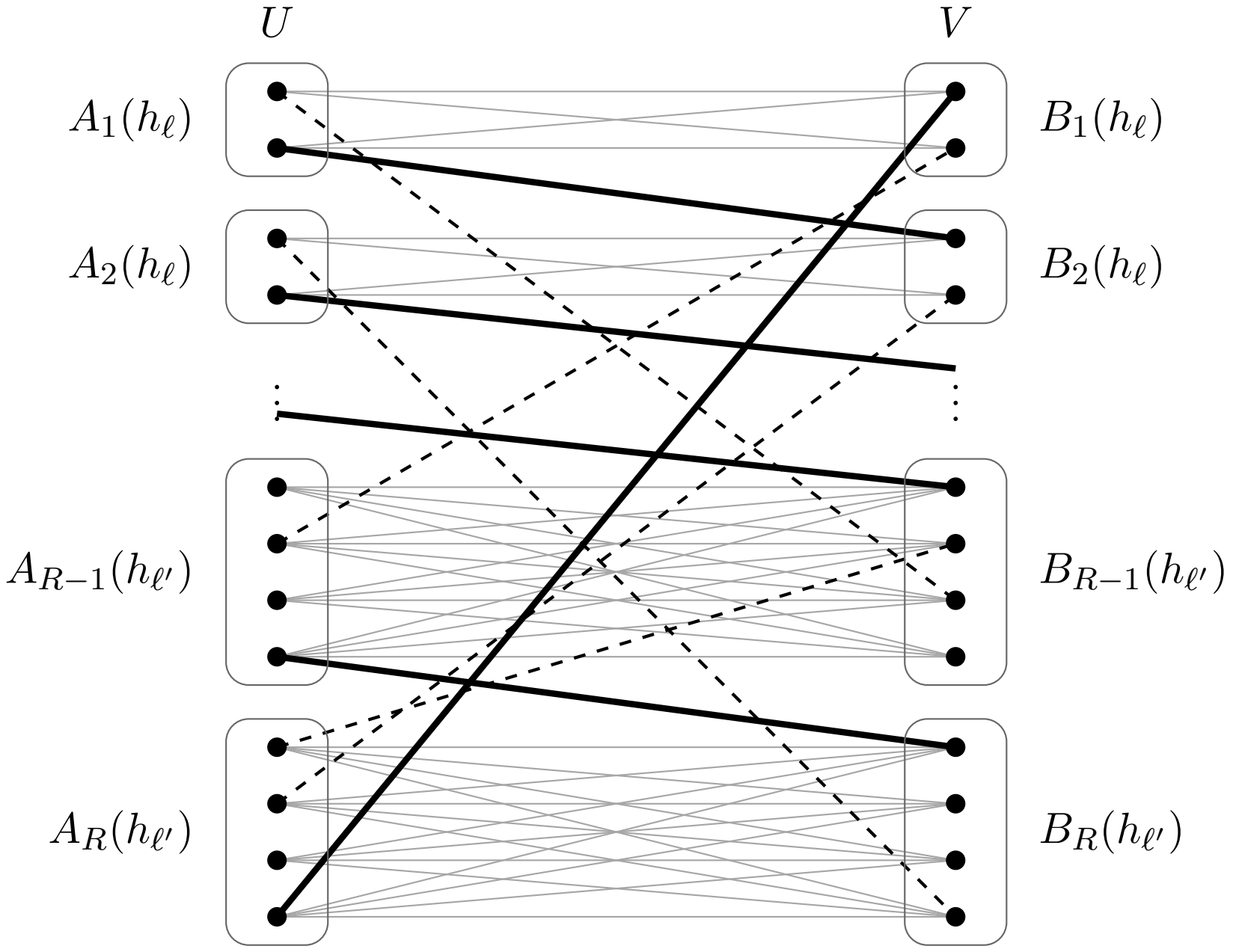

The graph is matching-covered. Every base edge is covered by a perfect
matching that uses that edge inside its complete block, completes the rest of
that block internally, and matches all other blocks internally. Now consider a
filler edge from block $r$ to block $s$. Together with the base-cycle path from
$s$ back to $r$, this edge forms a directed cycle of base blocks. Use the
filler edges along this cycle. In each touched block, exactly one left vertex
leaves the block and exactly one right vertex is occupied by the incoming filler
edge, so the remaining vertices can be matched internally inside the complete
block. All untouched blocks are matched internally. This perfect matching
contains the chosen filler edge.

It remains to check the statistical scale. Let $m_\ell=\abs{I_\ell}$, and let
$R_\ell$ be the number of base blocks created from bucket
$I_\ell$. Then
\[
    R_\ell
    \le
    \frac{m_\ell}{2^{\ell-1}}+\ind \big\{m_\ell - 2^{\ell-1} \lfloor m_{\ell} /
    2^{\ell-1} \rfloor >0 \big\}~.
\]
Since $d_i<2^{\ell+1}$ for $i\in I_\ell$,
\[
    \frac{m_\ell}{2^{\ell-1}}
    \le
    4\sum_{i\in I_\ell}\frac1{d_i}~.
\]
Write
\[
    S(d)=\sum_{i=1}^n \frac1{d_i}~,
    \qquad
    L=\lceil \log_2 n\rceil~.
\]
Summing over the at most $L$ nonempty buckets and using
$
    S(d)\ge n/n=1
$
gives
\begin{align}
    R
    \le
    4S(d)+L
    \le
    (L+4)S(d)~.
    \label{eq:degree_sequence_block_count}
\end{align}

We next prove the Laplacian-energy comparison for the same graph. Let $L_G$ be
the unnormalized Laplacian of $G$, and let
\[
    \mathcal E_G=u\T L_G^\dagger u
    =
    \min\left\{\sum_{e\in E}x_e^2:Bx=u\right\}
\]
be the energy of the minimum-norm left-to-right unit flow, where $B$ is the
oriented incidence matrix. For the lower bound, let $x$ be any feasible flow
with $Bx=u$. For each left vertex $u_i$, the incident flows sum to one, and
hence, writing $E(u_i)$ for the set of edges incident to $u_i$,
\[
    1
    =
    \left(\sum_{e\in E(u_i)}x_e\right)^2
    \le
    d_i\sum_{e\in E(u_i)}x_e^2~.
\]
The sets $E(u_i)$ partition the edge set according to left endpoints, so
\[
    \sum_{e\in E}x_e^2
    =
    \sum_{i=1}^n\sum_{e\in E(u_i)}x_e^2
    \ge
    \sum_{i=1}^n\frac1{d_i}~.
\]
Taking the minimum over feasible $x$ gives
\[
    \mathcal E_G\ge \sum_{i=1}^n\frac1{d_i}~.
\]

For the upper bound, use only the base edges and ignore the filler edges. On a
base block $A_r\times B_r$, write $g_r=\abs{A_r}=\abs{B_r}$ and put flow
$1/g_r$ on every edge of $A_r\times B_r$. This sends one unit out of every
left vertex in $A_r$ and one unit into every right vertex in $B_r$. Its energy
on this block is
\[
    g_r^2\left(\frac1{g_r}\right)^2=1~.
\]
Doing this independently on all $R$ base blocks gives a feasible flow on $G$
with zero flow on the filler edges and total energy $R$. Therefore
\[
    \mathcal E_G
    \le
    R
    \le
    (\lceil \log_2 n\rceil+4)\sum_{i=1}^n\frac1{d_i}~,
\]
where the last inequality is \cref{eq:degree_sequence_block_count}. This proves
the stated energy comparison, since $L+4=\lceil\log_2 n\rceil+4\le\log_2
n+5\le6\log_2 n$ for $n\ge2$.

Now place the hard prior only on the base block matchings: independently in
each base block $A_r\times B_r$, sample a uniformly random perfect matching,
and ignore the filler edges. This prior is supported on $\cM(G)$, because
the product of the base block matchings is a perfect matching of the full
graph.

Set
\[
    \theta=\frac{1}{4\sqrt{(L+4)S(d)}}~.
\]
The same chi-square calculation as in the proof of
\cref{thm:block_regular_lower}, applied block by block with sizes
$\abs{A_1},\ldots,\abs{A_R}$, gives
\[
    1+\chi^2(\overline P_{\theta,\pi},P_0)
    \le
    \prod_{r=1}^R \exp(4\theta^2)
    =
    \exp(4R\theta^2)
    \le
    e^{1/4}
    <
    2~.
\]
Here we used \cref{lem:block_cycle_index} separately for each base block; the
bound in \cref{eq:block_cycle_index_bound} is uniform in the block size.
Therefore
\[
    \TV(\overline P_{\theta,\pi},P_0)<\frac12.
\]
Le Cam's testing argument from the proof of \cref{thm:block_regular_lower}
therefore yields some
$
    \theta_\star\in\{0,\theta\}
$
and
$
    M_\star\in\cM(G)
$
such that
\[
    P_{\theta_\star,M_\star}
    \left(
    \abs{\widehat\theta-\theta_\star}
    \ge
    \frac{1}{8\sqrt{(L+4)S(d)}}
    \right)
    \ge
    \frac14~.
\]
Finally, $8\sqrt{L+4}\le8\sqrt{6\log_2 n}\le20\sqrt{\log_2 n}$, so this event
gives the stated degree-based lower bound. The Laplacian-energy lower bound
follows on the same event from the bound $S(d)\le\mathcal E_G=u\T L_G^\dagger u$.
\end{proof}

\subsection{Lower bounds for data-dependent
graphs}\label{sec:proofs_lower_data_dependent}

This subsection proves \cref{thm:adaptive_graphs}.
The proof uses the following bound to quantify how adding unbiased Bernoulli
variables conceals a small bias in one additional variable.

\begin{lemma}[Binomial smoothing]\label{lem:binomial_kl}
Let $r\ge0$ be an integer, $s\in\{-1,+1\}$, and $0<\theta_0\le1/4$. For
$\theta\in\{-\theta_0,+\theta_0\}$, let $\mu_\theta$ be the law of
$K_\theta=Z+S_\theta$, where $Z\sim\mathrm{Bin}(r,1/2)$ and
$S_\theta\sim\mathrm{Ber}(1/2+s\theta)$ are independent. Then
\begin{align*}
\KL(\mu_{\theta_0},\mu_{-\theta_0})\le\frac{32\theta_0^2}{r+1}~.
\end{align*}
\end{lemma}

\begin{proof}
We upper-bound KL divergence by chi-squared divergence and evaluate the
resulting binomial sum exactly. By symmetry, it suffices to take $s=+1$. Let
$p_k=2^{-r}\binom rk$ for $0\le k\le r$, with $p_{-1}=p_{r+1}=0$. For every
$0\le k\le r+1$,
\begin{align*}
\mu_\theta(k)=\left(\frac12+\theta\right)p_{k-1}
+\left(\frac12-\theta\right)p_k
\ge\frac14(p_{k-1}+p_k)~.
\end{align*}
The inequality $\log t\le t-1$ gives $\KL\le\chi^2$, so summing over the full
support yields
\begin{align*}
\KL(\mu_{\theta_0},\mu_{-\theta_0})
&\le\sum_{k=0}^{r+1}\frac{(\mu_{\theta_0}(k)-\mu_{-\theta_0}(k))^2}{\mu_{-%
\theta_0}(k)}\\
&\le16\theta_0^2\sum_{k=0}^{r+1}\frac{(p_{k-1}-p_k)^2}{p_{k-1}+p_k}~.
\end{align*}
Let $v_k=2^{-(r+1)}\binom{r+1}{k}$, the mass function of
$T\sim\mathrm{Bin}(r+1,1/2)$. Pascal's identity and the
adjacent-binomial-coefficient identities give
$p_{k-1}+p_k=2v_k$ and
$p_{k-1}-p_k=2v_k(2k-r-1)/(r+1)$, including both endpoints. Therefore
\begin{align*}
\sum_{k=0}^{r+1}\frac{(p_{k-1}-p_k)^2}{p_{k-1}+p_k}
=\frac{2}{(r+1)^2}\E[(2T-r-1)^2]
=\frac{8\Var(T)}{(r+1)^2}
=\frac{2}{r+1}.
\end{align*}
Substitution gives the claimed bound $32\theta_0^2/(r+1)$.
\end{proof}

We now prove \cref{thm:adaptive_graphs}.

\begin{proof}[Proof of \cref{thm:adaptive_graphs}]
Take $\theta_0=1/100$ and $n\ge10^4$. We construct two distributions with
covariances $\pm\theta_0$ and a graph rule depending only on the $X$-samples.
The rule uses complete bipartite blocks on an event of probability at least
$0.96$ and the identity matching otherwise. We first verify the claimed conditions on the graph for
every sample. We then use \cref{lem:binomial_kl} to bound the total variation
distance between the observations under the two distributions and conclude by Le
Cam's two-point argument.

\paragraph{Construction of the random variables.} We let $X_1,\dots,X_n$ be
i.i.d.\ random variables taking values in $\{-1,0,1\}$ with
\begin{align*}
\Pr(X_i=1)=\Pr(X_i=-1)=\frac{1}{4},
\qquad
\Pr(X_i=0)=\frac{1}{2}~.
\end{align*}
Conditional on $X$, draw $Y_1,\ldots,Y_n\in\{-1,+1\}$ independently, with
\begin{align*}
\Pr(Y_i=1 \mid X_i=x)=\frac{1}{2} + \theta x~.
\end{align*}
Then $|X_i|,|Y_i| \le 1$. Also,
\begin{align*}
\E[Y_i \mid X_i=x]=2\theta x~,
\end{align*}
so $\E[X_i]=0$, $\E[Y_i]=0$, and
\begin{align*}
\E[X_iY_i]
=
\E\!\left[X_i \E[Y_i \mid X_i]\right]
=
2\theta \E[X_i^2]
=
\theta~.
\end{align*}
The two distributions $\cD_1, \cD_2$ then correspond to the cases $\theta=+\theta_0$ and $\theta=-\theta_0$, respectively.

\paragraph{The adaptive graph rule.}
Write $U=\{u_1,\ldots,u_n\}$ and $V=\{v_1,\ldots,v_n\}$. Let
$$
I_+=\{i\in[n]:X_i=1\}~,
\qquad 
I_0=\{i\in[n]:X_i=0\}~,
\qquad 
I_-=\{i\in[n]:X_i=-1\}~.
$$
Write 
$$
N_+=|I_+|~,\quad
N_0=|I_0|~,\quad 
N_-=|I_-|~,\quad
b=\min\{N_+,N_-\}~,\quad
R=|N_+-N_-|~.
$$
Thus $b$ counts pairs of opposite nonzero observations, while $R$
counts the unmatched nonzero observations. Define the event
\begin{align}\label{eq:adaptive_good_event}
\mathcal{G}=\left\{b\ge\frac n5,\quad N_0\ge\frac n3,\quad \frac{\sqrt n}{40}\le
R\le3\sqrt n\right\}~.
\end{align}
On $\mathcal{G}^c$, the rule returns the identity matching
$\{(u_i,v_i):i\in[n]\}$. On $\mathcal{G}$, it constructs the following blocks.

Pair the first $b$ indices of $I_+$ with the first $b$ indices of $I_-$, both in
increasing order. For each resulting pair $(a_k,b_k)$, place a copy of $K_{2,2}$
on $\{u_{a_k},u_{b_k}\}\cup\{v_{a_k},v_{b_k}\}$. These are the \emph{balanced
gadgets}.

Let $s\in\{-1,+1\}$ be the sign of the majority among the nonzero observations,
and list its $R$ remaining indices as $J_0=\{i_1<\cdots<i_R\}$. Since $R>0$ on
$\mathcal{G}$, we may set $r=\lfloor N_0/R\rfloor$. For each $j\in[R]$, take the
next $r$ unused indices from $I_0$ to form $S_j$ and place a copy $C_j$ of
$K_{r+1,r+1}$ on the two vertex sets indexed by $\{i_j\}\cup S_j$. We call their
union the \emph{active block} and its indices the \emph{active index set}.

Finally, let $S=I_0\setminus\bigcup_{j=1}^R S_j$ and $q=|S|=N_0-rR$, so $0\le
q<R$. If $q>0$, place a leftover clique $C=K_{q,q}$ on the two vertex sets
indexed by $S$; otherwise there is no leftover clique. All of its observations
have $X_i=0$. This completes the graph rule, which depends only on $X$ and
always contains the identity matching.
The block construction is illustrated in \cref{figure:lower_bd_graphrule}.

\begin{figure}[ht]
\centering
\begin{tikzpicture}[scale=0.95]

\tikzstyle{vertex}=[circle, draw=black, fill=white, inner sep=1.2pt, minimum
size=17pt]
\tikzstyle{edge}=[-, line width=0.7pt, black]
\tikzstyle{active edge}=[-, line width=0.5pt, black!35]
\tikzstyle{set border}=[draw=black!80, rounded corners=2mm, line width=0.8pt]

\def\Ucol{0}
\def\Vcol{5}
\def\rowh{1.1}

\useasboundingbox (\Ucol-0.6, -13.5) rectangle (\Vcol+0.6, 0);

\foreach \i in {1,...,11} {
    \node[vertex] (u\i) at (\Ucol, -\rowh*\i) {$u_{\i}$};
    \node[vertex] (v\i) at (\Vcol, -\rowh*\i) {$v_{\i}$};
}

\foreach \u in {1,2} \foreach \v in {1,2} \draw[edge] (u\u) -- (v\v);
\foreach \u in {3,4} \foreach \v in {3,4} \draw[edge] (u\u) -- (v\v);

\foreach \i in {5,6,7} \foreach \j in {5,6,7} \draw[edge] (u\i) -- (v\j);
\draw[set border] ($(u5.north west)+(-0.35,0.15)$) rectangle ($(u7.south
east)+(0.35,-0.15)$);
\draw[set border] ($(v5.north west)+(-0.35,0.15)$) rectangle ($(v7.south
east)+(0.35,-0.15)$);

\foreach \i in {8,9,10} \foreach \j in {8,9,10} \draw[edge] (u\i) -- (v\j);
\draw[set border] ($(u8.north west)+(-0.35,0.15)$) rectangle ($(u10.south
east)+(0.35,-0.15)$);
\draw[set border] ($(v8.north west)+(-0.35,0.15)$) rectangle ($(v10.south
east)+(0.35,-0.15)$);

\foreach \i in {11} \foreach \j in {11} \draw[edge] (u\i) -- (v\j);

\node[anchor=west, overlay] at (\Vcol+1.0, -2.5*\rowh) {$\leftarrow$ Balanced
Gadgets};
\node[anchor=west, overlay] at (\Vcol+1.0, -7.5*\rowh) {$\leftarrow$
\begin{tabular}{l} Active Block \\ (Disjoint $C_j$) \end{tabular}};
\node[anchor=west, overlay] at (\Vcol+1.0, -11*\rowh) {$\leftarrow$ Leftover
Clique $C$};

\node[font=\bfseries, anchor=south] at (\Ucol, -0.5*\rowh) {$U$};
\node[font=\bfseries, anchor=south] at (\Vcol, -0.5*\rowh) {$V$};

\end{tikzpicture}
\caption{The block construction illustrated with $n=11$, $b=2$ balanced gadgets,
$R=2$ active cliques, and the leftover clique $C$. Such a graph could arise if
$X_1=X_3=X_5=X_8=+1$, $X_2=X_4=-1$,
$X_6=X_7=X_9=X_{10}=X_{11}=0$.}\label{figure:lower_bd_graphrule}
\end{figure}
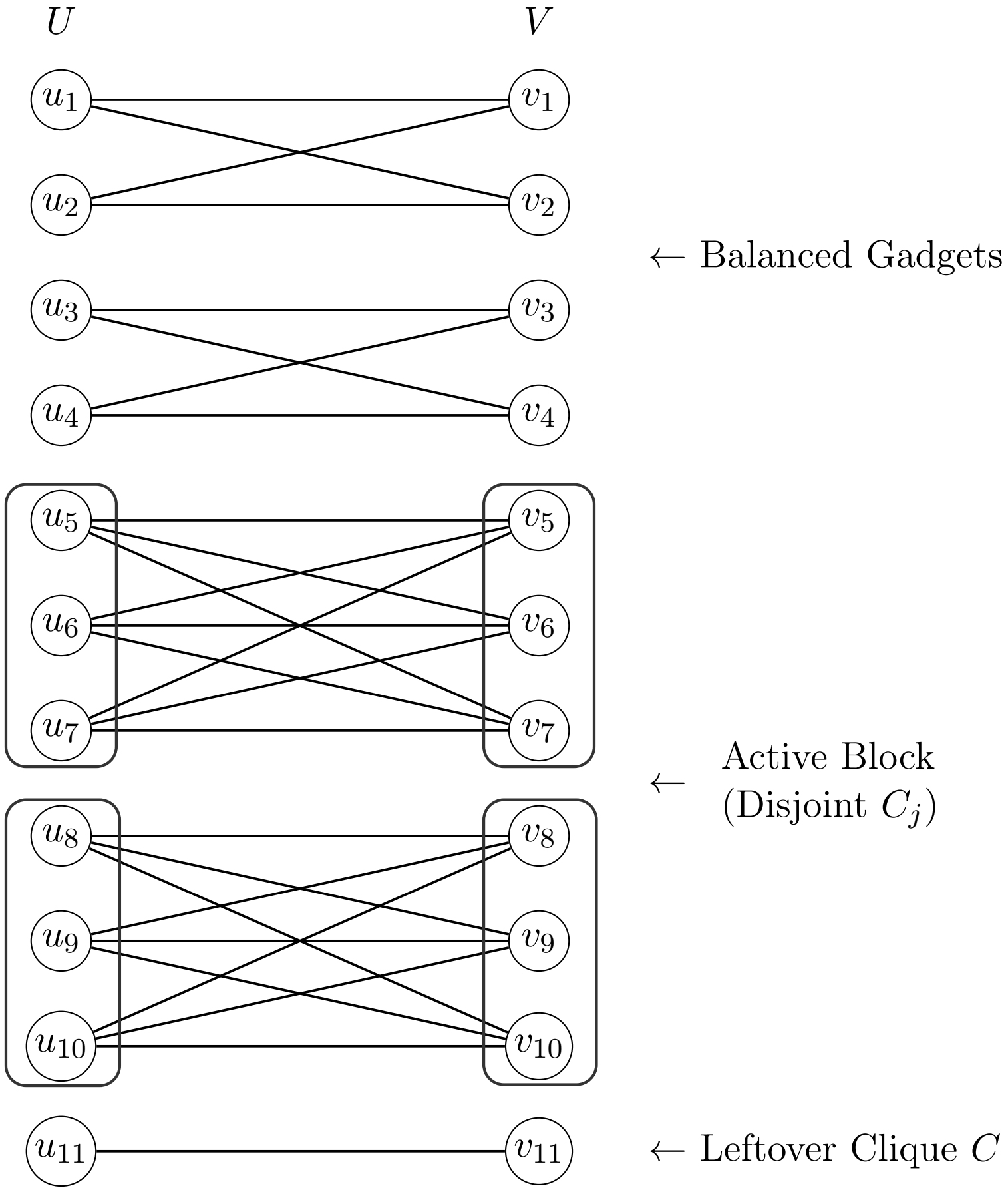

\paragraph{Verifying the graph conditions \cref{eq:datadependent_graphconditions}}
For every sample, $G$ is a disjoint union of balanced complete bipartite graphs,
so every edge belongs to a perfect matching. On $\mathcal{G}$, each balanced
gadget contributes $1$ to the inverse-degree sum on each side. Hence both sums
are at least $b\ge n/5$, and their inverse square roots are at most
$\sqrt{5/n}\le3/\sqrt n$.

Each balanced gadget has four edges, and each complete bipartite block with $k$
vertices on either side has $k^2$ edges. Thus, on $\mathcal{G}$, the edge count
$m=|E|$ is
\begin{align}\label{eq:lowerbd_edges_numbedges}
m=4b+q^2+R(r+1)^2
\le2n+R^2+\frac{N_0^2}{R}+2N_0+R~.
\end{align}
Here we used $b\le n/2$, $q<R$, and $r\le N_0/R$. Since $N_0\le n$ and $\sqrt
n/40\le R\le3\sqrt n$, it follows that
\begin{align}\label{eq:lowerbd_edges_numbedges_finish}
m\le40n^{3/2}+13n+3\sqrt n\le49n^{3/2},
\qquad \frac{\sqrt m}{n}\le\frac7{n^{1/4}}~.
\end{align}
The last inequality holds for $n\ge3$. On $\mathcal{G}^c$, the identity matching
has $m=n$ and degree $1$ at every vertex, so it also satisfies both graph conditions.

\paragraph{Probability of the block construction.}
We show that $\Pr(\cG^c) \le 0.04$. Indeed, Hoeffding's
inequality, applied to $N_+,N_-\sim\mathrm{Bin}(n,1/4)$ and
$N_0\sim\mathrm{Bin}(n,1/2)$, gives
\begin{align}\label{eq:lowerbd_degree_sum_prob1}
\Pr(b<n/5)\le2e^{-n/200},\qquad
\Pr(N_0<n/3)\le e^{-n/18}.
\end{align}
To control $R$, note that $X_i$ has the same law as the sum of two independent
$\mathrm{Ber}(1/2)$ variables minus $1$. Therefore $N_+-N_-=\sum_iX_i$ has the
law of $W-n$, where $W\sim\mathrm{Bin}(2n,1/2)$. The largest point probability
of $W$ is $\alpha_n=4^{-n}\binom{2n}{n}\le(3n+1)^{-1/2}$. To verify the bound,
use $\alpha_0=1$, $\alpha_n/\alpha_{n-1}=(2n-1)/(2n)$, and
$(2n-1)^2(3n+1)\le4n^2(3n-2)$ for $n\ge1$ to induct on $n$. There are at most
$\sqrt n/20+1$ integers in the interval $|W-n|<\sqrt n/40$. Together with
Hoeffding's inequality for $W$, this yields
\begin{align}\label{eq:lowerbd_edges_anticoncentration_R}
\Pr(R<\sqrt n/40)\le\frac{\sqrt n/20+1}{\sqrt{3n+1}}~,\qquad
\Pr(R>3\sqrt n)\le2e^{-9}~.
\end{align}
A union bound now gives, for $n\ge10^4$,
\begin{align}\label{eq:lowerbd_degree_sum_prob2}
\Pr(\mathcal{G}^c)
\le2e^{-n/200}+e^{-n/18}
+\frac{\sqrt n/20+1}{\sqrt{3n+1}}+2e^{-9}
<0.04~.
\end{align}
The event and its probability are the same under both parameter values, since
the law of $X$ does not depend on $\theta$.

\paragraph{Estimation lower bound.}
Let $Q_\theta$ be the law of the full observation under the graph rule above and
the independent uniform permutation of the $Y$-side labels prescribed by the
model. Write $\bar Q_\theta^X$ for its conditional law given $X$. Since $X$ has
the same law under the two parameters,
\begin{align}\label{eq:adaptive_tv_conditional}
\TV(Q_{\theta_0},Q_{-\theta_0})
\le\E_X\!\left[\TV(\bar Q_{\theta_0}^X,\bar Q_{-\theta_0}^X)\right]~.
\end{align}
Indeed, express the difference of the probabilities of any observation event as
the expectation of the corresponding conditional difference, take absolute
values, and then take the supremum over observation events.

For the conditional analysis, fix $X\in\mathcal{G}$. The graph $G$ is then
fixed. As an auxiliary experiment, draw a uniformly random perfect matching $M$
of $G$, independently of $Y$ given $X$, and let $Q_\theta^X$ be the law of
$(Y_{M(i)})_{i=1}^n$. Because $G$ is a disjoint union of complete bipartite
blocks, $M$ independently permutes the indices within each block. Such
permutations leave $G$ unchanged. If we now apply an independent uniform
permutation $\pi$ to the $Y$-side labels and to $G$, the resulting observation
has law $\bar Q_\theta^X$: the effective permutation of the original $Y$-values
is $\pi\circ M^{-1}$, which is uniform independently of the original $Y$-values
given $X$, and relabeling $G$ by $\pi\circ M^{-1}$ gives the same graph as
relabeling it by $\pi$. Thus $\bar Q_\theta^X$ is obtained from $Q_\theta^X$ by
a channel independent of $\theta$, and data processing gives
\begin{align}\label{eq:lowerbd_reducetonum1}
\TV(\bar Q_{\theta_0}^X,\bar Q_{-\theta_0}^X)
\le\TV(Q_{\theta_0}^X,Q_{-\theta_0}^X)~.
\end{align}

First, we show that the balanced gadgets and the clique $C$ make no contribution
to $\operatorname{TV}(Q_{\theta_0}^X,Q_{-\theta_0}^X)$. To formalize this,
consider $\theta \in \{-\theta_0, +\theta_0\}$ and let
$Q_{\theta}^{X,\activeblock}$ denote the conditional law given $X$ of
$(Y_{M(i)})$ for $i$ in the active index set. We define $Q_{\theta}^{X,
\balanced}$, $Q_{\theta}^{X, \leftover}$ similarly for $i$ corresponding to the
balanced gadgets and the clique $C$, respectively. We now study these
conditional laws.
\begin{itemize}
    \item Consider a balanced gadget on indices $\{a_k,b_k\}$ with $X_{a_k}=1$
    and $X_{b_k}=-1$.
Under parameter $\theta$, we have
\begin{align*}
\Pr_\theta(Y_{a_k}=1)=\frac{1}{2}+\theta,
\qquad
\Pr_\theta(Y_{b_k}=1)=\frac{1}{2}-\theta.
\end{align*}
Recall that $M$ is a uniformly chosen perfect matching of $G$. Therefore as the
balanced gadget is a disjoint $K_{2,2}$, the law of $Y_{M(a_k)}, Y_{M(b_k)}$
is determined by the unordered pair $\{Y_{a_k},Y_{b_k}\}$ followed by a
uniformly random ordering. A direct computation shows that
\begin{align*}
\Pr_\theta\bigl( \{Y_{a_k},Y_{b_k}\} = \{1,1\} \,\big|\, X \bigr)
=
\Pr_\theta\bigl( \{Y_{a_k},Y_{b_k}\} = \{-1,-1\} \,\big|\, X \bigr)
=
\frac{1-4\theta^2}{4}~,
\end{align*}
and
\begin{align*}
\Pr_\theta\bigl( \{Y_{a_k},Y_{b_k}\} = \{-1,1\} \,\big|\, X \bigr)
=
\frac{1}{2}+2\theta^2~.
\end{align*}
Thus the $Y_i$ corresponding to each balanced gadget have the same conditional
law under the hypothesis $\theta=+\theta_0$ and $\theta=-\theta_0$. As the
balanced gadgets are disjoint, it follows that $Q_{\theta_0}^{X, \balanced},
Q_{-\theta_0}^{X, \balanced}$ are identical in law.

\item Furthermore, we have for all $i$ corresponding to $C$ that
\begin{align*}
\Pr_\theta\bigl( Y_i = 1 \bigr) = \frac12~.
\end{align*}
Therefore $(Y_{M(i)})$ for $i$ corresponding to $C$ is a family of i.i.d.
Rademacher random variables under both of the two hypotheses
$\theta\in\{+\theta_0,-\theta_0\}$, and thus $Q_{\theta_0}^{X, \leftover},
Q_{-\theta_0}^{X, \leftover}$ are identical in law.
\end{itemize}
Since the balanced gadgets, the active block, and $C$ are disjoint, the
conditional laws $Q_{\theta}^{X, \activeblock}, Q_{\theta}^{X, \balanced}$,
$Q_{\theta}^{X, \leftover}$ are independent. Therefore
\begin{align}\label{eq:lowerbd_onlyactiveblock}
\TV(Q_{\theta_0}^X,Q_{-\theta_0}^X) = \TV \big(Q_{\theta_0}^{X,\activeblock},
Q_{-\theta_0}^{X,\activeblock} \big)~.
\end{align}

It remains to upper bound the distance in TV from the active block, specifically
$\TV\big(Q_{\theta_0}^{X,\activeblock}, Q_{-\theta_0}^{X,\activeblock} \big)$.
To this end we use the bipartite structure of the active block, that the
matching $M$ is chosen uniformly at random, and the Data Processing Inequality
to reduce this to bounding the TV between the laws of two random vectors.

To begin, for all $1 \le j \le R$, let $Q_{\theta}^{X, j}$ be the conditional
law given $X$ of $(Y_{M(i)})_{i \in \{i_j\} \cup S_j}$. Since the $C_1, \ldots,
C_R$ are disjoint,
\begin{align}\label{eq:lowerbd_active_product}
Q_{\theta}^{X, \activeblock} = \bigotimes_{j=1}^R Q_{\theta}^{X, j}~.
\end{align}
Recall that $s \in \{-1, +1\}$ is the sign of the `majority class'.
For all $1 \le j \le R$ and $\theta \in \{+\theta_0, -\theta_0\}$, define
independent random variables $Z_j,S_{j,\theta}$ and their sums:
\begin{align*}
K_j = Z_j + S_{j, \theta}\text{ where }Z_j \sim \mathrm{Bin}(r,1/2)\,,\,S_{j,
\theta} \sim \mathrm{Ber}(1/2+s\theta)~.
\end{align*}
In particular, note that $\big|\{i:Y_i=+1, i \in \{i_j\} \cup S_j\} \big|$ and
$K_j$ have the same distribution. Let $\mu_{\theta}^{X, j}$ denote the
conditional law of $K_j$ given $X$, and let $\mu_{\theta}^X$ denote the law of
the random vector $K = (K_1, \ldots, K_R)$.

We claim that conditional on $X$ and therefore on $G$, we have the following
equality in law for a randomized channel $\cP_j$ that only depends on $K_j$ and
does not depend on $\theta$:
\begin{align}\label{eq:lowerbd_dataprocessing_init}
Q_{\theta}^{X, j} \stackrel{\mathrm{(d)}}{=} \cP_j \mu_{\theta}^{X, j}~.
\end{align}
In particular, consider $\cP_j$ that chooses a uniformly random subset of size
$K_j$ of the indices $i \in \{i_j\} \cup S_j$ and labels the corresponding
$Y_i=+1$, labels $Y_i = -1$ for the remaining indices $i \in \{i_j\} \cup S_j$,
and returns $( Y_i)_{i \in \{i_j\} \cup S_j}$. Since $C_j$ is a disjoint
$K_{r+1, r+1}$ and $M$ is chosen uniformly at random among the perfect matchings
of $G$, the restriction of $M$ to $\{i_j\}\cup S_j$ is a uniformly random
permutation of these indices. Since $\big|\{i:Y_i=+1, i \in \{i_j\} \cup S_j\}
\big|$ and $K_j$ have the same distribution, the equality
\cref{eq:lowerbd_dataprocessing_init} follows.

Let $\cP$ denote the product channel $\bigotimes_{j=1}^R \cP_j$. By the Data
Processing Inequality, combining \cref{eq:lowerbd_active_product} and
\cref{eq:lowerbd_dataprocessing_init},\footnote{Also note $\mu_{\theta}^{X, j}$
is the output of $Q_{\theta}^{X, j}$ by another channel that returns $\big|
\{Y_i=+1\,:\, i \in \{i_j\} \cup S_j \}\big|$, so another application of Data
Processing shows that \cref{eq:lowerbd_dataprocessing} is in fact an equality.}
\begin{align}\label{eq:lowerbd_dataprocessing}
\TV \big(Q_{\theta_0}^{X,\activeblock}, Q_{-\theta_0}^{X,\activeblock} \big) =
\TV\Bigg( \cP \bigotimes_{j=1}^R \mu_{\theta_0}^{X, j}, \cP \bigotimes_{j=1}^R
\mu_{-\theta_0}^{X, j} \Bigg) \le \TV\Bigg( \bigotimes_{j=1}^R
\mu_{\theta_0}^{X, j}, \bigotimes_{j=1}^R \mu_{-\theta_0}^{X, j} \Bigg)~.
\end{align}
Pinsker's inequality and additivity of KL divergence for independent product
distributions give
\begin{align}\label{eq:lowerbd_tensorization}
\TV\Bigg( \bigotimes_{j=1}^R \mu_{\theta_0}^{X, j}, \bigotimes_{j=1}^R
\mu_{-\theta_0}^{X, j} \Bigg)^2 \le \KL\Bigg( \bigotimes_{j=1}^R
\mu_{\theta_0}^{X, j}, \bigotimes_{j=1}^R \mu_{-\theta_0}^{X, j}\Bigg) = R \cdot
\KL\big( \mu_{\theta_0}^{X, 1}, \mu_{-\theta_0}^{X, 1} \big)~.
\end{align}
By \cref{lem:binomial_kl},
\begin{align}\label{eq:lowerbd_kl}
\KL\big(\mu_{\theta_0}^{X,1},\mu_{-\theta_0}^{X,1}\big)
\le\frac{32\theta_0^2}{r+1}~.
\end{align}

On $\mathcal{G}$, we have $r+1>N_0/R$, $N_0\ge n/3$, and $R\le3\sqrt n$.
Combining
\cref{eq:lowerbd_reducetonum1,eq:lowerbd_onlyactiveblock,%
eq:lowerbd_dataprocessing,eq:lowerbd_tensorization,eq:lowerbd_kl} therefore
gives
\begin{align*}
\TV(\bar Q_{\theta_0}^X,\bar Q_{-\theta_0}^X)
\le\sqrt{\frac{32\theta_0^2R}{r+1}}
\le\sqrt{\frac{32\theta_0^2R^2}{N_0}}
\le\sqrt{864}\,\theta_0<0.3~.
\end{align*}
On $\mathcal{G}^c$, this total variation is at most $1$. Thus
\cref{eq:adaptive_tv_conditional,eq:lowerbd_degree_sum_prob2} imply
\begin{align}\label{eq:lowerbd_TV_upperbd}
\TV(Q_{\theta_0},Q_{-\theta_0})
&\le\E_X\!\left[\ind\{\mathcal{G}\}\TV(\bar Q_{\theta_0}^X,\bar
Q_{-\theta_0}^X)\right]
+\Pr(\mathcal{G}^c) \notag\\
&\le0.3\Pr(\mathcal{G})+\Pr(\mathcal{G}^c)\le0.34~.
\end{align}

Finally, let $\widehat{\theta}$ be any possibly randomized estimator of $\theta$ and use
$\phi=\ind\{\widehat{\theta}\ge0\}$ as a test of the two hypotheses $\theta \in \{+\theta_0, -\theta_0\}$. If the test selects the wrong hypothesis, this implies that $|\widehat{\theta}-\theta|\ge\theta_0/2$. For any test, if $f$ is
its probability of returning the positive hypothesis given the observation, then
$0\le f\le1$ and the sum of its testing errors is
$1-(\E_{Q_{\theta_0}}f-\E_{Q_{-\theta_0}}f)\ge1-\TV(Q_{\theta_0},Q_{-\theta_0}%
)$.
(The inequality follows by writing $f=\int_0^1\ind\{f>t\}\,dt$ and using the
definition of total variation for each event $\{f>t\}$.) Hence
\begin{align*}
\max_{\theta\in\{-\theta_0,+\theta_0\}}
\Pr_\theta\!\left(|\widehat{\theta}-\theta|\ge\frac{\theta_0}{2}\right)
\ge\frac{1-\TV(Q_{\theta_0},Q_{-\theta_0})}{2}
\ge0.33>\frac15~,
\end{align*}
establishing~\cref{eq:datadependent_testing}.

To establish the lower bound~\cref{eq:datadependent_learning} for learning, let $\popl_\theta$ denote the 0-1 risk under the distribution with
parameter $\theta$. For a predictor $h:\{-1,0,1\}\to\{-1,1\}$, the construction
gives for all $x$,
\begin{align*}
\Pr(Y\ne h(x)\mid X=x)=1/2-\theta x h(x)~,
\end{align*}
and therefore
\begin{align*}
\popl_\theta(h)=1/2-\theta\,(h(1)-h(-1))/4~.
\end{align*}
Under $\theta=\theta_0$, the best
hypothesis in $\hyps$ is $h_+$, with risk $1/2-\theta_0/2$, and the excess risk
of $h$ equals $\theta_0\,(2-h(1)+h(-1))/4\in\{0,\theta_0/2,\theta_0\}$. In particular, if a hypothesis $h$ satisfies $h(1)=-1$, the excess risk of $h$ is at least $\theta_0/2$. Symmetrically, under
$\theta=-\theta_0$ the best hypothesis is $h_-$, and a hypothesis $h$ satisfying $h(1)=1$ has excess risk at least $\theta_0/2$. 

Now let $\widehat h$ be the output of the learning algorithm as in the statement of the theorem, and use $\phi=\ind\{\widehat h(1)=1\}$ as the test between the two hypotheses. 
By the testing bound
above, we have 
\begin{align*}
\max_{\theta\in\{-\theta_0,+\theta_0\}}
\Pr_\theta \left(
\popl_\theta(\widehat h)-\min_{h\in\hyps}\popl_\theta(h)
\ge\frac{\theta_0}{2}
\right)
\ge\frac{1-\TV(Q_{\theta_0},Q_{-\theta_0})}{2}
>\frac15~.
\end{align*}
This proves~\cref{eq:datadependent_learning}.

Finally, both of the claimed graph conditions in~\cref{eq:datadependent_graphconditions} hold for every sample by
construction, completing the proof.
\end{proof}

\section{Proofs for \texorpdfstring{\cref{sec:shuffled_sgd}: Stochastic Gradient
Descent}{Section \ref{sec:shuffled_sgd}}}\label{app:proofs_sgd}

This appendix contains the proofs for the stochastic gradient descent algorithm
of \cref{sec:shuffled_sgd}.

The analysis uses the expected uniform covariance bound in
\cref{thm:uniform_covariance}, whose graph dependence comes from the optimal
weight norm in \cref{lem:geom_opt}. Symmetrization from the proof of
\cref{lem:bounded_empirical_comparison} controls the marginal means. The
second-moment calculation underlying \cref{lem:multiclass_vector_coefficients}
controls the pseudo-label norm, and hence the sampled-gradient second moment.
These statistical inputs combine with the pseudo-label identity and the usual
projected-SGD argument to prove \cref{thm:shuffled_sgd}.

We first state three supporting lemmas and use them to prove the theorem; their
proofs are deferred to \cref{app:shuffled_sgd_lemmas}.
The first lemma bounds the expected covariance error uniformly over the
label-dependent class and controls the remaining sample means.
\begin{lemma}[Uniform estimation of affine losses]\label{lem:sgd_uniform_loss}
Under the assumptions of \cref{subsec:shuffled_sgd_setting},
\begin{align}\label{eq:sgd_uniform_loss_bound}
    \E\sup_{\theta\in\Theta}|\widehat F_G(\theta)-F(\theta)|
    \le\frac{C(\rho+DL_0)}{\sqrt{u\T L^\dagger u}},
\end{align}
where $C>0$ is an absolute constant.
\end{lemma}
The supremum inside the expectation controls parameters selected using the
sample.

The next lemma concerns optimization conditional on the data. Let $S$ denote the
observed graph and unlinked samples, and let $\E_{\mathrm{alg}}[\cdot\mid S]$
average only over the index draws. The pseudo-labels can be dependent across
examples; independent index sampling is enough for the conditional gradient
identity.
\begin{lemma}[Conditional SGD guarantee]\label{lem:sgd_finite_sum}
For every sample satisfying the bounds in \cref{subsec:shuffled_sgd_setting},
$\widehat F_G$ is convex. With $\mathcal H_t=\sigma(S,I_1,\ldots,I_{t-1})$, the
$\sigma$-algebra generated by $S,I_1,\ldots,I_{t-1}$,
\begin{align}\label{eq:sgd_conditional_gradient}
    \E[g_t\mid\mathcal H_t]=\nabla\widehat F_G(\theta_t)~,
    \qquad
    \E[\norm{g_t}_2^2\mid\mathcal H_t]\le V_G^2~.
\end{align}
Consequently, the SGD algorithm in \cref{subsec:shuffled_sgd_algorithm}
satisfies
\begin{align}\label{eq:sgd_empirical_optimization}
    \E_{\mathrm{alg}}\left[
        \widehat F_G(\bar \theta_T)-\min_{\theta\in\Theta}\widehat F_G(\theta)
        \mid S\right]\le\frac{DV_G}{\sqrt T}~.
\end{align}
\end{lemma}
This is the usual averaged projected-SGD guarantee \citep{nemirovski2009robust},
applied after the graph has been absorbed into the pseudo-labels.

Finally, the same weight norm that governs covariance estimation controls the
average squared pseudo-label.
\begin{lemma}[Pseudo-label second moment]\label{lem:sgd_pseudo_label_norm}
Under the graph, sampling, and label assumptions of
\cref{subsec:shuffled_sgd_setting},
\begin{align}\label{eq:sgd_pseudo_label_bound}
    (\E Q_G^2)^{1/2}\le C\sqrt{\frac{n}{u\T L^\dagger u}}~.
\end{align}
\end{lemma}
It suffices to control this average; the analysis does not require every
pseudo-label to remain in the original label range.\\

We are now ready to prove \cref{thm:shuffled_sgd}.

\begin{proof}[Proof of \cref{thm:shuffled_sgd}]
We average the conditional optimization guarantee over the sample, then apply
the expected uniform loss bound and the pseudo-label second-moment bound. Let
$\theta^\star$ minimize $F$ over $\Theta$, and write
$\Delta_S=\sup_{\theta\in\Theta}|\widehat F_G(\theta)-F(\theta)|$. For every
sample and every output of the algorithm,
\begin{align*}
    F(\bar \theta_T)-F(\theta^\star)
    &\le\widehat F_G(\bar \theta_T)-\widehat F_G(\theta^\star)
          +2\Delta_S\\
    &\le\widehat F_G(\bar \theta_T)-\min_{\theta\in\Theta}\widehat F_G(\theta)
          +2\Delta_S~.
\end{align*}
Taking total expectation and applying
\cref{lem:sgd_finite_sum,lem:sgd_uniform_loss} gives
\begin{align*}
    \E[F(\bar \theta_T)-F(\theta^\star)]
    \le\frac{D\E V_G}{\sqrt T}
        +\frac{C(\rho+DL_0)}{\sqrt{u\T L^\dagger u}}~.
\end{align*}
Cauchy-Schwarz and \cref{lem:sgd_pseudo_label_norm} give
\begin{align*}
    \E V_G=L_0(1+\E Q_G)
    \le L_0\left(1+C\sqrt{\frac{n}{u\T L^\dagger u}}\right).
\end{align*}
Feasibility gives $1=\langle w^\star,x_M\rangle\le\sqrt n\,\norm{w^\star}_2$,
hence $u\T L^\dagger u\le n$. Using this inequality to bound $\E V_G$ in the
excess-risk estimate proves \cref{eq:sgd_population_guarantee}, after increasing
the absolute constant. For $T\ge n$, the inequality $DL_0\sqrt{n/T}\le
DL_0\le\rho+DL_0$ absorbs the optimization term into the statistical term and
proves \cref{eq:sgd_population_statistical_rate}.
\end{proof}

\subsection{Generalized linear
models}\label{app:shuffled_sgd_glm}\label{subsec:shuffled_sgd_glm}

We specialize \cref{thm:shuffled_sgd} to generalized linear losses, for which
both the convexity condition and the class complexities admit explicit bounds.
Suppose that $X\in\R^d$, $\norm{X}_2\le R_X$ almost surely, and $0\in\Theta$,
with reference parameter $\theta_0=0$. Let $\psi$ be convex and differentiable, with
$|\psi'(s)|\le L_\psi$ for $|s|\le DR_X$, where $R_X,L_\psi>0$. Consider
\begin{align}\label{eq:sgd_glm_loss}
    \ell_\theta(x,y)
    =\psi(\langle \theta,x\rangle)-\psi(0)-y\langle \theta,x\rangle~.
\end{align}
Here $a_\theta(x)=\psi(\langle \theta,x\rangle)-\psi(0)$ is convex and
$b_\theta(x)=-\langle \theta,x\rangle$ is affine, so convexity is preserved for
every pseudo-label.

The proposition gives a dimension-independent rate under Euclidean bounds on the
inputs and parameters. The algorithm uses $L_0=R_X\max\{1,L_\psi\}$.
\begin{proposition}[SGD for generalized linear
models]\label{cor:shuffled_sgd_glm}
Under the graph and sampling assumptions of \cref{subsec:shuffled_sgd_setting}
and the preceding generalized linear assumptions, for every $T\ge1$,
\begin{align}\label{eq:sgd_glm_guarantee}
    &\E\left[F(\bar \theta_T)-\min_{\theta\in\Theta}F(\theta)\right] \le
        \frac{CDR_X\max\{1,L_\psi\}}{\sqrt{u\T L^\dagger u}}
        \left(\sqrt{\frac nT}+1\right).
\end{align}
The sampled gradient is
$g_t= \Big(\psi'(\langle \theta_t,X_{I_t}\rangle)-\widetilde
Y_{I_t}\Big)X_{I_t}$.
\end{proposition}
For logistic loss with $Y\in\{0,1\}$, take $\psi(s)=\log(1+e^s)$ and $L_\psi=1$.
For half the squared loss, after omitting the label-only term, take
$\psi(s)=s^2/2$ and $L_\psi=DR_X$. If $G$ is a single perfect matching,
$\widetilde Y_i=Y_{M(i)}$ and $u\T L^\dagger u=n$, so the algorithm is ordinary
SGD on the paired sample. For disjoint blocks $K_{k,k}$, $u\T L^\dagger u=n/k$:
the optimization and estimation terms scale as $\sqrt{k/T}$ and $\sqrt{k/n}$,
respectively.

We now prove \cref{cor:shuffled_sgd_glm}.

\begin{proof}[Proof of \cref{cor:shuffled_sgd_glm}]
We bound the common complexity $\rho$ by the parameter diameter and input norm,
verify the gradient bound, and apply \cref{thm:shuffled_sgd}. Since $0\in\Theta$
and its diameter is at most $D$, every $\theta\in\Theta$ has norm at most $D$.
For any fixed sample and $\norm{\alpha}_2\le1$,
\begin{align*}
    \E_\eps\sup_{\theta\in\Theta}
    \left|\sum_i\eps_i\alpha_i\langle \theta,X_i\rangle\right|
    &\le D\,\E_\eps\norm{\sum_i\eps_i\alpha_iX_i}_2\\
    &\le D\left(\sum_i\alpha_i^2\norm{X_i}_2^2\right)^{1/2}
    \le DR_X~.
\end{align*}
Taking the supremum over $\alpha$ gives $\widehat{\mathfrak R}_X(\mathcal B)\le
DR_X$. To bound the complexity of $\mathcal A$, the Rademacher contraction lemma
\citep[Lemma~26.9]{shalev2014understanding} implies that, for a bounded set
$\mathcal V\subset\R^n$ containing zero and coordinate maps $\phi_i$ that vanish
at zero and are $\lambda$-Lipschitz,
\begin{align*}
    \E_\eps\sup_{v\in\mathcal V}\left|\sum_i\eps_i\phi_i(v_i)\right|
    \le 2\lambda\,\E_\eps\sup_{v\in\mathcal V}\left|\sum_i\eps_i v_i\right|~.
\end{align*}

The factor two allows the absolute value: bound the positive and negative
suprema separately and apply contraction to each. No additive term is present as
$\phi_i(0)=0$. Apply this form with
$\mathcal V=\{(\alpha_i\langle \theta,X_i\rangle)_{i=1}^n : \theta\in\Theta\}$
and
$\phi_i(s)=\alpha_i[\psi(s/\alpha_i)-\psi(0)]$ when $\alpha_i\ne0$, and
$\phi_i=0$ otherwise. Each map is $L_\psi$-Lipschitz on the relevant coordinate
interval and can be extended outside it with the same constant. Taking the
supremum over $\alpha$ gives $\widehat{\mathfrak R}_X(\mathcal A)\le2L_\psi
DR_X$. Averaging the two complexity bounds over the sample yields
$\rho\le2DR_X\max\{1,L_\psi\}=2DL_0$. The gradients of $a_\theta$ and $b_\theta$
have norms at most $L_\psi R_X$ and $R_X$, respectively, so
\cref{eq:sgd_gradient_envelopes} holds with $L_0=R_X\max\{1,L_\psi\}$.
Substitution into \cref{thm:shuffled_sgd} proves \cref{eq:sgd_glm_guarantee}.
\end{proof}

\subsection{Proofs of the supporting lemmas}\label{app:shuffled_sgd_lemmas}

\begin{proof}[Proof of \cref{lem:sgd_uniform_loss}]
We apply the expectation claim of \cref{thm:uniform_covariance} to $\mathcal B$,
then control the marginal means by symmetrization. Write $\mu_{a,\theta}=\E
a_\theta(X)$, $\mu_{b,\theta}=\E b_\theta(X)$, and $\mu_Y=\E Y$. The affine loss
representation gives
\begin{align*}
    F(\theta)=\mu_{a,\theta}+\mu_{b,\theta}\mu_Y
        +\Cov(b_\theta(X),Y)~.
\end{align*}
Since $|b_\theta(X)|\le DL_0$ and $|Y|\le1$, apply
\cref{eq:uniform_covariance_graph_expectation} with $\mathcal F=\mathcal B$,
$B_F=DL_0$, and $B_Y=1$. The definition of $\rho$ gives
\begin{align*}
    \E\sup_{\theta\in\Theta}
    |Z_{b_\theta}(w^\star)-\Cov(b_\theta(X),Y)|
    \le\frac{C(\rho+DL_0)}{\sqrt{u\T L^\dagger u}}~.
\end{align*}
The symmetrization inequality $\E Z\le2\E R$ established in the proof of
\cref{lem:bounded_empirical_comparison}, with coefficients $1/n$, yields
\begin{align*}
    \E\sup_{\theta\in\Theta}|\bar a_\theta-\mu_{a,\theta}|
        \le\frac{2\rho}{\sqrt n}~,
    \qquad
    \E\sup_{\theta\in\Theta}|\bar b_\theta-\mu_{b,\theta}|
        \le\frac{2\rho}{\sqrt n}~.
\end{align*}
Here we used the coefficient vector $\mathbf1_n/\sqrt n$ in
\cref{def:coefficient_empirical_rademacher}. Independence of the labels gives
$\E|\bar Y-\mu_Y|\le1/\sqrt n$ by the variance bound and Cauchy-Schwarz. Since
$|\bar Y|\le1$ and $|\mu_{b,\theta}|\le DL_0$, it follows that
\begin{align*}
    \E\sup_{\theta\in\Theta}|\bar b_\theta\bar Y-\mu_{b,\theta}\mu_Y|
    \le\frac{2\rho+DL_0}{\sqrt n}~.
\end{align*}

Combining these estimates with \cref{eq:sgd_estimated_loss} gives
\begin{align*}
    \E\sup_{\theta\in\Theta}|\widehat F_G(\theta)-F(\theta)|
    \le\frac{C(\rho+DL_0)}{\sqrt{u\T L^\dagger u}}
        +\frac{4\rho+DL_0}{\sqrt n}~.
\end{align*}
The bound $u\T L^\dagger u\le n$, established in the proof of
\cref{thm:shuffled_sgd}, absorbs the marginal terms into the first term after
increasing $C$, proving \cref{eq:sgd_uniform_loss_bound}.
\end{proof}

\begin{proof}[Proof of \cref{lem:sgd_finite_sum}]
The argument follows standard analyses of gradient descent (see e.g., \cite{bubeck2015convex,hazan2016introduction}). 
We bound the stochastic gradient second moment and telescope the projected-SGD
inequality, conditional on the sample. Each summand in \cref{eq:sgd_finite_sum}
is convex by the assumption on real labels, hence so is $\widehat F_G$.
Conditional on $\mathcal H_t$, the component gradients are fixed and $I_t$ is
uniform, proving the first identity in \cref{eq:sgd_conditional_gradient}. The
gradient bounds and the triangle inequality in the Euclidean norm on $\R^n$
yield
\begin{align*}
    \left(\E[\norm{g_t}_2^2\mid\mathcal H_t]\right)^{1/2}
    &\le L_0\left(\frac1n\sum_i(1+|\widetilde Y_i|)^2\right)^{1/2}\\
    &\le L_0(1+Q_G)=V_G~.
\end{align*}
Fix $\theta\in\Theta$. Euclidean projection onto the closed convex set $\Theta$
is nonexpansive, and $\Pi_{\Theta}(\theta)=\theta$. Applying this property to
the update $\theta_{t+1}=\Pi_{\Theta}(\theta_t-\eta g_t)$ and expanding the
squared norm gives
\begin{align*}
    \norm{\theta_{t+1}-\theta}_2^2
    &\le \norm{\theta_t-\eta g_t-\theta}_2^2\\
    &=\norm{\theta_t-\theta}_2^2-2\eta\langle g_t,\theta_t-\theta\rangle
      +\eta^2\norm{g_t}_2^2~.
\end{align*}
Rearranging isolates the inner product in terms of the decrease in squared
distance:
\begin{align*}
    \langle g_t,\theta_t-\theta\rangle
    \le
    \frac{\norm{\theta_t-\theta}_2^2-\norm{\theta_{t+1}-\theta}_2^2}{2\eta}
    +\frac{\eta}{2}\norm{g_t}_2^2~.
\end{align*}
Convexity gives $\widehat F_G(\theta_t)-\widehat F_G(\theta)
\le\langle\nabla\widehat F_G(\theta_t),\theta_t-\theta\rangle$.
Take conditional expectations, sum over $t$, and use the diameter bound and
\cref{eq:sgd_conditional_gradient}. Convexity at the average then gives
\begin{align*}
    \E_{\mathrm{alg}}\left[\widehat F_G(\bar \theta_T)-\widehat F_G(\theta)\mid S \right]
    \le\frac{D^2}{2\eta T}+\frac{\eta V_G^2}{2}
    =\frac{DV_G}{\sqrt T}~.
\end{align*}
Choose $\theta$ to minimize $\widehat F_G$ on the compact set $\Theta$. This
proves \cref{eq:sgd_empirical_optimization}.
\end{proof}

\begin{proof}[Proof of \cref{lem:sgd_pseudo_label_norm}]
We separate the constant and centered parts of the pseudo-label vector, then
compute the second moment using independence of the original labels. Let
$C_G=\Pi A\Pi$, $\mu_Y=\E Y$, and $\zeta=Y-\mu_Y\mathbf1_n$. The constant and
centered terms in \cref{eq:graph_pseudo_labels} are orthogonal, $C_GY=C_G\zeta$,
and $\norm{C_G}_\frob\le\norm{A}_\frob=(u\T L^\dagger u)^{-1/2}$. Thus
\begin{align*}
    Q_G^2=\bar Y^2+n\norm{C_G\zeta}_2^2
    \le1+n\norm{C_G\zeta}_2^2~.
\end{align*}
The coordinates of $\zeta$ are independent and centered, with variance at most
$1$. Cross terms therefore vanish, giving
\begin{align*}
    \E\norm{C_G\zeta}_2^2
    =\sum_{i,j}(C_G)_{ij}^2\E\zeta_j^2
    \le\norm{C_G}_\frob^2
    \le\frac{1}{u\T L^\dagger u}~.
\end{align*}
Consequently,
\begin{align*}
    \E Q_G^2
    \le1+\frac{n}{u\T L^\dagger u}
    \le\frac{2n}{u\T L^\dagger u}~,
\end{align*}
where the last inequality uses $u\T L^\dagger u\le n$. Taking square roots
proves \cref{eq:sgd_pseudo_label_bound}.
\end{proof}

\section{Properties of \texorpdfstring{$\widehat{\mathfrak
R}_X$}{coefficient-normalized complexity} and comparison to standard Rademacher
complexity}\label{app:rademacher_comparison}

In this appendix, we investigate the coefficient-normalized Rademacher
complexity $\widehat{\mathfrak R}_X(\hyps)$, its basic properties, compare it
with the standard notion of Rademacher complexity, and
investigate which function classes $\hyps$ are learnable at the rate
$1/\sqrt{\neff(G)}$.

Let $\hyps$ be nonempty and let $X=(X_1,\ldots,X_n)\in\cX^n$, with $n\ge1$.
Let $\eps=(\eps_1,\ldots,\eps_n)$ consist of independent Rademacher
signs. We define the empirical Rademacher complexity using the absolute-value:
\[
  {\mathfrak R}_X(\hyps) = \E_{\eps}\Bigg[\sup_{h\in
  \hyps}\Bigg|\frac1n\sum_{i=1}^n \eps_i\,h(X_i)\Bigg|\Bigg]~.
\]
The coefficient-normalized Rademacher complexity used in this paper is instead
\[
\widehat{\mathfrak R}_X(\hyps) =
\sup_{\alpha \in \R^n \colon \|\alpha\|_2 \le 1}
\E_{\eps}\Bigg[\sup_{h\in \hyps}\Bigg|\sum_{i=1}^n
\eps_i\alpha_i\,h(X_i)\Bigg|\Bigg]~.
\]
A closely related quantity is the \emph{minimax weighted Rademacher complexity} of \cite[Eq.~(3)]{mohri2019agnostic}: it maximizes, over mixture weights $\lambda$ in a subset of the simplex, the expected Rademacher average of the loss class in which each of the $m_k$ samples of domain $k$ receives the weight $\lambda_k/m_k$.
For fixed coefficients $\alpha_i$, this is a weighted Rademacher average
\citep[Definition~1]{sun2011two}. 

Note that the supremum over $\alpha$ sits outside the expectation
$\E_{\eps}$. If it were
moved inside, Cauchy-Schwarz would give
the different quantity
\begin{align*}
\E_\eps\sup_{\|\alpha\|_2\le1}\sup_{h\in\hyps}\left|\sum_i\eps_i\alpha_i
h(X_i)\right|
 =\sup_{h\in\hyps}\|(h(X_1),\ldots,h(X_n))\|_2~,
\end{align*}
so the Rademacher averaging would disappear.

Also note that, by virtue of the normalization $1/n$, we are expecting
${\mathfrak R}_X(\hyps)$ to be of the form $1/\sqrt{n}$ (this is the case, e.g.,
for classes with finite VC-dimension). On the other hand, from
\cref{thm:intro_affine}, since our generalization bounds are in the form
$\widehat{\mathfrak R}_X(\hyps)/{\sqrt{\neff(G)}}$, we are rather looking for
conditions on $\hyps$ that make $\widehat{\mathfrak R}_X(\hyps)$ a {\em
constant} independent of the sample size $n$.

\subsection{Basic properties}
We begin by presenting some elementary properties of $\widehat{\mathfrak
R}_X(\hyps)$.
\begin{proposition}[Elementary facts]\label{prop:elementary}
\leavevmode
\begin{enumerate}[label=(\alph*)]
  \item \emph{Sign invariance.} Since $\eps_i\alpha_i$ has the same
  distribution as $\eps_i|\alpha_i|$,
        one may restrict to $\alpha \ge 0$.
  \item \emph{The sphere suffices.} The objective is nonnegative and positively
  homogeneous in $\alpha$, so its supremum over the unit ball equals its
  supremum over $\|\alpha\|_2=1$.
  \item \emph{Nonnegativity.} $\widehat{\mathfrak R}_X(\hyps) \ge  0$.
  \item \emph{Monotonicity in the sample.} If $X'$ is a subsequence of $X$, then
    $\widehat{\mathfrak R}_{X'}(\hyps) \le \widehat{\mathfrak R}_X(\hyps)$ (to
    see this, simply pad $\alpha$ with zeros). Note that the standard
    ${\mathfrak R}_X(\hyps)$ lacks this property because its weights are fixed
    at $1/n$.
\item For every $X \in \cX^n$,
\[
  \max\Big\{\sqrt{n}\,{\mathfrak R}_{X}(\hyps),\ \sup_{1 \le i \le n} \sup_{h \in \hyps} \big| h(X_i) \big| \Big\}
  \;\le\; \widehat{\mathfrak R}_{X}(\hyps) \;\le\; \sup_{h\in
  \hyps}\big\|(h(X_1),\ldots,h(X_n))\big\|_2~.
\]
In particular, if $|h|\le B$ then $\widehat{\mathfrak R}_{X}(\hyps) \le
B\sqrt{n}$. For the lower bounds take $\alpha = \mathbf{1}_n/\sqrt{n}$ and
$\alpha = e_i$. The upper bound is Cauchy-Schwarz.
\end{enumerate}
\end{proposition}

Note that item (e) above shows that the natural scale of $\widehat{\mathfrak
R}_{X}(\hyps)$ is $\sqrt{n}\,{\mathfrak R}_{X}(\hyps)$. The extra supremum lets
the
weights concentrate on the sample points where $\hyps$ is richest.

The following are weighted counterparts of classical Rademacher-complexity
properties \citep[Theorem~12]{bartlett2002rademacher}. Item (f) below was proven
as \cref{lem:contractionlemma}, while item (c) below follows from (e).

\begin{proposition}[Structural properties]\label{prop:structural}
For nonempty classes $\hyps, \hyps', \hyps_1, \hyps_2$ and $c \in \R$, we have:
\begin{enumerate}[label=(\alph*)]
  \item $\hyps \subseteq \hyps' \Rightarrow \widehat{\mathfrak R}_{X}(\hyps)
  \le \widehat{\mathfrak R}_{X}(\hyps') $;
  \item $\widehat{\mathfrak R}_{X} (c\hyps) = |c|\,\widehat{\mathfrak
  R}_{X}(\hyps)$;
  \item $\big| \widehat{\mathfrak R}_{X}(\hyps + h_0) - \widehat{\mathfrak
  R}_{X}(\hyps) \big| \le \max_{1 \le i \le n} |h_0(X_i)|$ for any fixed
  function $h_0$;
  \item $\widehat{\mathfrak R}_{X}(\operatorname{conv} \hyps) =
  \widehat{\mathfrak R}_{X}(\hyps)$;
  \item $\widehat{\mathfrak R}_{X}(\hyps_1 + \hyps_2) \le \widehat{\mathfrak
  R}_{X}(\hyps_1) + \widehat{\mathfrak R}_{X}(\hyps_2)$;
  \item \emph{Contraction.} If $\phi$ is $L$-Lipschitz, then
        $\widehat{\mathfrak R}_{X}(\phi\circ \hyps) \le 2L\,\widehat{\mathfrak
        R}_{X}(\hyps)+|\phi(0)|$.
\end{enumerate}
\end{proposition}
For further illustration, we now provide bounds on $\widehat{\mathfrak
R}_X(\hyps)$ for two example classes $\hyps$.

\begin{example}[Finite class]\label{ex:massart}
If $|h| \le B$, then $\|(\alpha_1 h(X_1),\ldots, \alpha_n h(X_n))\|_2 \le B$,
and Massart's finite-class lemma applied to the signed evaluation vectors
\citep[Lemma~26.8]{shalev2014understanding} gives
$\widehat{\mathfrak R}_{X}(\hyps) \le B\sqrt{2\log(2|\hyps|)}$.
\end{example}

\begin{example}[Kernel ball]\label{ex:kernel}
Let $\hyps = \{x \mapsto \langle w, \Phi(x)\rangle : \|w\| \le D\}$ with kernel
$K$. Then
\[
  \widehat{\mathfrak R}_{X}(\hyps) = D\max_{i\in [n]}\|\Phi(X_i)\|~.
\]
The upper bound follows from
$\E_{\eps}\|\sum_i\eps_i\alpha_i\Phi(X_i)\| \le (\sum_i\alpha_i^2
K(X_i,X_i))^{1/2}$.
The lower bound comes from the choice $\alpha = e_{i}$, for some $i \in [n]$.
This is to be compared to the bound
$\sqrt{n}\,{\mathfrak R}_{X}(\hyps) \le
D(\frac1n\sum_{i=1}^n\|\Phi(X_i)\|^2)^{1/2}$ on the classical empirical
Rademacher complexity. Hence the
empirical $L^2$ norm is replaced by the exact maximum, and
the result still does not depend on $n$, provided $\|\Phi(X)\|$ is bounded uniformly
for all $X$. (This is the Hilbert space $R$-bound calculation discussed in
\citep[Section~7]{hytonen2008kato}.)
\end{example}

\newcommand{\tR}{\widehat{\mathfrak{R}}}
\newcommand{\hR}{{\mathfrak{R}}}
\newcommand{\cN}{\mathcal{N}}
\newcommand{\fat}{\mathrm{fat}}
\newcommand{\Pdim}{\mathrm{Pdim}}

\subsection{When is \texorpdfstring{$\tR_X(\hyps)$}{the complexity} bounded
independently of \texorpdfstring{$n$}{sample size}?}

Here we investigate more thoroughly when $\tR_X(\hyps)$ is bounded independently of $n$. In \cite[Lemma~1]{mohri2019agnostic}, the authors bound their weighted complexity for VC classes; for $\widehat{\mathfrak R}_X$, Massart's lemma combined with the Sauer-Shelah lemma gives the analogous bound $\widehat{\mathfrak R}_X(\hyps) = O(\sqrt{d \log(en/d)})$ when $\hyps$ is a VC class with VC dimension $d$. In \cref{lem:vc_complexity}, we showed a tighter bound without the log factor, $\widehat{\mathfrak R}_X(\hyps) = O(\sqrt{d+1})$. In this section, we further investigate such bounds for more general hypothesis classes $\hyps$.

We say $\tR_X(\hyps)$ is \emph{$n$-independent} if
\begin{align}\label{eq:n_independence_def}
  \sup_{n\ge1}\ \sup_{X\in\cX^n}\tR_X(\hyps) < \infty ~.
\end{align}
Note this condition does \emph{not} assert that the quantity $\tR_X(\hyps)$ is
itself independent of $n$, it rather asserts that $\tR_X(\hyps)$ is
\emph{upper-bounded} by an $n$-independent quantity. Set $p_i=\alpha_i^2$ and
let $\Delta_n=\{p\in[0,1]^n:\sum_i p_i=1\}$. These are weights on sample
indices, including when inputs repeat. By sign invariance and the sphere
reduction of \cref{prop:elementary}(b), we can rewrite
\begin{align}\label{eq:normalizedrademacher_distribution_rewrite}
  \tR_X(\hyps) = \sup_{p\in\Delta_n}\E_{\eps}\sup_{h\in \hyps}
  \Bigg|\sum_{i=1}^n\eps_i\sqrt{p_i}\,h(X_i)\Bigg|~.
\end{align}

For $p\in\Delta_n$, define $\mu_p=\sum_i p_i\delta_{X_i}$, combining masses at
repeated inputs if necessary. For a finitely supported probability measure
$\mu$, write $\|h-g\|_{L_2(\mu)}=(\int|h-g|^2\,d\mu)^{1/2}$. Let
$\cN(\vartheta,\hyps,L_2(\mu))$ be the minimum number of closed balls of radius
$\vartheta$, centered in $\hyps$ in this pseudometric, needed to cover $\hyps$.
If $|h|\le B$ for every $h\in\hyps$, define the sample-dependent entropy
integral
\begin{align*}
 J_X(\hyps)=\sup_{p\in\Delta_n}\int_0^{2B}\sqrt{\log\cN(\vartheta,\hyps,L_2(%
 \mu_p))}\,d\vartheta.
\end{align*}

\begin{proposition}[Entropy integral conditions]\label{prop:suff-nec}
We have the following conditions for $n$-independence of $\tR_X(\hyps)$.
\begin{enumerate}[label=(\alph*)]
  \item \emph{(Sufficient.)}
  $\sup_{n\ge1}\sup_{X\in\cX^n}J_X(\hyps)<\infty$ and $|h| \le B$ for all $h \in
  \hyps$ for some $B>0$ implies $\tR_X(\hyps)$ is $n$-independent. This is
  because there is a universal constant $C > 0$ such that
  $$
  \tR_X(\hyps) \le B+C\,J_X(\hyps)
  $$
  for all $n \ge 1, X \in \cX^n$.

  \item \emph{(Necessary.)}
Suppose $\tR_X(\hyps)$ is $n$-independent. Then
$\hR_{X'}(\hyps)=O(1/\sqrt{|X'|})$ uniformly over all sample sizes, samples $X$,
and nonempty subsequences $X'$ of $X$, with a common constant and no logarithmic
factor, where $\hR_{X'}$ denotes the standard Rademacher complexity.
\end{enumerate}
\end{proposition}

\begin{proof}
For (a), define the process $Z_h = \sum_{i=1}^n \eps_i\sqrt{p_i}\,h(X_i)$,
indexed by $h \in \hyps$. Consider any $h_0 \in \hyps$ and write
\begin{align*}
\E_\eps \sup_{h \in \hyps} |Z_h| \le \E_\eps |Z_{h_0}| + \E_\eps \sup_{h \in
\hyps} |Z_h - Z_{h_0}|~.
\end{align*}
Note that by Hoeffding's inequality, the process $Z_h-Z_{h_0}$
is sub-Gaussian with respect to the (pseudo-)metric $\|h-h'\|_{L_2(\mu_p)}$.
Dudley's integral inequality (e.g., \citep[Theorem~8.1.3]{vershynin2026high})
therefore gives $\E_\eps \sup_{h \in \hyps} |Z_h - Z_{h_0}| \le C J_X(\hyps)$.
Since $\E_\eps |Z_{h_0}| \le \sqrt{\E_\eps Z_{h_0}^2} \le B$ by the fact that
$\eps_1,\ldots, \eps_n$ are independent and zero-mean, (a) follows upon
taking supremums over $p \in \Delta_n$.

For (b), note that for every $X'\subseteq X$,
$\tR_X(\hyps) \ge \sqrt{|X'|}\,\hR_{X'}(\hyps)$ by Proposition
\ref{prop:elementary}(e). Placing uniform weights on $X'$ and zeros elsewhere,
we immediately see that $n$-independence of $\tR_X(\hyps)$ forces
$\hR_{X'}(\hyps) = O(1/\sqrt{|X'|})$ uniformly over subsamples $X'$.
\end{proof}
For binary classes with finite VC dimension, the necessary condition on
$\hR_{X'}(\hyps)$ in \cref{prop:suff-nec}(b) follows from the usual
VC Rademacher estimate \citep[Remark~8.3.16]{vershynin2026high}.
Moreover, the family for which $\tR_X(\hyps)$ is \emph{$n$-independent} is
closed under convex hulls, scaling
and Lipschitz composition (\cref{prop:structural}).
The following table enumerates several function classes for which $\tR_X(\hyps)$
is independent of $n$.

\begin{center}
\renewcommand{\arraystretch}{1.25}
\begin{tabular}{>{\raggedright}p{0.38\textwidth}
>{\raggedright}p{0.25\textwidth} p{0.28\textwidth}}
\toprule
\textbf{Function class $\hyps$} & \textbf{Bound on $\tR_X(\hyps)$} &
\textbf{Reason} \\
\midrule
Finite, $|h|\le B$ & $B\sqrt{2\log(2|\hyps|)}$ & \cref{ex:massart} \\
Kernel ball, $\|w\|\le D$, $\|\Phi\|\le R$ & $D\max_i\|\Phi(X_i)\|\le DR$ &
\cref{ex:kernel} \\
$\ell_1$-ball linear in $\R^d$, $\|w\|_1 \leq D$, $\|x\|_\infty\le R$ & $D
R\sqrt{2\log(2d)}$ & Convex hull of $2d$ functions \\
Binary output, VC dimension $d\ge0$ & $O(\sqrt{d+1})$ &
\cref{sec:vc_shuffled_learning} (proof of \cref{lem:vc_complexity}
therein) \\
$B$-bounded and $L$-Lipschitz on $[0,1]$ & $O(B+\sqrt{LB})$ & Grid entropy
estimate below \\
H\"older/Sobolev on $[0,1]^d$, smoothness $s>d/2$ \citep[Theorem~2.7.1 and
Corollary~2.7.2]{VW96} & $O(1)$ & $\log\cN\big(\vartheta,\hyps,L_\infty\big) =
O(\vartheta^{-d/s})$, $d/s<2$ \\
\bottomrule
\end{tabular}
\end{center}

To justify the complexity bound for bounded Lipschitz functions on $[0,1]$ in
the table, note that quantizing values on a grid of mesh proportional to
$\vartheta/L$ gives
\begin{align*}
 \log\cN(\vartheta,\hyps,L_\infty)\le
 C\bigl(\log(1+B/\vartheta)+L/\vartheta\bigr),
 \qquad 0<\vartheta\le2B.
\end{align*}
Here $\|h-g\|_{L_\infty}=\sup_x|h(x)-g(x)|$, and $\cN(\vartheta,\hyps,L_\infty)$
denotes the covering number of $\hyps$ with balls of radius $\vartheta$, with
centers in $\hyps$, needed to cover $\hyps$ in this metric. The first grid value
has $O(1+B/\vartheta)$ quantized choices; each subsequent value has a constant
number of choices by the Lipschitz constraint. Choosing a representative for
each occupied pattern gives the cover. Integrating its square root yields
$O(B+\sqrt{LB})$.

On the other hand, the following are cases where it is immediate that
$\tR_X(\hyps)$ is {\em not} $n$-independent:
\begin{itemize}
  \item \emph{Smoothness $s<d/2$}, e.g.\ Lipschitz functions on $[0,1]^d$ with
  $d\ge3$.
        Put $n$ bumps of height $\asymp n^{-s/d}$ on a grid and uniform weights
        on
        their centers. This gives $\tR_X =\Omega( n^{1/2-s/d})\to\infty$, for $n
        \rightarrow \infty$ (e.g., \cite[Sect. 2.6]{tsybakov2009introduction})
  \item Any class for which a lower bound shows that $\sup_{X\in\cX^n}\sqrt
  n\,\hR_X(\hyps)$ is unbounded
        (\cref{prop:suff-nec}(b)).
\end{itemize}

\subsection{Conditions based on pseudo-dimension and fat-shattering dimension}

Recall that for a class of functions $\hyps =\{h\,:\,\cX \mapsto \cZ
\subseteq \R\}$, the {\em pseudo-dimension} (or {\em sub-graph dimension})
$\Pdim(\hyps)$ is simply the VC-dimension of the class $\hyps' = \{ (x,\theta)
\mapsto \one{(h(x) \geq \theta)}\,:\,h \in \hyps\}$ on $\cX \times \R$
\cite{pollard1990empirical}. That is, $\Pdim(\hyps)$ is the largest integer $k$
such that there exists a finite subset of distinct points $X = \{X_1, \ldots,
X_k\} \subseteq \cX$ and thresholds $\mathbf{r} = (r_1, \ldots, r_k) \in \R^k$
so that for all $b \in \{0,1\}^k$, there exists a function $h \in \hyps$
satisfying
\begin{align*}
\one\{h(X_i) \ge r_i\} = b_i \qquad \text{for all } i = 1,\ldots, k~.
\end{align*}
If arbitrarily large such $X$ exist, then $\Pdim(\hyps)=\infty$.

\begin{proposition}[Pseudo-dimension condition]\label{prop:pdim}
Let $\hyps$ be a class of functions with $|h| \leq B$ and pseudo-dimension
$\Pdim(\hyps) = d<\infty$. Then, for some universal constant $C>0$,
$$
\tR_X(\hyps)\le C\,B\sqrt{d+1}
$$
for all $n\ge1$ and $X\in\cX^n$.
\end{proposition}
\begin{proof}
If $B=0$, the claim is immediate. If $d=0$, all functions coincide and
Cauchy-Schwarz gives $\tR_X(\hyps)\le B$. Hence assume $B>0$ and $d\ge1$. Let
us start with the case where $h \in [0,2B]$. Then from\footnote
{
The VC-subgraph covering bound is also stated in \citep[Theorem~2.6.7]{VW96}.
}
\cite{haussler1995sphere}, for any probability measure $\mu$ on $\cX$ and any
scale $\vartheta \in (0, 2B]$, the packing number $\cM\big(\vartheta, \hyps,
L_1(\mu)\big)$ of $\hyps$ under the $L_1(\mu)$ metric satisfies
\begin{align}\label{eq:haussler_bd_packing}
  \cM\big(\vartheta, \hyps, L_1(\mu)\big) \le e (d + 1) \left(
  \frac{4eB}{\vartheta} \right)^d~.
\end{align}
To apply the above to $\tR_X(\hyps)$, we consider any $p \in \Delta_n$ and
control the covering numbers of $\hyps$ under the $L_2(\mu_p)$ metric, where we
recall the definitions
$\|f - g\|_{L_2(\mu_p)} = \left(\E_{X \sim \mu_p} [f(X) -
g(X)]^2\right)^{1/2}$ and $\mu_p = \sum_i p_i \delta_{X_i}$.
Since $\hyps$ is uniformly bounded in $[0, 2B]$, we can relate the $L_1$ and
$L_2$ geometries using the standard point-wise comparison:
\[
  |f(X) - g(X)|^2 \le 2B\,|f(X) - g(X)| \quad \text{for all } X \in \mathcal{X}
  ~.
\]
Taking expectations on both sides yields the norm inequality:
\[
  \|f - g\|_{L_2(\mu_p)}^2 \le 2B\,\|f - g\|_{L_1(\mu_p)}~.
\]
This inequality implies that any $\vartheta$-packing under the $L_2(\mu_p)$
metric is a $\vartheta^2/(2B)$-packing under $L_1(\mu_p)$.
Substituting into Haussler's bound~\cref{eq:haussler_bd_packing} yields
\[
  \log \mathcal{N}\big(\vartheta, \hyps, L_2(\mu_p)\big) \le \log \cM\big(
  \vartheta^2/(2B), \hyps, L_1(\mu_p) \big)
  \le C d \log\left( \frac{CB}{\vartheta} \right)~,
\]
uniformly in $\mu_p$, with a universal $C>2$. 
Integrating and taking supremums over $p \in \Delta_n$ gives $J_X(\hyps) \le
C\,B\sqrt{d+1}$. \cref{prop:suff-nec}(a) thus gives $\tR_X(\hyps)\le
C\,B\sqrt{d+1}$; the additional additive term of at most $B$ is absorbed into
$C$. Classes with values in $[-B,B]$ are
handled by translation (\cref{prop:structural}(c)), again absorbing
the additive term by increasing $C$.
\end{proof}

The result of \cref{prop:pdim} is just a {\em sufficient} condition, as there
are well-known examples for which the bound is not tight. For instance, for
$\hyps = \{\langle w,\cdot\rangle:\|w\|_2\le D\}$ on the radius-$R$ ball of
$\R^m$, the pseudo-dimension bound gives $\tR_X(\hyps) \leq C D R\sqrt{m+1}$,
whereas we have already seen via a direct argument (\cref{ex:kernel}) a bound of
the form $DR$ \citep{mendelson2004shattering}.

A more refined set of conditions is provided by fat-shattering
\citep{kearns1994efficient, bartlett1994fat}. Recall that a finite subset of
points $X = \{X_1, \dots, X_k\} \subseteq \cX$ is said to be
\emph{$\gamma$-shattered} by $\hyps$ if there exists a vector of real-valued
witnesses (or thresholds) $\mathbf{r} = (r_1, \dots, r_k) \in \R^k$ such
that, for every binary sign vector $(\eps_1, \dots, \eps_k) \in \{-1,
+1\}^k$, there exists a function $h \in \hyps$ satisfying:
\[
  \eps_i \big(h(X_i) - r_i\big) \ge \gamma \qquad \text{for all } i = 1,
  \dots, k~.
\]
Then the fat-shattering dimension of $\hyps$ at scale $\gamma > 0$, denoted by
$\fat_\gamma(\hyps)$, is the cardinality of the largest subset $X \subseteq \cX$
that is $\gamma$-shattered by $\hyps$. If arbitrarily large finite subsets can
be $\gamma$-shattered, then $\fat_\gamma(\hyps) = \infty$.

The fat-shattering dimension generalizes classic non-scale-sensitive complexity
measures by capturing behavior at a specific resolution scale. In particular:
\begin{itemize}
  \item The pseudo-dimension $\Pdim(\hyps)$ corresponds to the limit of the
  fat-shattering dimension as the resolution scale $\gamma$ approaches zero:
  \(
    \Pdim(\hyps) = \lim_{\gamma \to 0^+} \fat_\gamma(\hyps)~.
  \)
  Consequently, $\fat_\gamma(\hyps) \le \Pdim(\hyps)$ holds for all $\gamma > 0$
  \citep{kearns1994efficient}.
  \item For binary-valued classes $\hyps \subseteq \{0, 1\}^\mathcal{X}$, the
  values of the witnesses may always be chosen at $r_i = 1/2$. For any scale $0
  < \gamma \le 1/2$, the threshold requirement reduces to standard binary
  shattering, meaning the fat-shattering dimension is constant and recovers the
  VC-dimension:
  $\fat_\gamma(\hyps)$ is equal to the VC-dimension of $\hyps$ for all $\gamma
  \in (0, 1/2]$ \citep{alon1997scale}.
\end{itemize}

\begin{proposition}[Fat-shattering conditions]\label{prop:fat}
Let $\hyps$ be such that $|h| \leq B$ for all $h \in \hyps$. Then:
\begin{enumerate}[label=(\alph*)]
\item \emph{(Necessary.)} If $\tR_X(\hyps)$ is $n$-independent and uniformly
upper bounded by constant $M > 0$, then $\fat_\gamma(\hyps)\le M^2/\gamma^2$ for
all $\gamma>0$.
\item \emph{(Sufficient.)} If $\fat_\gamma(\hyps)\le C\gamma^{-p}$ for
$0<\gamma\le B$, some $0\le p<2$, and a finite class-dependent constant $C$,
then $\tR_X(\hyps)$ is $n$-independent.
\end{enumerate}
\end{proposition}
For $B$-bounded functions, $\fat_\gamma(\hyps)=0$ when $\gamma>B$; smaller
scales test increasingly fine distinctions between function values. Note also
that sufficiency of the exponent $p<2$ in \cref{prop:fat}(b) already
appears for $n$-independence of the ordinary Gaussian complexity in
\citep[Theorem~10]{bartlett2002rademacher}.

\begin{proof}
(a) If $X$ contains $k$ points $\gamma$-shattered by $\hyps$, then
$$
\tR_X(\hyps)\ge\gamma\sqrt k~.
$$
Hence
$
\sup_{n\ge1}\ \sup_{X\in\cX^n}\tR_X(\hyps)\le M
$
implies
$
k\le M^2/\gamma^2~.
$
To see why the above display holds, denote the witnesses by $(r_1, \dots, r_k)$. For
each $(\eps_1,\ldots,\eps_k)$,
there exists $h \in \hyps$ satisfying $\eps_i(h(X_i)-r_i)\ge\gamma$ for all
$i$. Consider uniform weights $\alpha_i=1/\sqrt k$ supported on the $k$
$\gamma$-shattered points. Since $\E_\eps \sum_i\eps_i\alpha_i r_i = 0$, it
follows that $\E_\eps \sup_{h \in \hyps} \Big|\sum_i\eps_i\alpha_i h(X_i)
\Big| \ge \gamma\sum_i\alpha_i=\gamma\sqrt k$.

(b) By the Mendelson-Vershynin bound~\cite{mendelson2003entropy}, the metric
entropy under any probability measure is uniformly controlled by the
scale-sensitive fat-shattering dimension, independently of the sample size $n$.
Specifically, there exist universal constants $c, C > 0$ such that for every
probability measure $\mu$ on $\cX$ and any resolution scale $\vartheta \in (0,
B]$, the covering numbers $\mathcal{N}\big(\vartheta, \hyps, L_2(\mu)\big)$
satisfy:
\begin{align}\label{eq:fatshatteringcoveringcontrol}
  \log \mathcal{N}\big(\vartheta, \hyps, L_2(\mu)\big) \le C
  \operatorname{fat}_{c \vartheta}(\mathcal{H})
  \log\left(\frac{2B}{\vartheta}\right)~.
\end{align}
Hence the Dudley integral $J_X(\hyps)$ is $n$-independent when $p<2$. By
\cref{prop:suff-nec}(a), the same applies for $\tR_X(\hyps)$.
\end{proof}
The Mendelson-Vershynin bound~\cite{mendelson2003entropy} also gives for
universal constants $c,C>0$ the inequality $c
\operatorname{fat}_{C\vartheta}(\mathcal{H}) \le \log
\mathcal{N}\big(\vartheta\big)$, where $\log \mathcal{N}\big(\vartheta\big) =
\sup_\mu \log \mathcal{N}\big(\vartheta, \hyps, L_2(\mu)\big)$ and where the
$\sup$ is taken over all finitely supported probability measures. It follows
that a log covering exponent $\log \mathcal{N}\big(\vartheta\big) =
O(\vartheta^{-p})$ yields the same exponent $p$ for fat shattering.

The following table contains examples of function classes $\hyps$ for which the
condition $\fat_\gamma(\hyps)=O(\gamma^{-p})$, $p<2$ implies that $\tR_X(\hyps)$
is $n$-independent.
The first four rows of the table give fat-shattering dimension bounds; the last
two give log-covering bounds uniform over finitely supported probability
measures. The envelopes and other class parameters are fixed, and the last
column tests the displayed sufficient criterion $p<2$ from Proposition
\ref{prop:fat}. 

\begin{center}
\renewcommand{\arraystretch}{1.25}
\begin{tabular}{>{\raggedright}p{0.45\textwidth} >{\raggedright}p{0.2\textwidth}
>{\raggedright}p{0.08\textwidth} p{0.15\textwidth}}
\toprule
\textbf{Class (uniformly bounded)} & $\fat_\gamma$/$\log \mathcal{N}(\vartheta)$
& $p$ & $p<2$? \\
\midrule
Finite pseudo-dimension $d$ & $\le d$ & $0$ & yes \\
Monotone $[0,1]\to[0,1]$ & $O(1/\gamma)$ & $1$ & yes \\
Bounded variation $V$ on $[0,1]$ & $O(1+V/\gamma)$ & $1$ & yes \\
Lipschitz on $[0,1]^d$ & $\Theta(\gamma^{-d})$ & $d$ & iff $d=1$ \\
Bounded convex Lipschitz on a fixed convex body in
$\R^d$~\citep[Theorem~6]{Bro76} & $O(\vartheta^{-d/2})$ & $d/2$ & iff $d\le3$ \\
Convex hull of a class with uniform
$\mathcal{N}\big(\vartheta\big)=O(\vartheta^{-V})$, $V>0$
\citep[Theorem~2.6.9]{VW96} & $O(\vartheta^{-2V/(V+2)})$ & $\frac{2V}{V+2}$ &
always \\
\bottomrule
\end{tabular}
\end{center}

Note that the condition $\fat_\gamma(\hyps)\lesssim\gamma^{-p}$ with
$p<2$ is sufficient but not necessary for $n$-independence. Indeed, consider the
class $\hyps=\{x\mapsto\langle w,x\rangle:\|w\|_2\le D\}$ on
$\cX=\{x\in\ell_2:\|x\|_2\le R\}$, with $D,R>0$.
Following the discussion of \cref{ex:kernel}, we obtain $\tR_X(\hyps) \le DR$
for all $n \ge 1$ and $X$ of size $n$; this is the Hilbert space $R$-bound
calculation discussed in \citep[Section~7]{hytonen2008kato}.
However, by taking orthogonal inputs $X_i = Re_i$ and thresholds $r_i=0$, the
Hilbert-ball shattering calculation gives
\[
  \fat_\gamma(\hyps) \ge \lfloor(DR/\gamma)^2\rfloor~.
\]
See \citep{mendelson2004shattering}. Consequently, this class satisfies no bound
$\fat_\gamma(\hyps)=O(\gamma^{-p})$ with $p<2$.
(On the other hand, Talagrand's generic chaining \cite{talagrand1996majorizing}
recovers an $O(DR)$ bound for linear classes and Hilbert balls.)

\subsection{Properties of the multiclass complexity}\label{app:rademacher_multiclass} 

We also present upper bounds on the
quantity $\multiclassrademacherstandard_X(\hyps)$, defined in
\cref{lem:multiclass_contraction}, for various hypothesis classes $\hyps$. Recall that this quantity governs the statistical rate of 2) in
\cref{thm:affine_learning_multiclass}
through $\multiclassrademachernormalized_X(\hyps)$ as per \cref{lem:multiclass_contraction}, and that we showed in \cref{lem:mauermulticlassrademacher_natarajanbd} that $\multiclassrademacherstandard_X(\hyps) = O(\sqrt{d
\log(nk)})$ when $\hyps$ has Natarajan dimension $d$. 

We now discuss several other conditions that lead to an upper bound on $\multiclassrademacherstandard_X(\hyps)$. In the following discussion, define $n$-independence of $\multiclassrademacherstandard_X(\hyps)$ analogously
to \cref{eq:n_independence_def}.

Consider a multi-class function space $\hyps$ made up of predictors $h = (h_1,\ldots, h_k)\,:\,\cX \rightarrow \cZ$, 
and let $\hyps_r = \{x \mapsto h_r(x)\,:\,
h \in \hyps\}$, for $r \in [k]$.
We first note that we have $\multiclassrademacherstandard_X(\hyps) \le Mk$ whenever $\tR_X(\hyps_r) \le M$ for
all $r \in [k]$. This follows from
\begin{align*}
\multiclassrademacherstandard_X(\hyps) \le \sum_{r=1}^k \E_\eps \sup_{h_r \in \hyps_r} \sum_{i=1}^n \eps_{ir} \alpha_i h_r(X_i)
\le \sum_{r=1}^k \tR_X(\hyps_r)\,.
\end{align*}
In the sequel, we focus on the dependence on the number of classes $k$. In fact, there are a number of relevant examples where $\multiclassrademacherstandard_X(\hyps)$ admits an upper bounded with a much better dependence on $k$. The first two examples were considered in \cite{maurer2016vector}, Section 4, where the author investigated the complexity measure $\E_\eps \sup_{f \in \cF} \sum_{i,r} \eps_{ir} f_r(X_i)$ for these two examples. The third example encompasses certain regularized SVMs considered by \cite{lei2019data}, who provided bounds for several other function spaces for a similar complexity measure. The main difference between our work and \cite{maurer2016vector, lei2019data} is that our complexity measure involves an outer supremum over $\alpha$.

For these examples, we suppose that $\hyps$ takes the form $\phi \circ \cG$, where $\cG:\cX \rightarrow \R^k$ is another function class and $\phi$ is the Euclidean projection of vectors in $\R^k$ onto the $k$-dimensional probability simplex $\Delta_k=\{p\in\R^k:p_r\ge0,\,\sum_{r=1}^k p_r=1\}$. This representation is needed to ensure that the predictions form a valid probability distributions over the $k$ classes, as per the discussion after \cref{thm:affine_learning_multiclass} in \cref{sec:multiclass_shuffled_learning}. In particular, the bound in~\cref{eq:multiclass_G_result} therein shows that to upper bound the excess risk $\popl(\widehat h)-\inf_{h\in\hyps}\popl(h)$ for such $\hyps$, 
it suffices to upper bound $\multiclassrademacherstandard_X(\cG)$. We now present such a bound for several examples of $\cG$.

\begin{example}[Linear predictors with a Hilbert-Schmidt constraint]\label{ex:linearHS}
Let $\cU$ be a real Hilbert space with inner product $\langle \cdot, \cdot \rangle$ and norm $\norm{\cdot}$ and consider a fixed map $\Phi:\cX \rightarrow \cU$. Suppose the hypothesis class $\hyps = \phi \circ \cG$, where $\cG$ consists of linear maps of the form
\begin{align*}
\cG = \left\{x \mapsto W \Phi(x)\,:\, \norm{W}_{\HS} \le D \right\}\,,
\end{align*}
where $W:\cU \rightarrow \R^k$ and $\norm{\cdot}_\HS$ is the Hilbert-Schmidt norm. Then we have the bound 
\begin{align}\label{eq:linearHSmulticlassex}
\multiclassrademacherstandard_X(\cG) \le D\sqrt{k} \max_i \norm{\Phi(X_i)}~.
\end{align}
Indeed, letting $w_1, \ldots, w_k \in \cU$ denote the rows of $W$, $g_r$ denote the $r$-th component function of $g$, and $Z_r = \sum_{i=1}^n \eps_{ir} \alpha_i \Phi(X_i)$, we have 
\begin{align*}
\E_\eps \sup_{g \in \cG} \sum_{i=1}^n \sum_{r=1}^k \eps_{ir} \alpha_i g_r(X_i) = \E_\eps \sup_{w_r\,:\,\sum_r \norm{w_r}^2 \le B} \sum_{r=1}^k \langle w_r, Z_r \rangle \le \E_\eps \left[ D\Big(\sum_{r=1}^k \norm{Z_r}^2 \Big)^{1/2} \right]~.
\end{align*}
We obtain by direct calculation that each $\E_\eps \norm{Z_r}^2=\sum_{i=1}^n \alpha_i^2 \norm{\Phi(X_i)}^2$, and thus combining with the above inequality, applying Jensen's inequality, and taking supremums over $\norm{\alpha}_2 \le 1$ yields~\cref{eq:linearHSmulticlassex}.
\end{example}

\begin{example}[Ball in reproducing kernel Hilbert space]
A generalization of the above example is when $\cF$ is a reproducing kernel Hilbert space (RKHS) of functions $f:\cX \rightarrow \R^k$ with kernel $K$, inner product $\langle \cdot,\cdot\rangle$, and norm $\norm{\cdot}$, and 
\begin{align*}
\hyps = \phi \circ \cG \quad\text{where}\quad \cG = \left\{ g \in \cF\,:\, \norm{g} \le D \right\}~.
\end{align*}
Then we have the bound 
\begin{align}\label{eq:RKHSmulticlassex}
\multiclassrademacherstandard_X(\cG) \le B\sqrt{\max_i \tr K(X_i, X_i)}~.
\end{align}
We obtain \cref{ex:linearHS} by taking $K(x,y) = \langle \Phi(x), \Phi(y) \rangle I_k$.

To justify the bound, let $e_1, \ldots, e_k$ be the standard basis vectors of $\R^k$. By the reproducing property, we have $g_r(X_i) = \langle g, K(\cdot, X_i) e_r \rangle$. Thus letting $Z = \sum_{i,r} \eps_{ir} \alpha_i K(\cdot, X_i) e_r$, we have 
\begin{align*}
\E_\eps \sup_{g \in \cG} \sum_{i=1}^n \sum_{r=1}^k \eps_{ir} \alpha_i g_r(X_i) = \E_\eps \sup_{\norm{g} \le D} \langle g, Z \rangle \le D\sqrt{\E_\eps \norm{Z}^2}~.
\end{align*}
A direct computation using the reproducing property gives $\E_\eps \norm{Z}^2 = \sum_i \alpha_i^2 \tr K(X_i, X_i)$, and taking supremums over $\norm{\alpha}_2 \le 1$ yields~\cref{eq:RKHSmulticlassex}.
\end{example}

\begin{example}[Regularized multiclass SVM]
Consider when $\hyps = \phi \circ \cG$ and $\cG$ satisfies the following coordinatewise decomposition for some other function space $\cF:\cX \rightarrow \R$ and some set of real coordinates $w_r \in \R, 1 \le r \le k$:
\begin{align}\label{eq:logkmulticlassex}
\cG = \left\{ x \mapsto \left(w_1 f_1(x), \ldots, w_k f_k(x)\right) \,:\, f_1, \ldots, f_k \in \cF\,,\,\sum_{r=1}^k |w_r| \le D \right\}~.
\end{align}
A concrete example of such $\hyps$ is the block-$\ell_{2,1}$-constrained
multiclass SVM considered by \cite{lei2015multi,lei2019data}. In particular, this example corresponds to the case where, for some real Hilbert space $\cU$ with inner product $\langle \cdot, \cdot\rangle$ and norm $\norm{\cdot}$, and some $\Phi:\cX \rightarrow \cU$, we have 
\begin{align*}
\cF = \left\{ x \mapsto \langle u, \Phi(x) \rangle\,:\, \norm{u} \le 1\right\}~.
\end{align*}
Indeed, taking the above definition of $\cF$ in~\cref{eq:logkmulticlassex}, it follows that
\begin{align*}
\cG = \left\{ x \mapsto \left( \langle v_1, \Phi(x) \rangle, \ldots, \langle v_r, \Phi(x) \rangle \right)\,:\, v_1, \ldots, v_r \in \cU\,,\, \sum_{r=1}^k \norm{v_r} \le D \right\}~.
\end{align*}
This is precisely the example (4) of \cite{lei2019data} with the block $\ell_{2,1}$-norm, $\norm{\cdot}_{2,1}$, that they consider. 

For $\cG$ of the form~\cref{eq:logkmulticlassex}, we claim that if all $f\in \cF$ are uniformly
bounded by $B$ and $\sup_{n\geq 1} \sup_{X \in \cX^n} \tR_X(\cF) \le M$, then for a universal constant $C>0$,
\begin{align}\label{eq:multiclasscomplexity_log_claim}
\multiclassrademacherstandard_X(\cG) \le CD\big( M + B \sqrt{\log k}
\big)~.
\end{align}
A similar argument was provided in \cite{maurer2014inequality}; here, we give a
self-contained proof. Fixing $\alpha$ with $\|\alpha\|_2 \le 1$ and writing
$T_r = \sup_{f \in \cF} |\sum_{i=1}^n \eps_{ir} \alpha_i f_r(X_i)|$, we have
\begin{align*}
\E_\eps \sup_{g\in\cG} \sum_{i=1}^n \sum_{r=1}^k \eps_{ir} \alpha_i g_r(X_i) \le \E_\eps \sup_{\|w\|_1 \le D} \sum_{r=1}^k |w_r| T_r = D \max_{1 \le r \le k}
T_r~.
\end{align*}
By definition of $\tR_X$, we have $\E T_r \le M$, while changing each
$\eps_{ir}$ changes $T_r$ by at most $2B |\alpha_i|$. Hence each $T_r - \E T_r$ is sub-Gaussian with parameter at most $B^2$, which yields by standard bounds \cite{vershynin2026high} that
\begin{align*}
\E \max_{1 \le r \le k} T_r \le M + B\sqrt{2\log k}~.
\end{align*}
Combining with the preceding display
proves~\cref{eq:multiclasscomplexity_log_claim}.
\end{example}

\section{Supporting technical claims}\label{app:helping_claims}
Here, we prove supporting claims and detail several examples used in this paper:
our assumption that $G$ is matching-covered without loss of generality, various
bounds controlling the Laplacian energy, and a proof of our claim on affine
losses from exponential families.

\subsection{Matching-Covered Reduction} \label{app:matching_covered}

In this appendix, we justify our simplifying assumption from
\cref{sec:problem_setting} that the bipartite graph $G$ is matching-covered. Let
us call an edge \emph{allowed} if it belongs to at least one perfect matching.
The \emph{matching-covered reduction} of $G$ is the subgraph obtained by
deleting all non-allowed edges. Note that this reduction preserves the set of
perfect matchings of $G$ exactly.

\subsubsection{Why preprocessing is necessary} \label{app:el_counterexample}

The matching-covered reduction of $G$ preserves the affine-hull optimization
problem over perfect matching indicators, but it need not preserve the raw
electrical flow energy $u\T L^\dagger u$ if it is computed on the original,
unreduced graph. The following example makes this distinction explicit.

\begin{example} \label{ex:el_counterexample}
For any $n \ge 2$, consider the ``lower-triangular'' bipartite graph
\begin{align*}
G_n = (U_n \cup V_n,E_n),
\qquad
E_n = \{(u_i,v_j) : 1 \le j \le i \le n\},
\end{align*}
where $U_n=\{u_1,\dots,u_n\}$ and $V_n=\{v_1,\dots,v_n\}$.
\end{example}

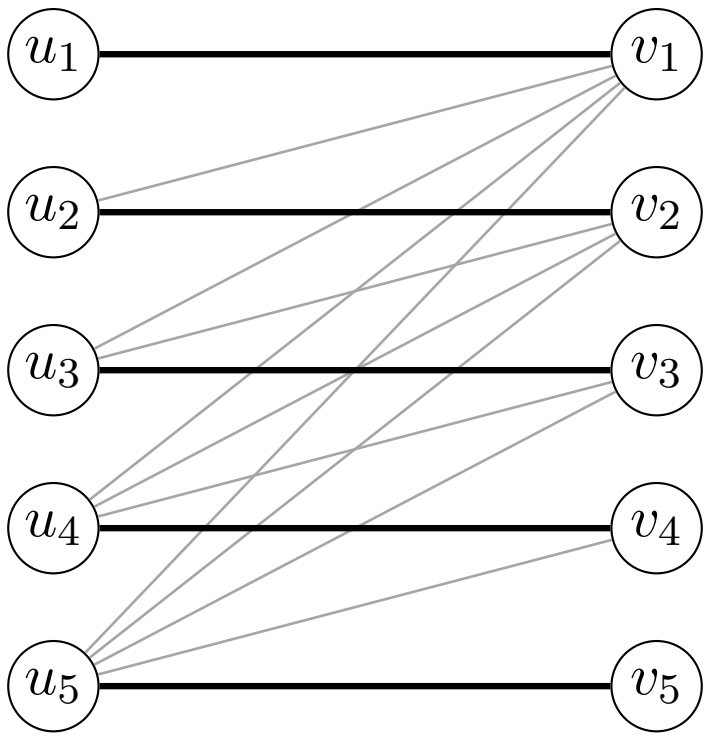
\begin{figure}[t]
\centering
\begin{tikzpicture}[scale=0.95]
\tikzstyle{vertex}=[circle,draw,fill=white,inner sep=1.2pt,minimum size=17pt]
\foreach \i in {1,...,5} {
    \node[vertex] (u\i) at (0,-1.1*\i) {$u_{\i}$};
    \node[vertex] (v\i) at (4.2,-1.1*\i) {$v_{\i}$};
}
\foreach \i/\j in {1/1,2/1,2/2,3/1,3/2,3/3,4/1,4/2,4/3,4/4,5/1,5/2,5/3,5/4,5/5}
{
    \draw[gray!70, line width=0.5pt] (u\i) -- (v\j);
}
\foreach \i in {1,...,5} {
    \draw[line width=1.2pt] (u\i) -- (v\i);
}
\end{tikzpicture}
\caption{The lower-triangular graph $G_n$ in \cref{ex:el_counterexample}, for
$n=5$. The thick diagonal edges form its unique perfect matching, which is also
its matching-covered reduction.}
\end{figure}

\begin{proposition} \label{lem:triangular_gap}
Let $L_n$ denote the Laplacian of $G_n$, and let $\widetilde{L}_n$ denote the
Laplacian of its matching-covered reduction. Then
\begin{align*}
\frac{u\T \widetilde{L}_n^\dagger u}{u\T L_n^\dagger u}
=
\frac{n+1}{2H_n}
=
\Theta\Big(\frac{n}{\log{n}}\Big)
,
\end{align*}
where, as throughout, $u=(\mathbf{1}_n,-\mathbf{1}_n)\T \in \R^{2n}$ is
the bipartite demand vector, and $H_n=\sum_{i=1}^n 1/i$ is the $n$th harmonic
number.
\end{proposition}

\begin{proof}
First note that the graph $G_n$ has a unique perfect matching, namely
$\{(u_i,v_i)\}_{i=1}^n$, and therefore its matching-covered reduction is exactly
this diagonal matching. This is immediate by forward induction: the vertex $u_1$
is incident only to $v_1$, so the edge $(u_1,v_1)$ must be chosen in any perfect
matching, after which the same argument applies to the induced subgraph on
$\{u_2,\dots,u_n\} \cup \{v_2,\dots,v_n\}$.

Hence, the matching-covered reduction consists only of the diagonal edges, so it
is the disjoint union of $n$ isolated copies of $K_{1,1}$. By interleaving the
vertex ordering pair-by-pair as $(u_1, v_1, u_2, v_2, \dots, u_n, v_n)$, the
Laplacian $\widetilde{L}_n$ of the reduced graph is block diagonal with $n$
copies of
$
\begin{pmatrix}
1 & -1 \\
-1 & 1
\end{pmatrix}
$
along the diagonal, whose pseudoinverse is $\frac{1}{4}\begin{pmatrix} 1 & -1 \\
-1 & 1 \end{pmatrix}$. Since the restriction of the demand vector $u$ to each
block is $(1,-1)\T$, each block contributes
\begin{align*}
(1,-1)\frac{1}{4}
\begin{pmatrix}
1 & -1 \\
-1 & 1
\end{pmatrix}
\begin{pmatrix}
1 \\ -1
\end{pmatrix}
=
1,
\end{align*}
and summing over all $n$ blocks yields $u\T \widetilde{L}_n^\dagger u=n$.

Recall that the value $u\T L_n^\dagger u$ represents the total power dissipated
by the network (which equals its effective resistance) when we inject 1 Amp of
current into every single node on the left and extract 1 Amp from every node on
the right. To find $u\T L_n^\dagger u$, we have to solve the electrical equation
$L_n\phi = u$, where $\phi$ represents the electrical potential (voltage) at
each node.

To compute the electrical-flow value on the full unreduced graph, let $H_0=0$
and define vertex potentials $\phi \in \R^{2n}$ by
\begin{align*}
\phi_{u_i}
=
\frac{1}{n+1} \left( H_{n-i}-H_{i-1}+\frac{n}{i} \right),
\qquad
\phi_{v_j}
=
-\phi_{u_{n+1-j}}.
\end{align*}
By symmetry, it suffices to verify the Laplacian equations on the
$U$-side.\footnote{Let $\pi$ be the specific graph automorphism that swaps the
left and right vertex sets while reversing their indices. Because this
permutation perfectly preserves the graph's edges, the Laplacian matrix $L_n$
commutes with its permutation matrix ($P_\pi L_n = L_n P_\pi$). Since we define
$\phi$ such that $P_\pi\phi = -\phi$, it follows algebraically that
$P_\pi(L_n\phi) = L_n(P_\pi\phi)= -L_n\phi$; because the target $u$ shares this
exact anti-symmetry ($P_\pi u = -u$), satisfying the equations on the $U$-side
deterministically satisfies them on the $V$-side.} For $1 \le i \le n$, the
vertex $u_i$ has degree $i$ and neighbors exactly $v_1,\dots,v_i$, so
\begin{align*}
(L_n\phi)_{u_i} = i\phi_{u_i} - \sum_{j=1}^i \phi_{v_j}.
\end{align*}

Therefore, expanding this using the potential definitions gives:
\begin{align}
(n+1)(L_n\phi)_{u_i}
&=
i\left(H_{n-i}-H_{i-1}+\frac{n}{i}\right)
-
\sum_{j=1}^i (n+1)\phi_{v_j} \nonumber\\
&=
i(H_{n-i}-H_{i-1}) + n +
\sum_{k=n+1-i}^n \left(H_{n-k}-H_{k-1}+\frac{n}{k}\right).
\label{eq:proof_harmonics}
\end{align}
Here, we substituted $k = n+1-j$ in the summation over the $V$-potentials.
Because the closed-form prefix sum formula of the harmonic series requires the
upper summation bound to be non-negative, we handle the boundary case $i=n$ and
the general case $1 \le i \le n-1$ separately.

For the boundary case $i=n$, the equation simplifies significantly without
evaluating undefined harmonic numbers. The first term evaluates to $n(H_0 -
H_{n-1}) + n = -nH_{n-1} + n$. The summation over $k$ runs from $1$ to $n$:
\begin{align*}
\sum_{k=1}^n \left(H_{n-k}-H_{k-1}+\frac{n}{k}\right) = \sum_{k=1}^n H_{n-k} -
\sum_{k=1}^n H_{k-1} + n H_n = n H_n,
\end{align*}
since the two harmonic sums represent the exact same sequence in reverse (both
evaluate to $\sum_{r=0}^{n-1} H_r$) and cancel each other out. Thus,
\begin{align*}
(n+1)(L_n\phi)_{u_n} &= -nH_{n-1} + n + n H_n = n(H_n - H_{n-1}) + n \\
&= n\left(\frac{1}{n}\right) + n = n+1.
\end{align*}
For $1 \le i \le n-1$, we separate the summation in \cref{eq:proof_harmonics}
into three sums and use the prefix sum identity $\sum_{r=1}^m H_r=(m+1)H_m-m$,
which directly implies $\sum_{r=0}^m H_r = (m+1)H_m - m$ since $H_0 = 0$. We
evaluate the middle sum as
\begin{align*}
\sum_{r=n-i}^{n-1} H_r
&= \sum_{r=0}^{n-1} H_r - \sum_{r=0}^{n-i-1} H_r\\
&= \big(nH_{n-1} - (n-1)\big) - \big((n-i)H_{n-i-1} - (n-i-1)\big)\\
&= nH_{n-1} - (n-i)H_{n-i-1} - i~.
\end{align*}
This yields:
\begin{align*}
(n+1)(L_n\phi)_{u_i}
&=
i(H_{n-i}-H_{i-1}) + n +
\sum_{r=0}^{i-1} H_r -
\sum_{r=n-i}^{n-1} H_r +
n(H_n-H_{n-i}) \\
&=
i(H_{n-i}-H_{i-1}) + n + \Big(iH_{i-1}-(i-1)\Big)
-
\Big(nH_{n-1}-(n-i)H_{n-i-1}-i\Big) \\
&\hspace{1.5em}+
n(H_n-H_{n-i}) \\
&= i H_{n-i} - i H_{i-1} + n + i H_{i-1} - i + 1 - n H_{n-1} \\
&\hspace{1.5em} + (n-i)H_{n-i-1} + i + n H_n - n H_{n-i} \\
&= n + 1 - (n-i)H_{n-i} - nH_{n-1} + (n-i)H_{n-i-1} + nH_n \\
&= n + 1 - (n-i)\left(H_{n-i-1} + \frac{1}{n-i}\right) - nH_{n-1} +
(n-i)H_{n-i-1} + n\left(H_{n-1} + \frac{1}{n}\right) \\
&= n + 1 - (n-i)H_{n-i-1} - 1 - nH_{n-1} + (n-i)H_{n-i-1} + nH_{n-1} + 1 \\
&= n+1~.
\end{align*}

Thus $(L_n\phi)_{u_i}=1$ for all $i$, and as we argued by symmetry,
$(L_n\phi)_{v_j}=-1$ for all $j$, hence $L_n\phi=u$. Since $\phi$ has zero sum,
it follows that $\phi=L_n^\dagger u$. Therefore,
\begin{align*}
u\T L_n^\dagger u
=
u\T \phi
=
\sum_{i=1}^n \phi_{u_i} - \sum_{j=1}^n \phi_{v_j}
=
2 \sum_{i=1}^n \phi_{u_i}~.
\end{align*}
Finally, we get that
\begin{align*}
2 \sum_{i=1}^n \phi_{u_i}
=
\frac{2}{n+1}
\sum_{i=1}^n
\left(H_{n-i}-H_{i-1}+\frac{n}{i}\right)
=
\frac{2}{n+1} \sum_{i=1}^n \frac{n}{i}
=
\frac{2n}{n+1} H_n,
\end{align*}
since $\sum_{i=1}^n H_{n-i} = \sum_{i=1}^n H_{i-1}$. This proves the claim.
\end{proof}

\subsubsection{Efficient preprocessing algorithm}

The next proposition shows that the matching-covered reduction can be computed
in polynomial time as a preprocessing step before constructing the bilinear
estimator.

\begin{proposition} \label{lem:matching_covered_reduction}
Let $G=(U \cup V,E)$ be a bipartite graph with $|U|=|V|=n$ and $|E|=m$ that
contains at least one perfect matching. There is an efficient algorithm that
computes the matching-covered reduction of $G$, running in time $O(m^{1+o(1)})$.
\end{proposition}

\begin{proof}
We first compute one perfect matching $M$ of $G$.
This can be done in
$O(m^{1+o(1)})$ using the recent result of
\cite{chen2022maximum_sicomp} (A slower classical simpler algorithm by
Hopcroft-Karp, runs in $O(m\sqrt{n})$ time,  see \cite{cormen2009algorithms}).
Next, we construct a directed graph $D$ on the same vertex set $U \cup V$ by
orienting each edge of $G$ as follows:
\begin{enumerate}[label=(\roman*)]
    \item if $e=(u,v) \in M$, orient it as $v \to u$;
    \item if $e=(u,v) \notin M$, orient it as $u \to v$.
\end{enumerate}
We then compute the strongly connected components of $D$ in linear time. This is
standard and takes $O(m)$ time by depth first search (see
\cite{cormen2009algorithms}).

We say that an edge is \emph{allowed} if it is contained in some perfect
matching.
We claim that an edge $e=(u,v)$ is allowed
if and only if either $e \in M$, or $u$ and $v$ lie in the same strongly
connected component of $D$.

The forward direction is standard. Suppose $e \notin M$ is allowed, so there
exists a perfect matching $M'$ containing $e$. Then the symmetric difference $M
\triangle M'$ is a disjoint union of even $M$-alternating cycles and paths.
Because both $M$ and $M'$ are perfect matchings, only cycles can occur. The edge
$e$ lies on one of these alternating cycles, and under the orientation rule
above this cycle becomes a directed cycle in $D$. Hence $u$ and $v$ lie in the
same strongly connected component.

Conversely, suppose $e=(u,v) \notin M$ and that $u$ and $v$ lie in the same
strongly connected component of $D$. Then there exists a directed path from $v$
to $u$. Appending the arc $u \to v$ corresponding to $e$ yields a directed cycle
in $D$. By construction, this is an $M$-alternating cycle. Flipping the matching
status of the cycle edges transforms $M$ into another perfect matching that
contains $e$. Thus $e$ is allowed. Every edge of $M$ is trivially allowed.

Therefore, the matching-covered reduction of $G$ is obtained by keeping all
edges of $M$ together with all non-matching edges whose endpoints belong to the
same strongly connected component of $D$.
The running time is dominated by the time it takes to find $M$.
\end{proof}

\subsection{The Effective Sample Size}\label{app:examples}

This appendix proves the degree bounds of \cref{lem:degree_bound}, compares them
with the Laplacian energy, and shows that some of the optimal weights can be
negative. Only \cref{lem:degree_bound} is used in the proofs of our main
results.

\subsubsection{Proof of the degree
bounds}\label{app:degree_bound_proof}\label{sec:degree_bound}

\begin{proof}[Proof of \cref{lem:degree_bound}]
We express the Laplacian energy as a sum of squared potential differences, apply
Cauchy-Schwarz at each vertex, and then use the total degree to obtain the
edge-count bound.

Set $z=L^\dagger u$. Since $u$ is orthogonal to the kernel of $L$, we have
$Lz=u$. Consequently, the energy equals
\begin{align*}
    u\T L^\dagger u
    =u\T z
    =z\T Lz
    =\sum_{(i,j)\in E}(z_i-z_j)^2~,
\end{align*}
where the last identity follows by expanding $L=D-A_G$.
For a vertex $v$, let $N(v)$ be its set of neighbors. The equation $Lz=u$ and
the fact that $u_v\in\{-1,1\}$ give
\begin{align*}
    1=u_v^2
    =\left(\sum_{w\in N(v)}(z_v-z_w)\right)^2
    \le \deg(v)\sum_{w\in N(v)}(z_v-z_w)^2~.
\end{align*}
The last inequality is Cauchy-Schwarz. Since $G$ has a perfect matching, every
degree is positive, so the energy incident to $v$ is at least $1/\deg(v)$.

Each edge has exactly one endpoint in $U$. Summing these local bounds over $U$
therefore gives
\begin{align*}
    u\T L^\dagger u
    =\sum_{i\in U}\sum_{j\in N(i)}(z_i-z_j)^2
    \ge \sum_{i\in U}\frac{1}{\deg(i)}~.
\end{align*}
Summing instead over $V$ counts each edge exactly once as well, and yields $u\T
L^\dagger u\ge\sum_{j\in V}1/\deg(j)$. Together, these inequalities prove the
first inequality in \cref{eq:laplacian_energy_degree_bound}.

Finally, Cauchy-Schwarz applied to the degrees on $U$ gives
\begin{align*}
    n^2
    =\left(\sum_{i\in U}\sqrt{\deg(i)}\,\frac{1}{\sqrt{\deg(i)}}\right)^2
    \le \left(\sum_{i\in U}\deg(i)\right)
       \left(\sum_{i\in U}\frac{1}{\deg(i)}\right)
    =m\sum_{i\in U}\frac{1}{\deg(i)}~.
\end{align*}
Thus $\sum_{i\in U}1/\deg(i)\ge n^2/m$, which lower-bounds the maximum in
\cref{eq:laplacian_energy_degree_bound} and proves its second inequality.
\end{proof}

\subsubsection{Comparing Laplacian and degree bounds}\label{app:ratio_bound}

The degree bounds of \cref{lem:degree_bound} bound $\neff(G)$ from below, and
the minimum-norm characterization of $\neff(G)$ in the proof of
\cref{lem:geom_opt} yields upper bounds from explicit flows. The next example
uses such a flow to show that the degree bound is nearly tight for the time
windows of \cref{fig:intro_examples} (c); \cref{lem:ratio_bound} then shows that
it can be loose by a factor of order $n$.

\begin{example}[Time windows]\label{ex:time_window}
Let $w\ge1$ and $n\ge2w$, and let $G$ be the time-window graph, with an edge
$(i,j)$ for all $i,j\in[n]$ such that $\abs{i-j}\le w$. We show that $G$ is
matching-covered and that
\begin{align*}
    \frac{n}{2w+1}\le\neff(G)\le\frac{n}{2w+1}+\frac{w}{2}~.
\end{align*}
For an edge $(i,j)$ with $i<j$, the perfect matching that maps $i$ to $j$, maps
each $k$ with $i<k\le j$ to $k-1$, and maps every other vertex to itself uses
only edges of $G$. Edges with $i>j$ are handled symmetrically, and edges with
$i=j$ lie in the identity matching, so $G$ is matching-covered. Every vertex has
degree at most $2w+1$, so \cref{lem:degree_bound} gives the lower bound.

For the upper bound, the proof of \cref{lem:geom_opt} shows that
$\neff(G)=\norm{x^\star}_2^2$ is the smallest squared norm of a flow
$x\in\R^{|E|}$ with $Bx=u$. We represent a flow by the $n\times n$ matrix $P$
with entries $P_{ij}=x_{(i,j)}$ for $(i,j)\in E$ and $P_{ij}=0$ otherwise; the
condition $Bx=u$ states that every row and every column of $P$ sums to one. Let
$P_{ij}=1/(2w+1)$ whenever $0<\abs{i-j}\le w$, and let
$P_{ii}=1-(\deg(i)-1)/(2w+1)$. The matrix $P$ is symmetric and its rows sum to
one, so it defines a feasible flow. A row with $w<i\le n-w$ has $\deg(i)=2w+1$
entries, all equal to $1/(2w+1)$, and contributes $1/(2w+1)$ to
$\norm{P}_\frob^2$. A row with $i\le w$ has $\deg(i)=w+i$ entries, since
$n\ge2w$. Writing $k=w+2-i\in\{2,\ldots,w+1\}$, the matrix has $2w+1-k$
off-diagonal entries equal to $1/(2w+1)$ and the diagonal entry $k/(2w+1)$, so
it contributes $1/(2w+1)+k(k-1)/(2w+1)^2$. By symmetry, the rows with $i>n-w$
contribute the same amounts. Summing over all rows and using
$\sum_{k=2}^{w+1}k(k-1)=w(w+1)(w+2)/3$ gives
\begin{align*}
    \neff(G)\le\norm{P}_\frob^2
    =\frac{n}{2w+1}+\frac{2w(w+1)(w+2)}{3(2w+1)^2}
    \le\frac{n}{2w+1}+\frac{w}{2}~,
\end{align*}
where the last inequality is equivalent to $4(w+1)(w+2)\le3(2w+1)^2$, that is,
to $8w^2\ge5$.
\end{example}

We now quantify, for general graphs, the loss from replacing the exact graph
factor in \cref{thm:meannonzero_result} by its degree-based upper bound. The
comparison below concerns squared weight norms; taking square roots gives the
corresponding comparison between estimation-error bounds.

\begin{proposition} \label{lem:ratio_bound}
Let $V_{\mathrm{lap}}$ denote the exact minimal squared norm from
\cref{lem:geom_opt}, and let $V_{\mathrm{deg}}$ denote the degree-based upper
bound from \cref{lem:degree_bound}, namely,
\begin{align*}
    V_{\mathrm{lap}} = (u\T L^\dagger u)^{-1}~,\qquad
    V_{\mathrm{deg}} = \min \left\{ \left( \sum_{i \in U} \frac{1}{\deg(i)}
    \right)^{-1}, \left( \sum_{j \in V} \frac{1}{\deg(j)} \right)^{-1}
    \right\}~.
\end{align*}
For any bipartite graph $G$ with $n$ vertices on each side containing a perfect
matching, the ratio $V_{\mathrm{deg}} / V_{\mathrm{lap}}$ is at most $n$.
Furthermore, this bound is asymptotically tight for matching-covered graphs:
there exists a family of matching-covered bipartite graphs for which the ratio
is $\Theta(n)$.
\end{proposition}

\begin{proof}
We first establish the upper bound. By \cref{lem:geom_opt}, $V_{\mathrm{lap}} =
(\|x^*\|_2^2)^{-1}$, where $x^*$ is the minimal norm flow on the affine hull of
the perfect matching indicator vectors. Because $G$ contains at least one
perfect matching $M$, its indicator vector $x_M \in \{0,1\}^m$ lies in this
affine hull. Since a perfect matching contains exactly $n$ edges, its squared
Euclidean norm is $\|x_M\|_2^2 = n$. As $x^*$ is the minimum norm point in the
affine hull, we have $\|x^*\|_2^2 \le n$, which implies $V_{\mathrm{lap}} \ge
1/n$.

For the degree-based bound $V_{\mathrm{deg}}$, observe that the maximum possible
degree of any vertex in a simple bipartite graph with $n$ vertices on each side
is $n$. Thus, $\frac{1}{\deg(i)} \ge \frac{1}{n}$ for all $i \in U$. Summing
this over all $n$ vertices in $U$ yields:
\begin{align*}
    \sum_{i \in U} \frac{1}{\deg(i)} \ge \sum_{i \in U} \frac{1}{n} = 1 .
\end{align*}
This implies $V_{\mathrm{deg}} \le 1$. Taking the ratio gives $V_{\mathrm{deg}} /
V_{\mathrm{lap}} \le 1 / (1/n) = n$.

To prove asymptotic tightness, let $k \ge 2$ and set $n=3k$. We partition $U=U_1
\cup U_2$ and $V=V_1 \cup V_2$ so that $|U_1|=|V_2|=2k$ and $|U_2|=|V_1|=k$. We
then construct a bipartite graph $G_k$ by placing all edges of $U_1 \times V_1$
and all edges of $U_2 \times V_2$, and by adding a matching $E_C$ of size $k+1$
between $k+1$ selected vertices of $U_1$ and $k+1$ selected vertices of $V_2$.
We refer to the edges of $E_C$ as the cross edges.

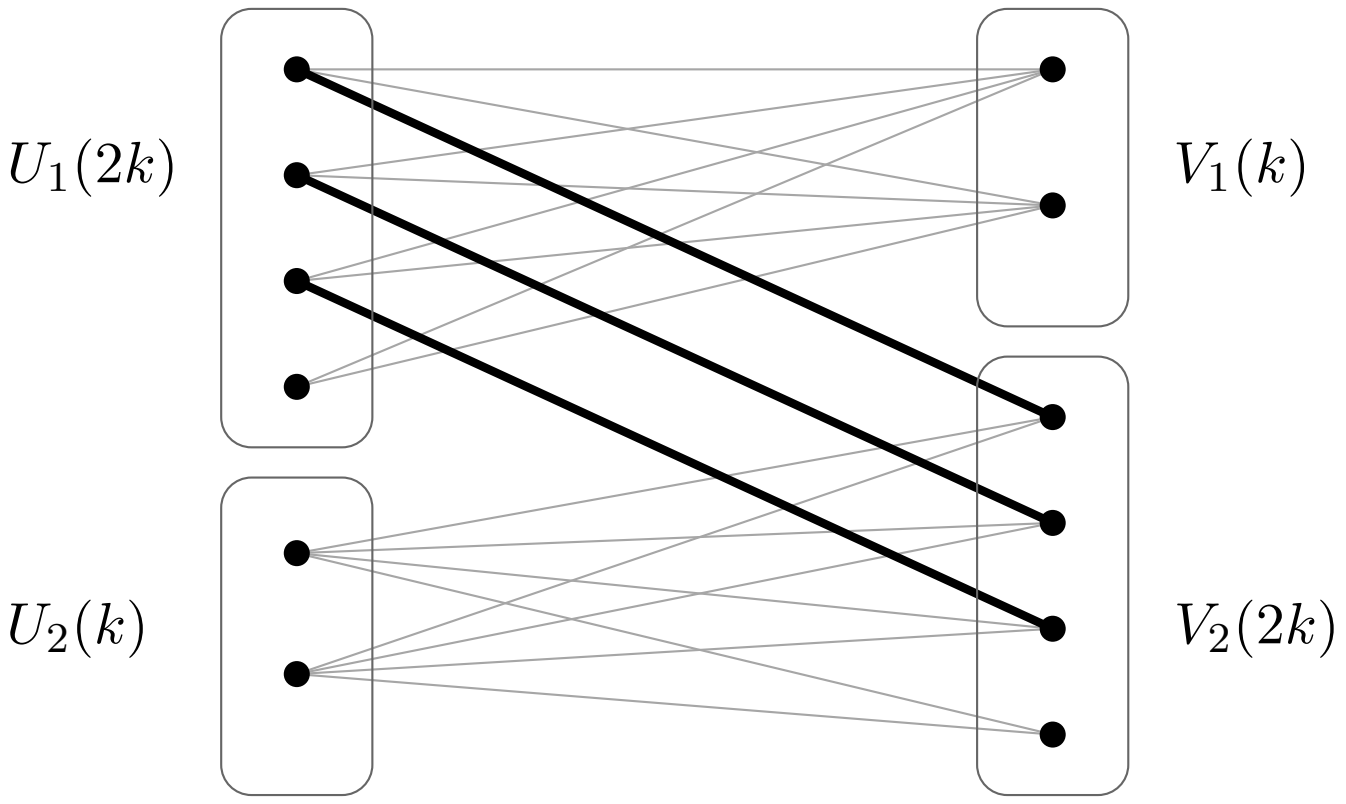
\begin{figure}[ht]
    \centering
    \begin{tikzpicture}[
        vertex/.style={circle, draw=black, fill=black, inner sep=0pt, minimum
        size=4.5pt},
        dense edge/.style={-, thin, black!35},
        cross edge/.style={-, ultra thick, black},
        set border/.style={draw=black!60, rounded corners=2mm, thin}
    ]

        \foreach \i/\y in {1/4.8,2/4.1,3/3.4,4/2.7} {
            \coordinate (u1\i) at (0,\y);
        }
        \foreach \i/\y in {1/4.8,2/3.9} {
            \coordinate (v1\i) at (5,\y);
        }
        \foreach \i/\y in {1/1.6,2/0.8} {
            \coordinate (u2\i) at (0,\y);
        }
        \foreach \i/\y in {1/2.5,2/1.8,3/1.1,4/0.4} {
            \coordinate (v2\i) at (5,\y);
        }

        \foreach \i in {1,2,3,4} {
            \foreach \j in {1,2} {
                \draw[dense edge] (u1\i) -- (v1\j);
            }
        }
        \foreach \i in {1,2} {
            \foreach \j in {1,2,3,4} {
                \draw[dense edge] (u2\i) -- (v2\j);
            }
        }

        \draw[cross edge] (u11) -- (v21);
        \draw[cross edge] (u12) -- (v22);
        \draw[cross edge] (u13) -- (v23);

        \draw[set border] (-0.5,2.3) rectangle (0.5,5.2);
        \draw[set border] (-0.5,0.0) rectangle (0.5,2.1);
        \draw[set border] (4.5,3.1) rectangle (5.5,5.2);
        \draw[set border] (4.5,0.0) rectangle (5.5,2.9);

        \node at (-1.35,4.15) {$U_1(2k)$};
        \node at (-1.45,1.1) {$U_2(k)$};
        \node at (6.25,4.15) {$V_1(k)$};
        \node at (6.35,1.1) {$V_2(2k)$};

        \foreach \i in {1,2} {
            \node[vertex] at (u2\i) {};
            \node[vertex] at (v1\i) {};
        }
        \foreach \i in {1,2,3,4} {
            \node[vertex] at (u1\i) {};
            \node[vertex] at (v2\i) {};
        }
    \end{tikzpicture}

    \caption{A schematic illustration of the family of graphs used in the proof
    of \cref{lem:ratio_bound}. The gray edges represent the complete bipartite
    blocks $U_1 \times V_1$ and $U_2 \times V_2$, while the thick black edges
    represent the cross-edge matching $E_C$ of size $k+1$ between selected
    vertices of $U_1$ and $V_2$. The picture shows the case $k=2$, so
    $|U_1|=|V_2|=4$, $|U_2|=|V_1|=2$, and $|E_C|=3$.}
    \label{fig:ratio_bound_matching_covered}
\end{figure}

We first claim that $G_k$ is matching-covered; see
\cref{fig:ratio_bound_matching_covered} for the block structure. Any perfect
matching must match all vertices of $V_1$, and since $V_1$ is adjacent only to
$U_1$, exactly $k$ vertices of $U_1$ must be matched to $V_1$. Because
$|U_1|=2k$, the remaining $k$ vertices of $U_1$ must be matched to $V_2$. The
only edges from $U_1$ to $V_2$ are the $k+1$ cross edges, so every perfect
matching uses exactly $k$ of them. Conversely, any choice of $k$ cross edges
extends to a perfect matching: the unmatched vertices in $U_1$ and $V_1$ can be
perfectly matched inside the complete bipartite graph $U_1 \times V_1$, and the
unmatched vertices in $U_2$ and $V_2$ can be perfectly matched inside $U_2
\times V_2$. It follows that each cross edge belongs to a perfect matching. The
same extension argument shows that every edge of $U_1 \times V_1$ belongs to a
perfect matching, by selecting $k$ cross edges that avoid its endpoint in $U_1$
if needed, and similarly every edge of $U_2 \times V_2$ belongs to a perfect
matching by selecting $k$ cross edges that avoid its endpoint in $V_2$ if
needed. Hence $G_k$ is matching-covered.

We next compute the degree-based quantity. Exactly $k+1$ vertices of $U_1$ are
incident to a cross edge, so they have degree $k+1$, while the remaining $k-1$
vertices of $U_1$ have degree $k$. Every vertex of $U_2$ has degree $2k$.
Therefore,
\begin{align*}
    \sum_{i \in U} \frac{1}{\deg(i)}
    = (k+1)\frac{1}{k+1} + (k-1)\frac{1}{k} + k\frac{1}{2k}
    = \frac{5}{2} - \frac{1}{k}
    .
\end{align*}
By symmetry, the same value is obtained on the $V$ side, and therefore
\begin{align*}
    V_{\mathrm{deg}} = \left(\frac{5}{2} - \frac{1}{k}\right)^{-1} = \Theta(1) .
\end{align*}

Finally, we lower bound the Laplacian energy. Let $x^*=B\T L^\dagger u$ be the
minimum-energy flow from \cref{lem:geom_opt}. Since $G_k$ is matching-covered,
we may sum the conservation equations $Bx^*=u$ over the vertex set $U_1 \cup
V_1$. All contributions from edges internal to $U_1 \cup V_1$ cancel, and the
only edges leaving this set are the $k+1$ cross edges, each oriented from $U_1$
to $V_2$. Because the total demand on $U_1 \cup V_1$ is $|U_1|-|V_1|=2k-k=k$, we
obtain
$
    \sum_{e \in E_C} x_e^* = k .
$
Applying Cauchy-Schwarz on the set $E_C$ yields
\begin{align*}
    \sum_{e \in E_C} (x_e^*)^2 \ge \frac{\left(\sum_{e \in E_C}
    x_e^*\right)^2}{|E_C|} = \frac{k^2}{k+1} .
\end{align*}
Hence
$
    u\T L^\dagger u = \|x^*\|_2^2 \ge \frac{k^2}{k+1} ,
$
which implies
\begin{align*}
    V_{\mathrm{lap}} \le \frac{k+1}{k^2} = \Theta\left(\frac{1}{k}\right) =
    \Theta\left(\frac{1}{n}\right) .
\end{align*}
Combining this with $V_{\mathrm{deg}}=\Theta(1)$ gives
\begin{align*}
    \frac{V_{\mathrm{deg}}}{V_{\mathrm{lap}}} = \Theta(k) = \Theta(n) ,
\end{align*}
as claimed.
\end{proof}

\subsubsection{Optimal weights may be negative}\label{app:negative_weights}

The electrical flow $x^\star$ in the proof of \cref{lem:geom_opt} lies in
$\operatorname{aff}(\mathcal P(G))$ but need not lie in $\mathcal P(G)$, because
some of its coordinates can be negative.

\begin{example}[Negative weights]\label{ex:negative_weights}
Write $u_i$ and $v_j$ for the $i$th vertex of $U$ and the $j$th vertex of $V$.
Let $n=5$, and let $G$ consist of the five edges $u_3v_1,\ldots,u_3v_5$ together
with the nine edges
\begin{align*}
    u_1v_1,\ u_1v_4,\ u_2v_3,\ u_2v_4,\ u_4v_2,\ u_4v_4,\ u_4v_5,\ u_5v_4,%
    \ u_5v_5~.
\end{align*}
The six perfect matchings
\begin{align*}
    &\{u_1v_1,u_2v_3,u_3v_2,u_4v_4,u_5v_5\},\quad
    \{u_1v_1,u_2v_3,u_3v_2,u_4v_5,u_5v_4\},\quad
    \{u_1v_1,u_2v_3,u_3v_4,u_4v_2,u_5v_5\},\\
    &\{u_1v_1,u_2v_3,u_3v_5,u_4v_2,u_5v_4\},\quad
    \{u_1v_1,u_2v_4,u_3v_3,u_4v_2,u_5v_5\},\quad
    \{u_1v_4,u_2v_3,u_3v_1,u_4v_2,u_5v_5\}
\end{align*}
together cover every edge, so $G$ is matching-covered. It is also connected,
since $u_3$ is adjacent to every vertex of $V$. Let $z\in\R^{10}$ take the
values $\frac1{20}(7,7,-1,3,9)$ on $u_1,\ldots,u_5$ and
$\frac1{20}(-7,-9,-7,1,-3)$ on $v_1,\ldots,v_5$. Checking the ten vertices one
at a time shows that $Lz=u$; for instance, $u_3$ has degree five and
\begin{align*}
    (Lz)_{u_3}=5\cdot\Big(-\frac1{20}\Big)-\frac{-7-9-7+1-3}{20}=1~.
\end{align*}
Because $G$ is connected, the kernel of $L$ consists of the constant vectors, so
$z$ and $L^\dagger u$ differ by a constant vector. The matrix $B\T$ maps
constant vectors to zero, and therefore $x^\star=B\T L^\dagger u=B\T z$. Its
coordinate on the edge $u_3v_4$ is $z_{u_3}-z_{v_4}=-1/10$, and the optimal
weight $w^\star=x^\star/\neff(G)$ is negative on this edge as well, where
$\neff(G)=\norm{x^\star}_2^2=5/2$.
\end{example}

\subsection{Affine Losses from Exponential
Families}\label{app:exponential_family_affine_losses}

In this appendix, we justify the sufficient condition for affine regression
losses in \cref{sec:problem_setting}. The key is that the natural parameter of
an exponential family multiplies the label, while the remaining dependence on
the prediction is contained in a normalizing term.

To cover both discrete and continuous labels, let $\nu$ be a fixed reference
measure on $\cY\subseteq\R$, such as counting measure for discrete labels or
Lebesgue measure for continuous labels. A single-parameter canonical exponential
family with sufficient statistic $y$ has densities, with respect to $\nu$, of
the form
\begin{align}\label{eq:canonical_exponential_family}
    p_{\vartheta}(y)
    =b(y)\exp\{\vartheta y-\Lambda(\vartheta)\},
    \qquad
    \Lambda(\vartheta)=\log\int_{\cY} b(t)e^{\vartheta t}\,\nu(dt)~.
\end{align}
Here $b:\cY\to(0,\infty)$ is a fixed function, $\vartheta\in\R$ is the
\emph{natural parameter}, and its domain $\mathcal I$ consists of the values for
which the integral is positive and finite. The \emph{log-partition function}
$\Lambda$ ensures that $p_{\vartheta}$ integrates to one. The support $\cY$ and
the function $b$ do not depend on $\vartheta$. A prediction $z\in\cZ$ selects a
distribution through a fixed map $\eta:\cZ\to\mathcal I$; in particular, $z$
need not itself be the natural parameter.

The following proposition gives the affine representation up to a label-only
term.
\begin{proposition}[Affine representation of exponential-family
losses]\label{prop:exponential_family_affine_loss}
For the family in \cref{eq:canonical_exponential_family}, define the negative
log-likelihood loss by $\ell(z,y)=-\log p_{\eta(z)}(y)$. Then
\begin{align*}
    \ell(z,y)=f_1(z)+yf_2(z)+r(y),
    \qquad
    f_1(z)=\Lambda(\eta(z)),\quad f_2(z)=-\eta(z),\quad r(y)=-\log b(y)~.
\end{align*}
Consequently, the loss $\widetilde\ell(z,y)=\ell(z,y)-r(y)$ is affine in $y$.
\end{proposition}

The affine representation here is understood up to the label-only term $r(y)$,
which may be nonlinear in $y$. Thus the original loss $\ell(z,y)$ need not be
affine in $y$; the modified loss $\widetilde\ell(z,y)=f_1(z)+yf_2(z)$ is affine.
For any data distribution and hypothesis class such that $r(Y)$ and
$\ell(h(X),Y)$ are integrable for every $h\in\hyps$, removing $r(y)$ shifts
every hypothesis' population loss by the same constant $-\E[r(Y)]$. Hence the
two losses have the same population-risk minimizers and the same excess risks.

\begin{proof}
We obtain the decomposition by expanding the negative logarithm. Since $b(y)>0$
and $\eta(z)\in\mathcal I$, taking the negative logarithm in
\cref{eq:canonical_exponential_family} gives
\begin{align*}
    -\log p_{\eta(z)}(y)
    =\Lambda(\eta(z))-y\eta(z)-\log b(y)~.
\end{align*}
This is the stated decomposition, and subtracting $r(y)=-\log b(y)$ leaves
$\widetilde\ell(z,y)=f_1(z)+yf_2(z)$, which is affine in $y$.
\end{proof}

This argument concerns the form of the loss and does not require the data
distribution to belong to the exponential family. For example, a Gaussian model
with mean $z$ and fixed variance $\sigma^2>0$ has negative log-likelihood
$(y-z)^2/(2\sigma^2)+\tfrac12\log(2\pi\sigma^2)$. Multiplying by $2\sigma^2$ and
removing the constant $\sigma^2\log(2\pi\sigma^2)$ yields the square loss
$(y-z)^2=y^2-2yz+z^2$. Removing the label-only term $y^2$ then gives the affine
loss $z^2-2yz$, with $f_1(z)=z^2$ and $f_2(z)=-2z$. For a Poisson model with
mean $z>0$, $p(y)=e^{-z}z^y/y!$ for nonnegative integers $y$, so
$\ell(z,y)=z-y\log z+\log(y!)$ and removing $\log(y!)$ gives $f_1(z)=z$ and
$f_2(z)=-\log z$.

\end{document}